\documentclass[11pt]{article}

\usepackage{fullpage}
\usepackage{multirow}
\usepackage{afterpage}

\usepackage{mathtools}
\usepackage{amssymb,amsfonts,amsthm}
\usepackage{amsbsy}

\usepackage{thmtools}

\usepackage[T1]{fontenc}
\usepackage[english]{babel}
\usepackage[utf8]{inputenc}
\usepackage{dsfont}

\usepackage{graphicx}
\usepackage{wrapfig}
\usepackage{sidecap}
\usepackage{caption}
\usepackage{subcaption} 
\usepackage{tikz}
\usepackage{tikz-3dplot}
\usetikzlibrary{arrows.meta,calc,3d}

\usepackage{pgfplots}
\pgfplotsset{compat=1.18}

\usepackage[ruled,vlined,linesnumbered]{algorithm2e}

\usepackage{booktabs}
\usepackage{tabularx}
\usepackage{array}

\usepackage{xcolor}
\usepackage[colorlinks,citecolor=blue,urlcolor=blue,linkcolor=blue]{hyperref}

\usepackage[
    style=numeric,
    backend=biber,
    maxbibnames=99
]{biblatex}
\theoremstyle{plain}
\newtheorem{theorem}{Theorem}[section]
\newtheorem{lemma}[theorem]{Lemma}
\newtheorem{proposition}[theorem]{Proposition}
\newtheorem{corollary}[theorem]{Corollary}

\theoremstyle{definition}
\newtheorem{definition}[theorem]{Definition}
\newtheorem{remark}[theorem]{Remark}
\newtheorem{example}[theorem]{Example}

\newif\ifshowcomments
\showcommentsfalse

\DeclareMathOperator*{\argmax}{arg\,max}
\DeclareMathOperator*{\argmin}{arg\,min}

\DeclareMathOperator{\aff}{aff}
\DeclareMathOperator{\affdim}{\mathsf{affdim}}
\DeclareMathOperator{\colspan}{col}

\DeclareMathOperator{\cone}{cone}
\DeclareMathOperator{\conv}{conv}
\DeclareMathOperator{\interior}{int}
\DeclareMathOperator{\Ker}{ker}

\DeclareMathOperator{\linear}{Linear}
\DeclareMathOperator{\lineality}{lin}
\DeclareMathOperator{\proj}{proj}
\DeclareMathOperator{\rank}{rank}
\DeclareMathOperator{\rec}{rec}
\DeclareMathOperator{\relint}{relint}
\DeclareMathOperator{\rowspan}{row}
\DeclareMathOperator{\spann}{span}

\DeclareMathOperator{\ExtRays}{ExtRays}
\DeclareMathOperator{\err}{err}
\DeclareMathOperator{\dist}{dist}

\renewcommand{\Pr}{\mathbb{P}}

\newcommand{\round}[2]{{#1}^{(#2)}}

\newcommand{\FAIL}{\textsc{fail}}

\newcommand{\Afr}{\mathfrak{A}}
\newcommand{\Dfr}{\mathfrak{D}}

\newcommand{\sCont}{s_{\mathrm{cont}}^\star}
\newcommand{\sImp}{s_{\mathrm{imp}}^\star}
\newcommand{\sSnd}{s_{\mathrm{snd}}^\star}
\newcommand{\sRet}{s_{\mathrm{ret}}^\star}
\newcommand{\sEx}{s_{\mathrm{ex}}^\star}

\newcommand{\Ipareto}{\mathfrak{I}_{\mathrm{P}}}
\newcommand{\Iviol}{\mathfrak{I}_{\mathrm{V}}}

\newcommand{\Bb}{\mathbb{B}}

\newcommand{\Rb}{\mathbb{R}}
\newcommand{\Sb}{\mathbb{S}}

\newcommand{\Zb}{\mathbb{Z}}

\newcommand{\Ac}{\mathcal{A}}
\newcommand{\Bc}{\mathcal{B}}
\newcommand{\Cc}{\mathcal{C}}
\newcommand{\Dc}{\mathcal{D}}
\newcommand{\Ec}{\mathcal{E}}
\newcommand{\Fc}{\mathcal{F}}
\newcommand{\Gc}{\mathcal{G}}
\newcommand{\Hc}{\mathcal{H}}
\newcommand{\Ic}{\mathcal{I}}
\newcommand{\Jc}{\mathcal{J}}
\newcommand{\Kc}{\mathcal{K}}
\newcommand{\Lc}{\mathcal{L}}
\newcommand{\Mc}{\mathcal{M}}
\newcommand{\Nc}{\mathcal{N}}

\newcommand{\Pc}{\mathcal{P}}
\newcommand{\Qc}{\mathcal{Q}}

\newcommand{\Sc}{\mathcal{S}}
\newcommand{\Tc}{\mathcal{T}}
\newcommand{\Uc}{\mathcal{U}}
\newcommand{\Vc}{\mathcal{V}}
\newcommand{\Wc}{\mathcal{W}}
\newcommand{\Xc}{\mathcal{X}}
\newcommand{\Yc}{\mathcal{Y}}

\newcommand{\tFc}{\widetilde{\Fc}}

\newcommand{\Qex}{\mathfrak{Q}_{\mathrm{ex}}}

\newcommand{\Psf}{\mathsf{P}}

\newcommand{\Vsf}{\mathsf{V}}

\newcommand{\ba}{\mathbf{a}}
\newcommand{\bb}{\mathbf{b}}
\newcommand{\bc}{\mathbf{c}}
\newcommand{\bd}{\mathbf{d}}
\newcommand{\be}{\mathbf{e}}
\newcommand{\bff}{\mathbf{f}}
\newcommand{\bg}{\mathbf{g}}
\newcommand{\bh}{\mathbf{h}}

\newcommand{\bk}{\mathbf{k}}

\newcommand{\bm}{\mathbf{m}}
\newcommand{\bn}{\mathbf{n}}

\newcommand{\bp}{\mathbf{p}}
\newcommand{\bq}{\mathbf{q}}
\newcommand{\br}{\mathbf{r}}

\newcommand{\bt}{\mathbf{t}}
\newcommand{\bu}{\mathbf{u}}
\newcommand{\bv}{\mathbf{v}}
\newcommand{\bw}{\mathbf{w}}
\newcommand{\bx}{\mathbf{x}}
\newcommand{\by}{\mathbf{y}}
\newcommand{\bz}{\mathbf{z}}

\newcommand{\bA}{\mathbf{A}}
\newcommand{\bB}{\mathbf{B}}
\newcommand{\bC}{\mathbf{C}}
\newcommand{\bD}{\mathbf{D}}

\newcommand{\bF}{\mathbf{F}}
\newcommand{\bG}{\mathbf{G}}

\newcommand{\bI}{\mathbf{I}}
\newcommand{\bJ}{\mathbf{J}}

\newcommand{\bL}{\mathbf{L}}
\newcommand{\bM}{\mathbf{M}}

\newcommand{\bP}{\mathbf{P}}
\newcommand{\bQ}{\mathbf{Q}}
\newcommand{\bR}{\mathbf{R}}
\newcommand{\bS}{\mathbf{S}}

\newcommand{\bU}{\mathbf{U}}
\newcommand{\bV}{\mathbf{V}}
\newcommand{\bW}{\mathbf{W}}
\newcommand{\bX}{\mathbf{X}}
\newcommand{\bY}{\mathbf{Y}}
\newcommand{\bZ}{\mathbf{Z}}

\newcommand{\bzero}{\mathbf{0}}
\newcommand{\bone}{\mathbf{1}}

\newcommand{\balpha}{\boldsymbol{\alpha}}
\newcommand{\bbeta}{\boldsymbol{\beta}}

\newcommand{\blambda}{\boldsymbol{\lambda}}
\newcommand{\bmu}{\boldsymbol{\mu}}
\newcommand{\bnu}{\boldsymbol{\nu}}

\newcommand{\bGamma}{\boldsymbol{\Gamma}}
\newcommand{\bDelta}{\boldsymbol{\Delta}}

\newcommand{\bLambda}{\boldsymbol{\Lambda}}

\newcommand{\bSigma}{\boldsymbol{\Sigma}}

\newcommand{\IntDualBasis}{\textsc{IntDualBasis}}
\newcommand{\ImprovLin}{\textsc{ImprovementLinear}}
\newcommand{\ImprovLinMonotone}{\textsc{ImprovementLinearMonotone}}

\newcommand{\MinimalPointedVRep}{\textsc{MinimalPointedVRep}}
\newcommand{\ProjNetScore}{\textsc{ProjNetScore}}

\newcommand{\MinExactParetoScore}{\textsc{MinimumExactParetoScore}}

\newcommand{\pareto}{\mathsf{Pareto}}

\newcommand{\Kcpt}{\mathcal{K}_{\mathrm{pt}}}

\usepackage[margin=.75in]{geometry}

\title{Dimension Reduction for Comparison and Optimization}

\author{Mina Karzand%
}
\date{
Department of Statistics and Data Science\\
University of California, Davis\\
\texttt{mkarzand@ucdavis.edu}
}

\begin{document}

\maketitle
 
\begin{abstract}
Consider an agent whose performance is described by
a high-dimensional feature vector but evaluated through
a small number of scores.
How many scores are necessary to compare agents
or identify those that are Pareto optimal under
prescribed performance criteria?
Given a feature space $\Fc\subseteq\Rb^d$ and a
preorder induced by a polyhedral comparison cone,
we seek a linear score function
$S(\bff)=\bS\bff\in\Rb^s$ of minimum dimension $s$.
Exact improvement requires that improvements in the
scores imply improvements under the original preorder.
When $\Fc$ has nonempty relative interior, we
characterize the minimum dimension for exact
improvement and construct optimal scores.
For multiobjective optimization, we show that preserving
the Pareto set can require substantially fewer scores
than reproducing all pairwise comparisons.
However, for compact convex feature spaces with smooth
boundary, exact Pareto identification requires
reproducing the entire comparison preorder unless
every feature vector is Pareto optimal.
We also study relaxed improvement, allowing
score-improving movements to deviate from the
comparison cone within a prescribed tolerance.
For componentwise comparisons with matched $\ell_p$
movement and deviation norms, we characterize the
exact tradeoff between score dimension and tolerance.
For a corresponding family of distributions on
feature movements, we construct linear scores that
simultaneously attain the deterministic frontier
and the optimal exponential decay rate of the
conditional violation probability under a coverage
constraint.
For nearly rank-one Gaussian movements, we characterize
how the orientation of the limiting line relative to the
comparison cone determines whether a single score can
certify improvement with vanishing failure probability
at fixed positive coverage.
\end{abstract}



\tableofcontents

\section{Introduction}

There is an inherent tension between compression and information
preservation in dimension reduction.
The choice of dimension-reduction method depends on what
information the compressed representation must preserve.
The downstream task therefore determines the appropriate
criterion for fidelity.

We study dimension reduction for the purpose of comparison.
Consider a feature vector $\bff\in\Fc\subseteq\Rb^d$
describing, for example, various aspects of the performance
of an agent or an institution.
We refer to $\Fc$ as the feature space.
Given prescribed criteria for comparing feature vectors,
we seek to design a linear score function
$S(\bff)=\bS\bff\in\Rb^s$ that summarizes the $d$ features
in $s$ scores for direct comparison.
The succinctness of this summary is measured by its
dimension $s$.
In applications such as ranking, incentivization,
and multiobjective optimization, the scores should
certify improvements under the original comparison
criteria or preserve the original optimal solutions.

Principal component analysis seeks to minimize reconstruction
error~\cite{pearson1901liii}, while Johnson--Lindenstrauss
embeddings approximately preserve pairwise Euclidean
distances~\cite{johnson1984extensions}.
A low-dimensional representation may satisfy either objective
and still fundamentally alter the comparisons among feature
vectors.
Neither method is designed to preserve which feature vectors
improve upon which others, which remain incomparable, or
which remain optimal when the resulting coordinates are
used directly as scores.
We ask how few linear scores suffice to meet prescribed
comparison and optimization objectives.

Consider, for example, the evaluation of Medicare health
plans.
To facilitate comparisons among plans,
Zaslavsky et al.~\cite{zaslavsky2002combining} proposed
four composite scores based on an analysis of 20 performance
measures.
They observed that further aggregation would make
comparisons among plans depend on additional tradeoffs
among distinct aspects of healthcare quality.
For instance, how much improvement in customer service
should compensate for a deterioration in the quality of
care received at a physician's office?
In the absence of a principled basis for determining
the relative weights of these aspects of care, the authors
recommended against further dimension reduction.

In multiobjective optimization, each feature may represent
the value of an objective function, and $\Fc$ the set of
attainable objective vectors.
The goal is to identify the Pareto-optimal feature vectors
in $\Fc$.
Dimension reduction in this setting corresponds to replacing
the $d$ original objectives by $s$ linear combinations of
them.
Such a reduction can cause some feature vectors to lose
their Pareto optimality and others to become Pareto optimal.
We seek to design scores that prevent one or both types
of changes.

A convex cone $\Cc\subseteq\Rb^d$ induces a
\emph{preorder} on $\Rb^d$ defined by
$\bff'\succeq_{\Cc}\bff$ if $\bff'-\bff\in\Cc$.
The componentwise order commonly used in multiobjective
optimization corresponds to $\Cc=\Rb^d_+$.
More general comparison cones encode both changes that are immaterial to comparison and acceptable tradeoffs among features. 
In this paper, we restrict attention to polyhedral
comparison cones, which correspond to finitely many
linear comparison criteria.
Score vectors, in turn, are compared componentwise.

We consider two distinct classes of objectives for the
design of linear scores.
The \emph{exact improvement objective} requires that
every improvement in the scores constitute an improvement
under the original preorder, i.e.,
\[
S(\bff')\succeq S(\bff)
\quad\Longrightarrow\quad
\bff'\succeq_{\Cc}\bff,
\qquad \bff,\bff'\in\Fc.
\]
Thus, the only way to improve the scores is to improve
performance under the original comparison criteria.

The \emph{Pareto objectives} concern the optimization
of the scores over $\Fc$.
\emph{Pareto retention} requires that every Pareto-optimal
feature vector attain Pareto-optimal scores.
Conversely, \emph{Pareto soundness} requires that every
feature vector attaining Pareto-optimal scores be Pareto
optimal under the original preorder.
Requiring both yields \emph{exact Pareto identification}.

A linear score function is \emph{linear--monotone} if it
preserves the original comparisons, i.e.,
$\bff'\succeq_{\Cc}\bff$ implies
$S(\bff')\succeq S(\bff)$ for all $\bff,\bff'\in\Fc$.
Given a feature space $\Fc$ and a comparison cone $\Cc$,
we seek to characterize the minimum score dimension $s$
for each objective, both for unrestricted linear scores
and for linear--monotone scores.

\paragraph{Limitations of scalarization.}
A common approach to comparing multidimensional performance
is \emph{scalarization}, in which the $d$ features are
summarized by a scalar score.
Much of the appeal of scalarization stems from the fact
that it induces a total preorder on the feature space.
This very property, however, limits its ability to meet
the comparison objectives.
If $\Fc$ contains even one pair of incomparable feature
vectors under $\succeq_{\Cc}$, no scalar score can satisfy
the exact improvement objective.
In such cases, the difficulty lies in the dimensionality
of the score itself, regardless of how the individual
features are weighted.

\paragraph{What determines compressibility?}
Consider $\Cc=\Rb_+^2$ and the two feature spaces
$\Fc_1=\{(x,x):x\in[0,1]\}$ and
$\Fc_2=\{(x,1-x):x\in[0,1]\}$.
Both are one-dimensional and admit exact reconstruction
from the first feature.
On $\Fc_1$, increasing $x$ corresponds to a movement
along $(1,1)\in\Cc$, and the scalar score $S(\bff)=f_1$
reproduces the original comparisons.
On $\Fc_2$, all movements are parallel to $(1,-1)$,
and neither $(1,-1)$ nor $(-1,1)$ belongs to $\Cc$.
Thus, any two distinct feature vectors are incomparable,
and no scalar score satisfies exact improvement.
The two-dimensional score $S(\bff)=(f_1,-f_1)$
preserves this incomparability and hence satisfies
exact improvement.
Thus, the minimum score dimension for exact improvement
is one on $\Fc_1$ and two on $\Fc_2$, depending on the
orientation of the feasible movements relative to $\Cc$.

\subsection{Main Contributions}

\paragraph{Exact improvement.}
Let $\Lc:=\spann(\Fc-\Fc)$ denote the direction space of
$\Fc$ and $\Hc_{\bS}:=\{\bv\in\Rb^d:\bS\bv\succeq\bzero\}$
the cone of score-improving movements.
When $\Fc$ has nonempty relative interior in its affine
hull, every direction in $\Lc$ is realized by a feasible
movement.
Consequently, exact improvement is equivalent to
$\Hc_{\bS}\cap\Lc\subseteq\Cc$, whereas imposing
linear--monotonicity in addition requires
$\Hc_{\bS}\cap\Lc=\Cc\cap\Lc$.
Since each score coordinate defines one linear inequality,
minimizing the score dimension amounts to finding a
polyhedral cone $\Hc_{\bS}$ defined by as few inequalities
as possible subject to the corresponding containment
or equality constraint.
We characterize the minimum score dimension and give
algorithms for constructing optimal scores under both
design classes.

\paragraph{Pareto objectives.} 
A single linear--monotone score always suffices for
Pareto soundness, while a constant score function trivially
satisfies Pareto retention.
Satisfying both objectives simultaneously, however,
can require arbitrarily many scores.
While the minimum score dimension for exact improvement
depends on $\Fc$ only through the set of realized
movements $\Fc-\Fc$, that for exact Pareto identification
also depends on the boundary geometry of $\Fc$.
For polyhedral $\Fc$, we characterize the minimum score
dimension in terms of the normal cones of its faces.
In general, exact Pareto identification can require strictly
fewer scores than reproducing the original comparison preorder.
Such a reduction is impossible, however, if $\Fc$ is compact
and convex with $C^1$ boundary in its affine hull and contains
at least one feature vector that is not Pareto optimal.
In this case, exact Pareto identification forces
$\Hc_{\bS}\cap\Lc=\Cc\cap\Lc$, even under unrestricted
linear design.

\paragraph{Relaxed improvement.}

Consider, for example, componentwise comparison of
feature vectors ($\Cc=\Rb_+^d$).
The identity map $S(\bff)=\bff$ always satisfies exact
improvement, but no lower-dimensional linear score
function does so if $\Fc$ has nonempty interior in $\Rb^d$.
We study how much the score dimension can be reduced
by allowing score-improving movements to deviate from
$\Cc$ by at most a prescribed tolerance $\epsilon$.

We consider two models of deviation from exact improvement.
Under \emph{order-normalized deviation}, the set of
acceptable movements remains a convex cone containing
$\Cc$.
Thus, whether a movement is acceptable depends only
on its direction, irrespective of its magnitude.
When $\Fc$ has nonempty relative interior, this relaxation
reduces the minimum score dimension by at most one
under unrestricted linear design.
Larger reductions are possible under linear--monotone
design.

Under \emph{absolute deviation}, a movement is acceptable
if its distance from $\Cc$, measured in a prescribed
norm, is at most $\epsilon$.
Acceptance therefore depends on both the magnitude
and the direction of the movement.
For bounded $\Fc$, the reduction in score dimension
can be arbitrarily large under either design class.
We characterize the exact dimension--tolerance frontier
for several choices of the realized movement set
$\Fc-\Fc$, the comparison cone $\Cc$, and the norm.
In particular, suppose $\Cc=\Rb_+^d$, $\Fc-\Fc$ is
an $\ell_p$ ball, and deviation is measured in the
$\ell_p$ norm, where $1<p<\infty$.
We determine the minimum score dimension $s$ for
every tolerance $\epsilon$. For $s\geq1$, an optimal
score partitions the $d$ features into $s$ nearly
equal-sized blocks and sums the features within
each block.

\paragraph{Statistical preservation.}
The relaxed improvement objective requires every
score-improving movement to satisfy the prescribed
tolerance, regardless of how likely the movement is
to occur.
Given a distribution on feature movements, we instead
seek to minimize the conditional probability of
exceeding this tolerance given a score improvement.
We impose a lower bound on the probability of score
improvement, which we call \emph{coverage}, to prevent
this event from becoming arbitrarily rare.
Minimizing conditional error subject to a lower
bound on coverage has also been studied in
classification with abstention~\cite{franc2023optimal}
and in pairwise ranking~\cite{ferrara2026bounded}.

Consider again componentwise comparison and $\ell_p$
deviation, but suppose now that feature movements have
density proportional to $\exp(-\eta\|\bx\|_p^p)$,
where $\eta>0$.
For a fixed score dimension $1\leq s<d$ and minimum
coverage $0<q_0\leq 2^{-s}$, we characterize the
optimal exponential decay rate of the conditional
violation probability as $\epsilon\to\infty$.
The same block-sum scores that attain the deterministic
dimension--tolerance frontier also attain this optimal
decay rate.

We also revisit the limitations of scalarization under
Gaussian feature movements.
At zero tolerance ($\epsilon=0$), we study how reliably
an increase in a scalar score certifies an improvement
under the original comparison criteria.
Requiring a larger score increase can reduce the
conditional failure probability at the expense of
coverage.
We characterize how rapidly the minimum conditional
failure probability decays as coverage approaches zero
and construct a linear--monotone score that attains
the optimal exponent.
For a nearly rank-one Gaussian model, we characterize
the orientations of the limiting one-dimensional
subspace relative to the comparison cone for which
the failure probability can vanish at fixed positive
coverage.

\subsection{Related Work}

\paragraph{Dimension reduction for decision making.}
For a polytope $\Fc\subseteq\Rb^d$, let
$F(\bw)=\arg\max_{\bff\in\Fc}\bw^\top\bff$
denote the face of $\Fc$ exposed by $\bw$.
Bennouna et al.~\cite{bennouna2025what} seek a linear
map $\bA\in\Rb^{s\times d}$ with the smallest possible
output dimension $s$ such that
$\bA\bw=\bA\bw'\implies F(\bw)=F(\bw')$
for all $\bw,\bw'$ in a prescribed open convex set
$\mathcal W$.
Equivalently, $F$ must be constant on each affine
slice of $\mathcal W$ parallel to $\ker(\bA)$.
Ye et al.~\cite{ye2026learning} study how to learn
such representations from samples of $\bw$ with
probabilistic guarantees.
Ye and Bennouna~\cite{ye2026solving} study dimension
reduction of the feasible region while preserving
$F(\bw)$ for every $\bw\in\mathcal W$.
For $\mathcal W=\Rb_{++}^d$, we have
$\pareto_{\Rb_+^d}(\Fc)
=\bigcup_{\bw\in\mathcal W}F(\bw)$.
For exact Pareto identification under $\Cc=\Rb_+^d$,
we seek the smallest $s$ for which some
$\bS\in\Rb^{s\times d}$ satisfies
\[
\bigcup_{\bw\in\Rb_{++}^d} F(\bw)
=
\bigcup_{\bw\in\bS^\top\Rb_{++}^s} F(\bw).
\]

In earlier joint work, Kabra et al.~\cite{kabra2024score}
characterized the minimum score dimension for exact
improvement under componentwise comparison
($\Cc=\Rb_+^d$) in terms of cone containment and
generation when $\Fc$ has nonempty relative interior,
and showed that a single linear score suffices for
Pareto soundness.
The present work develops a general framework for
dimension reduction under preorders induced by
polyhedral cones and characterizes the limits of
compression for exact Pareto identification,
deterministic relaxations of improvement, and
statistical preservation of score improvements.

\paragraph{Representation of orders.}
The dimension of a partial order, introduced by
Dushnik and Miller~\cite{dushnik1941partially}, is
the minimum number of total orders whose intersection
equals the given partial order.
For finite $\Fc$, this is precisely the minimum
positive score dimension satisfying both monotonicity
and exact improvement, without requiring linearity.
For computational efficiency in multiobjective linear
optimization, L\"ohne and Zillmann~\cite{lohne2025low}
consider order representations in which the comparison
cone can be chosen freely.
For a polyhedral comparison cone $\Cc=\Hc_{\bC}$,
a rank factorization $\bC=\bL\bR$ reduces the number of objectives to
$\operatorname{rank}(\bC)$, since
$\bff'\succeq_{\Cc}\bff
\iff \bR\bff'\succeq_{\Hc_{\bL}}\bR\bff$.

\paragraph{Objective reduction in multiobjective optimization.}
The coordinate selection problem in~\cite{kabra2024score}
seeks a smallest subset of features satisfying exact
improvement under $\Cc=\Rb_+^d$.
For finite $\Fc$, this problem was studied earlier
by Brockhoff and Zitzler~\cite{brockhoff2009objective}
in the context of multiobjective optimization.
In subsequent work~\cite{brockhoff2010objective},
they allow convex combinations of the objectives
and propose greedy heuristics for minimizing the
maximum or average dominance error for a prescribed
number of aggregate objectives.
Their maximum-error criterion coincides with our
absolute deviation model under $\Cc=\Rb_+^d$
with $\ell_\infty$ deviation.
While their algorithms operate on finite feature
spaces, we show that when $\Fc-\Fc$ is an
axis-aligned box, coordinate selection is optimal
even among unrestricted linear score functions.

Objective reduction has also been studied with the
goal of preserving the Pareto set.
In multiobjective linear optimization, an objective
is called \emph{nonessential} if its removal leaves
the Pareto set unchanged~\cite{gal1977redundant,
malinowska2008computational}.
Lindroth et al.~\cite{lindroth2010approximating}
study the design of a reduced set of objectives
to approximate the Pareto set of a finite set
of solutions.
Neussel and Stein~\cite{neussel2026efficiency}
show that a bijective transformation preserving
the Pareto set for every feasible set must reproduce
the componentwise order.
In our dimension reduction problem, the score function
need not be bijective.
We show that exact Pareto identification on a fixed
feature space $\Fc$ requires reproducing the entire
comparison preorder whenever $\Fc$ is compact and
convex with $C^1$ boundary in its affine hull
and $\pareto_{\Cc}(\Fc)\neq\Fc$.

\section{Model}
\label{sec:model}

The performance of each object is represented by a feature vector $\bff$ in a nonempty
feature space $\Fc\subseteq\Rb^d$. A polyhedral comparison cone
$\Cc\subseteq\Rb^d$ encodes the desired comparisons among feature
vectors. We study low-dimensional linear score maps
$S:\Rb^d\to\Rb^s$, given by $S(\bff)=\bS\bff$, whose restriction to
$\Fc$ preserves specified comparison information.

\paragraph{Notation and cone conventions.}

Matrices are written as stacks of row vectors. For
$\bA\in\Rb^{m\times d}$ with rows
$\ba_1^\top,\ldots,\ba_m^\top$, we write
$\bA=[\ba_1^\top;\ldots;\ba_m^\top]$. The rank, row span, and column
span of $\bA$ are denoted by $\rank(\bA)$, $\rowspan(\bA)$, and
$\colspan(\bA)$, respectively. 
Vector inequalities are defined in Section~\ref{sec:model-comparison}.

For $\bA\in\Rb^{m\times d}$, let
$\Kc_{\bA}:=\cone(\ba_1,\ldots,\ba_m)
=\{\bA^\top\lambda:\lambda\in\Rb_+^m\}$ and 
$\Hc_{\bA}:=\{\bx\in\Rb^d:\bA\bx\succeq\bzero\}$ denote the polyhedral
cones generated and defined by $\bA$ respectively. These cones are dual:
$\Kc_{\bA}^*=\Hc_{\bA}$ and $\Hc_{\bA}^*=\Kc_{\bA}$.
For a cone $\Kc$, its lineality space is
$\lineality(\Kc):=\Kc\cap(-\Kc)$. A cone $\Kc$ is \emph{pointed} if
$\lineality(\Kc)=\{\bzero\}$ and \emph{nonpointed} otherwise.
Appendix~\ref{sec:convex_cones} reviews the definitions and
results from convex and conic geometry used throughout the paper.


\subsection{Feature Space and Feasible Movements}
\label{sec:model-feature-space}

For $\bff\in\Fc$, let
$\Fc_{\bff}:=\{\bff'-\bff:\bff'\in\Fc\}$ denote the set of feasible
movements from $\bff$. Let $\Lc:=\spann(\Fc-\Fc)$ be the direction
space of $\Fc$ parallel to
$\aff(\Fc)$, and set $t:=\dim(\Lc)$. Then
$\Fc_{\bff}\subseteq\Lc$ for every $\bff\in\Fc$.
If $t=0$, then $\Fc$ is a singleton and the dimension-reduction
problem is trivial. We therefore assume $t\geq1$ and fix a
full-column-rank matrix $\bZ\in\Rb^{d\times t}$ such that
$\colspan(\bZ)=\Lc$.
We write
$\bZ^\dagger:=(\bZ^\top\bZ)^{-1}\bZ^\top$, so that
$\bZ^\dagger\bZ=\bI_t$.

Fix $\bff_0\in\Fc$ and define \textit{the reduced feature and movement sets} by
$\tFc:=\{\bx\in\Rb^t:\bff_0+\bZ\bx\in\Fc\}$, and
$\Dc:=\tFc-\tFc
=\{\bx\in\Rb^t:\bZ\bx\in\Fc-\Fc\}$.
The map $\bx\mapsto\bff_0+\bZ\bx$ is an affine bijection from $\tFc$
onto $\Fc$, while $\bx\mapsto\bZ\bx$ is a linear bijection from $\Dc$
onto $\Fc-\Fc$. Thus, $\tFc$ and $\Dc$ provide $t$-dimensional
coordinates for the feature space and its realized movements. Changing
$\bff_0$ only translates $\tFc$ and leaves $\Dc$ unchanged.


\subsection{Comparison Preorder}
\label{sec:model-comparison}

\begin{definition}
\label{def:comparison-preorder}
Let $\Cc\subseteq\Rb^d$ be a closed convex cone. For
$\bff,\bff'\in\Rb^d$, define $\bff'\succeq_{\Cc}\bff$ if
$\bff'-\bff\in\Cc$, $\bff'\sim_{\Cc}\bff$ if
$\bff'-\bff\in\lineality(\Cc)$, and
$\bff'\succ_{\Cc}\bff$ if
$\bff'-\bff\in\Cc\setminus\lineality(\Cc)$. These are, respectively,
the comparison preorder, its induced equivalence relation, and its
strict part.
\end{definition}

\begin{figure}[t]
\centering
\begin{tikzpicture}[
    x=1cm,
    y=1cm,
    >=Latex,
    axis/.style={->, draw=gray!65, line width=0.5pt},
    coneboundary/.style={draw=blue!75!black, line width=0.8pt},
    point/.style={circle, fill=green!50!black, inner sep=1.8pt},
    every node/.style={font=\small}
]


\begin{scope}[shift={(0,0)}]

\node[font=\normalsize] at (1.0,3.05)
    {(a) Pointed cone $\Cc_1$};

\fill[blue!14]
    (0,0) -- (2.65,0.70) -- (2.65,-0.70) -- cycle;
\draw[coneboundary]
    (0,0) -- (2.65,0.70);
\draw[coneboundary]
    (0,0) -- (2.65,-0.70);

\draw[axis] (-0.65,0) -- (2.95,0);
\draw[axis] (0,-0.95) -- (0,2.75);

\node[point] at (0,2) {};
\node[point] at (0,0) {};
\node[point] at (2,0) {};

\node[anchor=east] at (-0.13,2) {$\bff_1$};
\node[anchor=north east] at (-0.10,-0.08) {$\bff_3$};
\node[anchor=north] at (2,-0.12) {$\bff_2$};

\node at (1.15,-1.25)
    {$\bff_2\succeq_{\Cc_1}\bff_3$};

\end{scope}

\begin{scope}[shift={(5.0,0)}]

\node[font=\normalsize] at (1.0,3.05)
    {(b) Pointed cone $\Cc_2$};

\end{scope}

\begin{scope}[shift={(5.6,0)}]
\fill[blue!14]
    (0,0) -- (-1.65,0.55) -- (-1.65,-0.55) -- cycle;
\draw[coneboundary]
    (0,0) -- (-1.65,0.55);
\draw[coneboundary]
    (0,0) -- (-1.65,-0.55);

\draw[axis] (-1.85,0) -- (2.95,0);
\draw[axis] (0,-0.95) -- (0,2.75);

\node[point] at (0,2) {};
\node[point] at (0,0) {};
\node[point] at (2,0) {};

\node[anchor=east] at (-0.13,2) {$\bff_1$};
\node[anchor=north east] at (-0.10,-0.08) {$\bff_3$};
\node[anchor=north] at (2,-0.12) {$\bff_2$};

\node at (1.15,-1.25)
    {$\bff_3\succeq_{\Cc_2}\bff_2$};

\end{scope}

\begin{scope}[shift={(10.3,0)}]

\node[font=\normalsize] at (1.0,3.05)
    {(c) Nonpointed cone $\Cc_3$};

\fill[blue!14]
    (0,-0.80) rectangle (2.70,2.60);

\draw[axis] (-0.75,0) -- (2.95,0);
\draw[axis] (0,-0.95) -- (0,2.75);

\draw[blue!75!black, line width=1.0pt, <->]
    (0,-0.82) -- (0,2.65);

\node[point] at (0,2) {};
\node[point] at (0,0) {};
\node[point] at (2,0) {};

\node[anchor=east] at (-0.13,2) {$\bff_1$};
\node[anchor=north east] at (-0.10,-0.08) {$\bff_3$};
\node[anchor=north] at (2,-0.12) {$\bff_2$};

\node[anchor=west] at (0.85,1.90)
    {$\lineality(\Cc_3)$};
\draw[->, gray!70, line width=0.5pt]
    (0.82,1.78) -- (0.10,1.25);

\node at (1.15,-1.25)
    {$\bff_1\sim_{\Cc_3}\bff_3$};

\end{scope}

\end{tikzpicture}
\caption{Different comparison cones induce different comparisons among
the same feature vectors. In panel (a),
$\bff_2\succeq_{\Cc_1}\bff_3$, while in panel (b),
$\bff_3\succeq_{\Cc_2}\bff_2$; in both cases, $\bff_1$ is incomparable
with $\bff_2$ and $\bff_3$. The cone $\Cc_3$ is nonpointed, with
lineality in the vertical direction, so
$\bff_1\sim_{\Cc_3}\bff_3$.}
\label{fig:comparison-cone-interpretation}
\end{figure}
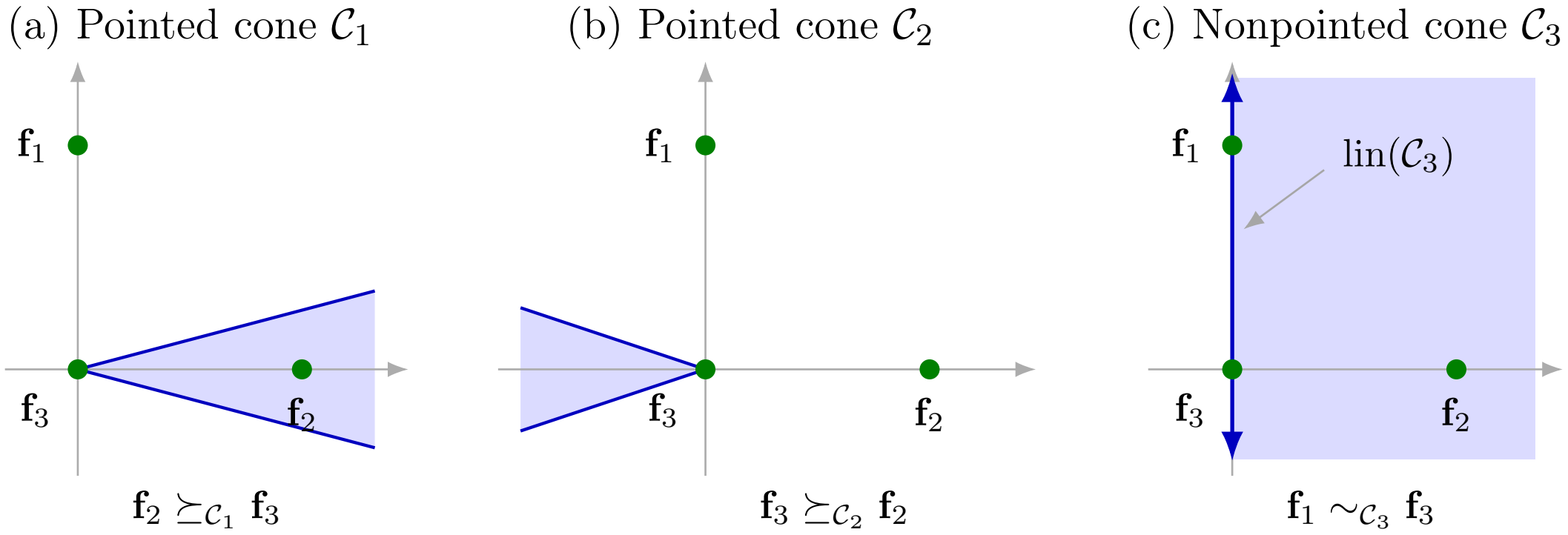

Geometrically, $\Cc$ specifies which feature differences are regarded as
improvements. 
The familiar choice $\Cc=\Rb_+^d$ gives componentwise
comparison. For $\bx,\by\in\Rb^q$, we write
$\bx\succeq\by$ if $x_i\geq y_i$ for every $i\in[q]$,
and $\bx\gg\by$ (equivalently, $\by\ll\bx$) if
$x_i>y_i$ for every $i\in[q]$.
Under componentwise comparison, $\bx\succ_{\Rb_+^q}\by$
if and only if $\bx\succeq\by$ and $\bx\neq\by$.
 More general comparison cones
can encode linear tradeoffs among features. The cone structure makes
$\succeq_{\Cc}$ a preorder: reflexivity follows from $\bzero\in\Cc$,
and transitivity from closure of $\Cc$ under addition. It is a partial
order precisely when $\Cc$ is pointed, since
$\Cc\cap(-\Cc)=\{\bzero\}$ is exactly the condition for antisymmetry.
The lineality space of $\Cc$ consists of the comparison-neutral
directions. 
Indeed, if $\bd\in\lineality(\Cc)$, then both $\bd$ and
$-\bd$ belong to $\Cc$, so feature vectors that differ by $\bd$ are
equivalent under $\sim_{\Cc}$.
Figure~\ref{fig:comparison-cone-interpretation} illustrates how different
comparison cones induce different comparisons on the same feature
vectors, and how lineality gives rise to equivalent vectors.

Throughout, we assume that $\Cc$ is polyhedral and write
$\Cc=\Hc_{\bC}$, where
$\bC=[\bc_1^\top;\ldots;\bc_m^\top]\in\Rb^{m\times d}$ is fixed.
Then $\bff'\succeq_{\Cc}\bff$ if and only if
$\bc_i^\top(\bff'-\bff)\geq0$ for every $i\in[m]$.
Thus, the rows of $\bC$ are linear comparison criteria, which may
aggregate or contrast the original features. Since
$\ker(\bC)=\lineality(\Cc)$, the neutral directions are precisely those
that leave every comparison criterion unchanged.

Restricting the comparison preorder to the feasible direction space
$\Lc=\colspan(\bZ)$, a reduced movement $\bx\in\Rb^t$ is an
improvement if and only if $\bC\bZ\bx\succeq\bzero$. Hence,
$\Hc_{\bC\bZ}$ is the reduced improvement cone, with
$\lineality(\Hc_{\bC\bZ})=\ker(\bC\bZ)$. Under
$\bx\mapsto\bZ\bx$, these neutral directions correspond to
$\Lc\cap\lineality(\Cc)$.

The dual cone
$\Kc_{\bC\bZ}=\Hc_{\bC\bZ}^*$ is generated by the reduced comparison
criteria $\bZ^\top\bc_1,\ldots,\bZ^\top\bc_m$.
Since
$\Kc_{\bC\bZ}=\bZ^\top\Kc_{\bC}=\bZ^\top\Cc^*$,
the reduced dual cone is independent of the choice of
$H$-representation of $\Cc$.
Let $r:=\rank(\bC\bZ)$. Since
$r=\dim\spann(\Kc_{\bC\bZ})
=t-\dim\ker(\bC\bZ)$,
$r$ is the dimension of the comparison-relevant part of the feasible
direction space.

\subsection{Pareto Optimality}
\label{sec:model-pareto}

\begin{definition}[Pareto optimality]
\label{def:cone-pareto-optimality}
For a nonempty set $\Ac\subseteq\Rb^q$ and a closed convex cone
$\Kc\subseteq\Rb^q$, define
$\pareto_{\Kc}(\Ac):=\{\bx\in\Ac:\nexists\,\bx'\in\Ac
\text{ such that }
\bx'-\bx\in\Kc\setminus\lineality(\Kc)\}$.
Its elements are called $\Kc$-Pareto optimal.
\end{definition}

Thus, $\pareto_{\Kc}(\Ac)$ consists of the nondominated points of
$\Ac$, or equivalently its maximal elements under the preorder induced
by $\Kc$. Viewing $\Ac$ as the feasible set and $\Kc$ as the
improvement cone, these are the Pareto-optimal solutions of the
corresponding multiobjective optimization problem. In particular,
$\pareto_{\Cc}(\Fc)$ denotes the feature Pareto set.
For the three comparison preorders in
Figure~\ref{fig:comparison-cone-interpretation}, the corresponding
Pareto sets are $\{\bff_1,\bff_2\}$, $\{\bff_1,\bff_3\}$, and
$\{\bff_2\}$, respectively.

\subsection{Score Model}
\label{sec:model-scores}

\begin{definition}
\label{def:linear-score-map}
For $s\in\Zb_{\geq0}$, a linear score map of dimension $s$ is a map
$S:\Rb^d\to\Rb^s$ of the form
$S(\bff)=\bS\bff$, where $\bS\in\Rb^{s\times d}$. Its attainable
score set on $\Fc$ is
$S(\Fc):=\{\bS\bff:\bff\in\Fc\}$.
\end{definition}

Score vectors are compared using the preorder induced by
$\Rb_+^s$, namely componentwise comparison. Thus,
$S(\bff')\succeq_{\Rb_+^s}S(\bff)$ if and only if
$\bS(\bff'-\bff)\succeq\bzero$.

For $\bff=\bff_0+\bZ\bx$, one has
$S(\bff)=\bS\bff_0+\bS\bZ\bx$. Hence, score comparisons on $\Fc$
depend on $\bS$ only through the reduced score matrix $\bS\bZ$.
We allow $s=0$, with $\Rb^0$ a singleton and
$\bS\in\Rb^{0\times d}$ the unique empty score matrix; consequently,
$S(\Fc)$ is a singleton.

Define the score-induced Pareto set by
$\pareto(S;\Fc):=
\Fc\cap S^{-1}\!\bigl(\pareto_{\Rb_+^s}(S(\Fc))\bigr)$.
Thus, $\pareto(S;\Fc)$ consists of the feature vectors
in $\Fc$ attaining Pareto-optimal scores in $S(\Fc)$.

\section{Problem Formulation}
\label{sec:problem-formulation}

Our goal is to determine the minimum number of scores needed
to preserve specified comparison information.
We consider two types of objectives: improvement objectives,
which concern pairwise comparisons induced by the scores,
and Pareto-set objectives, which concern the recovery of
Pareto-optimal feature vectors.
For each objective, we study how the minimum score dimension
depends on the class of admissible linear score maps.

\subsection{Improvement Objectives}
\label{sec:improvement-objectives}

\paragraph{Exact improvement.}
The \emph{exact improvement objective} requires
\begin{equation}
\label{eq:improvementobj}
S(\bff')\succeq S(\bff)
\quad \Longrightarrow \quad
\bff'\succeq_{\Cc}\bff,
\qquad
\bff,\bff'\in\Fc.
\end{equation}
Thus, every componentwise score improvement certifies an improvement
under the feature-space preorder. The score may omit genuine feature
comparisons, but it cannot introduce a false favorable comparison. In
particular, feature vectors with identical scores must be equivalent
under $\sim_{\Cc}$.

\paragraph{Deterministic relaxation.}
Let $\Afr:=(\Ac_\epsilon)_{\epsilon\geq0}$ be a prescribed nested
family of acceptance sets in $\Rb^d$, with $\Ac_0=\Cc$ and
$\Ac_{\epsilon_1}\subseteq\Ac_{\epsilon_2}$ whenever
$0\leq\epsilon_1\leq\epsilon_2$. The
\emph{$\epsilon$-relaxed improvement objective} requires
\begin{equation}
\label{eq:relaxed-improvementobj}
S(\bff')\succeq S(\bff)
\Longrightarrow
\bff'-\bff\in\Ac_\epsilon,
\qquad
\bff,\bff'\in\Fc.
\end{equation}
Thus, $\Ac_\epsilon$ specifies the feature movements that may be
certified as improvements at tolerance $\epsilon$. Since
$\Fc-\Fc\subseteq\Lc$, only $\Ac_\epsilon\cap\Lc$ affects the
requirement. At $\epsilon=0$,
Eq.~\eqref{eq:relaxed-improvementobj} reduces to exact improvement.
The acceptance families studied in this paper are introduced in
Section~\ref{sec:relaxed-improvement}.

\paragraph{Statistical relaxation.}
When a distribution is specified for a random feature movement
$\bDelta\in\Rb^d$, we may relax the requirement that every
score-improving movement be accepted and instead control the
conditional probability of a violation. For a score matrix $\bS$,
define its coverage by
$q(\bS):=\Pr(\bS\bDelta\succeq\bzero)$ and, when $q(\bS)>0$, its
conditional violation probability at tolerance $\epsilon$ by
\[
V_\epsilon(\bS)
:=
\Pr\!\left(
\bDelta\notin\Ac_\epsilon
\,\middle|\,
\bS\bDelta\succeq\bzero
\right).
\]
Statistical preservation seeks small conditional violation probability
while preventing the score-improvement event from becoming
arbitrarily rare, for example by imposing a coverage floor
$q(\bS)\geq q_0>0$. Section~\ref{sec:gaussian-score-reliability}
studies this reliability--coverage tradeoff for matched-$\ell_p$ and
Gaussian movement models. In the Gaussian setting, we focus in
particular on the reliability achievable with a single scalar score and
also consider criteria that require a positive standardized score
increase.


\subsection{Pareto-Set Objectives}
\label{sec:pareto-objectives}

The Pareto-set objectives compare the feature Pareto set
$\pareto_{\Cc}(\Fc)$ with the score-induced Pareto set
$\pareto(S;\Fc)$.

\begin{definition}
\label{def:pareto-objectives}
A score map $S$ satisfies:
\begin{enumerate}
\item \emph{Pareto soundness} if
\begin{equation}
\label{eq:pareto-soundness}
\pareto(S;\Fc)
\subseteq
\pareto_{\Cc}(\Fc);
\end{equation}

\item \emph{Pareto retention} if
\begin{equation}
\label{eq:pareto-retention}
\pareto_{\Cc}(\Fc)
\subseteq
\pareto(S;\Fc);
\end{equation}

\item \emph{exact Pareto identification} if
\begin{equation}
\label{eq:pareto-exact-identification}
\pareto(S;\Fc)
=
\pareto_{\Cc}(\Fc).
\end{equation}
\end{enumerate}
\end{definition}

Pareto soundness excludes false positives, whereas Pareto retention
excludes false negatives. Exact Pareto identification requires both and
allows the feature Pareto set to be recovered exactly by computing
Pareto optimality in the lower-dimensional score space.

These objectives compare subsets of $\Fc$, rather than only Pareto-optimal
score vectors in $S(\Fc)$. This distinction matters when $S$ is
noninjective: if several feature vectors share a Pareto-optimal score,
each belongs to $\pareto(S;\Fc)$. Thus, unlike the improvement
objectives, which constrain score-induced pairwise comparisons, the
Pareto objectives constrain only the feature vectors represented among
the Pareto-optimal attainable scores.



\subsection{Score Design Classes}
\label{sec:design-classes}

We consider two classes of linear score maps. Unrestricted linear
design imposes no restriction beyond linearity, whereas
linear--monotone design additionally requires every comparison in the
feature space to remain valid after scoring.

\begin{definition}
\label{def:score-design-restrictions}
Let
$\Dfr:=\{\mathsf{lin},\mathsf{lm}\}$.
For $s\in\Zb_{\geq0}$, define
\begin{align}
\Sc_s^{\mathsf{lin}}(\Fc,\Cc)
&:=\Rb^{s\times d},
\label{eq:linear-design-class}\\
\Sc_s^{\mathsf{lm}}(\Fc,\Cc)
&:=
\left\{
\bS\in\Rb^{s\times d}:
\bS\bff'\succeq\bS\bff
\text{ whenever }
\bff'\succeq_{\Cc}\bff,\quad
\bff,\bff'\in\Fc
\right\}.
\label{eq:linear-monotone-design-class}
\end{align}

For $\delta\in\Dfr$, the notation
$\Sc_s^\delta(\Fc,\Cc)$ refers to the corresponding design class.
\end{definition}

By construction,
$\Sc_s^{\mathsf{lm}}(\Fc,\Cc)
\subseteq
\Sc_s^{\mathsf{lin}}(\Fc,\Cc)$.
The linear--monotonicity requirement applies only to comparisons
realized within $\Fc$. Thus, it does not require
$\bS\bg\succeq\bzero$ for every $\bg\in\Cc$, but only when $\bg$ is
the difference of two feature vectors in $\Fc$.

For exact improvement, the implication is reversed: every comparison
induced by the score must be valid in the feature space. Thus, exact
improvement is an order-reflection requirement, whereas
linear--monotone design is an order-preservation requirement. A score
satisfying both obeys
$\bS\bff'\succeq\bS\bff
\Longleftrightarrow
\bff'\succeq_{\Cc}\bff$
for all $\bff,\bff'\in\Fc$, and therefore reproduces the original
comparison preorder on $\Fc$.

\subsection{Minimum Score Dimensions and Frontiers}
\label{sec:minimum-score-dimensions}

\paragraph{Exact improvement and Pareto objectives.}
For $\delta\in\Dfr$, let
$\sImp(\Fc,\Cc;\delta)$,
$\sSnd(\Fc,\Cc;\delta)$,
$\sRet(\Fc,\Cc;\delta)$, and
$\sEx(\Fc,\Cc;\delta)$ denote the minimum
$s\in\Zb_{\geq0}$ for which there exists
$\bS\in\Sc_s^\delta(\Fc,\Cc)$ whose associated score map satisfies,
respectively,
\eqref{eq:improvementobj},
\eqref{eq:pareto-soundness},
\eqref{eq:pareto-retention}, and
\eqref{eq:pareto-exact-identification}.

\paragraph{Deterministic relaxed improvement.}
For a fixed acceptance family
$\Afr=(\Ac_\epsilon)_{\epsilon\geq0}$, let
$s_\epsilon^\star(\Fc,\Afr;\delta)$ denote the minimum
$s\in\Zb_{\geq0}$ for which some
$\bS\in\Sc_s^\delta(\Fc,\Cc)$ satisfies
Eq.~\eqref{eq:relaxed-improvementobj}.
Thus, $s_\epsilon^\star(\Fc,\Afr;\delta)$ gives the minimum score
dimension at a prescribed tolerance $\epsilon$.

Conversely, for a score budget $s\in\Zb_{\geq0}$, define
\begin{equation}
\label{eq:relaxed-inverse-frontier}
\epsilon_s^\delta(\Fc,\Afr)
:=
\inf\left\{
\epsilon\geq0:
s_\epsilon^\star(\Fc,\Afr;\delta)\leq s
\right\}.
\end{equation}
The inverse frontier gives the infimal tolerance achievable with at
most $s$ score coordinates. Since $\Ac_0=\Cc$,
$s_0^\star(\Fc,\Afr;\delta)=\sImp(\Fc,\Cc;\delta)$.

All deterministic minimum dimensions defined above are finite. Indeed,
$S(\bff)=\bC\bff$ is linear--monotone and reproduces the comparison
preorder on $\Fc$; hence it satisfies exact improvement, exact Pareto
identification, and every relaxed objective because
$\Cc=\Ac_0\subseteq\Ac_\epsilon$.

\paragraph{Statistical preservation.}
For the statistical relaxation, the optimization criterion depends on
the probabilistic model for the movement and on which quantities are
held fixed, such as score dimension, tolerance, coverage, or violation
probability. Section~\ref{sec:gaussian-score-reliability} defines the
corresponding reliability--coverage optimization criteria for the
statistical models studied there.

\paragraph{Constant and nonconstant scores.}
The primary design problems allow constant score maps, including the
zero-dimensional score. When a nonconstant variant is needed, define
\[
\Sc_{s,\mathrm{nc}}^\delta(\Fc,\Cc)
:=
\left\{
\bS\in\Sc_s^\delta(\Fc,\Cc):
\bS\bZ\neq\bzero
\right\}.
\]
Because the columns of $\bZ$ span $\Lc$, the condition
$\bS\bZ\neq\bzero$ is equivalent to $S(\Fc)$ containing more than one
point.

\section{Main Results}
\label{sec:main-results}
The results in this section characterize the limits of compression
under the preservation objectives introduced above.
These limits depend not only on the intrinsic dimension of the feature
space, but also on its interaction with the comparison cone and on
which properties of the induced preorder must be preserved.
We first establish the minimum score dimensions for exact
improvement and exact Pareto identification. We then examine how much
further compression is possible when exact improvement is relaxed,
either deterministically or statistically.

\subsection{Exact Improvement}
\label{sec:results-exact-improvement}

Exact improvement requires $S(\bff')\succeq S(\bff)$ to imply $\bff'\succeq_{\Cc}\bff$
 for all $\bff,\bff'\in\Fc$. When $\Fc$ is
directionally rich---that is, when it has nonempty relative interior in
$\aff(\Fc)$, as does every nonempty convex feature space---realized
movements occur along every direction in $\Lc$. Exact improvement is
then equivalent to
$\Hc_{\bS}\cap\Lc\subseteq\Hc_{\bC}\cap\Lc$.
Restricting to $\Lc$ and using the coordinates induced by $\bZ$ gives
the reduced cones $\Kc_{\bC\bZ}=\bZ^\top\Kc_{\bC}$ and
$\Kc_{\bS\bZ}$, so by duality the condition becomes
$\Kc_{\bC\bZ}\subseteq\Kc_{\bS\bZ}$
(Proposition~\ref{prop:improvement-cone-containment}).
Thus, exact-improvement design reduces to finding a reduced score cone $\Kc_{\bS\bZ}$
with as few generators as possible subject to containing
$\Kc_{\bC\bZ}$.

Let $r=\rank(\bC\bZ)$. Under unrestricted linear design, Theorem~\ref{thm:improv-linear} gives
\[
\sImp(\Fc,\Cc;\mathsf{lin})
=
\begin{cases}
r,
& \Kc_{\bC\bZ}\text{ is pointed},\\
r+1,
& \Kc_{\bC\bZ}\text{ is nonpointed}.
\end{cases}
\]
%
%
Linear--monotone design additionally requires
$\bff'\succeq_{\Cc}\bff$ to imply
$S(\bff')\succeq S(\bff)$ for all $\bff,\bff'\in\Fc$.
Under directional richness, this is equivalent to the reverse
containment $\Kc_{\bS\bZ}\subseteq\Kc_{\bC\bZ}$. Together with exact
improvement, it therefore forces
$\Kc_{\bS\bZ}=\Kc_{\bC\bZ}$, and
Theorem~\ref{thm:improv-linear-monotone} gives
$\sImp(\Fc,\Cc;\mathsf{lm})=\mu(\Kc_{\bC\bZ})$,
where $\mu(\Qc)$ denotes the minimum number of nonzero generators
of a polyhedral cone $\Qc$, with $\mu(\{\bzero\})=0$.

Without directional richness, the realized movements need not force
global cone containment. Finite feature spaces give a complementary
regime in which only finitely many movements are realized. 
In this case, unrestricted linear design admits a complete
zero--one--two characterization, and in particular
$\sImp(\Fc,\Cc;\mathsf{lin})\leq2$
(Theorem~\ref{thm:finite-linear-improvement}), whereas under
linear--monotone design the minimum dimension is characterized by a
set-cover problem and can be arbitrarily large
(Theorem~\ref{thm:finite-linear-monotone}).


\subsection{Pareto-Optimality Preservation}
\label{sec:results-pareto-preservation}

Pareto preservation compares the feature Pareto set with the set of
feature vectors whose score vectors are Pareto optimal in $S(\Fc)$.
The
one-sided objectives are weak: Pareto soundness requires at most one
score, whereas Pareto retention always admits the zero-dimensional
score (Section~\ref{sec:one-sided-pareto-guarantees}). We therefore
focus on exact Pareto identification,
$\pareto(S;\Fc)=\pareto_{\Cc}(\Fc)$.

For polyhedral feature spaces, a point $\bx\in\tFc$ is feature-Pareto
if and only if its normal cone intersects
$\relint(\Kc_{\bC\bZ})$. Similarly, it is score-Pareto if and only if
its normal cone intersects $\relint(\Kc_{\bS\bZ})$
(Proposition~\ref{thm:polyhedral-pareto-scalarization}).
Exact Pareto identification is therefore equivalent to requiring
$\relint(\Kc_{\bS\bZ})$ to intersect the normal cones of all
inclusion-maximal faces contained in the feature Pareto set and avoid
the normal cones of all inclusion-minimal faces not contained in it
(Proposition~\ref{thm:normal-fan-pareto-preservation}).
This yields a
geometric characterization of the minimum score dimension as the
minimum number of generators of a polyhedral cone satisfying these
finite hit-and-avoid conditions, with the additional constraint
$\Kc_{\bS\bZ}\subseteq\Kc_{\bC\bZ}$ under linear--monotone design
(Theorem~\ref{thm:pareto-exact-minimum-generator}). 

The normal-fan characterization also yields a finite
procedure for computing the minimum score dimension
for polyhedral feature spaces. Starting from an
$H$-representation of $\Fc$, one can identify the
maximal Pareto and minimal violating faces by linear
programming. For each candidate score dimension,
the normal-cone intersection and avoidance conditions
lead to a joint bilinear feasibility problem.
The smallest feasible dimension is optimal, and the
corresponding generators yield an optimal score matrix
(Corollary~\ref{cor:pareto-exact-computability}).

For a pointed, nonzero $\Kc_{\bC\bZ}$ and a nonempty feature
Pareto set, fixing a comparison witness for each maximal Pareto
face leads to a strict nested-polytope problem.
The minimum number of vertices of a feasible intermediate
polytope gives an upper bound on the minimum score dimension
under linear--monotone design
(Appendix~\ref{app:pareto-nested-polytope}).

The minimum dimension for exact Pareto identification can depend on the
boundary geometry of $\tFc$. For polyhedral $\tFc$, the normal-fan
conditions above need not force
$\Kc_{\bS\bZ}=\Kc_{\bC\bZ}$; 
a cone with fewer generators can satisfy the same intersection and
avoidance conditions, so
$\sEx(\Fc,\Cc;\delta)<\mu(\Kc_{\bC\bZ})$
can occur.
In contrast, suppose $\tFc$ is compact, full-dimensional,
and convex, with $C^1$ boundary.
Then every boundary point has a unique outer unit normal.
Unless every feature vector is Pareto optimal, the
collection of outer unit normals at Pareto-optimal points
coincides with the set of unit vectors in $\Kc_{\bC\bZ}$.
Thus, the Pareto set determines the entire reduced
comparison-dual cone.
Consequently, exact Pareto identification forces
$\Kc_{\bS\bZ}=\Kc_{\bC\bZ}$ and hence
$\sEx(\Fc,\Cc;\delta)=\mu(\Kc_{\bC\bZ})$
for both design classes
(Theorem~\ref{thm:exact-pareto-smooth-strictly-convex}).


\subsection{Relaxed Improvement}
\label{sec:results-relaxed-improvement}

Throughout this subsection, assume that $\Fc$ is directionally rich.
For the \textit{order-normalized deviation model}, suppose further that
$\Kc_{\bC\bZ}$ is not a linear subspace
(see Remark~\ref{rem:order-normalized-boundary-cases} for the
remaining cases).
Fix a compact convex set $\Bc\subseteq\Kc_{\bC\bZ}$ containing
$\bzero$ such that $\cone(\Bc)=\Kc_{\bC\bZ}$, and an aggregate
comparison witness $\bh\in\relint(\Kc_{\bC\bZ})$.
In reduced coordinates, the acceptance set is
$\Ac_\epsilon
=\{\bx\in\Rb^t:
\bb^\top\bx\geq-\epsilon\bh^\top\bx
\text{ for every }\bb\in\Bc\}$.
It is a cone satisfying
$\Ac_\epsilon^*=\Qc_\epsilon=\cone(\Bc+\epsilon\bh)$ and
$\Qc_0=\Kc_{\bC\bZ}$.
As $\epsilon$ increases, $\Ac_\epsilon$ expands while its dual
$\Qc_\epsilon$ contracts within $\Kc_{\bC\bZ}$.

Under unrestricted linear design, order-normalized relaxation cannot
reduce the minimum score dimension below $r$; when
$\Kc_{\bC\bZ}$ is nonpointed, however, positive tolerance removes
the additional coordinate required for exact improvement
(Theorem~\ref{thm:order-normalized-frontiers}). Under
linear--monotone design, the score cone must satisfy
$\Qc_\epsilon\subseteq\Kc_{\bS\bZ}\subseteq\Kc_{\bC\bZ}$, giving a
cone-sandwich problem in which the minimum dimension is the smallest
generator count of an intermediate cone. In particular,
$s_{0,\mathrm{lm}}^\star=\mu(\Kc_{\bC\bZ})$, while
$s_{\epsilon,\mathrm{lm}}^\star=r$ for all sufficiently large finite
$\epsilon$.

For the \textit{absolute-deviation model}, let $\Uc\subseteq\Rb^d$ be the unit
ball of a prescribed norm and define
$\Ac_\epsilon
=\{\bx\in\Rb^t:\bZ\bx\in\Cc+\epsilon\Uc\}$ and 
$\nu_{\Uc}(\bx):=\dist_{\Uc}(\bZ\bx,\Cc)$
as in Eq.~\eqref{eq:absolute-deviation-model}. Thus,
$\Ac_\epsilon=\{\bx\in\Rb^t:\nu_{\Uc}(\bx)\leq\epsilon\}$.
Since
$\nu_{\Uc}(\lambda\bx)=\lambda\nu_{\Uc}(\bx)$ for every
$\lambda\geq0$, the radial extent of $\Dc$ affects the dimension
frontier. If $\Dc=\Rb^t$, the relaxed and exact feasible score classes
coincide for every finite $\epsilon$
(Proposition~\ref{prop:absolute-unbounded-directions}). For compact
convex $\Dc$, however, the minimum dimension can fall below $r$.

Suppose $\Dc$ is compact and convex. Let $q_\epsilon$ denote
the codimension of a maximum-dimensional linear subspace
$\Wc\subseteq\Rb^t$ satisfying
$\Dc\cap\Wc\subseteq\Ac_\epsilon$.
Under unrestricted linear design,
$s_{\epsilon,\mathrm{lin}}^\star\in\{q_\epsilon,q_\epsilon+1\}$
(Theorem~\ref{thm:absolute-deviation-dimension-frontier}).
Under linear--monotone design, the minimum dimension is obtained by
minimizing $\mu(\Kc)$ over finitely generated
$\Kc\subseteq\Kc_{\bC\bZ}$ satisfying
$\max_{\bx\in\Dc\cap\Kc^*}\nu_{\Uc}(\bx)\leq\epsilon$
(Proposition~\ref{prop:absolute-deviation-geometry}).
For both design classes, the minimum dimension reaches zero at the
finite terminal tolerance
$\overline{\epsilon}_{\Uc}
=\max_{\bx\in\Dc}\nu_{\Uc}(\bx)$.

Several structured absolute-deviation models admit sharper
characterizations. For aligned parallelotopes, we characterize the
complete dimension--tolerance frontier
(Theorem~\ref{thm:aligned-exact-frontier}). 
For the matched $\ell_p$ model with $1<p<\infty$,
$d=t$, $\bC=\bZ=\bI_t$, $\Dc=R\Bb_p^t$, and
$\ell_p$ deviation,
$\epsilon_s^{\mathrm{lin}}=\epsilon_s^{\mathrm{lm}}
=R\tau_{p,\lceil t/s\rceil}$ for $1\leq s<t$, where
$\tau_{p,k}=[1+(k-1)^{1-p}]^{-1/p}$
(Theorem~\ref{thm:absolute-lp-complete-frontier}). For matched
ellipsoids, the optimal scalar tolerance is characterized by a convex
quadratic program
(Proposition~\ref{prop:matched-ellipsoid-one-row}); the corresponding
score construction reappears in the Gaussian statistical analysis
below.


\subsection{Statistical Preservation}
\label{sec:results-statistical-preservation}

Statistical preservation allows violations of $\Ac_\epsilon$ with
small conditional probability given score improvement, while requiring
the score-improvement event to have nonnegligible coverage. Using the
coverage $q(\bS)=\Pr\!\left(
\bS\bDelta\succeq\bzero
\right)$ and conditional violation probability
$V_\epsilon(\bS)$ defined in
Section~\ref{sec:improvement-objectives}, we seek low-dimensional
scores with small $V_\epsilon(\bS)=\Pr\!\left(
\bDelta\notin\Ac_\epsilon
\,\middle|\,
\bS\bDelta\succeq\bzero
\right)$ subject to a positive coverage
requirement.

For the matched-$\ell_p$ model, the same scale
$\tau_{p,\lceil t/s\rceil}$ that determines the deterministic
dimension--tolerance frontier also governs the statistical
high-reliability regime. Fix $1<p<\infty$ and suppose the reduced
movement $\bD\in\Rb^t$ has density proportional to
$\exp(-\eta\lVert\bx\rVert_p^p)$. 
For $1\leq s<t$ and $0<q_0\leq2^{-s}$, let
$V_\epsilon^\star(s,q_0)$ denote the infimum of
$V_\epsilon(\bS)$ over $s$-dimensional linear scores satisfying
$q(\bS)\geq q_0$, and set $\tau=\tau_{p,\lceil t/s\rceil}$.
Then
\[
\lim_{\epsilon\to\infty}
-\frac{\log V_\epsilon^\star(s,q_0)}
{(\epsilon/\tau)^p}
=
\eta
\]
(Theorem~\ref{thm:statistical-matched-lp-frontier}).
The linear--monotone block-sum scores that attain the
deterministic frontier also attain this optimal decay
exponent.

The appearance of $\tau$ in both results follows from the
same geometric observation. For every $\bS\in\Rb^{s\times t}$
and every $R>0$, there exists a movement $\bx$ satisfying $\bS\bx=\bzero$, $\lVert\bx\rVert_p=R$, and 
$\lVert\bx_-\rVert_p\geq R\tau$,
where $(\bx_-)_i=\max\{-x_i,0\}$.
Since $\bS\bx\succeq\bzero$ and $\dist_{\ell_p}(\bx,\Rb_+^t)=\lVert\bx_-\rVert_p$, the deterministic
tolerance on $\Dc=R\Bb_p^t$ must be at least $R\tau$.

For the statistical lower bound, choose $R>\epsilon/\tau$.
Then, for every $\bz$ satisfying $\bS\bz\succeq\bzero$
and $\lVert\bz\rVert_p<R\tau-\epsilon$,
\[
\bS(\bx+\bz)=\bS\bz\succeq\bzero,
\qquad
\lVert(\bx+\bz)_-\rVert_p
\geq R\tau-\lVert\bz\rVert_p>\epsilon.
\]
Taking $R$ sufficiently close to $\epsilon/\tau$ places
these violations near the sphere of radius $\epsilon/\tau$,
where the density is proportional to
$\exp(-\eta(\epsilon/\tau)^p)$.
Bounding the probability of these violations yields a
lower bound that matches, to leading exponential order,
the upper bound attained by the block-sum scores.

We next ask how reliable a single scalar score
can be under Gaussian movements at zero tolerance
($\epsilon=0$).
Assume
$\bD\sim\Nc(\bzero,\bSigma)$ with $\bSigma\succ0$, and focus on the
nontrivial case in which $\Kc_{\bC\bZ}$ is pointed and $r\geq2$.
Since one scalar score generally cannot deterministically preserve a
multidimensional improvement cone, we ask whether requiring a larger
score increase can provide stronger evidence of feature improvement.
For a reduced score direction $\bb\ne\bzero$ and margin $u\geq0$, define
the standardized score increment
$T_{\bb}:=\bb^\top\bD/\sqrt{\bb^\top\bSigma\bb}$ and the conditional
failure probability
$V_{0,u}(\bb):=\Pr(\bD\notin\Hc_{\bC\bZ}\mid T_{\bb}\geq u)$.

Since $T_{\bb}\sim\Nc(0,1)$ for every $\bb\ne\bzero$,
the corresponding coverage is
$\Pr(T_{\bb}\geq u)=\overline\Phi(u)$ and is independent
of the score direction.
At zero margin, every nonzero linear--monotone score
attains the unrestricted optimum.
At positive margins, the choice of score becomes
nontrivial, but restricting attention to linear--monotone
scores still incurs no loss.
In fact, for every $\bb\notin\Kc_{\bC\bZ}$, there exists
a linear--monotone score direction $\widetilde{\bb}$
such that $V_{0,u}(\widetilde{\bb})<V_{0,u}(\bb)$
for every $u\geq0$
(Proposition~\ref{prop:gaussian-monotone-optimality}).

Let $\gamma$ be the Euclidean distance from the origin to the convex
hull of the whitened, normalized comparison generators. 
Equivalently, $\gamma$ is the largest achievable minimum correlation
between a score direction and the individual comparison criteria, and
therefore measures the angular concentration of the whitened comparison
directions. It approaches zero as the comparison-dual cone approaches
nonpointedness, while larger $\gamma$ corresponds to greater
concentration in the whitened geometry. The nearest point in the convex
hull determines a linear--monotone maximin-correlation score
$\bb_\star$.

If $n$ is the number of comparison generators, then
$V_{0,u}(\bb_\star)
\leq
n\inf_{\bb\ne\bzero}V_{0,u}(\bb)$
for every $u\geq0$
(Proposition~\ref{prop:gaussian-score-sandwich}).
Moreover, when
$0<\gamma<1$,
\[
\lim_{u\to\infty}
-\frac{1}{u^2}
\log\!\left(\inf_{\bb\ne\bzero}V_{0,u}(\bb)\right)
=
\frac{\gamma^2}{2(1-\gamma^2)},
\]
and $\bb_\star$ attains this optimal exponent
(Theorem~\ref{thm:gaussian-large-margin-exponent}). Since
$\gamma^2/[2(1-\gamma^2)]$ is increasing in $\gamma$, reliability
improves more rapidly with the score margin when the whitened
comparison directions are more angularly concentrated.

When the reduced comparison-dual cone spans a
two-dimensional subspace ($r=2$), the
maximin-correlation score $\bb_\star$
also minimizes $V_{0,u}(\bb)$ over all $\bb\ne\bzero$
at every finite margin $u\geq0$
(Theorem~\ref{thm:gaussian-rank-two-optimality}).
This finite-margin optimality does not extend to higher
rank in general. Example~\ref{ex:gaussian-rank-three-limitation}
gives a rank-three cone for which, at every fixed $u>0$,
a linear--monotone score achieves a strictly smaller
conditional failure probability than $\bb_\star$.

Moreover, when $\bM=\bSigma^{-1}$, $\bb_\star$ coincides with the scalar
score obtained from the deterministic matched-ellipsoid quadratic
program. Thus, the deterministic and Gaussian large-margin problems
select the same scalar score.

Since $\overline\Phi(u)\to0$ as $u\to\infty$, the large-margin regime
achieves reliability at the cost of vanishing coverage. We therefore
ask whether the failure probability can instead vanish at fixed
positive coverage. 
Consider the nearly rank-one model
$\bD_\sigma=Z_0\bv+\sigma\bG$, where $\bv\neq\bzero$ is fixed
and $Z_0\sim\Nc(0,1)$ and $\bG\sim\Nc(\bzero,\bI_t)$ are
independent.
For every fixed $u\geq0$,
$V_{0,u}^{(\sigma)}\to0$ is achievable as $\sigma\downarrow0$ if and
only if
$\spann(\bv)\cap\interior(\Hc_{\bC\bZ})\neq\varnothing$
(Theorem~\ref{thm:gaussian-orientation}), with the same criterion under
linear--monotone design. Thus, near-rank-one concentration alone is
not sufficient for reliable scalar compression: the one-dimensional
subspace around which the movements concentrate must intersect the
interior of the improvement cone.

In the reliable regime, orient $\bv$ so that
$\bv\in\interior(\Hc_{\bC\bZ})$ and consider the compact base
$\Bc_{\bv}:=\Kc_{\bC\bZ}\cap\{\bp:\bv^\top\bp=1\}$, obtained by slicing
the comparison-dual cone with the affine hyperplane normal to $\bv$.
Let $R_{\bv}$ be the radius of the minimum enclosing Euclidean ball of
$\Bc_{\bv}$. Then, for every fixed $u>0$,
\[
\inf_{\bb\ne\bzero}V_{0,u}^{(\sigma)}(\bb)
=
\Theta\!\left(
\sigma^3 e^{-u^2/(2R_{\bv}^2\sigma^2)}
\right),
\qquad \sigma\downarrow0,
\]
and this optimal asymptotic rate is attainable under linear--monotone
design
(Theorem~\ref{thm:gaussian-near-rank-one}).
Thus, the size of this cross-section determines the reliability
exponent: smaller $R_{\bv}$ gives faster decay of the optimal failure
probability. 
The center of this ball is the limiting normalized direction of the
maximin-correlation score $\bb_{\star,\sigma}$, and the corresponding
fixed linear--monotone score also attains the optimal asymptotic rate.
 Unlike the large-margin
regime, the coverage $\overline\Phi(u)>0$ remains fixed as the failure
probability vanishes.


\subsection{Geometry of Comparison-Preserving Compression}
\label{sec:results-comparison-geometry}

The comparison between two feature vectors $\bff,\bff'\in\Fc$
depends on the orientation of the movement $\bd=\bff'-\bff$
relative to the comparison cone $\Cc$.
If $\bff'\sim_{\Cc}\bff$, the movement is \emph{$\Cc$-neutral},
i.e., $\bd\in\lineality(\Cc)=\ker(\bC)$.
If $\bff'\succ_{\Cc}\bff$, the movement is \emph{strictly $\Cc$-improving},
i.e., $\bd\in\Cc\setminus\lineality(\Cc)$.
If $\bff$ and $\bff'$ are incomparable, i.e.,
$\bff'\nsucceq_{\Cc}\bff$ and $\bff\nsucceq_{\Cc}\bff'$,
the movement is \emph{$\Cc$-incomparable}, equivalently,
$\bd\notin\Cc\cup(-\Cc)$.
A linear score function $S(\bff)=\bS \bff$ induces an analogous
classification relative
to $\Hc_{\bS}$.

Exact improvement and linear--monotonicity impose restrictions
on each realized movement individually.
Exact improvement requires every $\Hc_{\bS}$-neutral movement
to be $\Cc$-neutral and every strictly $\Hc_{\bS}$-improving
movement to be either strictly $\Cc$-improving or $\Cc$-neutral.
Linear--monotonicity imposes the reverse requirements, with
the roles of $\Cc$ and $\Hc_{\bS}$ interchanged.
In particular, exact improvement preserves incomparability,
whereas linear--monotonicity preserves comparability.

For exact Pareto identification, the requirement concerns
the existence of strictly improving movements from each
feature vector.
We say that $\bff\in\Fc$ admits movement along a direction
$\bv\neq\bzero$ if $\bff+\lambda\bv\in\Fc$ for some $\lambda>0$.
Exact Pareto identification requires that each $\bff\in\Fc$
admit movement along a strictly $\Cc$-improving direction
if and only if it admits movement along a strictly
$\Hc_{\bS}$-improving direction.
The directions of strict improvement need not coincide under
the two preorders.

In particular, strictly improving directions may be redundant
in the sense that a proper closed convex subcone
$\Cc'\subsetneq\Cc$ can satisfy
$\pareto_{\Cc'}(\Fc)=\pareto_{\Cc}(\Fc)$.
Similarly, additional strictly improving directions may be
introduced without altering the Pareto set.

Let $d=2$, $\Cc=\Rb_+^2$, and consider the two feature spaces
$\Fc_1=\{\bff\in\Rb_+^2:f_1+f_2\leq1\}$ and
$\Fc_2=\Bb_2^2$.
Since both have nonempty interior in $\Rb^2$, exact improvement
is equivalent to $\Hc_{\bS}\subseteq\Cc$ for either feature space.
On $\Fc_1$,
either of the standard basis directions $\be_1$
and $\be_2$ alone suffices to identify the Pareto set:
\[
\pareto_{\Cc}(\Fc_1)
=\pareto_{\cone(\be_1)}(\Fc_1)
=\pareto_{\cone(\be_2)}(\Fc_1)
=\{\bff\in\Fc_1:f_1+f_2=1\}.
\]
Moreover, the scalar score $S(\bff)=f_1+f_2$ achieves exact
Pareto identification but violates exact improvement by
introducing comparisons between originally incomparable
feature vectors.

In contrast, on $\Fc_2$, exact Pareto identification requires
every strictly $\Cc$-improving direction to remain strictly
$\Hc_{\bS}$-improving.
Indeed, by Theorem~\ref{thm:exact-pareto-smooth-strictly-convex},
$\pareto(S;\Fc_2)=\pareto_{\Cc}(\Fc_2)$ implies
$\Hc_{\bS}=\Cc$.

Thus, although $\Fc_1$ and $\Fc_2$ impose identical requirements
for exact improvement, exact Pareto identification permits
scalarization on $\Fc_1$ and forces preservation of the entire
comparison preorder on $\Fc_2$.

Even for a fixed feature space and comparison preorder, the
limits of compression depend on the preservation objective.
Exact improvement and exact Pareto identification can require
substantially different score dimensions, while deterministic
and statistical relaxations reveal the tradeoffs between
score dimension, tolerance, and reliability.

\section{Exact Improvement}
\label{sec:improvement}

This section characterizes exact improvement through realized
feature movements and reduced cone geometry. We call $\Fc$
\emph{directionally rich} if it has nonempty relative interior
in $\aff(\Fc)$. Reduced cone containment is always sufficient
for exact improvement and is also necessary under directional
richness.

For general polyhedral comparison cones, we develop a new
algorithm for optimal cone containment under unrestricted
linear design. The construction has a geometric interpretation
in terms of improving directions. When $\Kc_{\bC\bZ}$ is
nonzero and pointed, we construct a basis of
$\spann(\Kc_{\bC\bZ})$ consisting of strictly improving
directions. The dual basis then generates a simplicial cone
containing $\Kc_{\bC\bZ}$ with the minimum number of
generators. Under linear--monotone design, the containment
problem reduces to exact cone generation.
Under directional richness, both constructions attain the
corresponding minimum exact-improvement dimensions.
We then return to the realized-movement formulation for
finite feature spaces without directional richness.


\subsection{Exact Improvement and Reduced Cone Containment}
\label{sec:score-design-improvement}

\begin{proposition}
\label{prop:movement_improvement}
Let $S(\bff)=\bS\bff$ be a linear score map. Then $S$ satisfies the
exact improvement objective~\eqref{eq:improvementobj} if and only if
$\Dc\cap\Hc_{\bS\bZ}\subseteq\Hc_{\bC\bZ}$.
\end{proposition}

\begin{proof}
By Section~\ref{sec:model-feature-space}, the map
$\bx\mapsto\bZ\bx$ is a bijection from $\Dc$ onto $\Fc-\Fc$.
Hence, for every $\bff,\bff'\in\Fc$, there is a unique $\bx\in\Dc$
such that $\bff'-\bff=\bZ\bx$. For this $\bx$,
$S(\bff')\succeq_{\Rb_+^s}S(\bff)$ if and only if
$\bx\in\Hc_{\bS\bZ}$, while
$\bff'\succeq_{\Cc}\bff$ if and only if
$\bx\in\Hc_{\bC\bZ}$. As $\bff,\bff'$ vary over $\Fc$, $\bx$ ranges
over $\Dc$, so~\eqref{eq:improvementobj} is equivalent to
$\Dc\cap\Hc_{\bS\bZ}\subseteq\Hc_{\bC\bZ}$.
\end{proof}


Proposition~\ref{prop:movement_improvement} requires only
$\Dc\cap\Hc_{\bS\bZ}\subseteq\Hc_{\bC\bZ}$.
The next result shows when the inclusion
$\Hc_{\bS\bZ}\subseteq\Hc_{\bC\bZ}$ is equivalent to
exact improvement.


\begin{proposition}
\label{prop:improvement-cone-containment}
Let $S(\bff)=\bS\bff$ be a linear score map. The inclusion
$\Hc_{\bS\bZ}\subseteq\Hc_{\bC\bZ}$, equivalently
$\Kc_{\bC\bZ}\subseteq\Kc_{\bS\bZ}$, is sufficient for exact
improvement~\eqref{eq:improvementobj}. If $\Fc$ has nonempty relative interior in $\aff(\Fc)$, i.e., if
$\Fc$ is directionally rich, then this condition is also necessary.
\end{proposition}

\begin{proof}
If $\Hc_{\bS\bZ}\subseteq\Hc_{\bC\bZ}$, then
$\Dc\cap\Hc_{\bS\bZ}\subseteq\Hc_{\bC\bZ}$, so
Proposition~\ref{prop:movement_improvement} gives exact improvement.
Duality gives the equivalent inclusion
$\Kc_{\bC\bZ}\subseteq\Kc_{\bS\bZ}$.

Conversely, suppose that $\Fc$ is directionally rich and that $S$
satisfies exact improvement. Choose $\bar{\bff}\in\relint(\Fc)$ and
$\rho>0$ such that $\bar{\bff}+\bg\in\Fc$ for every $\bg\in\Lc$ with
$\lVert\bg\rVert<\rho$.

Let $\bx\in\Hc_{\bS\bZ}$. The claim is immediate if $\bx=\bzero$.
Otherwise, set $\bg:=\bZ\bx$ and choose
$0<\alpha<\rho/\lVert\bg\rVert$. Then
$\bar{\bff}+\alpha\bg\in\Fc$, so
$\alpha\bx\in\Dc\cap\Hc_{\bS\bZ}$. By
Proposition~\ref{prop:movement_improvement},
$\alpha\bx\in\Hc_{\bC\bZ}$, and conicity gives
$\bx\in\Hc_{\bC\bZ}$. Thus,
$\Hc_{\bS\bZ}\subseteq\Hc_{\bC\bZ}$, and duality yields
$\Kc_{\bC\bZ}\subseteq\Kc_{\bS\bZ}$.
\end{proof}


Appendix~\ref{app:improvement-linear} gives weaker
ray-richness conditions under which exact improvement
still forces cone containment.
These two conditions on $\bS$ are independent of the chosen basis of
$\Lc$. If $\widehat{\bZ}=\bZ\bQ$ for a nonsingular $\bQ$, then
$\widehat{\Dc}=\bQ^{-1}\Dc$. Moreover, with $\bA$ denoting either
$\bS$ or $\bC$, one has
$\Hc_{\bA\widehat{\bZ}}=\bQ^{-1}\Hc_{\bA\bZ}$ and
$\Kc_{\bA\widehat{\bZ}}=\bQ^\top\Kc_{\bA\bZ}$.
Since $\bQ$ is nonsingular, both
$\Dc\cap\Hc_{\bS\bZ}\subseteq\Hc_{\bC\bZ}$ and
$\Kc_{\bC\bZ}\subseteq\Kc_{\bS\bZ}$ are basis invariant.



\begin{definition}
\label{def:containment-dimension}
For $\delta\in\Dfr$, the \emph{cone-containment dimension}
$\sCont(\Fc,\Cc;\delta)$ is the minimum $s\in\Zb_{\geq0}$ such that
there exists $\bS\in\Sc_s^\delta(\Fc,\Cc)$ satisfying
$\Kc_{\bC\bZ}\subseteq\Kc_{\bS\bZ}$.
\end{definition}

\begin{corollary}
\label{prop:improvement-vs-containment-dimension}
For every $\delta\in\Dfr$,
$\sImp(\Fc,\Cc;\delta)\leq\sCont(\Fc,\Cc;\delta)$, with equality if
$\Fc$ has nonempty relative interior in $\aff(\Fc)$.
\end{corollary}


By the standard containment criterion for finitely generated cones,
$\Kc_{\bC\bZ}\subseteq\Kc_{\bS\bZ}$ if and only if
$\bC\bZ=\bLambda\bS\bZ$ for some
$\bLambda\in\Rb_+^{m\times s}$.
For fixed $s$, this is a bilinear feasibility problem in
$(\bLambda,\bS)$; minimizing the number of score rows can therefore
be formulated as a nonconvex mixed-integer bilinear optimization
problem. Rather than solve this problem algebraically, the next two
subsections exploit the geometry of $\Kc_{\bC\bZ}$ to obtain
closed-form minimum dimensions and explicit constructions
using linear programming and standard linear algebra
under unrestricted linear and linear--monotone design.
For componentwise comparisons, $\Cc=\Rb_+^d$, the
corresponding characterization was established
in~\cite[Theorems~2 and~7]{kabra2024score}.

\subsection{Unrestricted Linear Design: Minimal Outer Cones}
\label{sec:improvement-linear}

Under unrestricted linear design, the reduced score matrix
$\bS\bZ$ can be chosen arbitrarily. Indeed, for any
$\bB\in\Rb^{s\times t}$, setting $\bS=\bB\bZ^\dagger$
gives $\bS\bZ=\bB$.
Thus, $\sCont(\Fc,\Cc;\mathsf{lin})$ is the minimum number
of generators of a polyhedral cone containing $\Kc_{\bC\bZ}$.
We refer to $\Kc_{\bC\bZ}$ as the \emph{target cone} and
$\Kc_{\bS\bZ}$ as the \emph{score cone}.

The following lower bound depends only on the dimension
of the span of the target cone and on whether it is pointed.

\begin{lemma}
\label{lem:improv-linear-lower}
Let $r:=\rank(\bC\bZ)$. Then
$\sCont(\Fc,\Cc;\mathsf{lin})\geq r$.
If $\Kc_{\bC\bZ}$ is nonpointed, then
$\sCont(\Fc,\Cc;\mathsf{lin})\geq r+1$.
\end{lemma}

\begin{proof}
Let $\bS\in\Rb^{s\times d}$ satisfy
$\Kc_{\bC\bZ}\subseteq\Kc_{\bS\bZ}$.
Taking linear spans gives
$\rowspan(\bC\bZ)\subseteq\rowspan(\bS\bZ)$,
so $r\leq\rank(\bS\bZ)\leq s$.
If $s=r$, the rows of $\bS\bZ$ are linearly independent
and hence generate a pointed cone
(Corollary~\ref{cor:independent_generators_pointed}).
Since every subcone of a pointed cone is pointed,
$\Kc_{\bC\bZ}$ must also be pointed.
\end{proof}

We next construct score cones attaining these lower bounds.
If $r=0$, the empty score matrix is optimal.
Henceforth, assume $r\geq1$.
By Lemma~\ref{lem:rowspace_reduction}, we may restrict
attention to score cones contained in
$\spann(\Kc_{\bC\bZ})$.

\paragraph{Pointed target cones.}
Suppose that $\Kc_{\bC\bZ}$ is pointed.
To attain the lower bound of $r$ scores, it suffices to
construct a simplicial cone containing $\Kc_{\bC\bZ}$
within its $r$-dimensional span.
The existence of such a cone follows from Gale's
regular-simplex enclosure theorem applied to a compact
base of $\Kc_{\bC\bZ}$~\cite{gale1953inscribing}.

Our construction uses cone duality.
Let $\bA$ be obtained from $\bC\bZ$ by deleting its
zero rows. If $\bv_1,\ldots,\bv_r$ form a basis of
$\rowspan(\bA)$ contained in $\Kc_{\bA}^*$, then every
vector in $\Kc_{\bA}$ has nonnegative coordinates in
the corresponding dual basis.
Consequently, the dual basis generates a simplicial
cone containing $\Kc_{\bA}$.

We construct such a basis by first finding a vector
$\bv_0\in\rowspan(\bA)$ satisfying
$\bA\bv_0\gg\bzero$, and then shifting the vectors of
an arbitrary basis along $\bv_0$.
The following lemma gives a linear program for finding
$\bv_0$ and establishes that such a vector exists
precisely when $\Kc_{\bA}$ is pointed.


\begin{lemma}
\label{lem:LP_boxed_interior}
Let
$\bA\in\Rb^{m\times t}$ have no
zero rows, and consider
\begin{equation}
\label{eq:LP_find_interior}
\begin{aligned}
\max_{\bx\in\Rb^m,\,\delta\in\Rb}\quad
& \delta
\quad
\text{s.t.}\quad
\bA\bA^\top\bx\succeq\delta\bone,\qquad
-\bone\preceq\bx\preceq\bone.
\end{aligned}
\end{equation}
Let $(\bx^\star,\delta^\star)$ be optimal. Then
$\delta^\star\geq0$. Moreover, $\Kc_{\bA}$ is pointed if and only if
$\delta^\star>0$; in this case, with
$\bv_0:=\bA^\top\bx^\star$, one has
$\bA\bv_0\gg\bzero$ and
$\bv_0\in
\relint\!\bigl(\Kc_{\bA}^*\cap\rowspan(\bA)\bigr)$.
\end{lemma}




The proof is given in Appendix~\ref{app:improvement-linear}.
The LP maximizes the common margin $\delta$ in
$\bA\bv\succeq\delta\bone$ over vectors
$\bv=\bA^\top\bx\in\rowspan(\bA)$. By Gordan's theorem, a positive
margin exists exactly when $\Kc_{\bA}$ is pointed. The box constraint
only normalizes $\bx$ and makes the LP bounded.

Starting from any basis $\bw_1,\ldots,\bw_r$ of
$\rowspan(\bA)$, set $\bv_k=\bw_k+t_k\bv_0$. The shifts below ensure
$\bA\bv_k\succeq\bA\bv_0\gg\bzero$. Writing
$\bv_0=\sum_{k=1}^r\beta_k\bw_k$, the shifted vectors are linearly
independent if and only if
$1+\sum_{k=1}^r\beta_k t_k\neq0$. If equality holds, replacing
$\bv_\ell$ by $\bv_\ell+\bv_0$ for any
$\ell$ with $\beta_\ell\neq0$ preserves strict positivity and makes
the shifted vectors linearly independent.


\begin{algorithm}[!htbp]
\caption{$\IntDualBasis$}
\label{alg:interior_dual_basis}

\KwIn{$\bA\in\Rb^{m\times t}$ with no zero rows}

\KwOut{A basis of $\rowspan(\bA)$ contained in $\relint\!\bigl(\Kc_{\bA}^*\cap\rowspan(\bA)\bigr)$, or $\FAIL$}

\BlankLine

Solve~\eqref{eq:LP_find_interior}, and let
$(\bx^\star,\delta^\star)$ be an optimal solution\;

\lIf{$\delta^\star\leq0$}{\Return{$\FAIL$}}

$\bv_0\gets\bA^\top\bx^\star$\;

$r\gets\rank(\bA)$\;

Construct a basis $\bw_1,\ldots,\bw_r$ of $\rowspan(\bA)$\;

\For{$k\gets1$ \KwTo $r$}{
    $t_k\gets
    1+\displaystyle\max_{j\in[m]}
    \frac{-(\bA\bw_k)_j}{(\bA\bv_0)_j}$\;
    
    $\bv_k\gets\bw_k+t_k\bv_0$\;
}

Compute $\bbeta\in\Rb^r$ such that
$\bv_0=\sum_{k=1}^r\beta_k\bw_k$\;

\If{$1+\sum_{k=1}^r\beta_k t_k=0$}{
    Choose $\ell\in[r]$ such that $\beta_\ell\neq0$\;

$\bv_\ell\gets\bv_\ell+\bv_0$\;
}

$\bV\gets[\bv_1^\top;\ldots;\bv_r^\top]$\;

\Return{$\bV$}

\end{algorithm}


\begin{proposition}
\label{prop:interior-dual-basis}
Let $\bA\in\Rb^{m\times t}$ have no zero rows, and set
$r:=\rank(\bA)\geq1$. Algorithm~\ref{alg:interior_dual_basis} returns
$\FAIL$ if and only if $\Kc_{\bA}$ is nonpointed. Otherwise, it returns
$\bV=[\bv_1^\top;\ldots;\bv_r^\top]\in\Rb^{r\times t}$ whose rows form
a basis of $\rowspan(\bA)$ and satisfy
$\bA\bv_k\gg\bzero$ for every $k\in[r]$. Hence,
$\bv_k\in
\relint\!\bigl(\Kc_{\bA}^*\cap\rowspan(\bA)\bigr)$ for every
$k\in[r]$. The algorithm solves one linear program and otherwise uses
standard linear-algebraic operations.
\end{proposition}


The proof is given in Appendix~\ref{app:improvement-linear}.


\begin{theorem}
\label{thm:improv-linear-pointed}
Suppose that $\Kc_{\bC\bZ}$ is nonzero and pointed, and let
$r:=\rank(\bC\bZ)$. Let $\bA$ be obtained from $\bC\bZ$ by deleting
its zero rows and let $\bV:=\IntDualBasis(\bA)$. Then
$\bS:=(\bV\bV^\top)^{-1}\bV\bZ^\dagger$ has $r$ rows and satisfies
$\Kc_{\bC\bZ}\subseteq\Kc_{\bS\bZ}$. Hence, $\bS$ is row-minimal and
$\sCont(\Fc,\Cc;\mathsf{lin})=r$.
\end{theorem}

\begin{proof}
Lemma~\ref{lem:improv-linear-lower} gives
$\sCont(\Fc,\Cc;\mathsf{lin})\geq r$.

Deleting zero rows does not change the generated cone or row span, so
$\Kc_{\bA}=\Kc_{\bC\bZ}$ and
$\rowspan(\bA)=\rowspan(\bC\bZ)$. By
Proposition~\ref{prop:interior-dual-basis}, the rows of $\bV$ form a
basis of $\rowspan(\bA)$ and satisfy
$\bA\bv_k\gg\bzero$ for every $k\in[r]$.

Set $\bB:=(\bV\bV^\top)^{-1}\bV$. Then
$\bV\bB^\top=\bI_r$, and $\bB^\top\bV$ acts as the identity on
$\rowspan(\bA)$. The rows of $\bB$ are linearly independent, so
$\Kc_{\bB}$ is simplicial.

Let $\bx\in\Kc_{\bC\bZ}\setminus\{\bzero\}$. Since
$\Kc_{\bA}=\Kc_{\bC\bZ}$, write
$\bx=\bA^\top\balpha$ with $\balpha\succeq\bzero$ and
$\balpha\neq\bzero$. Then, for every $k\in[r]$,
$(\bV\bx)_k=\balpha^\top\bA\bv_k>0$, so
$\bV\bx\gg\bzero$. Since $\bx\in\rowspan(\bA)$,
$\bx=\bB^\top\bV\bx$, and therefore
$\bx\in\Kc_{\bB}$. Hence,
$\Kc_{\bC\bZ}\subseteq\Kc_{\bB}$.

Finally, $\bS=\bB\bZ^\dagger$ gives $\bS\bZ=\bB$, and hence
$\Kc_{\bC\bZ}\subseteq\Kc_{\bS\bZ}$. Since $\bS$ has $r$ rows, it
attains the lower bound. Therefore,
$\sCont(\Fc,\Cc;\mathsf{lin})=r$, and $\bS$ is row-minimal.
\end{proof}



\paragraph{Nonpointed target cones.}
Suppose that $\Kc_{\bC\bZ}$ is nonpointed.
By Lemma~\ref{lem:improv-linear-lower}, at least $r+1$
scores are necessary.
To attain this bound, we decompose the target cone
into its lineality space and a pointed component.

Set $\Tc:=\lineality(\Kc_{\bC\bZ})$ and let
$\ell:=\dim(\Tc)$. By Proposition~\ref{prop:decomposition_cone},
$\Kc_{\bC\bZ}
=\Tc\oplus(\Kc_{\bC\bZ}\cap\Tc^\perp)$,
where $\Kc_{\bC\bZ}\cap\Tc^\perp$ is a pointed polyhedral cone whose
span has dimension $r-\ell$.

Choose a basis $\bu_1,\ldots,\bu_\ell$ of $\Tc$ and set
$\bu_0:=-\sum_{j=1}^\ell\bu_j$; then
$\cone\{\bu_0,\bu_1,\ldots,\bu_\ell\}=\Tc$, with the minimum possible
$\ell+1$ generators~\cite[Thm.~3.8]{davis1954theory}.
If $\Kc_{\bC\bZ}\cap\Tc^\perp\neq\{\bzero\}$, applying the construction of
Theorem~\ref{thm:improv-linear-pointed} to a
generator matrix of this pointed component gives a simplicial outer
cone with $r-\ell$ generators; otherwise, no generators are needed for this
component. Stacking the two blocks yields an $(r+1)$-generator cone
containing $\Kc_{\bC\bZ}$, attaining the lower bound.

\paragraph{Unified construction.}
Algorithm~\ref{alg:cone_lineality_decomposition} returns matrices
$\bL$ and $\bP$ satisfying
$\rowspan(\bL)=\Tc$ and
$\Kc_{\bP}=\Kc_{\bC\bZ}\cap\Tc^\perp$.
The procedure below positively spans $\Tc$, constructs a simplicial
outer cone for $\Kc_{\bP}$, stacks the two reduced generator blocks,
and lifts them through $\bZ^\dagger$.


\begin{algorithm}[!htbp]
\caption{$\ImprovLin$}
\label{alg:improv-linear}

\KwIn{$\bC\in\Rb^{m\times d}$ and a full-column-rank matrix
$\bZ\in\Rb^{d\times t}$}
\KwOut{A score matrix $\bS$}

\BlankLine

$\bA\gets$ the matrix of nonzero rows of $\bC\bZ$\;

\lIf{$\bA$ has no rows}
{\Return{$[\,]\in\Rb^{0\times d}$}}

$(\bL,\bP)\gets\textsc{LinealityDecomposition}(\bA)$ \tcp*[r]{Algorithm~\ref{alg:cone_lineality_decomposition}}

$\bB\gets[\,]$\;
$\ell\gets\rank(\bL)$\;

\If{$\ell>0$}{
    Construct a basis $\bu_1,\ldots,\bu_\ell$ of
    $\rowspan(\bL)$\;
    
    $\bu_0\gets-\sum_{j=1}^{\ell}\bu_j$\;
    
    $\bB\gets
    [\bu_0^\top;\bu_1^\top;\ldots;\bu_\ell^\top]$\;
}

\If{$\bP$ has at least one row}{
   $\bV\gets\IntDualBasis(\bP)$
\tcp*[r]{Algorithm~\ref{alg:interior_dual_basis}}
    
    $\bB\gets
    [\bB;(\bV\bV^\top)^{-1}\bV]$\;
}

$\bS\gets\bB\bZ^\dagger$\;

\Return{$\bS$}\;
\end{algorithm}

\begin{theorem}
\label{thm:improv-linear}
Let $r:=\rank(\bC\bZ)$. Algorithm~\ref{alg:improv-linear} returns a
score matrix $\bS$ satisfying
$\Kc_{\bC\bZ}\subseteq\Kc_{\bS\bZ}
\subseteq\spann(\Kc_{\bC\bZ})$
with exactly $\sCont(\Fc,\Cc;\mathsf{lin})$ rows, where
\begin{equation}
\label{eq:linear-containment-dimension}
\sCont(\Fc,\Cc;\mathsf{lin})
=
\begin{cases}
r,
& \Kc_{\bC\bZ}\text{ is pointed},\\
r+1,
& \Kc_{\bC\bZ}\text{ is nonpointed}.
\end{cases}
\end{equation}
The associated score map satisfies exact improvement. If $\Fc$ has
nonempty relative interior in $\aff(\Fc)$, then
$\sImp(\Fc,\Cc;\mathsf{lin})
=\sCont(\Fc,\Cc;\mathsf{lin})$, and the returned score is
row-minimal for exact improvement.

The algorithm solves at most $t+2$ linear programs and otherwise uses
standard linear-algebraic operations.
\end{theorem}

\begin{proof}
Proposition~\ref{prop:improv-linear-algorithm-correctness} in
Appendix~\ref{app:improvement-linear} gives the cone containment, span
preservation, row counts, and computational guarantee. 
Lemma~\ref{lem:improv-linear-lower} gives matching lower
bounds in both cases, proving
\eqref{eq:linear-containment-dimension}.

Exact improvement follows from
Proposition~\ref{prop:improvement-cone-containment}. If $\Fc$ has
nonempty relative interior in $\aff(\Fc)$,
Corollary~\ref{prop:improvement-vs-containment-dimension} gives
$\sImp(\Fc,\Cc;\mathsf{lin})
=\sCont(\Fc,\Cc;\mathsf{lin})$.
\end{proof}


For componentwise comparisons $\Cc=\Rb_+^d$, the corresponding minimum
score dimension was characterized in~\cite{kabra2024score}.
Theorem~\ref{thm:improv-linear} treats general polyhedral
comparison cones and provides a new construction based
on the duality between score vectors and improving
directions.


\begin{corollary}
\label{cor:improv-linear-strict}
Let $\bS\in\Rb^{s\times d}$ be returned by
Algorithm~\ref{alg:improv-linear}, and let
$S(\bff)=\bS\bff$. Then, for all $\bff,\bff'\in\Fc$,
$S(\bff')\succ_{\Rb_+^s}S(\bff)$ implies
$\bff'\succ_{\Cc}\bff$.
\end{corollary}
See Proposition~\ref{prop:improv-linear-strict} in
Appendix~\ref{app:improvement-linear}.

Thus, under unrestricted linear design, the minimum cone-containment
dimension depends only on the rank and pointedness of the reduced
target cone.
The cone-containment dimension
$\sCont(\Fc,\Cc;\mathsf{lin})$ coincides with the
semi-nonnegative rank of $(\bC\bZ)^\top$ studied
by Gillis and Kumar~\cite{gillis2015exact}.

\subsection{Linear--Monotone Design: Minimal Exact Representations}
\label{sec:improvement-linear-monotone}

In the cone-containment formulation, unrestricted linear design
requires only
$\Kc_{\bC\bZ}\subseteq\Kc_{\bS\bZ}$, so the score cone may strictly
contain the target cone. Linear--monotone design additionally requires
$S(\bff')\succeq_{\Rb_+^s}S(\bff)$ whenever
$\bff'\succeq_{\Cc}\bff$, for $\bff,\bff'\in\Fc$.

By the same reduced-movement argument as in
Proposition~\ref{prop:movement_improvement}, this monotonicity condition
is equivalent to
$\Dc\cap\Hc_{\bC\bZ}\subseteq\Hc_{\bS\bZ}$. The next result relates it
to the inclusion
$\Hc_{\bC\bZ}\subseteq\Hc_{\bS\bZ}$, equivalently
$\Kc_{\bS\bZ}\subseteq\Kc_{\bC\bZ}$.


\begin{proposition}
\label{prop:monotonicity_containment}
Let $S(\bff)=\bS\bff$ be a linear score map. The inclusion
$\Hc_{\bC\bZ}\subseteq\Hc_{\bS\bZ}$, equivalently
$\Kc_{\bS\bZ}\subseteq\Kc_{\bC\bZ}$, is sufficient for monotonicity
on $\Fc$. If $\Fc$ has nonempty relative interior in $\aff(\Fc)$,
then this condition is also necessary.
\end{proposition}


\begin{proof}
If $\Hc_{\bC\bZ}\subseteq\Hc_{\bS\bZ}$, then
$\Dc\cap\Hc_{\bC\bZ}\subseteq\Hc_{\bS\bZ}$, so the reduced-movement
characterization above gives monotonicity on $\Fc$. Taking dual cones
gives the equivalent inclusion
$\Kc_{\bS\bZ}\subseteq\Kc_{\bC\bZ}$.

Conversely, suppose that $\Fc$ has nonempty relative interior in
$\aff(\Fc)$ and that $S$ is monotone on $\Fc$. Choose
$\bar{\bff}\in\relint(\Fc)$ and $\rho>0$ such that
$\bar{\bff}+\bg\in\Fc$ for every $\bg\in\Lc$ with
$\lVert\bg\rVert<\rho$.

Let $\bx\in\Hc_{\bC\bZ}$. The case $\bx=\bzero$ is immediate.
Otherwise, set $\bg:=\bZ\bx$ and choose
$0<\alpha<\rho/\lVert\bg\rVert$. Then
$\bar{\bff}+\alpha\bg\in\Fc$ and
$\bar{\bff}+\alpha\bg\succeq_{\Cc}\bar{\bff}$. Monotonicity gives
$\alpha\bS\bZ\bx\succeq\bzero$, and hence
$\bx\in\Hc_{\bS\bZ}$. Thus,
$\Hc_{\bC\bZ}\subseteq\Hc_{\bS\bZ}$, and taking dual cones yields
$\Kc_{\bS\bZ}\subseteq\Kc_{\bC\bZ}$.
\end{proof}


The cone-containment conditions for exact improvement
and monotonicity are the opposite inclusions
$\Kc_{\bC\bZ}\subseteq\Kc_{\bS\bZ}$ and
$\Kc_{\bS\bZ}\subseteq\Kc_{\bC\bZ}$.
Their conjunction is exact cone generation.


\begin{corollary}
\label{cor:linear-monotone-exact-generation}
Let $S(\bff)=\bS\bff$ be a linear score map. If
$\Kc_{\bS\bZ}=\Kc_{\bC\bZ}$, then $S$ satisfies exact improvement and
is monotone on $\Fc$. If $\Fc$ has nonempty relative interior in
$\aff(\Fc)$, then this cone equality is also necessary.
\end{corollary}

Under this cone equality, the feature and score preorders on $\Fc$
coincide, as do their strict parts. Thus, for all
$\bff,\bff'\in\Fc$,
$\bff'\succeq_{\Cc}\bff$ if and only if
$S(\bff')\succeq_{\Rb_+^s}S(\bff)$, and
$\bff'\succ_{\Cc}\bff$ if and only if
$S(\bff')\succ_{\Rb_+^s}S(\bff)$.



\paragraph{Minimum exact representations.}
Because the rows of $\bS\bZ$ generate $\Kc_{\bS\bZ}$ and every reduced
generator matrix $\bB$ is realized by
$\bS=\bB\bZ^\dagger$, exact cone generation reduces to finding a
cardinality-minimal V-representation of $\Kc_{\bC\bZ}$. Its minimum
row count is $\mu(\Kc_{\bC\bZ})$.

Let $\Tc:=\lineality(\Kc_{\bC\bZ})$. By
Corollary~\ref{cor:min_generators_exact_cone},
\begin{equation}
\label{eq:linear-monotone-exact-generator-count}
\mu(\Kc_{\bC\bZ})
=
\begin{cases}
0,
& \bC\bZ=\bzero,\\
\left|\ExtRays(\Kc_{\bC\bZ})\right|,
& \Kc_{\bC\bZ}\text{ is nonzero and pointed},\\
\dim(\Tc)+1+
\left|\ExtRays(\Kc_{\bC\bZ}\cap\Tc^\perp)\right|,
& \Kc_{\bC\bZ}\text{ is nonpointed}.
\end{cases}
\end{equation}
This generator count was also established in
Section~5.3 of the extended version
of~\cite{kabra2024score}.
For a nonzero pointed cone, a cardinality-minimal representation
uses one generator on each extreme ray. In the nonpointed case,
$\dim(\Tc)+1$ generators positively span $\Tc$, and the
projections of the remaining generators onto $\Tc^\perp$
include one generator on each extreme ray of
$\Kc_{\bC\bZ}\cap\Tc^\perp$.


The following algorithm constructs a cardinality-minimal
V-representation of the target cone and lifts it through
$\bZ^\dagger$.

\begin{algorithm}[!htbp]
\caption{$\ImprovLinMonotone$}
\label{alg:improv-linear-monotone}

\KwIn{$\bC\in\Rb^{m\times d}$ and a full-column-rank matrix
$\bZ\in\Rb^{d\times t}$}
\KwOut{A score matrix $\bS$}

\BlankLine

$\bA\gets$ the matrix of nonzero rows of $\bC\bZ$\;

\lIf{$\bA$ has no rows}
{\Return{$[\,]\in\Rb^{0\times d}$}}

$(\bL,\bP)\gets\textsc{LinealityDecomposition}(\bA)$
\tcp*[r]{Algorithm~\ref{alg:cone_lineality_decomposition}}

$\bB\gets[\,]$\;
$\ell\gets\rank(\bL)$\;

\If{$\ell>0$}{
    Construct a basis $\bu_1,\ldots,\bu_\ell$ of
    $\rowspan(\bL)$\;
    
    $\bu_0\gets-\sum_{j=1}^{\ell}\bu_j$\;
    
    $\bB\gets
    [\bu_0^\top;\bu_1^\top;\ldots;\bu_\ell^\top]$\;
}

\If{$\bP$ has at least one row}{
    $\bR\gets\MinimalPointedVRep(\bP)$
    \tcp*[r]{Algorithm~\ref{alg:minimal_pointed_vrep}}
    
    $\bB\gets[\bB;\bR]$\;
}

$\bS\gets\bB\bZ^\dagger$\;

\Return{$\bS$}\;

\end{algorithm}

\begin{theorem}
\label{thm:improv-linear-monotone}
Algorithm~\ref{alg:improv-linear-monotone} returns a score matrix
$\bS$ satisfying
$\Kc_{\bS\bZ}=\Kc_{\bC\bZ}$ with exactly
$\mu(\Kc_{\bC\bZ})$ rows, the minimum possible among all score
matrices satisfying this equality.

The returned score satisfies exact improvement and is monotone on
$\Fc$. Consequently,
$\sImp(\Fc,\Cc;\mathsf{lm})
\leq\sCont(\Fc,\Cc;\mathsf{lm})
\leq\mu(\Kc_{\bC\bZ})$.
If $\Fc$ has nonempty relative interior in $\aff(\Fc)$, then equality
holds throughout, and the returned score is row-minimal for exact
improvement.
\end{theorem}

\begin{proof}
Proposition~\ref{prop:improv-linear-monotone-algorithm-correctness} in
Appendix~\ref{app:improvement-linear-monotone} proves that the
algorithm returns a matrix satisfying
$\Kc_{\bS\bZ}=\Kc_{\bC\bZ}$ with
$\mu(\Kc_{\bC\bZ})$ rows. If an $s$-row matrix
$\widehat{\bS}$ satisfies the same equality, then the rows of
$\widehat{\bS}\bZ$ form a V-representation of
$\Kc_{\bC\bZ}$ with at most $s$ nonzero generators. Hence,
$s\geq\mu(\Kc_{\bC\bZ})$, proving row minimality.

By Corollary~\ref{cor:linear-monotone-exact-generation}, the returned
score satisfies exact improvement and is monotone on $\Fc$.
Corollary~\ref{prop:improvement-vs-containment-dimension} gives
$\sImp(\Fc,\Cc;\mathsf{lm})
\leq\sCont(\Fc,\Cc;\mathsf{lm})$, while the returned score gives
$\sCont(\Fc,\Cc;\mathsf{lm})
\leq\mu(\Kc_{\bC\bZ})$.

If $\Fc$ has nonempty relative interior in $\aff(\Fc)$, every
linear--monotone exact-improvement score satisfies
$\Kc_{\bS\bZ}=\Kc_{\bC\bZ}$ by
Corollary~\ref{cor:linear-monotone-exact-generation}. It therefore has
at least $\mu(\Kc_{\bC\bZ})$ rows. Combined with the preceding
inequalities, this proves equality throughout.
\end{proof}

Thus, the two design classes optimize different cone representations:
unrestricted linear design seeks a minimum-generator outer cone,
whereas linear--monotone design seeks a cardinality-minimal exact
V-representation. Under directional richness, their optimal generator
counts are the corresponding minimum exact-improvement dimensions.
Without directional richness, exact cone generation remains a sufficient
linear--monotone construction, but it need not minimize the exact-
improvement dimension; the finite-feature results below characterize a
separate non-rich regime.


\subsection{Finite Feature Spaces}
\label{sec:improvement-nonrich}
By Proposition~\ref{prop:improvement-cone-containment},
the inclusion $\Hc_{\bS\bZ}\subseteq\Hc_{\bC\bZ}$
is sufficient for exact improvement. For finite $\Fc$, this condition can be conservative because exact improvement constrains only differences in
$\Fc-\Fc$. For finite $\Fc$,
$\sImp(\Fc,\Cc;\mathsf{lin})\leq2$, whereas $\sImp(\Fc,\Cc;\mathsf{lm})$ is a set-cover number over admissible rejection patterns and
can be arbitrarily large. The realized-movement characterization,
set-cover formulation, and proofs are given in
Appendix~\ref{app:improvement-nonrich}.

Under unrestricted linear design, finite $\Fc$ admits the zero--one--two
characterization below. The zero- and one-dimensional cases hold for
arbitrary $\Fc$ under both design classes; finiteness is needed only for
the two-dimensional score construction when $\succeq_{\Cc}$ is not total.
Thus, the two design classes can yield different minimum dimensions only when the comparison preorder on $\Fc$ is not total. See
Appendix~\ref{app:improvement-nonrich} for the general statements and
proofs.

\begin{theorem}
\label{thm:finite-linear-improvement}
Suppose that $\Fc$ is finite. Then
\begin{equation}
\label{eq:finite-linear-improvement-dimension}
\sImp(\Fc,\Cc;\mathsf{lin})
=
\begin{cases}
0,
& \bff\sim_{\Cc}\bff'
  \text{ for all }\bff,\bff'\in\Fc,\\
1,
& \begin{array}{l}
  \succeq_{\Cc}\text{ is total on }\Fc\text{ and}
  \text{ there exists }\,\bff,\bff'\in\Fc
  \text{ such that }\bff\not\sim_{\Cc}\bff',
  \end{array}\\
2,
& \text{otherwise}.
\end{cases}
\end{equation}
\end{theorem}

For the third case, finiteness permits a vector $\bu\in\Rb^d$ such that
$\bu^\top\bg\neq0$ for every
$\bg\in(\Fc-\Fc)\setminus\Cc$. The score
$S(\bff)=(\bu^\top\bff,-\bu^\top\bff)$ takes values on the
antidiagonal $\{(a,-a):a\in\Rb\}$, whose distinct points are
componentwise incomparable. It therefore satisfies exact improvement
by suppressing nontrivial score comparisons; valid feature comparisons
need not be preserved, so the construction need not be
linear--monotone. The proof is given in
Appendix~\ref{app:improvement-nonrich}.


\paragraph{Finite linear--monotone design.}

Partition the realized movements into the weak-improvement movements
$\Gc_{\mathrm{imp}}:=(\Fc-\Fc)\cap\Cc$ and the non-improvement
movements $\Gc_{\mathrm{non}}:=(\Fc-\Fc)\setminus\Cc$. A score row
$\bu^\top$ is \emph{admissible} if
$\bu^\top\bh\geq0$ for every $\bh\in\Gc_{\mathrm{imp}}$, as required
by linear--monotonicity. Exact improvement requires each
$\bg\in\Gc_{\mathrm{non}}$ to be strictly negative under at least one
admissible row. For admissible $\bu$, define its rejection pattern by
$R(\bu):=\{\bg\in\Gc_{\mathrm{non}}:\bu^\top\bg<0\}$, and let
$\mathfrak R_{\mathrm{lm}}$ be the family of all nonempty rejection
patterns. Since $\Fc$ is finite, so is $\mathfrak R_{\mathrm{lm}}$.

\begin{theorem}
\label{thm:finite-linear-monotone}
Suppose that $\Fc$ is finite. Then the following statements hold.
\begin{enumerate}
\item
The family $\mathfrak R_{\mathrm{lm}}$ covers
$\Gc_{\mathrm{non}}$, and
$\sImp(\Fc,\Cc;\mathsf{lm})$ equals the minimum cardinality of a
subfamily whose union is $\Gc_{\mathrm{non}}$, with the empty-cover
convention when $\Gc_{\mathrm{non}}=\varnothing$.

\item
The dimension satisfies
$\sImp(\Fc,\Cc;\mathsf{lm})
\leq
\min\{\mu(\Kc_{\bC\bZ}),|\Gc_{\mathrm{non}}|\}$.

\item
For every $n\geq3$, consider the subset of the binary grid
$\{0,1\}^n$ given by
$\Fc_n:=\{\ba_i,\bb_i:i\in[n]\}\subseteq\Rb^n$, where
$\ba_i:=\be_i$ and $\bb_i:=\bone-\be_i$.
Then
$\sImp(\Fc_n,\Rb_+^n;\mathsf{lm})=n$, whereas
$\sImp(\Fc_n,\Rb_+^n;\mathsf{lin})=2$.
\end{enumerate}
\end{theorem}

The first statement separates the geometric and combinatorial parts of
the problem: the inequalities
$\bu^\top\bh\geq0$ for all
$\bh\in \Gc_{\mathrm{imp}}$ determine the admissible rejection patterns,
and $\sImp(\Fc,\Cc;\mathsf{lm})$ is their \textit{set-cover number}. The two
bounds in part~2 follow, respectively, from exact generation of the
reduced target cone $\Kc_{\bC\bZ}$ and from selecting, for each
$\bg\in\Gc_{\mathrm{non}}$, a row $\bc_i^\top$ of $\bC$ satisfying
$\bc_i^\top\bg<0$, with the distinct selected rows used as score
coordinates. Part~3 shows that the linear--monotone dimension has no
universal constant bound and that the gap between the two design
classes is unbounded. The proof is given in
Appendix~\ref{app:improvement-nonrich}.


Thus, for finite feature spaces, the minimum exact-improvement dimension
depends on the realized comparisons and can differ sharply between the
two design classes.

\section{Pareto-Optimality Preservation}
\label{sec:pareto-preservation}

Exact improvement requires every pairwise comparison induced by the
score to be valid under the original feature-space preorder. The Pareto
objectives considered in this section instead concern the set of
nondominated feasible feature vectors, which constitute the solutions
of the corresponding multiobjective optimization problem. Recall that
$\pareto_{\Cc}(\Fc)$ is the feature Pareto set, whereas
$\pareto(S;\Fc)\subseteq\Fc$ consists of the feature vectors whose score
vectors are Pareto optimal in the attainable set $S(\Fc)$. We consider
Pareto soundness,
$\pareto(S;\Fc)\subseteq\pareto_{\Cc}(\Fc)$; Pareto retention,
$\pareto_{\Cc}(\Fc)\subseteq\pareto(S;\Fc)$; and exact Pareto
identification, $\pareto(S;\Fc)=\pareto_{\Cc}(\Fc)$.

We first determine the minimum dimensions for Pareto soundness and
retention for arbitrary $\Fc$. 
Exact improvement depends on the geometry of the realized
movements $\Fc-\Fc$ relative to the comparison cone $\Cc$.
Pareto preservation depends on the geometry of the boundary
of $\Fc$ relative to $\Cc$.
 For polyhedral $\Fc$, we characterize exact Pareto
identification through scalarization and the normal fan of the reduced feature polyhedron $\tFc$, and
reduce the minimum-dimension problem to minimizing the generator count
of a reduced score cone satisfying finite normal-fan conditions (Theorem~\ref{thm:pareto-exact-minimum-generator}). This
dimension can be strictly smaller than
$\mu(\Kc_{\bC\bZ})$, the number of score coordinates needed to
reproduce the full reduced comparison cone. In contrast, if $\tFc$ is
compact, full-dimensional, convex, and has $C^1$ boundary,
exact Pareto identification forces
$\Kc_{\bS\bZ}=\Kc_{\bC\bZ}$ unless
$\Kc_{\bC\bZ}$ is a linear subspace.


\subsection{One-Sided Pareto Guarantees}
\label{sec:one-sided-pareto-guarantees}

A linear score $S(\bff)=\bS\bff$ is constant on $\Fc$ if and only if
$\bS\bZ=\bzero$, in which case $\pareto(S;\Fc)=\Fc$.


\begin{theorem}
\label{thm:pareto-soundness-dimension}
For every $\delta\in\Dfr$, $\sSnd(\Fc,\Cc;\delta)$ equals $0$ when
$\pareto_{\Cc}(\Fc)=\Fc$ and $1$ otherwise. If
$\pareto_{\Cc}(\Fc)\subsetneq\Fc$, then every
$\blambda\in\Rb_{++}^m$ yields a scalar score
$S(\bff)=\blambda^\top\bC\bff$ that is linear--monotone, Pareto sound,
and nonconstant on $\Fc$.
\end{theorem}


\begin{proof}
If $\pareto_{\Cc}(\Fc)=\Fc$, the zero-dimensional score is Pareto
sound. If $\pareto_{\Cc}(\Fc)\subsetneq\Fc$, every zero-dimensional
score satisfies $\pareto(S;\Fc)=\Fc$ and therefore fails soundness, so
$\sSnd(\Fc,\Cc;\delta)\geq1$.

For the upper bound, fix $\blambda\in\Rb_{++}^m$ and let
$S(\bff)=\blambda^\top\bC\bff$. If
$\bff'\succeq_{\Cc}\bff$, then
$\bC(\bff'-\bff)\succeq\bzero$, and hence
$S(\bff')\geq S(\bff)$. Thus, $S$ is linear--monotone. If
$\bff'\succ_{\Cc}\bff$, then
$\bC(\bff'-\bff)\in\Rb_+^m\setminus{\bzero}$, so the positivity of
$\blambda$ gives $S(\bff')>S(\bff)$. Every
$\bff\notin\pareto_{\Cc}(\Fc)$ is therefore strictly dominated in
score space, which proves
$\pareto(S;\Fc)\subseteq\pareto_{\Cc}(\Fc)$. The proper inclusion
$\pareto_{\Cc}(\Fc)\subsetneq\Fc$ guarantees that such a feature vector
exists, so $S$ is nonconstant.
\end{proof}

Pareto soundness is a weak requirement: a positive scalarization always
suffices, although it may discard points from
$\pareto_{\Cc}(\Fc)$.

A constant score always satisfies Pareto retention. We therefore also
consider the minimum dimension among nonconstant unrestricted linear
scores. For a scalarization $S(\bff)=\ba^\top\bff$,
$\pareto(S;\Fc)=\argmax_{\bff\in\Fc}\ba^\top\bff$, where both sides are
empty if the maximum is not attained.


\begin{restatable}{theorem}{paretoretentionnonconstantlinear}
\label{thm:pareto-retention-nonconstant-linear}
For every $\delta\in\Dfr$, $\sRet(\Fc,\Cc;\delta)=0$. Among nonconstant
unrestricted linear scores, the minimum dimension is one if and only if
there exists $\ba\in\Rb^d$ such that $\ba^\top\bZ\neq\bzero$ and
$\pareto_{\Cc}(\Fc)\subseteq
\argmax_{\bff\in\Fc}\ba^\top\bff$; otherwise, it is two.
\end{restatable}

The proof is given in Appendix~\ref{app:pareto-one-sided}. For the
two-dimensional upper bound, take any $\ba$ with
$\ba^\top\bZ\neq\bzero$ and set
$S(\bff)=(\ba^\top\bff,-\ba^\top\bff)$. Any two comparable attainable
score vectors are then equal, so $\pareto(S;\Fc)=\Fc$. This construction
is generally not monotone; the $1$--$2$ refinement is therefore
specific to unrestricted linear design.

When $\pareto_{\Cc}(\Fc)\neq\varnothing$, a nonconstant scalarization
satisfying Pareto retention exists if and only if
$\pareto_{\Cc}(\Fc)$ is contained in a supporting hyperplane of
$\conv(\Fc)$ that does not contain $\Fc$. In particular, no such
scalarization exists if
$\aff(\pareto_{\Cc}(\Fc))=\aff(\Fc)$.

Thus, excluding constant scores does not remove the basic weakness of
Pareto retention: the two-dimensional construction above can make every
feature vector score-Pareto. Exact Pareto identification instead
requires both soundness and retention. It has the same zero-dimensional
boundary: for every $\delta\in\Dfr$,
$\sEx(\Fc,\Cc;\delta)=0$ if and only if
$\pareto_{\Cc}(\Fc)=\Fc$.

If a linear--monotone score also satisfies exact improvement, the
feature and score preorders coincide on $\Fc$. Their strict parts
therefore coincide, so
$\pareto(S;\Fc)=\pareto_{\Cc}(\Fc)$ and
\[
\sEx(\Fc,\Cc;\mathsf{lm})
\leq
\sImp(\Fc,\Cc;\mathsf{lm}).
\]
Thus, preserving the full pairwise preorder is sufficient for exact
Pareto identification, but it is not necessary in general.

We now characterize exact Pareto identification directly for
polyhedral feature spaces.


\subsection{Polyhedral Scalarization}
\label{sec:pareto-polyhedral-scalarization}

Throughout this subsection, assume that $\Fc$ is a nonempty
polyhedron, not necessarily bounded or full-dimensional in $\Rb^d$.
Since $\colspan(\bZ)=\Lc=\spann(\Fc-\Fc)$, the reduced feature set
$\tFc$ is a full-dimensional polyhedron in $\Rb^t$.

We use $\pareto_{\Cc}(\tFc)$ and $\pareto(S;\tFc)$ for the preimages
of $\pareto_{\Cc}(\Fc)$ and $\pareto(S;\Fc)$, respectively, under the
affine bijection $\bx\mapsto\bff_0+\bZ\bx$.

For $\bx\in\tFc$, let $\Nc_{\tFc}(\bx)$ denote the normal cone of
$\tFc$ at $\bx$; see Definition~\ref{def:tangent_normal_cones}. Then
$\bq\in\Nc_{\tFc}(\bx)$ if and only if
$\bx\in\argmax_{\by\in\tFc}\bq^\top\by$.
The following proposition gives a normal-cone formulation
of the classical scalarization characterization of
Pareto optimality in multiobjective linear
programming~\cite[Theorem~6.11]{ehrgott2005multicriteria}.

\begin{restatable}{proposition}{polyhedralparetoscalarization}
\label{thm:polyhedral-pareto-scalarization}
Let $S(\bff)=\bS\bff$. For every $\bx\in\tFc$,
\begin{align}
\bx\in\pareto_{\Cc}(\tFc)
&\Longleftrightarrow
\Nc_{\tFc}(\bx)\cap\relint(\Kc_{\bC\bZ})
\neq\varnothing,
\label{eq:feature-pareto-normal-cone}
\\
\bx\in\pareto(S;\tFc)
&\Longleftrightarrow
\Nc_{\tFc}(\bx)\cap\relint(\Kc_{\bS\bZ})
\neq\varnothing.
\label{eq:score-pareto-normal-cone}
\end{align}
\end{restatable}

The proof is given in Appendix~\ref{app:pareto-scalarization}. The first
equivalence states that $\bx\in\pareto_{\Cc}(\tFc)$ if and only if
$\bx$ maximizes $\bq^\top\by$ over $\tFc$ for some
$\bq\in\relint(\Kc_{\bC\bZ})$. By
Lemma~\ref{lem:relative-interior-dual-cone}, every such scalarization is
nondecreasing along weak feature comparisons and strictly increasing
along strict ones. The second equivalence gives the analogous
characterization for the score-induced preorder.


These characterizations are independent of the choice of reduced
coordinates. Changing $\bff_0$ only translates $\tFc$, while replacing
$\bZ$ by $\bZ\bQ$ for a nonsingular $\bQ$ maps $\tFc$ to
$\bQ^{-1}\tFc$ and transforms the reduced dual cones and normal cones
by $\bQ^\top$. The intersection conditions are therefore unchanged.
Moreover, $\mu(\bQ^\top\Qc)=\mu(\Qc)$, so the minimum-generator
characterizations below are basis invariant as well.


The relative interior cannot generally be replaced by
$\Kc_{\bC\bZ}$. For every
$\bq\in\Kc_{\bC\bZ}\setminus\relint(\Kc_{\bC\bZ})$,
Lemma~\ref{lem:relative-interior-dual-cone} gives
$\bd\in\Hc_{\bC\bZ}\setminus\lineality(\Hc_{\bC\bZ})$ such that
$\bq^\top\bd=0$. If $\bd=\by-\bx$ for
$\bx,\by\in\tFc$ and $\bq\in\Nc_{\tFc}(\bx)$, then $\by$ strictly
dominates $\bx$ but ties it under the scalarization:
$\bq^\top\by=\bq^\top\bx$. A boundary scalarization may therefore
select a dominated point.

The implication from the normal-cone condition to Pareto optimality
holds for any closed convex $\tFc$. Polyhedrality is needed for the
converse. If $\bx$ is Pareto optimal, then
$\Tc_{\tFc}(\bx)=\cone(\tFc-\bx)$ contains no strict comparison
direction. Since this tangent cone is closed and polyhedral,
Lemma~\ref{lem:polyhedral-strict-separation}, together with
$\Tc_{\tFc}(\bx)^\circ=\Nc_{\tFc}(\bx)$, yields the required
normal-cone intersection.



\subsection{Normal-Fan Characterization of Pareto Preservation}

By Proposition~\ref{thm:polyhedral-pareto-scalarization}, membership in
the feature and score Pareto sets is characterized pointwise by
intersections of $\relint(\Kc_{\bC\bZ})$ and
$\relint(\Kc_{\bS\bZ})$ with the normal cones
$\Nc_{\tFc}(\bx)$. Since $\tFc$ is polyhedral, these pointwise
conditions can be reduced to finitely many conditions indexed by its
faces.
In particular, exact Pareto identification does not require
$\Kc_{\bS\bZ}=\Kc_{\bC\bZ}$; it requires their relative interiors to
intersect the same face normal cones.

For each nonempty face $\Dc$ of $\tFc$, define
$\Nc_{\tFc}(\Dc):=\Nc_{\tFc}(\bx)$ for any
$\bx\in\relint(\Dc)$. This is well defined by
Lemma~\ref{lem:polytope_normal_cones}. The face normal cones form the
finite normal fan of $\tFc$, and the relative interiors of the
nonempty faces partition $\tFc$.

A nonempty face $\Gc$ is \emph{Pareto} if
$\Gc\subseteq\pareto_{\Cc}(\tFc)$, and \emph{maximal Pareto} if it is
inclusion-maximal among Pareto faces. A nonempty face $\Hc$ is
\emph{violating} if
$\Hc\not\subseteq\pareto_{\Cc}(\tFc)$, and \emph{minimal violating} if
it is inclusion-minimal among violating faces. Equivalently, every
proper face of a minimal violating face is Pareto. By
Lemma~\ref{lem:pareto-face-normal-characterization}, the maximal Pareto
faces cover $\pareto_{\Cc}(\tFc)$. Since $\tFc$ has finitely many
faces, both families are finite, and every violating face contains a
minimal violating face.


\begin{restatable}{proposition}{normalfanparetopreservation}
\label{thm:normal-fan-pareto-preservation}
Let $S(\bff)=\bS\bff$. Then $S$ satisfies Pareto retention if and only
if
\begin{equation}
\label{eq:normal-fan-retention}
\Nc_{\tFc}(\Gc)\cap\relint(\Kc_{\bS\bZ})\neq\varnothing
\qquad
\text{for every maximal Pareto face $\Gc$ of $\tFc$.}
\end{equation}
It satisfies Pareto soundness if and only if
\begin{equation}
\label{eq:normal-fan-soundness}
\Nc_{\tFc}(\Hc)\cap\relint(\Kc_{\bS\bZ})=\varnothing
\qquad
\text{for every minimal violating face $\Hc$ of $\tFc$.}
\end{equation}
Consequently, $S$ satisfies exact Pareto identification if and only if
Eqs.~\eqref{eq:normal-fan-retention}
and~\eqref{eq:normal-fan-soundness} both hold.
\end{restatable}


The proof is given in
Appendix~\ref{app:pareto-normal-fan-proofs}. The proposition replaces
the pointwise characterization in
Proposition~\ref{thm:polyhedral-pareto-scalarization} by two finite
families of facewise conditions. Since the maximal Pareto faces cover
$\pareto_{\Cc}(\tFc)$, the hitting conditions in
Eq.~\eqref{eq:normal-fan-retention} are equivalent to Pareto retention.
For soundness, every violating face $\Dc$ contains a minimal violating
subface $\Hc$. Since $\Hc\subseteq\Dc$ implies
$\Nc_{\tFc}(\Dc)\subseteq\Nc_{\tFc}(\Hc)$, any intersection of
$\relint(\Kc_{\bS\bZ})$ with $\Nc_{\tFc}(\Dc)$ also gives an
intersection with $\Nc_{\tFc}(\Hc)$. It therefore suffices to impose
the avoidance conditions in Eq.~\eqref{eq:normal-fan-soundness} on the
minimal violating faces.

Both conditions require the full face normal cones, not merely
individual facet normals or the relative interiors of the face normal
cones. A vector
$\bq\in\Nc_{\tFc}(\Dc)\setminus\relint(\Nc_{\tFc}(\Dc))$ exposes a
proper superface of $\Dc$ but still supports every point of $\Dc$.
Hence, if $\bq\in\relint(\Kc_{\bS\bZ})$, then
Eq.~\eqref{eq:score-face-normal-characterization} gives
$\Dc\subseteq\pareto(S;\tFc)$. Such a vector may witness retention when
$\Dc$ is Pareto. When $\Dc$ is violating, it makes at least one
non-Pareto feature vector score-Pareto, producing a false positive and
therefore ruling out Pareto soundness.


Thus, exact Pareto identification is a finite hit-and-avoid problem for
$\Kc_{\bS\bZ}$. The next subsection minimizes its number of generators.



\subsection{Minimum Dimension for Exact Pareto Identification}
\label{sec:pareto-minimum-generators}

We continue to assume that $\Fc$ is a nonempty polyhedron. Recall from
Corollary~\ref{cor:min_generators_exact_cone} that $\mu(\Qc)$ denotes
the minimum number of nonzero generators in a V-representation of a
polyhedral cone $\Qc$, with $\mu(\{\bzero\})=0$.
Define the admissible cone family
\begin{equation}
\label{eq:pareto-exact-candidate-cones}
\Qex
:=
\left\{
\Qc\subseteq\Rb^t:
\begin{array}{l}
\Qc\text{ is a closed convex cone},\\
\Nc_{\tFc}(\Gc)\cap\relint(\Qc)\neq\varnothing
\quad\text{for every maximal Pareto face $\Gc$ of $\tFc$},\\
\Nc_{\tFc}(\Hc)\cap\relint(\Qc)=\varnothing
\quad\text{for every minimal violating face $\Hc$ of $\tFc$}
\end{array}
\right\}.
\end{equation}
By Proposition~\ref{thm:normal-fan-pareto-preservation}, $\Qex$ is
precisely the family of closed convex cones whose relative interiors
satisfy the normal-fan conditions for exact Pareto identification.
Thus, a score $S(\bff)=\bS\bff$ is exactly Pareto identifying if and
only if $\Kc_{\bS\bZ}\in\Qex$. In particular,
$\Kc_{\bC\bZ}\in\Qex$.


\begin{restatable}{theorem}{paretoexactminimumgenerator}
\label{thm:pareto-exact-minimum-generator}
The minimum dimensions for exact Pareto identification are
\begin{align}
\sEx(\Fc,\Cc;\mathsf{lin})
&=
\min_{\Qc}\ \mu(\Qc)
\quad\text{s.t. }\Qc\in\Qex,\ \Qc\text{ is polyhedral},
\label{eq:pareto-exact-minimum-generator-linear}
\\
\sEx(\Fc,\Cc;\mathsf{lm})
&=
\min_{\Qc}\ \mu(\Qc)
\quad\text{s.t. }\Qc\in\Qex,\ \Qc\text{ is polyhedral},
\quad \Qc\subseteq\Kc_{\bC\bZ}.
\label{eq:pareto-exact-minimum-generator-monotone}
\end{align}
Both minima are attained.
\end{restatable}


The proof, including the score-lifting construction, is given in
Appendix~\ref{app:pareto-minimum-generators}. A cone $\Qc\subseteq\Rb^t$
can be realized as $\Kc_{\bS\bZ}$ by a score with finitely many rows if
and only if it is polyhedral. 
Indeed, if $\bB$ is a cardinality-minimal generator matrix with
$\Kc_{\bB}\in\Qex$, then $\bS:=\bB\bZ^\dagger$ has
$\mu(\Kc_{\bB})$ rows and satisfies
$\Kc_{\bS\bZ}=\Kc_{\bB}\in\Qex$.

For linear--monotone design, the nonempty polyhedron $\Fc$ has
nonempty relative interior in $\aff(\Fc)$, so
Proposition~\ref{prop:monotonicity_containment} gives
$\Kc_{\bS\bZ}\subseteq\Kc_{\bC\bZ}$. This yields the additional
constraint in
Eq.~\eqref{eq:pareto-exact-minimum-generator-monotone}.

\begin{restatable}{corollary}{paretoexactconeupperbound}
\label{cor:pareto-exact-cone-upper-bound}
The dimensions for exact Pareto identification satisfy
\begin{equation}
\label{eq:pareto-exact-cone-upper-bound}
\sEx(\Fc,\Cc;\mathsf{lin})
\leq
\sEx(\Fc,\Cc;\mathsf{lm})
\leq
\mu(\Kc_{\bC\bZ}).
\end{equation}
\end{restatable}


The proof is given in
Appendix~\ref{app:pareto-minimum-generators}. The second inequality is
obtained by taking $\Qc=\Kc_{\bC\bZ}$, which reproduces the full reduced
feature preorder. Exact Pareto identification need not reproduce this
preorder and may therefore require fewer score rows. In
Example~\ref{ex:triangle-normal-fan-exact},
$\mu(\Kc_{\bC\bZ})=2$, whereas
$\sEx(\Fc,\Cc;\mathsf{lin})
=\sEx(\Fc,\Cc;\mathsf{lm})=1$.

The next subsection gives a finite exact procedure for solving the
minimum-generator problems in
Eqs.~\eqref{eq:pareto-exact-minimum-generator-linear}
and~\eqref{eq:pareto-exact-minimum-generator-monotone}.



\subsection{Algorithm for Polyhedral Feature Spaces}
\label{sec:pareto-exact-computation}

The minimum-generator characterizations in
Eqs.~\eqref{eq:pareto-exact-minimum-generator-linear}
and~\eqref{eq:pareto-exact-minimum-generator-monotone} optimize over
all polyhedral cones in $\Qex$. Since $\tFc$ has a finite normal fan,
the admissibility of a finitely generated candidate cone can be encoded
by finitely many polynomial equalities and inequalities in its
generator matrix and auxiliary certificate variables.

\begin{corollary}
\label{cor:pareto-exact-computability}
Suppose that $\Fc\subseteq\Rb^d$ is a nonempty polyhedron given by
finitely many linear inequalities. For every $\delta\in\Dfr$, a finite
exact procedure returns
$s^\star=\sEx(\Fc,\Cc;\delta)$ and a matrix
$\bS^\star\in\Sc_{s^\star}^{\delta}(\Fc,\Cc)$ such that the score
$S^\star(\bff)=\bS^\star\bff$ satisfies
$\pareto(S^\star;\Fc)=\pareto_{\Cc}(\Fc)$.
\end{corollary}


Algorithm~\ref{alg:minimum-exact-pareto-score} is given in
Appendix~\ref{app:pareto-finite-procedure}, and
Theorem~\ref{thm:minimum-exact-pareto-score-correctness} establishes its
correctness.

The procedure first computes a full-dimensional reduced
$H$-representation of $\tFc$, enumerates the exact active sets of its
nonempty faces by linear programming, and classifies the corresponding
faces as Pareto or violating by linear feasibility. Active-set
inclusion then identifies the maximal Pareto and minimal violating
faces. If no violating face exists, the zero-dimensional score is
exactly identifying and optimal. If
$\pareto_{\Cc}(\tFc)=\varnothing$, the one-row score
$S(\bff)=\bone^\top\bC\bff$ is exactly identifying and optimal.


For a fixed row count $s$, a matrix
$\bB\in\Rb^{s\times t}$ generates a candidate reduced score cone.
The retention-hit and soundness-avoidance conditions in
Eqs.~\eqref{eq:fixed-row-hit-constraints}
and~\eqref{eq:fixed-row-avoid-constraints} form a joint bilinear
feasibility system in $\bB$ and auxiliary certificate variables.
Under linear--monotone design,
Eq.~\eqref{eq:fixed-row-monotonicity-constraints} additionally enforces
$\Kc_{\bB}\subseteq\Kc_{\bC\bZ}$. An exact-cone score provides a finite
upper bound on the row count. The procedure tests smaller row counts in
increasing order and lifts the first feasible matrix through
$\bS=\bB\bZ^\dagger$, returning the exact-cone score if no smaller row
count is feasible. The procedure is finite and exact, but no
polynomial-time guarantee is asserted.

The finite exact procedure above applies to arbitrary polyhedral
$\Kc_{\bC\bZ}$ and allows $\pareto_{\Cc}(\tFc)$ to be empty.
Appendix~\ref{app:pareto-nested-polytope} studies a stronger
fixed-witness restriction when $\Kc_{\bC\bZ}$ is nonzero
and pointed and $\pareto_{\Cc}(\tFc)\neq\varnothing$.
For each maximal Pareto face $\Gc_j$, fix a witness
$\bq_j\in\Nc_{\tFc}(\Gc_j)\cap\relint(\Kc_{\bC\bZ})$,
and restrict attention to polyhedral cones $\Qc$ satisfying
$\bq_j\in\relint(\Qc)$ for every $j$ and
$\Qc\setminus\{\bzero\}\subseteq\relint(\Kc_{\bC\bZ})$.
The first condition ensures Pareto retention, while the
second ensures Pareto soundness, so every feasible $\Qc$
yields an exactly identifying linear--monotone score.

Normalization on a common affine hyperplane gives an
equivalent strict nested-polytope problem.
The intermediate polytope must contain the normalized retention
witnesses in its relative interior and lie in the relative interior
of a compact base of $\Kc_{\bC\bZ}$. Each vertex gives one score row,
so minimizing the number of vertices minimizes the restricted score
dimension. The resulting minimum is a generally conservative upper
bound on the dimension for exact Pareto identification.

\subsection{Smooth Convex Feature Spaces}
\label{sec:pareto-smooth-strictly-convex}

The polyhedral results above show that
$\sEx(\Fc,\Cc;\delta)<\mu(\Kc_{\bC\bZ})$ can occur,
even for $\delta=\mathsf{lm}$.
For a polyhedral feature space, a Pareto-optimal point
may admit several linearly independent supporting normals.
Consequently, different comparison cones can induce the
same Pareto set.

We now consider compact convex feature spaces with
$C^1$ boundary, for which every boundary point has a
unique outer unit normal.
We show that, unless every feature vector is Pareto
optimal, the collection of outer unit normals at
Pareto-optimal points determines the entire reduced
comparison-dual cone.
Thus, exact Pareto identification forces
$\Kc_{\bS\bZ}=\Kc_{\bC\bZ}$ and hence
$\sEx(\Fc,\Cc;\delta)=\mu(\Kc_{\bC\bZ})$.


\begin{restatable}{theorem}{exactparetosmoothstrictlyconvex}
\label{thm:exact-pareto-smooth-strictly-convex}
Suppose $\tFc\subseteq\Rb^t$ is compact, full-dimensional,
and convex, with $C^1$ boundary. Then, for every
$\delta\in\Dfr$,
\begin{equation}
\label{eq:pareto-exact-smooth-strictly-convex-dimension}
\sEx(\Fc,\Cc;\delta)
=
\begin{cases}
0,
& \Kc_{\bC\bZ}\text{ is a linear subspace},\\
\mu(\Kc_{\bC\bZ}),
& \Kc_{\bC\bZ}\text{ is not a linear subspace}.
\end{cases}
\end{equation}
Moreover, in the second case, every score matrix $\bS$ satisfying exact
Pareto identification obeys
\begin{equation}
\label{eq:pareto-exact-smooth-strictly-convex-cone-equality}
\Kc_{\bS\bZ}
=
\Kc_{\bC\bZ}.
\end{equation}
\end{restatable}


The proof is given in
Appendix~\ref{app:pareto-smooth-strictly-convex}.
For $\bx\in\partial\tFc$, let $\bn_{\tFc}(\bx)$ denote
its outer unit normal.
By Lemma~\ref{lem:pareto-smooth-strictly-convex-body},
when $\Kc_{\bC\bZ}$ is not a linear subspace,
\[
\bn_{\tFc}\bigl(\pareto_{\Cc}(\tFc)\bigr)
=
\Kc_{\bC\bZ}\cap\Sb^{t-1}.
\]
Thus, the outer unit normals at the Pareto-optimal
points recover all unit vectors in the reduced
comparison-dual cone.

To see why every unit vector $\bq\in\Kc_{\bC\bZ}$
arises as the outer normal at a Pareto-optimal point,
consider the face of $\tFc$ exposed by $\bq$.
This face may contain more than one point, some of
which may be dominated.
However, any point dominating a point on this face
must itself lie on the face.
Maximizing a second linear functional with coefficient
vector in $\relint(\Kc_{\bC\bZ})$ over the face
therefore selects a Pareto-optimal point.
By smoothness, its outer unit normal is $\bq$.

An exactly identifying score cannot have
$\Kc_{\bS\bZ}$ as a linear subspace, since that would
make every feature vector score-Pareto.
The same normal-image characterization therefore
applies to the score Pareto set.
Equality of the two Pareto sets forces the two cones
to have the same unit vectors, and hence to coincide.
Thus, exact Pareto identification requires preservation
of the entire comparison preorder on $\Fc$.



The hypotheses hold for nondegenerate ellipsoids and
weighted $\ell_p$ bodies
$\Fc=\{\bff\in\Rb^d:\sum_{i=1}^d w_i|f_i|^p\leq1\}$,
where $w_i>0$ and $p>1$.
More generally, they hold for sublevel sets
$\Fc=\{\bff\in\Rb^d:\rho(\bff)\leq1\}$,
where $\rho:\Rb^d\to\Rb$ is coercive, convex, and
$C^1$, with $\min\rho<1$.
Indeed, convexity and $\min\rho<1$ imply that
$\nabla\rho$ is nonzero on the level set $\rho=1$.
Such sets arise naturally from smooth convex effort budgets.

For example, let $\Fc=\Bb_2^d$, $\bC=\bI_d$,
$\bff_0=\bzero$, and $\bZ=\bI_d$.
Then $\Kc_{\bC\bZ}=\Rb_+^d$ and
$\mu(\Kc_{\bC\bZ})=d$, so
\[
\sEx(\Fc,\Cc;\mathsf{lin})
=
\sEx(\Fc,\Cc;\mathsf{lm})
=
d.
\]
By contrast, Pareto soundness requires only one score component,
and nonconstant unrestricted-linear retention requires at most two.
Example~\ref{ex:triangle-normal-fan-exact} shows that polyhedral
feature spaces can admit exact Pareto identification with fewer than
$\mu(\Kc_{\bC\bZ})$ components. Thus, the exact Pareto dimension depends on how the geometry of the
reduced feature set interacts with the comparison cone.

\section{Relaxed Improvement}
\label{sec:relaxed-improvement}

This section studies the direct and inverse dimension--tolerance
frontiers associated with Eq.~\eqref{eq:relaxed-improvementobj}.
We quantify the reduction in score dimension obtained by allowing
controlled violations of exact improvement.
Throughout this section, assume that $\Fc$ is directionally rich.

The order-normalized model measures comparison-witness deficits
relative to aggregate comparison progress, so acceptance depends
only on movement direction. Compared with exact improvement, this
relaxation saves at most one coordinate under unrestricted linear
design, but can yield larger reductions under linear--monotone design.

Absolute deviation instead bounds the norm distance from a movement
to $\Cc$, so acceptance depends on its magnitude as well as its
direction. Under either design class, absolute deviation can reduce the score
dimension below that required for exact improvement at tolerances for
which $\Dc\nsubseteq\Ac_\epsilon$.

\subsection{Reduced-Space Formulation}
\label{sec:relaxed-reduced-formulation}

Recall from Section~\ref{sec:model-feature-space} that $\Dc$ is the
reduced realized-movement set. With a slight abuse of notation, for
$\bx\in\Rb^t$ we write $\bx\in\Ac_\epsilon$ when $\bZ\bx$ belongs to
the ambient acceptance set $\Ac_\epsilon\subseteq\Rb^d$. Since
$\bS\bZ\bx\succeq\bzero$ if and only if
$\bx\in\Hc_{\bS\bZ}$, the relaxed improvement objective in
Eq.~\eqref{eq:relaxed-improvementobj} is equivalent to
\begin{equation}
\label{eq:relaxed-improvement-reduced}
\Dc\cap\Hc_{\bS\bZ}
\subseteq
\Ac_\epsilon.
\end{equation}

Directional richness gives, for every $\bx\in\Rb^t$, some
$\alpha>0$ such that $\alpha\bx\in\Dc$.
By Proposition~\ref{prop:relaxed-reduced-monotonicity-app},
$\bS$ is linear--monotone if and only if
$\Dc\cap\Hc_{\bC\bZ}\subseteq\Hc_{\bS\bZ}$.
By conicity, this is equivalent to
$\Hc_{\bC\bZ}\subseteq\Hc_{\bS\bZ}$, or, dually,
$\Kc_{\bS\bZ}\subseteq\Kc_{\bC\bZ}$.
At $\epsilon=0$, the reduced acceptance set is
$\Ac_0=\Hc_{\bC\bZ}$, so the same scaling argument makes
Eq.~\eqref{eq:relaxed-improvement-reduced} equivalent to
$\Kc_{\bC\bZ}\subseteq\Kc_{\bS\bZ}$.
Hence, a linear--monotone score satisfies exact improvement if and
only if $\Kc_{\bS\bZ}=\Kc_{\bC\bZ}$.

These reduced feasibility conditions and the associated frontiers are
invariant under the choice of basis for $\Lc$; see
Lemma~\ref{lem:relaxed-basis-invariance-app}. With $(\Fc,\Afr)$ fixed,
we write $s_{\epsilon,\mathrm{lin}}^\star$,
$s_{\epsilon,\mathrm{lm}}^\star$, and $\epsilon_s^\delta$,
$\delta\in\Dfr$, with these arguments suppressed.



\subsection{Order-Normalized Deviation Model}
\label{sec:relaxed-order-normalized}
The order-normalized model relaxes the inequalities defining the comparison
cone while keeping the acceptance sets conic. We call $\bb\in\Cc^*$ a
\emph{comparison witness}, since $\bb^\top\bg\geq0$ for every
$\bg\in\Cc$.

Let $\Bc^{\mathrm{amb}}\subseteq\Cc^*$ be compact and convex, contain
$\bzero$, and satisfy
$\cone(\Bc^{\mathrm{amb}})=\Cc^*$. Fix
$\bh^{\mathrm{amb}}\in\relint(\Cc^*)$. For $\epsilon\geq0$, define \textit{the
ambient acceptance set} by
\begin{equation}
\label{eq:order-normalized-ambient-acceptance}
\Ac_\epsilon
:=
\left\{
\bg\in\Rb^d:
\bb^\top\bg
\geq
-\epsilon(\bh^{\mathrm{amb}})^\top\bg
\text{ for every }\bb\in\Bc^{\mathrm{amb}}
\right\}.
\end{equation}

Equation~\eqref{eq:order-normalized-ambient-acceptance} allows each
comparison-witness inequality to incur a deficit proportional to the
aggregate comparison progress
$(\bh^{\mathrm{amb}})^\top\bg$. The inequalities are homogeneous in
$\bg$, so $\Ac_\epsilon$ is a cone, and
$\Ac_0=\Cc$ because
$\cone(\Bc^{\mathrm{amb}})=\Cc^*$.

The radial extent of $\Bc^{\mathrm{amb}}$ in each dual direction fixes
the relative scale of the corresponding comparison witness: increasing
this extent makes deficits in that direction more costly. The vector
$\bh^{\mathrm{amb}}$ specifies the aggregate progress against which
these deficits are measured; since
$\bh^{\mathrm{amb}}\in\relint(\Cc^*)$,
$(\bh^{\mathrm{amb}})^\top\bg>0$ for every
$\bg\in\Cc\setminus\lineality(\Cc)$. A common positive rescaling of
$\Bc^{\mathrm{amb}}$ and $\bh^{\mathrm{amb}}$ leaves the acceptance
family unchanged, so only their relative geometry matters.


Passing to reduced coordinates, set
$\Bc:=\bZ^\top\Bc^{\mathrm{amb}}$ and
$\bh:=\bZ^\top\bh^{\mathrm{amb}}$. By
Lemma~\ref{lem:order-normalized-reduction-app},
$\Bc\subseteq\Kc_{\bC\bZ}$,
$\cone(\Bc)=\Kc_{\bC\bZ}$, and
$\bh\in\relint(\Kc_{\bC\bZ})$. Under the reduced-space convention of
Section~\ref{sec:relaxed-reduced-formulation},
Eq.~\eqref{eq:order-normalized-ambient-acceptance} gives \textit{the reduced acceptance set}
\begin{equation}
\label{eq:order-normalized-acceptance}
\Ac_\epsilon
=
\left\{
\bx\in\Rb^t:
\bb^\top\bx
\geq
-\epsilon\bh^\top\bx
\text{ for every }\bb\in\Bc
\right\}.
\end{equation}
For $\bx\in\Rb^t$, let
$\phi_{\Bc}(\bx):=\max_{\bb\in\Bc}(-\bb^\top\bx)$ denote its largest
comparison-witness deficit. Since $\bzero\in\Bc$,
$\phi_{\Bc}(\bx)\geq0$, with equality if and only if
$\bx\in\Hc_{\bC\bZ}$, because
$\cone(\Bc)=\Kc_{\bC\bZ}$. Define \textit{the order-normalized deviation} by
\begin{equation}
\label{eq:order-normalized-violation}
\nu_{\Bc,\bh}(\bx)
:=
\begin{cases}
\dfrac{\phi_{\Bc}(\bx)}{\bh^\top\bx},
& \bh^\top\bx>0,\\[0.8em]
0,
& \bx\in\lineality(\Hc_{\bC\bZ}),\\
+\infty,
& \text{otherwise}.
\end{cases}
\end{equation}
When $\bh^\top\bx>0$, $\nu_{\Bc,\bh}(\bx)$ is the largest
comparison-witness deficit per unit of aggregate progress and is
invariant under positive rescaling of $\bx$. If
$\bx\in\lineality(\Hc_{\bC\bZ})$, both $\phi_{\Bc}(\bx)$ and
$\bh^\top\bx$ are zero, so the deviation is set to zero; every other
$\bx$ with $\bh^\top\bx\leq0$ is assigned deviation $+\infty$.

Set $r:=\rank(\bC\bZ)$. Until
Remark~\ref{rem:order-normalized-boundary-cases}, assume that
$\Kc_{\bC\bZ}$ is not a linear subspace.

\begin{restatable}{proposition}{ordernormalizedshiftedcone}
\label{prop:order-normalized-shifted-cone}
For every $\epsilon\geq0$, the following properties hold.

\begin{enumerate}
\item[(i)] The reduced acceptance set is the sublevel set of the
order-normalized deviation function:
\begin{equation}
\label{eq:order-normalized-sublevels}
\Ac_\epsilon
=
\left\{
\bx\in\Rb^t:
\nu_{\Bc,\bh}(\bx)\leq\epsilon
\right\}.
\end{equation}
It is a closed convex cone with
$\Ac_0=\Hc_{\bC\bZ}$ and
$\lineality(\Ac_\epsilon)=\lineality(\Hc_{\bC\bZ})$. Moreover,
\begin{equation}
\label{eq:order-normalized-shifted-cone}
\Qc_\epsilon
:=
\Ac_\epsilon^*
=
\cone(\Bc+\epsilon\bh).
\end{equation}

\item[(ii)] One has $\Qc_0=\Kc_{\bC\bZ}$.
For every $\epsilon\geq0$, $\dim\spann(\Qc_\epsilon)=r$.
For every $\epsilon>0$, $\Qc_\epsilon$ is pointed and
$\bh\in\relint(\Qc_\epsilon)$.

\item[(iii)] If $0\leq\epsilon_1<\epsilon_2$, then
$\Qc_{\epsilon_2}\setminus\{\bzero\}
\subseteq\relint(\Qc_{\epsilon_1})$.
Hence, $(\Qc_\epsilon)_{\epsilon\geq0}$ is decreasing, strictly so when
$r\geq2$. Moreover,
$\bigcap_{\epsilon\geq0}\Qc_\epsilon=\Rb_+\bh$.
\end{enumerate}
\end{restatable}


By Eq.~\eqref{eq:order-normalized-sublevels}, if
$\bh^\top\bx\leq0$ and
$\bx\notin\lineality(\Hc_{\bC\bZ})$, then
$\bx\notin\Ac_\epsilon$ for every finite $\epsilon$.

The cones $\Qc_\epsilon$ govern the score-design geometry: increasing
$\epsilon$ expands $\Ac_\epsilon$ and contracts $\Qc_\epsilon$ toward
$\Rb_+\bh$, strictly when $r\geq2$. For every $\epsilon>0$,
$\Qc_\epsilon$ still spans an $r$-dimensional space but is pointed.
Consequently, under unrestricted design, a nonpointed
$\Kc_{\bC\bZ}$ requires $r+1$ rows at zero tolerance but only $r$ rows
at every positive tolerance, as stated in
Theorem~\ref{thm:order-normalized-frontiers}.


\begin{restatable}{theorem}{ordernormalizedfrontiers}
\label{thm:order-normalized-frontiers}
For the order-normalized acceptance family defined in
Eq.~\eqref{eq:order-normalized-ambient-acceptance}, for every finite
$\epsilon\geq0$, $s_{\epsilon,\mathrm{lin}}^\star=r+1$ if
$\epsilon=0$ and $\Kc_{\bC\bZ}$ is nonpointed, and
$s_{\epsilon,\mathrm{lin}}^\star=r$ otherwise.

Under linear--monotone design,
$s_{\epsilon,\mathrm{lm}}^\star$ is the minimum $\mu(\Kc)$ over all
finitely generated cones $\Kc$ satisfying
$\Qc_\epsilon\subseteq\Kc\subseteq\Kc_{\bC\bZ}$.
Consequently,
$s_{0,\mathrm{lm}}^\star=\mu(\Kc_{\bC\bZ})$,
$r\leq s_{\epsilon,\mathrm{lm}}^\star
\leq\mu(\Kc_{\bC\bZ})$, and
$s_{\epsilon,\mathrm{lm}}^\star=r$ for all sufficiently large
$\epsilon$.
\end{restatable}

Proposition~\ref{prop:order-normalized-optimal-scores-app} constructs
the corresponding optimal scores. Under unrestricted design,
Algorithm~\ref{alg:improv-linear} applies at $\epsilon=0$, whereas for
$\epsilon>0$ an optimal score is obtained from a simplicial cone
containing $\Qc_\epsilon$ and generated by $r$ vectors.
Under linear--monotone design,
Algorithm~\ref{alg:improv-linear-monotone} applies to $(\bC,\bZ)$ at
$\epsilon=0$.
For $\epsilon>0$, let $\Kc_\epsilon$ attain the minimum in
Theorem~\ref{thm:order-normalized-frontiers}, and choose a
cardinality-minimal generator matrix $\bB_\epsilon$ satisfying
$\Kc_{\bB_\epsilon}=\Kc_\epsilon$.
Then $\bS_\epsilon=\bB_\epsilon\bZ^\dagger$ is optimal.


Corollary~\ref{cor:order-normalized-inverse-frontiers} gives the
endpoint and attainment statements.
If $\Kc_{\bC\bZ}$ is pointed, then
$\epsilon_s^{\mathrm{lm}}$ is attained for every $s\geq r$ and is
strictly positive for $r\leq s<\mu(\Kc_{\bC\bZ})$.
If $\Kc_{\bC\bZ}$ is nonpointed, then
$\epsilon_r^{\mathrm{lin}}=0$, but the infimum is not attained:
every $\epsilon>0$ admits an $r$-row unrestricted score, whereas
$\epsilon=0$ requires $r+1$ rows.


The proofs of Proposition~\ref{prop:order-normalized-shifted-cone} and
Theorem~\ref{thm:order-normalized-frontiers}, together with the endpoint
analysis, appear in
Section~\ref{sec:app-relaxed-order-normalized}.



\begin{remark}
\label{rem:order-normalized-boundary-cases}
If $\Kc_{\bC\bZ}=\{\bzero\}$, then
$\Hc_{\bC\bZ}=\Rb^t$, so every reduced movement is exactly acceptable
and both minimum dimensions are zero. If $\Kc_{\bC\bZ}$ is a nonzero
linear subspace, then
$\Hc_{\bC\bZ}=\Kc_{\bC\bZ}^{\perp}$ and
$\bh^\top\bx=0$ for every $\bx\in\Hc_{\bC\bZ}$. In this case, the
shifted cone $\Qc_\epsilon$ may be pointed or nonpointed, and both
minimum dimensions equal $r$ or $r+1$, respectively; see
Proposition~\ref{prop:order-normalized-linear-space-app}.
\end{remark}


\subsubsection{Facet-Normalized Specialization}
\label{sec:relaxed-facet-normalized}

We specialize the abstract model by normalizing the facet normals and
taking a positive weighted average of their margins as aggregate
progress. This gives explicit matrix representations of the relaxed
cones and a nonnegative factorization of linear--monotone feasibility.

Assume that $\Kc_{\bC\bZ}$ is nonzero and pointed. Let
$\widehat{\bA}:=[\widehat{\ba}_1,\ldots,\widehat{\ba}_p]^\top
\in\Rb^{p\times t}$ satisfy
$\Hc_{\widehat{\bA}}=\Hc_{\bC\bZ}$, with its rows in one-to-one
correspondence with the facets of $\Hc_{\bC\bZ}$ and normalized to unit
norm with respect to a fixed norm on $\spann(\Kc_{\bC\bZ})$.

Choose $\blambda\in\Rb_{++}^p$ such that
$\bone^\top\blambda=1$, and set
$\Bc:=\conv\{\bzero,\widehat{\ba}_1,\ldots,\widehat{\ba}_p\}$ and
$\bh:=\widehat{\bA}^\top\blambda$.
By Lemma~\ref{lem:facet-normalized-cones-app},
$p=\mu(\Kc_{\bC\bZ})$,
$\cone(\Bc)=\Kc_{\bC\bZ}$, and
$\bh\in\relint(\Kc_{\bC\bZ})$.
For every $\bx\in\Rb^t$,
$\phi_{\Bc}(\bx)
=\max_{i\in[p]}(-\widehat{\ba}_i^\top\bx)_+$
is the largest normalized facet deficit, while
$\bh^\top\bx=\sum_{i=1}^p\lambda_i\widehat{\ba}_i^\top\bx$
is the weighted average of the facet margins.

For $\epsilon\geq0$, define
$\widehat{\bA}_\epsilon
:=\widehat{\bA}+\epsilon\bone\bh^\top
=(\bI_p+\epsilon\bone\blambda^\top)\widehat{\bA}$.
The $i$th relaxed inequality is
$\widehat{\ba}_i^\top\bx\geq -\epsilon\bh^\top\bx$.

\begin{restatable}{corollary}{facetnormalizedformulation}
\label{cor:facet-normalized-formulation}
Fix $\epsilon\geq0$. Then
$\Ac_\epsilon=\Hc_{\widehat{\bA}_\epsilon}$,
$\Qc_\epsilon=\Kc_{\widehat{\bA}_\epsilon}$, and
$\rank(\widehat{\bA}_\epsilon)=r$.
Under unrestricted design, $s_{\epsilon,\mathrm{lin}}^\star=r$.
An optimal score is
$\bS_\epsilon:=\bB_\epsilon\bZ^\dagger$, where
$\bB_\epsilon\in\Rb^{r\times t}$ is obtained by applying the
pointed-cone construction of
Theorem~\ref{thm:improv-linear-pointed} to
$\widehat{\bA}_\epsilon$ with basis matrix $\bI_t$.

Under linear--monotone design,
$s_{\epsilon,\mathrm{lm}}^\star$ is the smallest
$s\in\{r,\ldots,p\}$ for which there exist
$\bLambda\in\Rb_+^{p\times s}$ and
$\bGamma\in\Rb_+^{s\times p}$ satisfying
$\widehat{\bA}_\epsilon=\bLambda\bGamma\widehat{\bA}$.
Any such factorization yields the feasible $s$-row score
$\bS:=\bGamma\widehat{\bA}\bZ^\dagger$; this score is optimal when
$s=s_{\epsilon,\mathrm{lm}}^\star$.
\end{restatable}


The matrix $\bGamma$ certifies
$\Kc_{\bS\bZ}\subseteq\Kc_{\bC\bZ}$, while
$\bLambda$ certifies
$\Qc_\epsilon\subseteq\Kc_{\bS\bZ}$.
Given $\widehat{\bA}$, $\blambda$, and $\bZ^\dagger$, the unrestricted
construction solves one linear program and otherwise uses polynomially
many arithmetic operations; see
Proposition~\ref{prop:interior-dual-basis}.
For fixed $s$, the linear--monotone constraint is bilinear in the
nonnegative factors $(\bLambda,\bGamma)$; the fixed generator matrix
$\widehat{\bA}$ need not be nonnegative. Normalizing the cone sandwich
gives a nested-polytope problem, as in the geometric characterization
of restricted nonnegative rank~\cite{gillis2012geometric}.


Section~\ref{sec:app-relaxed-facet-normalized} gives a finite exact
construction from the factorization constraints. When $r=3$, it also
specifies how the nested-polygon algorithm described in
\cite[Sec.~2.2.1]{gillis2012geometric} yields an optimal
linear--monotone score.



\begin{figure}[t]
\centering
\begin{tikzpicture}[
  x=2.1cm, y=2.1cm,
  font=\footnotesize,
  line join=round,
  line cap=round
]
\pgfmathsetmacro{\sqtriA}{sqrt(2)-1}
\coordinate (A) at (-1,0);
\coordinate (B) at (\sqtriA,1);
\coordinate (C) at (\sqtriA,-1);

\fill[black!12]
  (-\sqtriA,-\sqtriA) rectangle (\sqtriA,\sqtriA);
\draw[line width=0.45pt]
  (-\sqtriA,-\sqtriA) rectangle (\sqtriA,\sqtriA);

\draw[line width=0.65pt] (-1,-1) rectangle (1,1);
\draw[line width=1pt, dash pattern=on 4pt off 2.4pt]
  (A) -- (B) -- (C) -- cycle;

\fill (A) circle[radius=1.4pt];
\fill (B) circle[radius=1.4pt];
\fill (C) circle[radius=1.4pt];
\node[anchor=east, xshift=-3pt] at (A) {$(-1,0)$};
\node[anchor=south, yshift=3pt] at (B) {$(a,1)$};
\node[anchor=north, yshift=-3pt] at (C) {$(a,-1)$};
\node at (0,0) {$aP$};
\node at (0.10,0.57) {$T_\star$};
\node at (0.82,0.82) {$P$};
\end{tikzpicture}
\caption{Square-to-triangle contraction at $\epsilon=\sqrt2$.
With $a=\sqrt2-1$, the shaded square and dashed triangle satisfy
$aP\subseteq T_\star\subseteq P=[-1,1]^2$.
They are the normalized sections of $\Qc_{\sqrt2}$,
$\Kc_{\bB_\star}$, and $\Kc_{\bC\bZ}$, respectively.
Appending a third coordinate equal to one to each triangle vertex
gives the three reduced score generators.
No triangle in $P$ contains $cP$ for $c>a$; see
Lemma~\ref{lem:optimal-square-triangle-app}.}
\label{fig:square-triangle-contraction}
\end{figure}
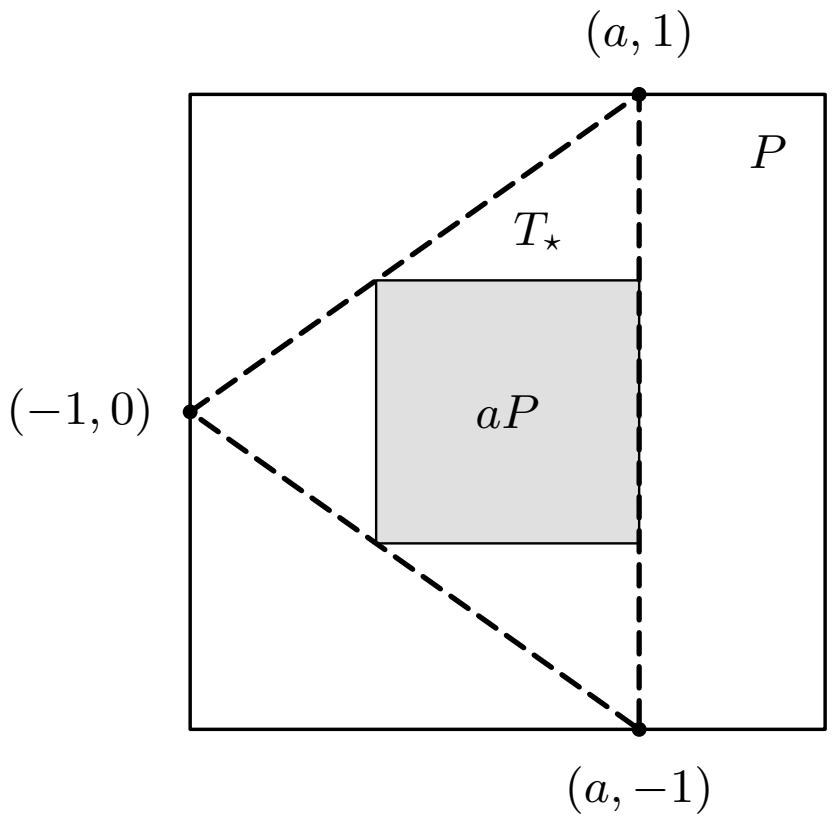

\paragraph{Square-to-triangle contraction.}
Let
$\Kc_{\bC\bZ}=\cone((\pm1,\pm1,1)^\top)$,
let $\Bc$ be the convex hull of the origin and these four generators,
and set $\bh=(0,0,1)^\top$.
Here $r=3$ and $\mu(\Kc_{\bC\bZ})=4$, so exact
linear--monotone design requires four coordinates, whereas a feasible
three-generator intermediate cone attains the rank lower bound $r$.
Intersecting the cones with the plane $x_3=1$, identified with
$\Rb^2$, converts the cone sandwich into a planar containment: the
cross-sections of $\Kc_{\bC\bZ}$ and $\Qc_\epsilon$ are, respectively,
\[
[-1,1]^2
\qquad\text{and}\qquad
\frac{1}{1+\epsilon}[-1,1]^2.
\]
Thus, a three-row linear--monotone score exists exactly when the
contracted square is contained in a triangle lying inside the outer
square. Proposition~\ref{prop:square-cone-exact-frontier-app} gives
the exact frontier
\[
s_{\epsilon,\mathrm{lin}}^\star=3,
\qquad
s_{\epsilon,\mathrm{lm}}^\star
=
\begin{cases}
4,
&0\leq\epsilon<\sqrt2,\\
3,
&\epsilon\geq\sqrt2.
\end{cases}
\]
The largest centered square that can be contained in a triangle inside
$[-1,1]^2$ has scale $\sqrt2-1$. Since the contracted square has scale
$(1+\epsilon)^{-1}$, the three-row threshold is
$\epsilon=\sqrt2$.
At this threshold, the triangle
$T_\star=\conv\{(-1,0),(\sqrt2-1,1),(\sqrt2-1,-1)\}$
attains the bound; see Fig.~\ref{fig:square-triangle-contraction}.


\subsection{Absolute Deviation Model}
\label{sec:relaxed-absolute-deviation}

The second model permits an additive error of size at most $\epsilon$
from the comparison cone. Let $\Uc\subseteq\Rb^d$ be the unit ball
of an ambient norm $\lVert\cdot\rVert_{\Uc}$. For $\epsilon\geq0$,
define the ambient acceptance set
$\Ac_\epsilon:=\Cc+\epsilon\Uc
=\{\bc+\epsilon\bu:\bc\in\Cc,\ \bu\in\Uc\}$.

For a norm with unit ball $\Vc\subseteq\Rb^n$ and a nonempty set
$\Xc\subseteq\Rb^n$, define
$\dist_{\Vc}(\bx,\Xc)
:=\inf_{\by\in\Xc}\lVert\bx-\by\rVert_{\Vc}$
for $\bx\in\Rb^n$.
For $\bx\in\Rb^t$, define the \emph{absolute-deviation function}
\begin{equation}
\label{eq:absolute-deviation-model}
\nu_{\Uc}(\bx)
:=
\dist_{\Uc}(\bZ\bx,\Cc).
\end{equation}

Under the reduced-space convention of
Section~\ref{sec:relaxed-reduced-formulation}, the reduced acceptance
set is
$\Ac_\epsilon
=\{\bx\in\Rb^t:\nu_{\Uc}(\bx)\leq\epsilon\}$,
since $\nu_{\Uc}(\bx)\leq\epsilon$ if and only if
$\bZ\bx\in\Cc+\epsilon\Uc$.
Throughout this subsection, set $r:=\rank(\bC\bZ)$.


The geometry of $\Uc$ determines the relative cost of
errors across ambient directions, while the normalization of
$\lVert\cdot\rVert_{\Uc}$ fixes the numerical scale of $\epsilon$.
Lemma~\ref{lem:absolute-violation-support-app} shows that
$\nu_{\Uc}$ is finite, continuous, and sublinear, with zero set
$\Hc_{\bC\bZ}$. Hence, $\Ac_0=\Hc_{\bC\bZ}$, so zero tolerance
recovers exact improvement.
Remark~\ref{rem:absolute-unbounded-error-set-app} explains how allowing
an unbounded ambient error set $\Uc$ can enlarge the zero-deviation set.

Because $\nu_{\Uc}$ is positively homogeneous, finite-tolerance
feasibility depends on the radial extent of the reduced realized-movement
set $\Dc$, namely, the set of reduced differences induced by
$\Fc-\Fc$. We first consider directions along which $\Dc$ is unbounded.
For a nonempty closed convex set $\Dc$, let
$\rec(\Dc)
:=\{\bv\in\Rb^t:\Dc+\Rb_+\bv\subseteq\Dc\}$
denote its recession cone.


\begin{restatable}{proposition}{absoluteunboundeddirections}
\label{prop:absolute-unbounded-directions}
Suppose that $\Dc$ is closed and convex. For every $\epsilon\geq0$ and
every score matrix $\bS$ satisfying relaxed improvement under the
absolute-deviation model at tolerance $\epsilon$,
\begin{equation}
\label{eq:absolute-recession-exactness}
\rec(\Dc)\cap\Hc_{\bS\bZ}
\subseteq
\Hc_{\bC\bZ}.
\end{equation}
Thus, every score-improving recession direction satisfies exact
improvement. In particular, if $\Dc=\Rb^t$, then the relaxed and exact
feasible score classes coincide for every $\epsilon\geq0$, and
$s_\epsilon^\star(\Fc,\Afr;\delta)
=\sImp(\Fc,\Cc;\delta)$ for every $\delta\in\Dfr$.

Moreover, $\rec(\Dc)$ is a linear subspace, and
$\Dc$ is bounded if and only if
$\rec(\Dc)=\{\bzero\}$.
\end{restatable}

The proposition shows that finite absolute tolerance does not weaken
the exact-improvement requirement along score-improving directions in
$\rec(\Dc)$. In the extreme case
$\Fc-\Fc=\Lc$, equivalently $\Dc=\Rb^t$, the relaxation does not change
the feasible score class at any finite tolerance, regardless of the
ambient norm; in particular, this holds for every standard $\ell_p$ norm,
$p\in[1,\infty]$.

If $\rec(\Dc)$ is a nonzero proper subspace, the model combines exact
and relaxed behavior: finite tolerance imposes exact improvement on the
score-improving directions in $\rec(\Dc)$, whereas rays outside
$\rec(\Dc)$ have finite realized extent and may admit relaxation.
Remark~\ref{rem:absolute-partially-unbounded-movements-app} describes
this intermediate regime. We do not pursue its full dimension
frontiers here. For the remaining analysis, we assume that $\Dc$ is
compact and convex; this makes its Minkowski functional a norm and
guarantees a finite terminal tolerance.


\subsubsection{Dimension Frontiers}
\label{sec:relaxed-absolute-compact-movements}

\paragraph{Radial geometry.}
Throughout this subsubsection, assume that $\Dc$ is compact and convex.
Since $\Dc=-\Dc$ and $\bzero\in\interior(\Dc)$, its Minkowski functional
$\lVert\bx\rVert_{\Dc}
:=\inf\{\lambda>0:\bx\in\lambda\Dc\}$
is a norm with unit ball $\Dc$. For every
$\bx\neq\bzero$,
$\Dc\cap\Rb_+\bx
=\{\alpha\bx:0\leq\alpha\leq1/\lVert\bx\rVert_{\Dc}\}$.

\begin{restatable}{proposition}{absoluteradialgeometry}
\label{prop:absolute-radial-geometry}
For every $\epsilon\geq0$ and $\bx\in\Rb^t$,
$\Dc\cap\Rb_+\bx\subseteq\Ac_\epsilon$ if and only if
$\nu_{\Uc}(\bx)\leq
\epsilon\lVert\bx\rVert_{\Dc}$.
\end{restatable}

For $\bx\neq\bzero$, the endpoint of the realized portion of the ray
$\Rb_+\bx$ is $\bx/\lVert\bx\rVert_{\Dc}$. Positive homogeneity of
$\nu_{\Uc}$ therefore gives
$\max_{\by\in\Dc\cap\Rb_+\bx}\nu_{\Uc}(\by)
=\nu_{\Uc}(\bx)/\lVert\bx\rVert_{\Dc}$.
This ratio is invariant under positive scaling of $\bx$ and accounts
for both the deviation in a given direction and the radial extent of
$\Dc$ in that direction. In contrast, order-normalized acceptance is
constant along each nonzero ray and is independent of its realized
extent. Applied to every ray of $\Hc_{\bS\bZ}$,
Proposition~\ref{prop:absolute-radial-geometry} shows that $\bS$
satisfies relaxed improvement at tolerance $\epsilon$ if and only if
$\nu_{\Uc}(\bx)\leq\epsilon\lVert\bx\rVert_{\Dc}$ for every
$\bx\in\Hc_{\bS\bZ}$.


\paragraph{Unrestricted linear design.}
For every realized movement $\bx\in\Dc\cap\Ker(\bS\bZ)$, the score
difference is zero, so both $\bx$ and $-\bx$ are declared weakly
improving. Relaxed improvement at tolerance $\epsilon$ therefore
requires
$\Dc\cap\Ker(\bS\bZ)\subseteq\Ac_\epsilon$. Define
\begin{equation}
\label{eq:absolute-largest-safe-subspace}
q_\epsilon
:=
t-
\max\left\{
\dim(\Wc):
\Wc\subseteq\Rb^t
\text{ is a linear subspace and }
\Dc\cap\Wc\subseteq\Ac_\epsilon
\right\}.
\end{equation}

Thus, $q_\epsilon$ is the codimension of a maximum-dimensional
acceptable subspace. For every feasible $s$-row score matrix $\bS$,
$\Ker(\bS\bZ)$ is acceptable, so
$\dim\Ker(\bS\bZ)\leq t-q_\epsilon$.
Rank--nullity therefore gives
$q_\epsilon\leq\rank(\bS\bZ)\leq s$.

\begin{restatable}{theorem}{absolutedeviationdimensionfrontier}
\label{thm:absolute-deviation-dimension-frontier}
Fix $\epsilon\geq0$. If $q_\epsilon=0$, then
$s_{\epsilon,\mathrm{lin}}^\star=0$.

If $q_\epsilon>0$, then
$s_{\epsilon,\mathrm{lin}}^\star
\in\{q_\epsilon,q_\epsilon+1\}$.
The lower value is attained if and only if there exists a closed
polyhedral cone $\Hc\subseteq\Rb^t$ satisfying
$\Dc\cap\Hc\subseteq\Ac_\epsilon$ and
$\mu(\Hc^*)=q_\epsilon$.
\end{restatable}


When the lower value is attained, an optimal score is
$\bS_{\Hc}=\bB_{\Hc}\bZ^\dagger$, where
$\bB_{\Hc}$ is a cardinality-minimal generator matrix of
$\Hc^*$. Otherwise, for a maximum-dimensional acceptable subspace
$\Wc$, apply the unrestricted exact-improvement construction of
Theorem~\ref{thm:improv-linear} to the linear target cone $\Wc^\perp$;
the resulting $(q_\epsilon+1)$-row score has score-improvement cone
$\Wc$ and is optimal.

The value $q_\epsilon$ is attainable precisely when a
maximum-dimensional acceptable subspace is the lineality space of an
acceptable polyhedral score-improvement cone whose dual has
$q_\epsilon$ generators. The proof and a two-dimensional example in
which the additional coordinate is necessary are given in
Section~\ref{sec:app-relaxed-absolute-linear}.




\paragraph{Linear--monotone design.}
Under linear--monotone design, the score-generated cone must satisfy
$\Kc_{\bS\bZ}\subseteq\Kc_{\bC\bZ}$. Let
$\Uc^\circ:=\{\ba\in\Rb^d:
\ba^\top\bu\leq1\text{ for every }\bu\in\Uc\}$
denote the ordinary polar of $\Uc$.
Since $\Uc$ is the unit ball of the ambient norm,
$\Uc^\circ$ is the unit ball of its dual norm. Define
\begin{equation}
\label{eq:absolute-dual-truncation}
\Bc_{\Uc}
:=
\bZ^\top
\bigl(
\Kc_{\bC}\cap\Uc^\circ
\bigr).
\end{equation}
Thus, $\Bc_{\Uc}$ represents the restrictions to $\Lc$ of ambient
comparison witnesses whose dual norm is at most one: for
$\ba\in\Kc_{\bC}\cap\Uc^\circ$, the reduced witness
$\bb=\bZ^\top\ba$ satisfies $\bb^\top\bx=\ba^\top\bZ\bx$.
By Lemma~\ref{lem:absolute-violation-support-app},
$\Bc_{\Uc}$ is compact,
$\cone(\Bc_{\Uc})=\Kc_{\bC\bZ}$, and, for every $\bx\in\Rb^t$,
\begin{equation}
\label{eq:absolute-support-representation}
\nu_{\Uc}(\bx)
=
\max_{\bb\in\Bc_{\Uc}}
(-\bb^\top\bx).
\end{equation}
Hence, $\nu_{\Uc}(\bx)$ is the largest deficit among the normalized
comparison-witness inequalities.


The polar $\Dc^\circ$ is the unit ball of the norm dual to
$\lVert\cdot\rVert_{\Dc}$, given by
$\lVert\bb\rVert_{\Dc^\circ}
:=\max_{\bx\in\Dc}|\bb^\top\bx|$.
For a closed convex cone $\Kc\subseteq\Rb^t$, define
\begin{equation}
\label{eq:absolute-covering-error}
\err_{\Uc}(\Kc)
:=
\max_{\bb\in\Bc_{\Uc}}
\dist_{\Dc^\circ}(\bb,\Kc).
\end{equation}
For $\bb\in\Bc_{\Uc}$, $\dist_{\Dc^\circ}(\bb,\Kc)$ is the
smallest uniform error in approximating the linear functional
$\bx\mapsto\bb^\top\bx$ on $\Dc$ by
$\bx\mapsto\bk^\top\bx$ with $\bk\in\Kc$, since
$\lVert\bb-\bk\rVert_{\Dc^\circ}
=\max_{\bx\in\Dc}|(\bb-\bk)^\top\bx|$.
Thus, $\Uc$ determines the witness normalization in $\Bc_{\Uc}$,
whereas $\Dc$ determines the norm in which the witnesses are
approximated.

\begin{restatable}{proposition}{absolutedeviationgeometry}
\label{prop:absolute-deviation-geometry}
For every closed convex cone $\Kc\subseteq\Rb^t$,
$\max_{\bx\in\Dc\cap\Kc^*}\nu_{\Uc}(\bx)
=\err_{\Uc}(\Kc)$.
Consequently, for every $\epsilon\geq0$,
\begin{equation}
\label{eq:absolute-lm-covering-dimension}
s_{\epsilon,\mathrm{lm}}^\star
=
\min\left\{
\mu(\Kc):
\begin{array}{l}
\Kc\subseteq\Kc_{\bC\bZ},\\[-0.2em]
\Kc\text{ is finitely generated},\\[-0.2em]
\err_{\Uc}(\Kc)\leq\epsilon
\end{array}
\right\}.
\end{equation}
\end{restatable}

For every score matrix $\bS$, expanding the definitions in
Proposition~\ref{prop:absolute-deviation-geometry} gives
\[
\begin{aligned}
&\max_{\bx\in\Dc\cap\Hc_{\bS\bZ}}
\inf_{\bc\in\Cc}
\lVert\bZ\bx-\bc\rVert_{\Uc}
=
\max_{\bb\in\Bc_{\Uc}}
\inf_{\bk\in\Kc_{\bS\bZ}}
\lVert\bb-\bk\rVert_{\Dc^\circ}.
\end{aligned}
\]
On the left, the inner infimum is the ambient distance from
$\bZ\bx$ to $\Cc$, and the maximum ranges over all realized
movements declared improving by $\bS$.
On the right, each normalized witness $\bb$ is approximated by
$\bk\in\Kc_{\bS\bZ}$, a nonnegative combination of the transposed
rows of $\bS\bZ$.
The inner infimum chooses $\bk$ separately for each $\bb$, with
uniform error over all of $\Dc$; the outer maximum selects the
worst normalized witness.

This dual error is measured from the normalized generating set
$\Bc_{\Uc}$ to the score cone, not as a symmetric distance between
the full cones $\Kc_{\bC\bZ}$ and $\Kc_{\bS\bZ}$.
Both sides of the displayed identity equal
$\err_{\Uc}(\Kc_{\bS\bZ})$.
Hence, relaxed improvement at tolerance $\epsilon$ holds if and only
if $\err_{\Uc}(\Kc_{\bS\bZ})\leq\epsilon$, equivalently
$\Bc_{\Uc}\subseteq\Kc_{\bS\bZ}+\epsilon\Dc^\circ$ by
Proposition~\ref{prop:absolute-polar-covering-app}.



\paragraph{Zero-tolerance consistency.}

At $\epsilon=0$, directional richness implies that every acceptable
subspace is contained in
$\lineality(\Hc_{\bC\bZ})=\Ker(\bC\bZ)$.
Since $\Ker(\bC\bZ)$ is itself acceptable,
$q_0=\rank(\bC\bZ)=r$.
Theorem~\ref{thm:absolute-deviation-dimension-frontier} recovers the
exact unrestricted dimension of Theorem~\ref{thm:improv-linear}:
$s_{0,\mathrm{lin}}^\star=r$ when $\Kc_{\bC\bZ}$ is pointed and
$s_{0,\mathrm{lin}}^\star=r+1$ otherwise.
Under linear--monotone design, a finitely generated candidate cone
$\Kc\subseteq\Kc_{\bC\bZ}$ satisfies
$\err_{\Uc}(\Kc)=0$ if and only if
$\Bc_{\Uc}\subseteq\Kc$. Since
$\cone(\Bc_{\Uc})=\Kc_{\bC\bZ}$, this forces
$\Kc=\Kc_{\bC\bZ}$ and gives
$s_{0,\mathrm{lm}}^\star=\mu(\Kc_{\bC\bZ})$.


\paragraph{Frontier endpoints.}

\begin{restatable}{corollary}{absolutefrontierendpoints}
\label{cor:absolute-frontier-endpoints}
Define
$\overline{\epsilon}_{\Uc}
:=\max_{\bx\in\Dc}\nu_{\Uc}(\bx)
=\err_{\Uc}(\{\bzero\})$.
The maximum is finite and attained. For every $\epsilon\geq0$,
$s_{\epsilon,\mathrm{lin}}^\star
=s_{\epsilon,\mathrm{lm}}^\star=0$
if and only if $\epsilon\geq\overline{\epsilon}_{\Uc}$.

If $\Kc_{\bC\bZ}$ is pointed, then, for every
$s\in\{0,\ldots,\mu(\Kc_{\bC\bZ})\}$, the infimum defining
$\epsilon_s^{\mathrm{lm}}$ is attained, and, for every
$\epsilon\geq0$, $s_{\epsilon,\mathrm{lm}}^\star\leq s$ if and only if
$\epsilon\geq\epsilon_s^{\mathrm{lm}}$.
Moreover, $\epsilon_0^{\mathrm{lm}}=\overline{\epsilon}_{\Uc}$ and
$\epsilon_{\mu(\Kc_{\bC\bZ})}^{\mathrm{lm}}=0$.
Under the same pointedness assumption, if
$\Kc_{\bC\bZ}\neq\{\bzero\}$, then
$\epsilon_s^{\mathrm{lm}}>0$ for every
$s<\mu(\Kc_{\bC\bZ})$.
\end{restatable}

Thus, under pointedness, the exact linear--monotone dimension
$\mu(\Kc_{\bC\bZ})$ persists for all sufficiently small positive
tolerances.
Under the same pointedness assumption, if
$\epsilon_s^{\mathrm{lm}}=\epsilon_{s+1}^{\mathrm{lm}}$ for some
$s\in\{0,\ldots,\mu(\Kc_{\bC\bZ})-1\}$, then the direct
linear--monotone frontier skips dimension $s+1$.

\paragraph{Aggregate improvement under an $\ell_1$ movement budget.}
Let $d=t\geq1$ and $R>0$, and set $\bZ=\bC=\bI_t$.
Write
$\Bb_1^t:=\{\bx\in\Rb^t:\lVert\bx\rVert_1\leq1\}$
for the closed $\ell_1$ unit ball, and take
$\Dc=R\Bb_1^t$ and $\Uc=\Bb_1^t$.
Then $\Hc_{\bC\bZ}=\Rb_+^t$ and
$\nu_{\Uc}(\bx)=\lVert\bx_-\rVert_1$, where
$(\bx_-)_i:=\max\{-x_i,0\}$ for $i\in[t]$.
For both design classes,
\begin{equation}
\label{eq:absolute-l1-frontier-example}
s_{\epsilon,\mathrm{lin}}^\star
=
s_{\epsilon,\mathrm{lm}}^\star
=
\begin{cases}
t,
& 0\leq\epsilon<R/2,\\
1,
& R/2\leq\epsilon<R,\\
0,
& \epsilon\geq R.
\end{cases}
\end{equation}
For $R/2\leq\epsilon<R$, the one-row score
$\bS=\bone^\top$ is optimal under both design classes.
The proof of Eq.~\eqref{eq:absolute-l1-frontier-example} is given in
Section~\ref{sec:app-relaxed-absolute-endpoints}.

Aligned parallelotopes admit an exact criterion-selection rule,
whereas norm-ball geometries admit finite-ray constructions and
finite-net error certificates.

\subsubsection{Exact Frontiers for Aligned Parallelotopes}
\label{sec:relaxed-aligned-parallelotopes}
Recall that $\nu_{\Uc}(\bx)$ in
Eq.~\eqref{eq:absolute-deviation-model} is the ambient norm distance
from $\bZ\bx$ to $\Cc$. In this and the next subsubsection, we
specialize to models in which this function is also a norm distance
to $\Hc_{\bC\bZ}$ in $\Rb^t$. We denote such a reduced norm and its
unit ball by $\lVert\cdot\rVert_{\Uc}$ and $\Uc\subseteq\Rb^t$, so
that
$\nu_{\Uc}(\bx)
=\dist_{\Uc}(\bx,\Hc_{\bC\bZ})$
for every $\bx\in\Rb^t$.
The existence of this representation is automatic when $t=d$.
More generally, it holds if the ambient distance from every
$\bg\in\Lc$ to $\Cc$ is attained at a point in $\Cc\cap\Lc$,
using the ambient norm restricted to $\Lc$ and expressed in reduced
coordinates.

Assume that $\Kc_{\bC\bZ}=\cone\{\bq_1,\ldots,\bq_t\}$, where
$\bq_1,\ldots,\bq_t\in\Rb^t$ are linearly independent, and that
\begin{align}
\Dc
&=
\left\{
\bx\in\Rb^t:
|\bq_i^\top\bx|\leq d_i,\ i\in[t]
\right\},
\label{eq:aligned-realized-movements}
\\
\Uc
&=
\left\{
\bx\in\Rb^t:
|\bq_i^\top\bx|\leq w_i,\ i\in[t]
\right\},
\label{eq:aligned-error-unit-ball}
\end{align}
for $d_i,w_i>0$. Here $d_i$ is the realized half-width and
$w_i$ is the unit error scale for the coordinate $\bq_i^\top\bx$.
By Lemma~\ref{lem:aligned-violation-app}, the absolute-deviation
function satisfies
$\nu_{\Uc}(\bx)
=\max_{i\in[t]}(-\bq_i^\top\bx)_+/w_i$
for every $\bx\in\Rb^t$.

For $i\in[t]$, set $\theta_i:=d_i/w_i$, the largest normalized
deficit in criterion $i$ over $\Dc$. At tolerance $\epsilon\geq0$,
let $\Ic_\epsilon:=\{i\in[t]:\theta_i>\epsilon\}$.

For $i\notin\Ic_\epsilon$, one has
$(-\bq_i^\top\bx)_+/w_i\leq\theta_i\leq\epsilon$
for every $\bx\in\Dc$, so criterion $i$ may be omitted from the score.
In particular, criteria with $\theta_i=\epsilon$ need not be retained.

\begin{restatable}{theorem}{alignedexactfrontier}
\label{thm:aligned-exact-frontier}
Under the preceding assumptions, for every $\epsilon\geq0$,
$q_\epsilon=|\Ic_\epsilon|$ and
$s_{\epsilon,\mathrm{lin}}^\star
=s_{\epsilon,\mathrm{lm}}^\star
=|\Ic_\epsilon|$.
A score matrix optimal under both design classes is
\begin{equation}
\label{eq:aligned-optimal-score}
\bS_\epsilon
=
\begin{bmatrix}
\bq_i^\top
\end{bmatrix}_{i\in\Ic_\epsilon}
\bZ^\dagger,
\end{equation}
where $\bZ^\dagger\bZ=\bI_t$; the matrix has no rows when
$\Ic_\epsilon=\varnothing$.

Let $\theta_{[1]}\geq\cdots\geq\theta_{[t]}>0$ be the thresholds in
nonincreasing order and set $\theta_{[t+1]}:=0$.
Then, for every $s\in\{0,\ldots,t\}$,
$\epsilon_s^{\mathrm{lin}}
=\epsilon_s^{\mathrm{lm}}
=\theta_{[s+1]}$.
Every inverse threshold is attained.
\end{restatable}

Here $r=t$, so both minimum dimensions are strictly below $r$
exactly when $\epsilon\geq\theta_{[t]}$.
If $\theta_{[t]}<\theta_{[1]}$, then
$0<s_{\epsilon,\mathrm{lin}}^\star
=s_{\epsilon,\mathrm{lm}}^\star<r$
for $\theta_{[t]}\leq\epsilon<\theta_{[1]}$.
Thus, absolute deviation can permit fewer than $r$ score coordinates
before every realized movement is accepted. In contrast, exact
improvement and order-normalized relaxation require at least $r$
coordinates under directional richness; see
Theorems~\ref{thm:improv-linear}
and~\ref{thm:order-normalized-frontiers}.

The score is linear--monotone because
$\Kc_{\bS_\epsilon\bZ}
=\cone(\bq_i:i\in\Ic_\epsilon)
\subseteq\Kc_{\bC\bZ}$.
Theorem~\ref{thm:aligned-exact-frontier} shows that criterion selection
is optimal even among unrestricted linear scores.

The drop in the minimum dimension at $\epsilon=\tau$ is
$|\{i\in[t]:\theta_i=\tau\}|$.
If exactly two thresholds equal $\tau$, the dimension drops by two,
skipping one intermediate value.
The proof, dual covering interpretation, and a repeated-threshold
example are given in
Section~\ref{sec:app-relaxed-aligned-parallelotopes}.


\subsubsection{Constructive Bounds for Norm-Ball Geometry}
\label{sec:relaxed-norm-ball-bounds}

The aligned parallelotope model admits exact dimension frontiers
because its movement and error constraints separate along the
comparison directions. We now consider general norm-ball geometries
without this alignment.
Let $\Dc=R\Vc$, where $R>0$ and
$\Vc,\Uc\subseteq\Rb^t$ are norm unit balls.
As in Section~\ref{sec:relaxed-aligned-parallelotopes}, assume that
$\nu_{\Uc}(\bx)=\dist_{\Uc}(\bx,\Hc_{\bC\bZ})$
for every $\bx\in\Rb^t$.
Here $\Vc$ determines the movement geometry and $R$ its scale,
while $\Uc$ determines the deviation norm.
Unlike the aligned model, the comparison rank
$r:=\rank(\bC\bZ)$ may be smaller than $t$.

Assume that $\Kc_{\bC\bZ}\neq\{\bzero\}$, and let
$\Vc^\circ$ and $\Uc^\circ$ denote the dual unit balls.
Under the reduced-distance assumption,
$\Bc_{\Uc}=\Kc_{\bC\bZ}\cap\Uc^\circ$.
Define the normalized comparison-witness set
$\Sigma_{\Uc}
:=\{\bb\in\Bc_{\Uc}:\lVert\bb\rVert_{\Uc^\circ}=1\}$
and the mismatch factor
$\kappa_{\Vc,\Uc}
:=\max_{\bb\in\Sigma_{\Uc}}\lVert\bb\rVert_{\Vc^\circ}$.
Since $\Kc_{\bC\bZ}\neq\{\bzero\}$,
$\Sigma_{\Uc}$ is nonempty and compact, so
$\kappa_{\Vc,\Uc}\in(0,\infty)$.
The factor $\kappa_{\Vc,\Uc}$ is the maximum ratio of the
dual movement and error norms along nonzero comparison-witness
directions.

By Lemma~\ref{lem:norm-ball-identities-app}, for every
closed convex cone $\Kc\subseteq\Rb^t$,
$\err_{\Uc}(\Kc)
=R\max_{\bb\in\Sigma_{\Uc}}
\dist_{\Vc^\circ}(\bb,\Kc)$.
Thus, the covering error is the largest distance from a
normalized comparison witness to the candidate cone, measured
in the $\Vc^\circ$-norm and scaled by $R$.
The same lemma gives
$\overline{\epsilon}_{\Uc}=R\kappa_{\Vc,\Uc}$,
the terminal tolerance at which the zero-row score becomes feasible.

Consequently, if $\epsilon>0$ and
$\Nc\subseteq\Sigma_{\Uc}$ is a finite $(\epsilon/R)$-net
in the $\Vc^\circ$-norm, then
$\err_{\Uc}(\cone(\Nc))\leq\epsilon$.
Since $\cone(\Nc)\subseteq\Kc_{\bC\bZ}$, using the
transposes of the net points as reduced score rows yields
a feasible linear--monotone score.


\begin{restatable}{theorem}{normballfiniteray}
\label{thm:norm-ball-finite-ray}
For every
$0<\epsilon\leq\overline{\epsilon}_{\Uc}
=R\kappa_{\Vc,\Uc}$,
there exist $\bv_1,\ldots,\bv_N\in\Sigma_{\Uc}$ with
$N\leq(1+2R\kappa_{\Vc,\Uc}/\epsilon)^r$
such that
$\bS_\epsilon:=[\bv_1,\ldots,\bv_N]^\top\bZ^\dagger$
is linear--monotone and satisfies relaxed improvement at
tolerance $\epsilon$. Consequently,
\begin{equation}
\label{eq:norm-ball-dimension-bound}
s_{\epsilon,\mathrm{lin}}^\star
\leq s_{\epsilon,\mathrm{lm}}^\star
\leq
\min\left\{
\mu(\Kc_{\bC\bZ}),
\left(1+\frac{2R\kappa_{\Vc,\Uc}}{\epsilon}\right)^r
\right\}.
\end{equation}

For every integer $s\geq3^r$,
\begin{equation}
\label{eq:norm-ball-inverse-bound}
\epsilon_s^{\mathrm{lin}}
\leq\epsilon_s^{\mathrm{lm}}
\leq
\frac{2R\kappa_{\Vc,\Uc}}{s^{1/r}-1}
\leq3R\kappa_{\Vc,\Uc}s^{-1/r}.
\end{equation}
Moreover,
$\epsilon_s^{\mathrm{lin}}
=\epsilon_s^{\mathrm{lm}}=0$
for every $s\geq\mu(\Kc_{\bC\bZ})$.
\end{restatable}

The theorem gives a constructive upper bound, not an exact
dimension characterization or an approximation guarantee
relative to the optimum. Its covering bound grows exponentially
with $r$ and improves the linear--monotone exact-improvement
bound $\mu(\Kc_{\bC\bZ})$ only if
$(1+2R\kappa_{\Vc,\Uc}/\epsilon)^r
<\mu(\Kc_{\bC\bZ})$.
For unrestricted design, exact improvement already admits
$r$ rows when $\Kc_{\bC\bZ}$ is pointed and $r+1$
otherwise, and these scores remain feasible at every tolerance.

Neither bound certifies a dimension below $r$.
Such reductions are nevertheless possible under absolute
deviation, as shown by Eq.~\eqref{eq:absolute-l1-frontier-example}
and Theorem~\ref{thm:aligned-exact-frontier}.

Theorem~\ref{thm:norm-ball-finite-ray} constructs feasible
scores, whereas Proposition~\ref{prop:norm-ball-net-certificate-app}
bounds the error of a prescribed score matrix $\bS$.
Given a finite $\eta$-net of $\Sigma_{\Uc}$ in the
$\Vc^\circ$-norm, the proposition bounds
$\err_{\Uc}(\Kc_{\bS\bZ})$ using distances from the net
points to $\Kc_{\bS\bZ}$, with an additive gap of $R\eta$.
An upper bound at most $\epsilon$ certifies feasibility,
while a lower bound exceeding $\epsilon$ certifies
infeasibility. Neither certifies optimality of the score
dimension.

For $\ell_p$ movement and $\ell_q$ error balls,
$\Dc=R\Bb_p^t$ and $\Uc=\Bb_q^t$, the mismatch factor
satisfies $\kappa_{\Vc,\Uc}\leq t^{(1/q-1/p)_+}$.
In particular, $\kappa_{\Vc,\Uc}\leq1$ when $p\leq q$,
whereas $\kappa_{\Vc,\Uc}\leq t^{1/q-1/p}$ when $p>q$.
Corollary~\ref{cor:lp-lq-norm-ball-bounds} gives the
corresponding direct and inverse frontier bounds.

When the movement and error balls are matched, $\Vc=\Uc$,
every $\bb\in\Sigma_{\Uc}$ satisfies
$\lVert\bb\rVert_{\Vc^\circ}=1$, so
$\kappa_{\Vc,\Uc}=1$.
Consequently, $\overline{\epsilon}_{\Uc}=R$ and
$\epsilon_s^{\mathrm{lm}}\leq3Rs^{-1/r}$ for $s\geq3^r$.
Algorithm~\ref{alg:matched-norm-projection-net-score}
constructs a feasible linear--monotone score for any
$\epsilon>0$ using metric projections, which reduce to
nonnegative least-squares problems for ellipsoidal balls.

\paragraph{Matched ellipsoids.}
The optimal tolerance for one-row scores admits an exact
characterization by a convex quadratic program.

\begin{restatable}{proposition}{matchedellipsoidonerow}
\label{prop:matched-ellipsoid-one-row}
Consider the reduced-space absolute-deviation model,
where deviation is measured by the distance to
$\Hc_{\bC\bZ}$ in the $\Uc$-norm.
Suppose $\Dc=R\Vc$, where $R>0$, and
$\Vc=\Uc=\{\bx\in\Rb^t:\bx^\top\bM\bx\leq1\}$,
with $\bM\succ0$ and
$\Kc_{\bC\bZ}\neq\{\bzero\}$.
Let $\ba_1,\ldots,\ba_n$ be nonzero generators of
$\Kc_{\bC\bZ}$, and set
$\bg_i:=\bM^{-1/2}\ba_i/
\lVert\bM^{-1/2}\ba_i\rVert_2$.
Define
\begin{equation}
\label{eq:matched-ellipsoid-one-row-program}
\gamma^2:=
\min_{\substack{\blambda\in\Rb_+^n\\
\bone^\top\blambda=1}}
\left\lVert\sum_{i=1}^n
\lambda_i\bg_i\right\rVert_2^2.
\end{equation}
Then
$\epsilon_1^{\mathrm{lin}}
=\epsilon_1^{\mathrm{lm}}
=R\sqrt{1-\gamma^2}$.
Both thresholds are attained, and $\gamma>0$
if and only if $\Kc_{\bC\bZ}$ is pointed.
\end{restatable}

The program finds the minimum-norm point in the
convex hull of the whitened and normalized
comparison-dual generators. When $\gamma>0$,
a minimizer $\blambda^\star$ determines an optimal
linear--monotone scalar score with row
$\bigl(\bM^{1/2}\sum_i\lambda_i^\star\bg_i\bigr)^\top
\bZ^\dagger$.


\subsubsection{Matched-$\ell_p$ Dimension--Tolerance Frontier}
\label{sec:relaxed-matched-lp-frontier}

For orthant comparisons with an $\ell_p$ ball of realized
movements and $\ell_p$ deviation, both the minimum score
dimension at a prescribed tolerance and the minimum
tolerance at a prescribed dimension can be determined
exactly under unrestricted and linear--monotone design.

\begin{restatable}{theorem}{thmabsolutelpcompletefrontier}
\label{thm:absolute-lp-complete-frontier}
Let $d=t\geq2$, $\bC=\bZ=\bI_t$, and
$\Dc=R\Bb_p^t$, $\Uc=\Bb_p^t$, where $R>0$ and
$1<p<\infty$. Set $\tau_{p,1}:=0$ and
$\tau_{p,k}:=[1+(k-1)^{1-p}]^{-1/p}$ for $2\leq k\leq t$.
For every integer $s\geq0$,
\begin{equation}
\label{eq:absolute-lp-partition-inverse-bound}
\epsilon_s^{\mathrm{lin}}=\epsilon_s^{\mathrm{lm}}
=\begin{cases}
R, & s=0,\\
R \tau_{p,\lceil t/s\rceil}, & 1\leq s<t,\\
0, & s\geq t.
\end{cases}
\end{equation}
For $0\leq\epsilon<R$, put
$K_p(u):=\max\{k\in[t]:\tau_{p,k}\leq u\}$.
The corresponding minimum dimensions are
\begin{equation}
\label{eq:absolute-lp-partition-direct-frontier}
s_{\epsilon,\mathrm{lin}}^\star
=s_{\epsilon,\mathrm{lm}}^\star
=\begin{cases}
\lceil t/K_p(\epsilon/R)\rceil, & 0\leq\epsilon<R,\\
0, & \epsilon\geq R.
\end{cases}
\end{equation}
All inverse thresholds are attained. For $1\leq s<t$,
partition $[t]$ into $s$ nonempty blocks
$I_1,\ldots,I_s$ of size at most $\lceil t/s\rceil$,
and define $\bS\in\Rb^{s\times t}$ by $(\bS\bx)_j=\sum_{i\in I_j}x_i$ for $j\in[s]$.
This linear--monotone score attains the common minimum
tolerance $\epsilon_s^{\mathrm{lin}}
=\epsilon_s^{\mathrm{lm}}$.
\end{restatable}

\begin{proof}
We first establish the minimum tolerance at each fixed score
dimension by deriving a lower bound for arbitrary linear scores
and constructing a linear--monotone score that attains it.

Since $\Cc=\Rb_+^t$ and $\Uc=\Bb_p^t$, minimizing the
$\ell_p$-distance to $\Cc$ coordinatewise gives
$\nu_{\Uc}(\bx)=\lVert\bx_-\rVert_p$.
By Proposition~\ref{prop:absolute-radial-geometry},
a score matrix $\bS$ is feasible at tolerance $\epsilon$
if and only if
$\lVert\bx_-\rVert_p\leq(\epsilon/R)\lVert\bx\rVert_p$
for every $\bx$ satisfying $\bS\bx\succeq\bzero$.

Fix $1\leq s<t$ and let $k:=\lceil t/s\rceil$.
Consider an arbitrary real score matrix $\bS$ with at most
$s$ rows, and suppose it is feasible at tolerance
$\epsilon$. We show that $\epsilon\geq R\tau_{p,k}$,
establishing the lower bound
$\epsilon_s^{\mathrm{lin}}\geq R\tau_{p,k}$.

First, suppose that $\Ker(\bS)$ contains a nonzero
vector $\bu\succeq\bzero$. Since
$\bS(-\bu)=\bzero$ and
$\lVert(-\bu)_-\rVert_p=\lVert\bu\rVert_p$,
feasibility requires $\epsilon\geq R$.
As $k\geq2$ and $p>1$, the definition
$\tau_{p,k}=[1+(k-1)^{1-p}]^{-1/p}$
gives $\tau_{p,k}<1$. Hence
$\epsilon\geq R \tau_{p,k}$ in this case.

Otherwise, $\Ker(\bS)\cap\Rb_+^t=\{\bzero\}$.
Let $\bv_i:=\bS\be_i$ denote the columns of $\bS$.
Then $\bzero\notin\conv\{\bv_1,\ldots,\bv_t\}$;
otherwise, a convex combination representing $\bzero$
would give a nonzero vector in
$\Ker(\bS)\cap\Rb_+^t$.
By strict separation, there exists $\ba\in\Rb^s$
such that $h_i:=\ba^\top\bv_i>0$ for every $i\in[t]$.
Consequently, the normalized columns
$\bq_i:=\bv_i/h_i$ lie in the affine hyperplane
$\{\bq\in\Rb^s:\ba^\top\bq=1\}$, of dimension $s-1$.

Since $k=\lceil t/s\rceil$, we have
$t\geq(k-1)s+1$.
Tverberg's theorem~\cite{tverberg1981generalization}
therefore gives a partition of $[t]$ into $k$
nonempty sets $I_1,\ldots,I_k$ whose corresponding
convex hulls of normalized columns have a common point
$\bq$. Thus, for each $j\in[k]$, there exist
coefficients $\lambda_{ji}\geq0$ satisfying
$\bq=\sum_{i\in I_j}\lambda_{ji}\bq_i$, where
$\sum_{i\in I_j}\lambda_{ji}=1$. 

Define 
$\bu_j:=\sum_{i\in I_j}
({\lambda_{ji}}/{h_i})\be_i$,
for all  $j\in[k]$.
These vectors are nonzero, nonnegative, and have
disjoint supports. Moreover,
$\bS\bu_j=\bq$ for every $j\in[k]$.

Choose $j\in[k]$ such that
$\lVert\bu_j\rVert_p
=\max_{\ell\in[k]}\lVert\bu_\ell\rVert_p$,
and set
\[
\bx:=-\bu_j+\frac{1}{k-1}\sum_{i\ne j}\bu_i.
\]

Then $\bS\bx=\bzero$ and, by disjointness of the supports,
$\lVert\bx_+\rVert_p^p
\leq(k-1)^{1-p}\lVert\bx_-\rVert_p^p$.
Consequently,
$\lVert\bx\rVert_p^p
\leq[1+(k-1)^{1-p}]\lVert\bx_-\rVert_p^p$,
so
$\lVert\bx_-\rVert_p/\lVert\bx\rVert_p
\geq\tau_{p,k}$.
Since $\bS\bx=\bzero$, the feasibility condition
implies $\epsilon\geq R\tau_{p,k}$.

Conversely, for $1\leq s<t$, let $k:=\lceil t/s\rceil$,
partition $[t]$ into $s$ nonempty blocks
$I_1,\ldots,I_s$ of size at most $k$, and define
$\bS\in\Rb^{s\times t}$ by
$(\bS\bx)_j=\sum_{i\in I_j}x_i$ for $j\in[s]$.

If $\bS\bx\succeq\bzero$, then
$\sum_{i\in I_j}(x_i)_-
\leq\sum_{i\in I_j}(x_i)_+$
for every $j\in[s]$.
If $I_j$ contains a negative coordinate, it has at most
$k-1$ positive coordinates. Thus, by H\"older's inequality,
\[
\begin{aligned}
\left(\sum_{i\in I_j}(x_i)_-^p\right)^{1/p}
&\leq \sum_{i\in I_j}(x_i)_-
\leq \sum_{i\in I_j}(x_i)_+
\leq (k-1)^{1-1/p}
\left(\sum_{i\in I_j}(x_i)_+^p\right)^{1/p}.
\end{aligned}
\]
For blocks without negative coordinates, the resulting
inequality is trivial. Raising to the power $p$ and
summing over the blocks gives
$\lVert\bx_+\rVert_p^p
\geq(k-1)^{1-p}\lVert\bx_-\rVert_p^p$.

The preceding inequality implies
$\lVert\bx_-\rVert_p\leq
\tau_{p,k}\lVert\bx\rVert_p$
whenever $\bS\bx\succeq\bzero$.
Thus, the constructed linear--monotone score is feasible
at tolerance $ R \tau_{p,k}$. Together with the lower bound
for arbitrary linear scores, this gives
$\epsilon_s^{\mathrm{lin}}=\epsilon_s^{\mathrm{lm}}
=R\tau_{p,k}$ for $1\leq s<t$.

For $s=0$, the minimum tolerance is $R$, whereas the
identity score achieves zero tolerance for $s\geq t$.
Finally, since $\tau_{p,k}$ is strictly increasing in $k$,
the minimum dimension at each tolerance follows by
inverting these thresholds. 
\end{proof}

In particular, the minimum score dimension remains $t$ for
$0\leq\epsilon<R2^{-1/p}$ and drops to $\lceil t/2\rceil$
at $\epsilon=R2^{-1/p}$.

For every $1\leq s<t$, the minimum tolerance
$R\tau_{p,\lceil t/s\rceil}$ converges to $R/2$
as $p\downarrow1$ and to $R$ as $p\to\infty$.
These limits agree with the $\ell_1$ frontier
in~\eqref{eq:absolute-l1-frontier-example} and
the $\ell_\infty$ frontier for the cube
in Theorem~\ref{thm:aligned-exact-frontier},
respectively.

The normalized threshold $\tau_{p,\lceil t/s\rceil}$
also determines the leading constant in the optimized
high-confidence statistical tolerance under the coverage
constraint of
Theorem~\ref{thm:statistical-matched-lp-frontier}.

\subsection{Comparison of the Deviation Models}
\label{sec:relaxed-model-comparison}

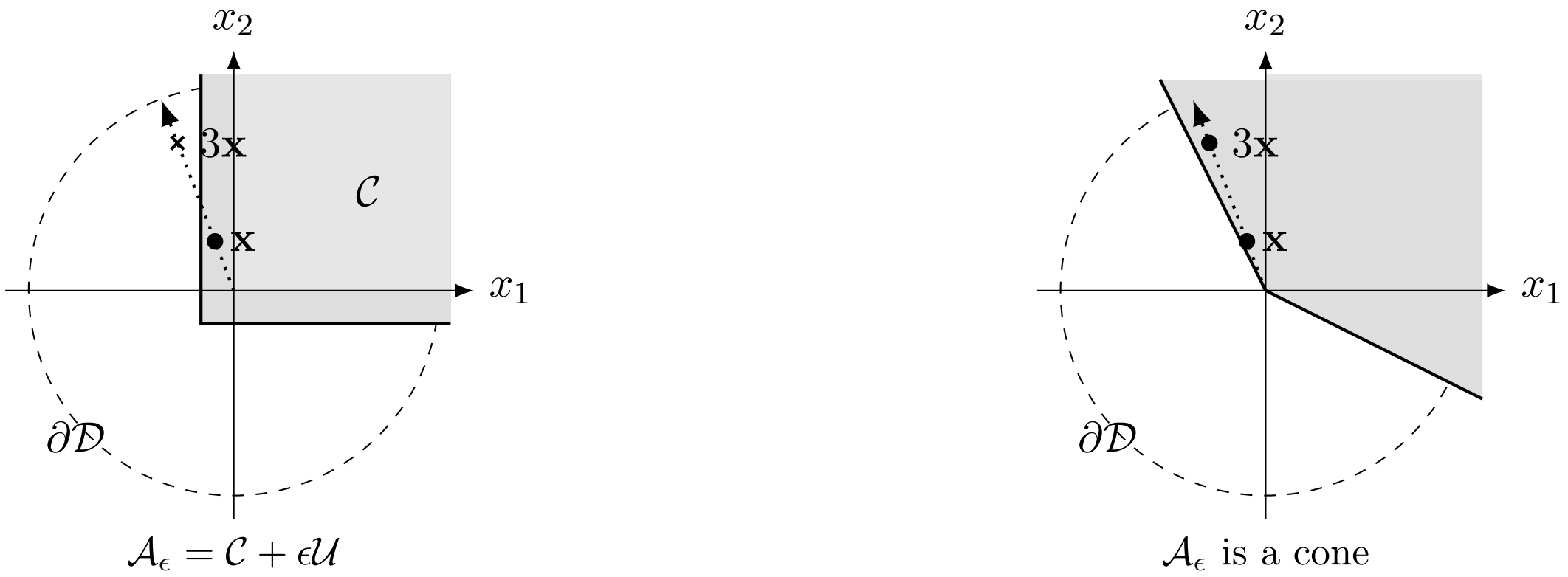
\begin{figure}[t]
\centering
\begin{subfigure}[t]{0.48\columnwidth}
\centering
\begin{tikzpicture}[scale=1.05,>=Latex]

\def\R{1.75}
\def\e{0.28}

\draw[dashed] (0,0) circle (\R);
\node at (-1.35,-1.25) {$\partial\Dc$};

\fill[black!13] (-\e,-\e) rectangle (1.85,1.85);
\draw[thick] (-\e,1.85) -- (-\e,-\e) -- (1.85,-\e);

\fill[black!10] (0,0) rectangle (1.85,1.85);
\node at (1.15,0.85) {$\Cc$};

\draw[->] (-1.95,0) -- (2.05,0) node[right] {$x_1$};
\draw[->] (0,-1.95) -- (0,2.05) node[above] {$x_2$};

\coordinate (X) at (-0.16,0.42);
\coordinate (Y) at (-0.48,1.26);

\draw[dotted,thick,->] (0,0) -- (-0.62,1.63);
\fill (X) circle (2pt);
\node[right] at (X) {$\bx$};

\draw[thick] ($(Y)+(-0.055,-0.055)$) -- ($(Y)+(0.055,0.055)$);
\draw[thick] ($(Y)+(-0.055,0.055)$) -- ($(Y)+(0.055,-0.055)$);
\node[right] at ($(Y)+(0.06,0)$) {$3\bx$};

\node at (0,-2.25) {\small
$\Ac_\epsilon=\Cc+\epsilon\Uc$};

\end{tikzpicture}
\caption{Absolute deviation.}
\label{fig:deviation-model-absolute}
\end{subfigure}
\hfill
\begin{subfigure}[t]{0.48\columnwidth}
\centering
\begin{tikzpicture}[scale=1.05,>=Latex]

\def\R{1.75}
\draw[dashed] (0,0) circle (\R);
\node at (-1.35,-1.25) {$\partial\Dc$};

\fill[black!10] (0,0) rectangle (1.85,1.85);
\node at (1.15,0.85) {$\Cc$};

\fill[black!13]
  (0,0) -- (-0.90,1.80) -- (1.85,1.80)
        -- (1.85,-0.925) -- cycle;

\draw[thick] (0,0) -- (-0.90,1.80);
\draw[thick] (0,0) -- (1.85,-0.925);

\draw[->] (-1.95,0) -- (2.05,0) node[right] {$x_1$};
\draw[->] (0,-1.95) -- (0,2.05) node[above] {$x_2$};

\coordinate (X) at (-0.16,0.42);
\coordinate (Y) at (-0.48,1.26);

\draw[dotted,thick,->] (0,0) -- (-0.62,1.63);
\fill (X) circle (2pt);
\node[right] at (X) {$\bx$};

\fill (Y) circle (2pt);
\node[right] at ($(Y)+(0.06,0)$) {$3\bx$};

\node at (0,-2.25) {\small
$\Ac_\epsilon\ \text{is a cone}$};

\end{tikzpicture}
\caption{Order-normalized deviation.}
\label{fig:deviation-model-order}
\end{subfigure}

\caption{Radial and directional relaxation for
$\Cc=\Rb_+^2$. The dashed circle represents the boundary
of the realized-movement set $\Dc$.
(a) Under absolute deviation, $\Uc=\Bb_\infty^2$ and
$\epsilon=0.28$; the movement $\bx$ is accepted but
$3\bx$ is not.
(b) Under order normalization,
$\Bc=\conv\{\bzero,\be_1,\be_2\}$,
$\bh=\be_1+\be_2$, and $\epsilon=1$.
The acceptance set is a cone, so both movements are
accepted. The tolerances have different normalizations
and are not directly comparable.}
\label{fig:deviation-model-comparison}
\end{figure}

Absolute deviation enlarges the comparison cone by a norm ball
of radius $\epsilon$, giving the acceptance set
$\Cc+\epsilon\Uc$.
Along any reduced direction
$\bx\notin\Hc_{\bC\bZ}$, only a bounded initial segment
of the ray $\Rb_+\bx$ is accepted.
Order normalization instead shifts each comparison-witness
normal $\bb\in\Bc$ to $\bb+\epsilon\bh$.
The defining halfspaces therefore change, but their
boundaries continue to pass through the origin.
The resulting acceptance set is a cone: once a direction
is accepted, all its positive multiples are accepted.
Figure~\ref{fig:deviation-model-comparison} illustrates
these radial and directional enlargements.



Under order normalization, increasing tolerance contracts the
required dual cone $\Qc_\epsilon$.
When $\Kc_{\bC\bZ}$ is not a linear subspace, however,
$\Qc_\epsilon$ continues to span
$r=\rank(\bC\bZ)$ dimensions at every finite tolerance.
Consequently, neither design class admits fewer than $r$
score coordinates.
Under unrestricted design, the minimum equals $r$ for every
positive tolerance, saving one coordinate relative to exact
improvement only when $\Kc_{\bC\bZ}$ is nonpointed.
Under linear--monotone design, the minimum dimension starts at
$\mu(\Kc_{\bC\bZ})$ for $\epsilon=0$ and reaches $r$ for all sufficiently
large tolerances $\epsilon$ (Theorem~\ref{thm:order-normalized-frontiers}).

Under absolute deviation, the comparison-witness set
$\Bc_{\Uc}$ remains fixed, while the score cone need only
approximate it.
For compact convex $\Dc$, linear--monotone feasibility
is equivalent to
$\Bc_{\Uc}\subseteq\Kc_{\bS\bZ}+\epsilon\Dc^\circ$
and $\Kc_{\bS\bZ}\subseteq\Kc_{\bC\bZ}$.
This relaxation can permit fewer than $r$ score coordinates
before the zero-row score becomes feasible
(Theorem~\ref{thm:aligned-exact-frontier}).
Both design classes reach dimension zero at the finite
terminal tolerance $\overline{\epsilon}_{\Uc}$
(Corollary~\ref{cor:absolute-frontier-endpoints}).
In contrast, if $\Dc=\Rb^t$, every finite tolerance leaves
the exact-improvement feasible score classes unchanged
(Proposition~\ref{prop:absolute-unbounded-directions}).







\section{Statistical Preservation of Score Improvements}
\label{sec:gaussian-score-reliability}

Sections~\ref{sec:improvement} and~\ref{sec:relaxed-improvement}
study deterministic preservation of score improvements, allowing
controlled deviation from exact improvement when fewer score
coordinates are desired. We now consider a complementary statistical
relaxation. Assuming a distribution for the reduced movement
$\bD:=\bZ^\dagger(\bF'-\bF)$, we no longer require every
score-improving movement to lie in the reduced acceptance set
$\Ac_\epsilon$. Instead, we ask how reliably score improvement
predicts membership in $\Ac_\epsilon$, as measured by
$\Pr(\bD\notin\Ac_\epsilon\mid\bS\bZ\bD\succeq\bzero)$, while also
controlling the probability of the score-improvement event.

We first revisit the matched-$\ell_p$ setting of
Theorem~\ref{thm:absolute-lp-complete-frontier}. There, the
deterministic dimension--tolerance frontier characterizes how much
deviation from exact improvement is unavoidable when the score
dimension is restricted. In the statistical setting, we instead ask
how this tradeoff changes when violations are allowed with small
probability, while requiring the score-improvement event to occur with probability bounded away from zero.
The resulting high-reliability
frontier is governed by the same geometric scale as in the
deterministic problem, and the same block-sum scores attain the
asymptotically optimal tradeoff.

We then specialize the statistical problem to a
single scalar score and zero tolerance ($\epsilon=0$).
Scalar scores summarize each
feature vector by one number and make every pair directly comparable,
making them particularly natural for ranking. However, one scalar
generally cannot deterministically preserve the geometry of a
multidimensional improvement cone. We therefore ask whether a sufficiently large scalar-score increase can serve as a reliable statistical certificate for the event $\bD\in\Ac_{0}$.
Requiring a larger score increase can improve reliability, but reduces the probability that the score criterion is satisfied.

At zero margin, every nonzero linear--monotone
scalar score attains the unrestricted minimum
conditional failure probability.
Increasing the standardized margin can drive
this probability to zero at the cost of vanishing
coverage.
We therefore also ask whether the failure probability
can vanish at a fixed standardized margin.
In a nearly rank-one covariance regime,
we give an exact geometric criterion for when this is possible and
characterize the corresponding score directions and sharp failure
rates.


\subsection{Statistical Matched-$\ell_p$ Frontier}
\label{sec:statistical-matched-lp}

The deterministic matched-$\ell_p$ frontier of
Theorem~\ref{thm:absolute-lp-complete-frontier}
controls absolute $\ell_p$ deviation for every movement in $\Dc=R\Bb_p^t$.
We now replace this worst-case requirement with a distributional one:
for a random reduced movement $\bD$, we control violations of
$\Ac_\epsilon$ conditional on the score-improvement event
$\bS\bD\succeq\bzero$.
We retain the orthant setting $d=t\geq2$,
$\bC=\bZ=\bI_t$, $\Cc=\Rb_+^t$, and
$\Uc=\Bb_p^t$, where $1<p<\infty$, with acceptance
sets $\Ac_\epsilon=\Cc+\epsilon\Uc$.

Fix $\eta>0$ and let $\bD$ be a random reduced movement with density
\begin{equation}
\label{eq:statistical-matched-lp-density}
f_{\eta,p}(\bx)=
\left(\frac{p\eta^{1/p}}{2\Gamma(1/p)}\right)^t
\exp\!\left(-\eta\lVert\bx\rVert_p^p\right),
\qquad \bx\in\Rb^t\,.
\end{equation}

For a score matrix $\bS\in\Rb^{s\times t}$, define its
\emph{coverage} by
$q(\bS):=\Pr(\bS\bD\succeq\bzero)$,
the probability that $\bD$ is score-improving.
When $q(\bS)>0$, define the
\emph{conditional violation probability} at tolerance $\epsilon$ by
\begin{equation}
\label{eq:statistical-matched-lp-risk}
V_\epsilon(\bS):=
\Pr(\bD\notin\Ac_\epsilon
\mid\bS\bD\succeq\bzero).
\end{equation}
Since $\Ac_\epsilon=\Rb_+^t+\epsilon\Bb_p^t$, $\bD\notin\Ac_\epsilon$ if and only if
$\lVert\bD_-\rVert_p>\epsilon$, where
$(\bD_-)_i:=\max\{-D_i,0\}$.


To rule out scores with arbitrarily small coverage, fix
$q_0>0$ and require $q(\bS)\geq q_0$.
For a fixed score dimension $s$, define the
\emph{optimal violation probability}
$V_\epsilon^\star(s,q_0)$ as the infimum of
$V_\epsilon(\bS)$ over all $\bS\in\Rb^{s\times t}$
satisfying the  coverage constraint $q(\bS)\geq q_0$.
Given a target $\delta$, the corresponding dimension problem
is to find the smallest $s$ for which some
$\bS\in\Rb^{s\times t}$ satisfies
$q(\bS)\geq q_0$ and $V_\epsilon(\bS)\leq\delta$.

\begin{restatable}{theorem}{thmstatisticalmatchedlpfrontier}
\label{thm:statistical-matched-lp-frontier}
Fix $t\geq2$, $1<p<\infty$, $\eta>0$,
$1\leq s<t$, and $0<q_0\leq2^{-s}$, and set
$\tau:=\tau_{p,\lceil t/s\rceil}$.
Then, as $\epsilon\to\infty$,
\begin{equation}
\label{eq:statistical-matched-lp-exponent}
-\log V_\epsilon^\star(s,q_0)
=\eta(\epsilon/\tau)^p+O(\log\epsilon).
\end{equation}

For $\delta\in(0,1)$, let
$\epsilon_{\delta,q_0}^{\star}$ be the infimum over
$\epsilon\geq0$ for which there exists
$\bS\in\Rb^{s\times t}$ with coverage
$q(\bS)\geq q_0$ and violation probability
$V_\epsilon(\bS)\leq\delta$.
Then, as $\delta\downarrow0$,
\begin{equation}
\label{eq:statistical-matched-lp-confidence}
\epsilon_{\delta,q_0}^{\star}
\sim
\tau\left[
\frac{1}{\eta}\log(1/\delta)
\right]^{1/p}.
\end{equation}
The block-sum scores of
Theorem~\ref{thm:absolute-lp-complete-frontier}
have coverage $2^{-s}$ and attain both asymptotic optima.
Since they are linear--monotone, the same asymptotic optima
hold under linear--monotone design.
\end{restatable}

The proof also gives nonasymptotic bounds.
Let $Q(a,z):=\Gamma(a,z)/\Gamma(a)$ denote the
regularized upper incomplete Gamma function.
For every $\epsilon>0$ and $a>0$,
\begin{equation}
\label{eq:statistical-matched-lp-finite-bounds}
\begin{aligned}
&f_{\eta,p}(\bzero)\operatorname{vol}(\Bb_p^t)a^t
\exp\!\left[
-\eta\left(\frac{\epsilon+a}{\tau}+a\right)^p
\right]
\leq V_\epsilon^\star(s,q_0)
\leq Q\left(t/p,\eta(\epsilon/\tau)^p\right).
\end{aligned}
\end{equation}
The upper bound holds for the block-sum scores.
The lower bound holds uniformly over all linear scores
with positive coverage, including scores whose coverage
vanishes as $\epsilon\to\infty$.
Thus, allowing arbitrarily small positive coverage
does not improve the optimal error exponent.
The proof is given in Appendix~\ref{app:statistical-matched-lp}.

The block-sum scores constructed in
Theorem~\ref{thm:absolute-lp-complete-frontier} also give a bound
on the conditional expected deviation. For any such score $\bS$,
$\nu_{\Uc}(\bD)\leq\tau\lVert\bD\rVert_p$
whenever $\bS\bD\succeq\bzero$.
By the radial decomposition of~\eqref{eq:statistical-matched-lp-density},
$\lVert\bD\rVert_p$ is independent of the score-improvement event
$\bS\bD\succeq\bzero$.
Therefore,
\begin{equation}
\label{eq:statistical-matched-lp-expected-deviation}
\mathbb E\!\left[
\nu_{\Uc}(\bD)\mid\bS\bD\succeq\bzero
\right]
\leq
\tau\eta^{-1/p}
\frac{\Gamma((t+1)/p)}{\Gamma(t/p)}.
\end{equation}

The density in~\eqref{eq:statistical-matched-lp-density}
specifies the distribution of the reduced difference $\bD$ directly
and has full support on $\Rb^t$, unlike the bounded movement model
$\Dc=R\Bb_p^t$ of
Theorem~\ref{thm:absolute-lp-complete-frontier}.
For $p\ne2$, this distribution need not arise as the difference
of two independent product generalized-Gaussian feature vectors.
The restriction $q_0\leq 2^{-s}$ ensures that the
block-sum scores satisfy the coverage constraint.
The optimal error exponent for larger coverage
requirements is not characterized here.

\subsection{Gaussian Model and Conditional Failure Probability}
\label{sec:gaussian-reliability-model}

The previous subsection allowed deviations from exact improvement
and measured violations of $\Ac_\epsilon$.
We now set $\epsilon=0$, so the reduced acceptance
set is $\Ac_0=\Hc_{\bC\bZ}$.
In this zero-tolerance setting, we refer to
$\bD\notin\Hc_{\bC\bZ}$ as a \emph{failure}.
For brevity, write
$\Hc:=\Hc_{\bC\bZ}\subseteq\Rb^t$ and
$\Kc:=\Kc_{\bC\bZ}=\Hc^*$.

Assume $\bD\sim\Nc(\bzero,\bSigma)$, where
$\bSigma\succ0$, and restrict attention to scalar linear scores.
For $S(\bff)=\bS\bff$ with $s=1$, write
$\bb^\top:=\bS\bZ\ne\bzero^\top$ for its reduced score row, so that
$\bb^\top\bD$ is the corresponding score increment. Since positive
rescaling of $\bb$ does not change the induced ranking, we measure
the size of a score increase relative to its standard deviation. For
$u\geq0$, define
\begin{equation}
\label{eq:gaussian-score-risk}
T_{\bb}:=\frac{\bb^\top\bD}
{\sqrt{\bb^\top\bSigma\bb}},
\qquad
V_{0,u}(\bb):=
\Pr(\bD\notin\Hc\mid T_{\bb}\geq u).
\end{equation}
Thus, $T_{\bb}\geq0$ is exactly the score-improvement event
$\bb^\top\bD\geq0$, while $T_{\bb}\geq u$ for $u>0$ requires a
score increase of at least $u$ standard deviations. The quantity
$V_{0,u}(\bb)$ is the conditional probability that this score
criterion incorrectly certifies exact improvement. The first
subscript is the deviation tolerance, which is zero here; in
contrast, $u$ controls how large a score increase is required.

Since $T_{\bb}\sim\Nc(0,1)$ for every $\bb\ne\bzero$,
\[
\Pr(T_{\bb}\geq u)=\overline\Phi(u),
\]
where $\overline\Phi$ is the standard normal upper-tail function.
Hence, for fixed $u$, every nonzero score direction is evaluated at
the same probability $\overline\Phi(u)$ of satisfying the score
criterion. This separates score design from selectivity: changing
$\bb$ changes the conditional failure probability without changing
the probability of the conditioning event. We study the zero-margin
case $u=0$, fixed positive margins $u>0$, and the large-margin regime
$u\to\infty$.

We refer to $\Pr(T_{\bb}\geq u)=\overline\Phi(u)$ as the coverage of
the score criterion. 
We consider unrestricted scalar linear scores and
linear--monotone scalar scores. In the Gaussian model,
the latter satisfy $\bb^\top\bx\geq0$ for every
$\bx\in\Hc$, or equivalently,
$\bb\in\Kc\setminus\{\bzero\}$.

\subsection{Maximin-Correlation Score and Gaussian Failure Bounds}
\label{sec:gaussian-reliability-score}

We first show that, at zero margin, every nonzero
linear--monotone scalar score attains the
unrestricted optimum.
We then study positive margins, derive finite-margin
failure bounds, and construct a linear--monotone scalar
score attaining the optimal decay exponent as
$u\to\infty$.
Finally, we show that restricting attention to
linear--monotone scores incurs no loss at any finite
margin and examine when the proposed score attains
the unrestricted optimum.

We begin with the degenerate cases. If $\Kc=\{\bzero\}$, then
$\Hc=\Rb^t$, so every reduced movement is an exact improvement and
$V_{0,u}(\bb)=0$ for every $\bb\ne\bzero$ and finite $u\geq0$.
If $\Kc$ is nonpointed, then
$\lineality(\Kc)=\Hc^\perp\ne\{\bzero\}$ by
Lemma~\ref{lem:lineality_dual_orthogonal}, so $\Hc$ is
lower-dimensional. Since $\bSigma\succ0$, the distribution of $\bD$
is absolutely continuous, and therefore
$\Pr(\bD\in\Hc)=0$ and $V_{0,u}(\bb)=1$ for every
$\bb\ne\bzero$ and finite $u\geq0$.
If $\Kc$ is a nonzero ray, then for every
$\bb\in\Kc\setminus\{\bzero\}$ and $u\geq0$, the event
$T_{\bb}\geq u$ implies $\bD\in\Hc$, so
$V_{0,u}(\bb)=0$. We henceforth assume only that $\Kc$ is nonzero
and pointed; the ray case is included in the results below, although
the failure probability is already zero for its generating score.

\paragraph{Zero-margin baseline.}
For every $\bb\ne\bzero$, $\Pr(T_{\bb}\geq0)=1/2$.
If $\bb\in\Kc\setminus\{\bzero\}$, then
$\Hc\subseteq\{\bx:\bb^\top\bx\geq0\}$, so
$V_{0,0}(\bb)=1-2\Pr(\bD\in\Hc)$.
For an unrestricted score $\bb\ne\bzero$,
$\Pr(\bD\in\Hc,\;T_{\bb}\geq0)\leq\Pr(\bD\in\Hc)$, and hence
\[
\inf_{\bb\ne\bzero}V_{0,0}(\bb)
=
1-2\Pr(\bD\in\Hc).
\]
Hence every nonzero $\bb\in\Kc$ attains the unrestricted optimum.
The score-design problem becomes nontrivial
when a positive standardized margin $u>0$ is imposed.

\paragraph{Maximin-correlation construction.}
Let $\ba_1^\top,\ldots,\ba_n^\top$ be nonzero rows of
$\bC\bZ$ whose conic hull is $\Kc$.
Conditional on $T_{\bb}\geq u$, the failure event is
$\{\bD\notin\Hc\}
=\bigcup_{i\in[n]}\{\ba_i^\top\bD<0\}$.
Rather than minimize the probability of this union directly, we control
the largest individual conditional failure probability
$\Pr(\ba_i^\top\bD<0\mid T_{\bb}\geq u)$.
Under the Gaussian model, each such probability decreases as the
correlation between $\bb^\top\bD$ and $\ba_i^\top\bD$ increases.
Thus, minimizing the worst individual failure probability leads to
maximizing the minimum correlation between the score increment and the
comparison criteria.

For $i\in[n]$ and $\bb\ne\bzero$, define the whitened and
normalized comparison generators and score direction by
\begin{equation}
\label{eq:gaussian-correlation-geometry}
\bg_i:=
\frac{\bSigma^{1/2}\ba_i}
{\sqrt{\ba_i^\top\bSigma\ba_i}},
\qquad
\bh_{\bb}:=
\frac{\bSigma^{1/2}\bb}
{\sqrt{\bb^\top\bSigma\bb}}.
\end{equation}
These are unit vectors, and
$\bh_{\bb}^\top\bg_i$ is the correlation between
$\bb^\top\bD$ and $\ba_i^\top\bD$.
Define
\begin{equation}
\label{eq:gaussian-minimax-correlation}
\gamma^2:=
\min_{\substack{\blambda\in\Rb_+^n\\
\bone^\top\blambda=1}}
\left\lVert\sum_{i=1}^n
\lambda_i\bg_i\right\rVert_2^2.
\end{equation}
Let $\blambda^\star$ be a minimizer and set
$\bw:=\sum_i\lambda_i^\star\bg_i$.
Equivalently, $\gamma$ is the Euclidean distance from the origin to
$\conv\{\bg_1,\ldots,\bg_n\}$, with $\bw$ a nearest point.
Since $\Kc$ is pointed,
$\bzero\notin\conv\{\bg_1,\ldots,\bg_n\}$, so
$\gamma=\lVert\bw\rVert_2>0$.
The nearest-point geometry yields the corresponding maximin direction.
Mapping it back to the reduced coordinates gives
$\bb_\star:=\bSigma^{-1/2}\bw\in\Kc\setminus\{\bzero\}$, which satisfies
\begin{equation}
\label{eq:gaussian-maximin-property}
\max_{\lVert\bh\rVert_2=1}
\min_i\bh^\top\bg_i
=
\min_i\bh_{\bb_\star}^\top\bg_i
=\gamma.
\end{equation}
Thus, $\bb_\star$ maximizes the minimum correlation
between the score increment and the individual
comparison criteria.
This maximin-correlation optimization is a
fixed-covariance instance of the fractional minimax
problem studied in~\cite[Thm.~1]{kim2008minimax}.
The same geometric optimization problem arises
in the maximin projection method of
Shi et al.~\cite{shi2018maximin} for designing
a common treatment rule across heterogeneous
populations.
The resulting score $\bb_\star$ coincides, up to
positive scaling, with the quadratic-program score
of Proposition~\ref{prop:matched-ellipsoid-one-row}
when $\bM=\bSigma^{-1}$.

\paragraph{Failure bounds.}
For $-1\leq\rho\leq1$, let $(Y,Z)$ be jointly standard Gaussian with
$\operatorname{Corr}(Y,Z)=\rho$ and define
\[
B_u(\rho):=\Pr(Y<0\mid Z\geq u).
\]
As shown in Appendix~\ref{app:gaussian-core-correlation},
$B_u(\rho)$ is nonincreasing in $\rho$.
Hence, $\bb_\star$ minimizes
$\max_i B_u(\bh_{\bb}^\top\bg_i)$ over
$\bb\ne\bzero$ for every $u\geq0$.
Since the failure event is the union of the individual comparison
failures, its conditional probability is bounded below by their
largest conditional probability and above by their sum.
The following proposition therefore relates the maximin-correlation
surrogate to the conditional failure probability $V_{0,u}(\bb)$.


\begin{restatable}{proposition}{propgaussianscoresandwich}
\label{prop:gaussian-score-sandwich}
Suppose $\Kc$ is nonzero and pointed, and
$\bSigma\succ0$. For every $u\geq0$,
\begin{equation}
\label{eq:gaussian-optimized-sandwich}
B_u(\gamma) \leq \inf_{\bb\ne\bzero}V_{0,u}(\bb)
\leq V_{0,u}(\bb_\star)\leq nB_u(\gamma).
\end{equation}
\end{restatable}

Thus, for every $u\geq0$,
$V_{0,u}(\bb_\star)\leq
n\inf_{\bb\ne\bzero}V_{0,u}(\bb)$.
The same bounds also determine the optimal
large-margin logarithmic rate.

\begin{restatable}{theorem}{thmgaussianlargemarginexponent}
\label{thm:gaussian-large-margin-exponent}
Suppose $0<\gamma<1$. Then
\begin{equation}
\label{eq:gaussian-large-margin-exponent}
\begin{aligned}
\lim_{u\to\infty}
-\frac{\log V_{0,u}(\bb_\star)}{u^2}
&=
\lim_{u\to\infty}
-\frac{\log\bigl(\inf_{\bb\ne\bzero}
V_{0,u}(\bb)\bigr)}{u^2}
=\frac{\gamma^2}{2(1-\gamma^2)}.
\end{aligned}
\end{equation}
The same logarithmic rate is optimal under linear--monotone
design, since $\bb_\star\in\Kc\setminus\{\bzero\}$.
\end{restatable}

The common limit follows from the preceding bounds and
Gaussian-tail estimates~\cite{savage1962mills}.
The theorem identifies the optimal large-margin logarithmic rate;
it does not assert that $\bb_\star$ minimizes
$V_{0,u}(\bb)$ at each fixed $u$.
Vanishing failure itself requires less: for any fixed
$\bb\ne\bzero$, $V_{0,u}(\bb)\to0$ as $u\to\infty$ if and only if
$\ba_i^\top\bSigma\bb>0$ for every $i\in[n]$, equivalently,
$\bh_{\bb}^\top\bg_i>0$ for every $i\in[n]$.
The proofs are given in Appendix~\ref{app:gaussian-score-reliability}.

\paragraph{Optimality of linear--monotone design.}
At zero margin, every nonzero linear--monotone score
minimizes $V_{0,0}(\bb)$.
At positive margins, the choice of score within $\Kc$
can affect the failure probability, but restricting
attention to linear--monotone scores still incurs no loss.
In fact, every score direction outside $\Kc$ can be
strictly improved upon by a single linear--monotone
score simultaneously at all margins.

This result also holds when we allow a positive
tolerance in the reduced Mahalanobis distance to $\Hc$,
defined by
\[
\nu_{\bSigma}(\bx):=
\inf_{\by\in\Hc}
\sqrt{(\bx-\by)^\top\bSigma^{-1}(\bx-\by)}.
\]
For $u,\epsilon\geq0$, let
$V_{\epsilon,u}(\bb):=
\Pr(\nu_{\bSigma}(\bD)>\epsilon\mid T_{\bb}\geq u)$,
which reduces to $V_{0,u}(\bb)$ at $\epsilon=0$.
Proposition~\ref{prop:gaussian-monotone-optimality}
shows that for every $\bb\notin\Kc$, there exists
$\widetilde{\bb}\in\Kc\setminus\{\bzero\}$ such that
\[
V_{\epsilon,u}(\widetilde{\bb})<V_{\epsilon,u}(\bb)
\qquad\text{for every }u,\epsilon\geq0.
\]
For every $u,\epsilon\geq0$, the minimum of
$V_{\epsilon,u}(\bb)$ over $\bb\ne\bzero$ is attained,
and every minimizer belongs to $\Kc$.

\paragraph{Optimality of the maximin-correlation score.}
When $\dim\spann(\Kc)=2$, the maximin-correlation
score $\bb_\star$ minimizes $V_{\epsilon,u}(\bb)$
over all $\bb\ne\bzero$ for every $u,\epsilon\geq0$
(Theorem~\ref{thm:gaussian-rank-two-optimality}).
This finite-margin optimality does not extend to
higher rank in general.
Example~\ref{ex:gaussian-rank-three-limitation} gives a
pointed rank-three cone such that, at every fixed $u>0$,
there exists a linear--monotone score direction $\bb$
satisfying $V_{0,u}(\bb)<V_{0,u}(\bb_\star)$.

Because $\Pr(T_{\bb}\geq u)=\overline\Phi(u)$, driving the failure
probability to zero by taking $u\to\infty$ comes at the cost of
vanishing coverage.
We now ask whether a scalar score can become
reliable at a fixed standardized margin and
hence at fixed coverage.


\subsection{Nearly Rank-One Covariance}
\label{sec:gaussian-reliability-rank-one}

We study a small-noise model in which the reduced movement is the sum of a rank-one component along a fixed direction $\bv$
and an isotropic perturbation:
\begin{equation}
\label{eq:gaussian-rank-one-model}
\bD_\sigma=Z_0\bv+\sigma\bG,
\qquad
\bSigma_\sigma=\bv\bv^\top+\sigma^2\bI_t,
\end{equation}
where $Z_0\sim\Nc(0,1)$ and
$\bG\sim\Nc(\bzero,\bI_t)$ are independent,
$\bv\ne\bzero$ is fixed, and $\sigma>0$.
We study the limit $\sigma\downarrow0$, with $\bv$ and the comparison
cone $\Hc$ fixed. At $\sigma=0$, all reduced movements lie on the
one-dimensional subspace $\spann(\bv)$. 
When either $\bv$ or $-\bv$ lies in $\Hc$, a scalar score can
exactly certify improvement on this rank-one support.
The regime $\sigma\downarrow0$ therefore asks
how reliably this scalar certificate survives a small multidimensional
perturbation. For every $\sigma>0$, $\bSigma_\sigma\succ0$, while
$\bSigma_\sigma\to\bv\bv^\top$, so the distribution of
$\bD_\sigma$ becomes increasingly concentrated around
$\spann(\bv)$. A positive-definite covariance for the perturbation
$\bG$ can be reduced to the isotropic case by whitening, with $\bv$
and the comparison cone transformed accordingly.    

Write $V_{0,u}^{(\sigma)}$, $\gamma_\sigma$, and
$\bb_{\star,\sigma}$ for the corresponding quantities under
$\bSigma_\sigma$. For any fixed margin $u\geq0$,
$\Pr(T_{\bb}\geq u)=\overline\Phi(u)$ for every
$\bb\ne\bzero$ and every $\sigma>0$. Thus, any improvement in
reliability as $\sigma\downarrow0$ occurs at fixed positive coverage.
We first characterize when there exist scalar score directions whose
failure probability vanishes in this limit, and then determine the
corresponding score geometry and failure rates.


\paragraph{Scalar-score reliability criterion.}
In the rank-one limit, the distribution is supported on
$\spann(\bv)$. Since $Z_0\bv$ and $-Z_0\bv$ have the same
distribution, only this line matters, rather than a chosen orientation
of $\bv$. The following result shows that vanishing failure is possible
exactly when one orientation of this line lies strictly inside the
improvement cone.

\begin{restatable}{theorem}{thmgaussianorientation}
\label{thm:gaussian-orientation}
Suppose $\Kc$ is pointed with
$\dim\spann(\Kc)\geq2$ and $\bv\ne\bzero$.
Under the model in Eq.~\eqref{eq:gaussian-rank-one-model}, for
every fixed $u\geq0$, there exist nonzero, possibly
$\sigma$-dependent score directions $\bb_\sigma$ satisfying
$V_{0,u}^{(\sigma)}(\bb_\sigma)\to0$ if and only if
\begin{equation}
\label{eq:gaussian-orientation-criterion}
\spann(\bv)\cap\interior(\Hc)\ne\varnothing.
\end{equation}
The equivalence remains valid if the score directions are restricted to
$\bb_\sigma\in\Kc\setminus\{\bzero\}$ for every $\sigma$.
\end{restatable}

In particular, allowing unrestricted scalar scores
$\bb_\sigma\ne\bzero$, rather than restricting to linear--monotone
scores $\bb_\sigma\in\Kc\setminus\{\bzero\}$, does not enlarge the
class of $\bv$ for which vanishing failure is achievable.
When the condition in
Eq.~\eqref{eq:gaussian-orientation-criterion} fails, the failure
probability remains bounded away from zero uniformly over all scalar
score directions. The appendix gives more precise zero-margin
descriptions for the boundary and lineality cases.

The excluded case $\dim\spann(\Kc)=1$ is simpler: when $\Kc$ is a
nonzero ray, its generator gives
$V_{0,u}^{(\sigma)}(\bb)=0$ for every $\sigma>0$ and $u\geq0$,
independently of $\bv$.

\paragraph{Sharp asymptotics in the reliable regime.}
We now assume that
Eq.~\eqref{eq:gaussian-orientation-criterion} holds.
Since replacing $\bv$ by $-\bv$ leaves the distribution in
Eq.~\eqref{eq:gaussian-rank-one-model} unchanged, we may orient
$\bv$ so that $\bv\in\interior(\Hc)$.
In this regime, we characterize the failure rates at zero and fixed
positive margins and the corresponding score geometry.

Under this orientation, $\ba_i^\top\bv>0$ for every $i\in[n]$.
Define $\bp_i:=\ba_i/(\ba_i^\top\bv)$.
The vectors $\bp_i$ normalize the comparison generators to the
hyperplane $\{\bp:\bp^\top\bv=1\}$, with
$\Kc\cap\{\bp:\bp^\top\bv=1\}
=\conv\{\bp_1,\ldots,\bp_n\}$.

With this normalization, $\bD_\sigma\in\Hc$ if and only if
$Z_0\geq\sigma W_{\bv}$, where
$W_{\bv}:=\max_{i\in[n]}(-\bp_i^\top\bG)$.
Thus, $\sigma W_{\bv}$ is the random threshold that the scalar
coefficient $Z_0$ must exceed for exact improvement.
Writing $m_{\bv}:=\mathbb E[W_{\bv}]$,
Theorem~\ref{thm:gaussian-near-rank-one} shows that
$\sqrt{2/\pi}\,m_{\bv}$ is the coefficient of the leading linear
term in the zero-margin failure probability.

Let $R_{\bv}$ be the radius of the smallest Euclidean ball containing
$\bp_1,\ldots,\bp_n$:
\begin{equation}
\label{eq:gaussian-enclosing-ball}
R_{\bv}:=\min_{\bc\in\Rb^t}
\max_{i\in[n]}\lVert\bp_i-\bc\rVert_2.
\end{equation}
Let $\bc_{\bv}$ denote the unique center of this ball.
The theorem below shows that $\bc_{\bv}$ determines the limiting
score direction as $\sigma\downarrow0$, while $R_{\bv}$ determines
the exponential decay rate of the optimal failure probability
$\inf_{\bb\ne\bzero}V_{0,u}^{(\sigma)}(\bb)$ for each fixed $u>0$.


\begin{restatable}{theorem}{thmgaussiannearrankone}
\label{thm:gaussian-near-rank-one}
Suppose $\Kc$ is pointed with
$\dim\spann(\Kc)\geq2$ and
$\bv\in\interior(\Hc)$.
The cone $\Kc$ and vector $\bv$ are fixed as
$\sigma\downarrow0$.

\emph{(i) Zero margin.}
We have $m_{\bv}>0$ and
$V_{0,0}^{(\sigma)}(\bb)
=\sqrt{2/\pi}\,m_{\bv}\sigma+O(\sigma^3)$,
uniformly over $\bb\in\Kc\setminus\{\bzero\}$,
including score directions $\bb$ that depend on $\sigma$.

\emph{(ii) Maximin correlation and score direction.}
We have $R_{\bv}>0$, and the optimal minimum correlation between
$\bb^\top\bD_\sigma$ and the comparison variables
$\ba_i^\top\bD_\sigma$, $i\in[n]$, satisfies
$\gamma_\sigma^2
=1-R_{\bv}^2\sigma^2+O(\sigma^4)$.
This optimum is attained by $\bb_{\star,\sigma}$, which satisfies
$\bb_{\star,\sigma}/(\bb_{\star,\sigma}^\top\bv)
\to\bc_{\bv}$ as $\sigma\downarrow0$.

\emph{(iii) Fixed positive margin.}
For every fixed $u>0$, there exist
$c_-,c_+,\sigma_0>0$, depending only on
$u$, $\Kc$, and $\bv$, such that
for $0<\sigma<\sigma_0$,
\begin{equation}
\label{eq:gaussian-rank-one-sharp-sandwich}
\begin{aligned}
c_-\sigma^3e^{-u^2/(2R_{\bv}^2\sigma^2)}
&\leq
\inf_{\bb\ne\bzero}V_{0,u}^{(\sigma)}(\bb)
=
\inf_{\bb\in\Kc\setminus\{\bzero\}}
V_{0,u}^{(\sigma)}(\bb)\\
&\leq
V_{0,u}^{(\sigma)}(\bb_{\star,\sigma})
\leq
c_+\sigma^3e^{-u^2/(2R_{\bv}^2\sigma^2)}.
\end{aligned}
\end{equation}
\end{restatable}

The expansion in part~(ii), together with the fixed-$u$
high-correlation Gaussian-tail estimate in
Lemma~\ref{lem:gaussian-core-tail-estimates}, explains the
exponential rate in part~(iii).

The same asymptotic order does not require a $\sigma$-dependent
score. The fixed score $\bc_{\bv}\in\Kc\setminus\{\bzero\}$ is
independent of $\sigma$ and achieves the same order as
$\bb_{\star,\sigma}$. Specifically, for every fixed $u>0$,
Eq.~\eqref{eq:gaussian-rank-one-sharp-sandwich} remains valid with
$V_{0,u}^{(\sigma)}(\bb_{\star,\sigma})$ replaced by
$V_{0,u}^{(\sigma)}(\bc_{\bv})$, after possibly changing the
multiplicative constants.

Consequently, for both unrestricted and linear--monotone scalar
scores, the optimal failure probability is $\Theta(\sigma)$ at zero
margin, whereas for every fixed $u>0$ it is
$\Theta\!\left(
\sigma^3e^{-u^2/(2R_{\bv}^2\sigma^2)}
\right)$.
Thus, at any fixed positive margin, the failure probability can
vanish while the coverage
$\overline\Phi(u)>0$ remains fixed as $\sigma\downarrow0$.
This contrasts with the large-margin regime $u\to\infty$, where
vanishing failure is accompanied by
$\overline\Phi(u)\to0$.

\paragraph{Two-dimensional orthant example.}
Theorem~\ref{thm:gaussian-near-rank-one} gives the sharp asymptotic
order at fixed $u>0$, but not the leading multiplicative constant.
For $\Hc=\Rb_+^2$ and $\bv=(1,1)$, symmetry makes both the score
geometry and the failure probability explicit:
$\bb_{\star,\sigma}$ is proportional to $(1,1)$ and
$R_{\bv}^2=1/2$, and the leading asymptotic constants can be computed
in closed form. See Example~\ref{ex:gaussian-positive-orthant}.

\section{Discussion}

In designing a low-dimensional score function for
comparison, it is natural to ask both how much of
the original comparison structure should be retained
and what guarantees should accompany the comparisons
made on the basis of the scores.
For feature spaces with nonempty relative interior
as well as finite feature spaces, we characterize
the minimum score dimension for exact improvement,
with and without the additional requirement of
monotonicity, and provide algorithms for constructing
optimal scores.
The cost of retaining all original comparisons,
measured by the number of additional score coordinates, can
be arbitrarily large.
When the purpose of comparison is optimization,
however, retaining all pairwise comparisons may
be unnecessary.
Different comparison preorders can induce the
same set of Pareto-optimal feature vectors.
The extent to which this flexibility can be
exploited for dimension reduction depends on
the geometry of the feature space.

A further question is how much compression is
possible if one is willing to tolerate errors
in the comparisons induced by the scores.
We consider both deterministic bounds on the
magnitude of such errors and probabilistic guarantees
on their occurrence.
The design of the score function also depends on
what is known about the feature space.
The deterministic improvement guarantees must hold
for every pair of feature vectors in $\Fc$, whereas
statistical reliability is assessed under a prescribed
distribution of feature movements.
In practice, one may have access only to a sample
of feature vectors.

The distinction between the observed feature vectors
and the underlying feature space can have substantial
consequences for dimension reduction.
Consider componentwise comparison on $\Fc=[0,1]^d$
with $d\geq3$, and its uniform discretizations
$\Fc^{(n)}=\{0,1/n,\ldots,1\}^d$.
Exact improvement requires $d$ scores on $\Fc$,
whereas two unrestricted linear scores suffice
on $\Fc^{(n)}$ for every $n$.
Even arbitrarily fine discretizations can therefore
substantially underestimate the minimum score dimension.

The two-score construction renders all distinct
feature vectors in $\Fc^{(n)}$ incomparable.
More generally, every reduction in dimension comes
at the cost of vanishing coverage.
Indeed, let $\bX$ and $\bY$ be independent and
uniformly distributed on $\Fc^{(n)}$.
While $\Pr(\bY\succeq\bX)\to2^{-d}$ as
$n\to\infty$, Lemma~\ref{lem:grid-comparisons}
gives
$\Pr(\bS\bY\succeq\bS\bX)=O(1/n)$
uniformly over all linear scores of dimension less
than $d$ satisfying exact improvement.
Consequently, any fixed coverage requirement
$0<q_0<2^{-d}$ restores the minimum score
dimension of $d$ for all sufficiently large $n$.

Under linear--monotone design, the minimum score
dimension is $d$ on both $\Fc$ and $\Fc^{(n)}$
for every $n$, since $\Fc^{(n)}$ contains all
the vertices of the cube
(Theorem~\ref{thm:finite-linear-monotone}, part~3).

\printbibliography[heading=bibintoc]

\newpage
\appendix

\section{Convex and Conic Geometry}\label{sec:convex_cones}

This appendix collects the convex- and conic-geometry facts used throughout the paper. All vector spaces are over~$\mathbb{R}$, and all cones are assumed to be convex unless stated otherwise. In addition to cone duality and generation, we record the polyhedral face and normal-cone facts used in the Pareto analysis.

For a comprehensive review of this background, see~\cite{Karzan_Nemirovski_2025}.

\subsection{Affine and Linear Structure}\label{sec:affine_linear}

\begin{definition}[Affine hull]\label{def:affine_hull}
Let $\Sc \subseteq \Rb^d$ be nonempty. The \emph{affine hull} of $\Sc$ is
\[
\aff(\Sc)
:=
\left\{
\sum_{i=1}^k \lambda_i \bx_i
\;\middle|\;
k\ge 1,\ \bx_i \in \Sc,\ \lambda_i \in \Rb,\ 
\sum_{i=1}^k \lambda_i = 1
\right\}.
\]
Equivalently, $\aff(\Sc)$ is the smallest affine subspace of $\Rb^d$
containing $\Sc$.
\end{definition}

\begin{definition}[Direction space of the affine hull]\label{def:linear_affine}
Let $\Sc \subseteq \Rb^d$ be nonempty and fix any $\bx_0 \in \Sc$. The
\emph{direction space} of $\aff(\Sc)$ is
\[
\linear(\Sc)
:=
\aff(\Sc)-\bx_0
=
\{\bz-\bx_0:\bz\in\aff(\Sc)\}.
\]
This linear space is independent of the choice of $\bx_0$, and satisfies
\[
\linear(\Sc)
=
\spann\{\bx-\by:\bx,\by\in\Sc\},
\qquad
\aff(\Sc)=\bx_0+\linear(\Sc).
\]
The affine dimension of $\Sc$ is
$\affdim(\Sc):=\dim(\linear(\Sc))$.
\end{definition}


\subsection{Convex Sets and Relative Interiors}
\label{sec:convex_sets_faces}

A set $\mathcal X\subseteq\Rb^d$ is \emph{convex} if
$\lambda\bx+(1-\lambda)\by\in\mathcal X$ for every
$\bx,\by\in\mathcal X$ and $\lambda\in[0,1]$. A \emph{polyhedron} is
an intersection of finitely many closed halfspaces, and a \emph{polytope}
is a bounded polyhedron.

\begin{definition}
\label{def:relative_interior}
Let $\mathcal X\subseteq\Rb^d$ be nonempty. Its
\emph{relative interior} is
\[
\relint(\mathcal X)
:=
\left\{
\bx\in\mathcal X:
\text{there exists }\epsilon>0\text{ such that }
\{\by\in\aff(\mathcal X):\lVert\by-\bx\rVert_2<\epsilon\}
\subseteq\mathcal X
\right\}.
\]
Thus, relative interior is taken with respect to $\aff(\mathcal X)$.
\end{definition}

For every nonempty convex set $\mathcal X$ and linear map $\bA$, one has
$\bA(\relint(\mathcal X))=\relint(\bA(\mathcal X))$.

\subsection{Convex Cones and V/H Representations}
\label{sec:convex_cones_vh}

\begin{definition}[Cone]\label{def:cone}
A nonempty set $\Kc \subseteq \Rb^d$ is a \emph{cone} if
$\bx\in\Kc$ and $\lambda\in\Rb_+$ imply $\lambda\bx\in\Kc$. It is a
\emph{convex cone} if, in addition, $\bx,\by\in\Kc$ implies
$\bx+\by\in\Kc$. Equivalently, $\Kc$ is closed under nonnegative linear
combinations.
\end{definition}

\begin{definition}[V-representation]\label{def:cone_vrep}
Let $\bA\in\Rb^{m\times d}$ have rows $\ba_1^\top,\dots,\ba_m^\top$. The
cone generated by the rows of $\bA$ is
\[
\Kc_\bA
:=
\cone(\ba_1,\dots,\ba_m)
=
\{\bA^\top\blambda:\blambda\in\Rb_+^m\}.
\]
The matrix $\bA$ gives a \emph{V-representation}, or generator representation,
of $\Kc_\bA$. Zero rows do not affect $\Kc_\bA$ and are removed without
further comment.
\end{definition}

We use the convention that the cone generated by an empty matrix is
$\{\bzero\}$.

\begin{lemma}\label{lem:cone_dim}
For any $\bA\in\Rb^{m\times d}$,
$\spann(\Kc_\bA)=\rowspan(\bA)$ and hence
$\dim(\Kc_\bA)=\rank(\bA)$, where
$\dim(\Kc_\bA):=\dim(\spann(\Kc_\bA))$.
\end{lemma}

\begin{proof}
Each row of $\bA$ belongs to $\Kc_\bA$, so
$\rowspan(\bA)\subseteq\spann(\Kc_\bA)$. Conversely,
$\Kc_\bA\subseteq\rowspan(\bA)$ because every element of $\Kc_\bA$ is a
nonnegative linear combination of the rows of $\bA$. Therefore
$\spann(\Kc_\bA)=\rowspan(\bA)$, and taking dimensions gives the claim.
\end{proof}

\begin{definition}[H-representation]\label{def:cone_hrep}
Let $\bA\in\Rb^{m\times d}$. The inequality-defined cone associated with
$\bA$ is
\[
\Hc_\bA := \{\bx\in\Rb^d:\bA\bx\succeq\bzero\},
\]
where the inequality is componentwise. The matrix $\bA$ gives an
\emph{H-representation}, or inequality representation, of $\Hc_\bA$.
\end{definition}

\begin{definition}[Polyhedral cone]\label{def:polyhedral_cone}
A cone is \emph{polyhedral} if it admits a finite H-representation.
Equivalently, by the Minkowski--Weyl theorem, a cone is polyhedral if and only
if it admits a finite V-representation. In particular, every polyhedral cone is closed.
\end{definition}


\subsection{Cone Duality and Polarity}
\label{sec:cone_duality}

\begin{definition}[Dual cone]\label{def:dual_cone}
For a cone $\Kc \subseteq \Rb^t$, its \emph{dual cone} is
\[
\Kc^*
:=
\{\by \in \Rb^t : \bx^\top\by \ge 0 \ \text{for all } \bx \in \Kc\}.
\]
\end{definition}

\begin{lemma}[Bipolar theorem for cones]\label{lem:bipolar_cone}
For any convex cone $\Kc\subseteq\Rb^t$,
$\Kc^{**}=\overline{\Kc}$. In particular, if $\Kc$ is closed, then
$\Kc^{**}=\Kc$.
\end{lemma}


\begin{lemma}[Order reversal under duality]\label{lem:dual_order_reversal}
If $\Kc_1,\Kc_2\subseteq\Rb^t$ are cones and $\Kc_1\subseteq\Kc_2$, then
$
\Kc_2^*\subseteq\Kc_1^*.
$
\end{lemma}

\begin{proof}
Let $\by\in\Kc_2^*$. Since $\Kc_1\subseteq\Kc_2$, every
$\bx\in\Kc_1$ also belongs to $\Kc_2$, and hence $\bx^\top\by\ge 0$.
Thus $\by\in\Kc_1^*$.
\end{proof}


\begin{proposition}[Duality between V- and H-representations]
\label{prop:v_h_duality}
Let $\bA=[\ba_1,\dots,\ba_m]^\top\in\Rb^{m\times t}$, so that the
$i$th row of $\bA$ is $\ba_i^\top$. Then
$
\Kc_\bA^*=\Hc_\bA,
$ and $
\Hc_\bA^*=\Kc_\bA .
$
\end{proposition}

\begin{proof}
For $\bx\in\Rb^t$, the condition $\bx\in\Kc_\bA^*$ is equivalent to
$\ba_i^\top\bx\ge 0$ for every $i\in[m]$. Necessity follows from
$\ba_i\in\Kc_\bA$. Conversely, if $\ba_i^\top\bx\ge 0$ for all $i$, then for
any $\bz=\sum_{i=1}^m\lambda_i\ba_i\in\Kc_\bA$, with
$\lambda_i\ge 0$, we have
$\bz^\top\bx=\sum_{i=1}^m\lambda_i\ba_i^\top\bx\ge 0$. Hence
$\bx\in\Kc_\bA^*$ if and only if $\bA\bx\succeq\bzero$, which proves
$\Kc_\bA^*=\Hc_\bA$.

Since $\Kc_\bA$ is finitely generated, it is a closed convex cone. Therefore,
by Lemma~\ref{lem:bipolar_cone},
$\Hc_\bA^*=(\Kc_\bA^*)^*=\Kc_\bA^{**}=\Kc_\bA$. This proves the claim.
\end{proof}

\begin{definition}[Ordinary polar]
\label{def:ordinary-polar}
The \emph{ordinary polar} of a nonempty set $\Xc\subseteq\Rb^t$ is
$\Xc^\circ:=\{\by\in\Rb^t:\by^\top\bx\leq1
\text{ for every }\bx\in\Xc\}$.
\end{definition}

The ordinary polar $\Xc^\circ$ is closed and convex and contains
$\bzero$. Moreover, polarity reverses inclusion, i.e.,
$\Xc\subseteq\Yc$ implies $\Yc^\circ\subseteq\Xc^\circ$.


\begin{definition}[Polar cone]
\label{def:polar_cone}
The \emph{polar cone} of a cone $\Kc\subseteq\Rb^t$ is
$\Kc^\circ:=\{\by\in\Rb^t:\by^\top\bx\leq0
\text{ for every }\bx\in\Kc\}$.
\end{definition}

Since $\Kc$ is closed under nonnegative scaling,
$\by^\top\bx\leq1$ for every $\bx\in\Kc$ if and only if
$\by^\top\bx\leq0$ for every $\bx\in\Kc$. Thus, the polar cone
coincides with the ordinary polar of $\Kc$ and satisfies
$\Kc^\circ=-\Kc^*$.


\begin{lemma}[Bipolar theorem for ordinary polars]
\label{lem:bipolar-ordinary-polar}
Let $\Xc\subseteq\Rb^t$ be closed and convex with
$\bzero\in\Xc$. Then $(\Xc^\circ)^\circ=\Xc$.
Consequently, for every closed convex set $\Yc\subseteq\Rb^t$
containing $\bzero$,
$\Xc\subseteq\Yc$ if and only if
$\Yc^\circ\subseteq\Xc^\circ$.
\end{lemma}

\begin{proof}
The inclusion $\Xc\subseteq(\Xc^\circ)^\circ$ follows directly
from Definition~\ref{def:ordinary-polar}.
Conversely, let $\bz\notin\Xc$. By strict separation, there
exists $\ba\in\Rb^t$ such that
$\sup_{\bx\in\Xc}\ba^\top\bx<\ba^\top\bz$.
Since $\bzero\in\Xc$, we may choose $\alpha>0$ satisfying
\[
\sup_{\bx\in\Xc}\ba^\top\bx\leq\alpha<\ba^\top\bz.
\]
Then $\ba/\alpha\in\Xc^\circ$ and
$(\ba/\alpha)^\top\bz>1$, so $\bz\notin(\Xc^\circ)^\circ$.
Hence, $(\Xc^\circ)^\circ=\Xc$.

Finally, if $\Yc^\circ\subseteq\Xc^\circ$, reversing inclusion
under polarity gives
$\Xc=(\Xc^\circ)^\circ\subseteq(\Yc^\circ)^\circ=\Yc$.
\end{proof}


\begin{lemma}[Ordinary polar of an intersection]
\label{lem:ordinary-polar-intersection}
Let $\Xc,\Yc\subseteq\Rb^t$ be closed and convex with
$\bzero\in\Xc\cap\Yc$. Then
\begin{equation}
\label{eq:ordinary-polar-intersection}
(\Xc\cap\Yc)^\circ
=
\overline{\conv}(\Xc^\circ\cup\Yc^\circ).
\end{equation}
\end{lemma}

\begin{proof}
Since $\Xc\cap\Yc\subseteq\Xc$ and $\Xc\cap\Yc\subseteq\Yc$,
inclusion reversal under polarity gives
$\Xc^\circ\cup\Yc^\circ\subseteq(\Xc\cap\Yc)^\circ$.
Since $(\Xc\cap\Yc)^\circ$ is closed and convex, it follows that
\[
\overline{\conv}(\Xc^\circ\cup\Yc^\circ)
\subseteq(\Xc\cap\Yc)^\circ.
\]

For the reverse inclusion, let
$\bz\in\bigl(\overline{\conv}(\Xc^\circ\cup\Yc^\circ)\bigr)^\circ$.
Then $\bz^\top\by\leq1$ for every
$\by\in\Xc^\circ\cup\Yc^\circ$. Thus,
$\bz\in(\Xc^\circ)^\circ\cap(\Yc^\circ)^\circ=\Xc\cap\Yc$,
where the equality follows from
Lemma~\ref{lem:bipolar-ordinary-polar}. Hence,
\[
\bigl(\overline{\conv}(\Xc^\circ\cup\Yc^\circ)\bigr)^\circ
\subseteq\Xc\cap\Yc.
\]
Taking polars reverses this inclusion. Since
$\overline{\conv}(\Xc^\circ\cup\Yc^\circ)$ is closed and convex
and contains $\bzero$, Lemma~\ref{lem:bipolar-ordinary-polar}
gives
\[
(\Xc\cap\Yc)^\circ
\subseteq\overline{\conv}(\Xc^\circ\cup\Yc^\circ).
\]
This proves Eq.~\eqref{eq:ordinary-polar-intersection}.
\end{proof}


\subsection{Pointedness and Lineality}
\label{sec:pointed_lineality}

\begin{definition}[Lineality and pointedness]
\label{def:lineality_pointed}
Let $\Kc\subseteq\Rb^t$ be a convex cone. Its \emph{lineality space} is
$\lineality(\Kc):=\Kc\cap(-\Kc)$; equivalently, it is the largest linear
subspace contained in $\Kc$. The cone $\Kc$ is \emph{pointed} if
$\lineality(\Kc)=\{\bzero\}$, and is \emph{nonpointed} otherwise.
\end{definition}

\begin{lemma}[Lineality through the dual cone]
\label{lem:lineality_dual_orthogonal}
If $\Kc\subseteq\Rb^t$ is a closed convex cone, then
$\lineality(\Kc)=(\Kc^*)^\perp$.
\end{lemma}

\begin{proof}
Since $\Kc=\Kc^{**}$,
\[
\begin{aligned}
\bx\in\lineality(\Kc)
&\Longleftrightarrow
\bx,-\bx\in\Kc^{**} \\
&\Longleftrightarrow
\by^\top\bx\geq0
\ \text{and}\
-\by^\top\bx\geq0
\quad\text{for every }\by\in\Kc^* \\
&\Longleftrightarrow
\by^\top\bx=0
\quad\text{for every }\by\in\Kc^*.
\end{aligned}
\]
The last condition is equivalent to
$\bx\in(\Kc^*)^\perp$.
\end{proof}



\begin{lemma}[Nonnegative-dependence criterion]
\label{lem:nonpointed_dependence}
Let $\bA=[\ba_1,\dots,\ba_m]^\top\in\Rb^{m\times t}$ have no zero rows. Then
$\Kc_\bA$ is nonpointed if and only if there exists
$\blambda\in\Rb_+^m$ such that $\bA^\top\blambda=\bzero$ and
$\blambda\neq\bzero$.
\end{lemma}
\begin{proof}
If $\Kc_\bA$ is nonpointed, then there exists $\bx\neq\bzero$ such that
$\bx,-\bx\in\Kc_\bA$. Hence
$\bx=\bA^\top\blambda_1$ and $-\bx=\bA^\top\blambda_2$ for some
$\blambda_1,\blambda_2\in\Rb_+^m$. Thus
$\bA^\top(\blambda_1+\blambda_2)=\bzero$, with
$\blambda_1+\blambda_2\neq\bzero$.

Conversely, suppose $\blambda\in\Rb_+^m$ satisfies
$\bA^\top\blambda=\bzero$ and $\blambda\neq\bzero$. Since
$\blambda$ is nonzero and nonnegative, there exists $i\in[m]$ such that
$\lambda_i>0$. By assumption, $\ba_i\neq\bzero$. Set
$\bx:=\lambda_i\ba_i$. Then $\bx\in\Kc_\bA$ and $\bx\neq\bzero$, while
$-\bx=\sum_{j\neq i}\lambda_j\ba_j\in\Kc_\bA$. Therefore
$\Kc_\bA$ contains the nontrivial line through $\bx$, and is nonpointed.
\end{proof}


\begin{corollary}[Linear independence of generators implies pointedness]
\label{cor:independent_generators_pointed}
Let $\bA=[\ba_1,\dots,\ba_m]^\top\in\Rb^{m\times t}$ have linearly independent
rows. Then $\Kc_\bA$ is pointed.
\end{corollary}
\begin{proof}
The rows of $\bA$ are nonzero. If $\Kc_\bA$ were nonpointed, then
Lemma~\ref{lem:nonpointed_dependence} would give a nonzero
$\blambda\succeq\bzero$ such that
$\bA^\top\blambda=\sum_{i=1}^m\lambda_i\ba_i=\bzero$, contradicting linear
independence of the rows.
\end{proof}


\subsection{Relative Interiors of Polyhedral Cones}
\label{sec:relative_interiors_polyhedral_cones}


\begin{lemma}
\label{lem:relative-interior-dual-cone}
Let $\Hc\subseteq\Rb^t$ be a polyhedral cone. Then
$\bq\in\relint(\Hc^*)$ if and only if 
\[
\bq^\top\bh=0
\quad\text{for every }\bh\in\lineality(\Hc),
\qquad \text{ and }\qquad
\bq^\top\bh>0
\quad\text{for every }
\bh\in\Hc\setminus\lineality(\Hc).
\]
\end{lemma}
\begin{proof}
By Lemma~\ref{lem:lineality_dual_orthogonal},
$\Ec:=\spann(\Hc^*)=\lineality(\Hc)^\perp$.

Suppose that $\bq\in\relint(\Hc^*)$. Since $\bq\in\Ec$,
$\bq^\top\bh=0$ for every $\bh\in\lineality(\Hc)$.
For any $\bh\in\Hc\setminus\lineality(\Hc)$, we have
$\bh\notin\Ec^\perp=\lineality(\Hc)$. Hence, there exists $\bv\in\Ec$ such that
$\bv^\top\bh>0$. Since $\bq\in\relint(\Hc^*)$,
$\bq-\epsilon\bv\in\Hc^*$ for sufficiently small $\epsilon>0$.
It follows that
\[
\bq^\top\bh\geq\epsilon\bv^\top\bh>0.
\]

Conversely, suppose that $\bq\in\lineality(\Hc)^\perp=\Ec$
and $\bq^\top\bh>0$ for every
$\bh\in\Hc\setminus\lineality(\Hc)$.
Choose a finite V-representation
$\Hc=\cone(\bh_1,\ldots,\bh_m)$ and let
$I:=\{i\in[m]:\bh_i\notin\lineality(\Hc)\}$. Then
\[
\Hc^*
=
\{\bu\in\Ec:\bu^\top\bh_i\geq0
\text{ for every }i\in I\}.
\]
Since $\bq^\top\bh_i>0$ for every $i\in I$ and $I$ is finite,
these inequalities remain strict in a neighborhood of $\bq$
in $\Ec$. Hence, $\bq\in\relint(\Hc^*)$.
\end{proof}


\begin{corollary}
\label{cor:relative-interior-restricted-dual}
Let $\bA\in\Rb^{m\times t}$ have no zero rows, and suppose that
$\Kc_{\bA}$ is pointed. Set $\Ec:=\rowspan(\bA)$. Then
\[
\relint(\Kc_{\bA}^*\cap\Ec)
=
\{\bv\in\Ec:\bA\bv\in\Rb_{++}^m\}.
\]
\end{corollary}

\begin{proof}
By Lemma~\ref{lem:cone_dim}, $\Ec=\spann(\Kc_{\bA})$.
The dual of $\Kc_{\bA}$ in $\Ec$ is
$\Kc_{\bA}^*\cap\Ec$. Applying
Lemma~\ref{lem:relative-interior-dual-cone} in $\Ec$ and using
pointedness, we obtain
\[
\bv\in\relint(\Kc_{\bA}^*\cap\Ec)
\quad\Longleftrightarrow\quad
\bv\in\Ec
\ \text{and}\
\bv^\top\bh>0
\quad\text{for every }
\bh\in\Kc_{\bA}\setminus\{\bzero\}.
\]
Since the rows of $\bA$ are nonzero and generate $\Kc_{\bA}$,
the strict positivity condition is equivalent to
$\bA\bv\gg\bzero$.
\end{proof}


\begin{lemma}[Relative interior of a finitely generated cone]
\label{lem:relative-interior-finitely-generated-cone}
Let $\bB\in\Rb^{s\times t}$.
If $s\geq1$, then
\begin{equation}
\label{eq:relative-interior-positive-coefficients}
\relint(\Kc_{\bB})
=
\{\bB^\top\blambda:	\blambda\in\Rb_{++}^s\}.
\end{equation}
If $s=0$, then $\relint(\Kc_{\bB})=\{\bzero\}$.
\end{lemma}

\begin{proof}
For $s\geq1$, we have $\Kc_{\bB}=\bB^\top\Rb_+^s$.
Since linear maps preserve relative interiors of convex sets,
\[
\relint(\Kc_{\bB})
=\bB^\top\relint(\Rb_+^s)
=\bB^\top\Rb_{++}^s.
\]
The case $s=0$ is immediate.
\end{proof}


\subsection{Faces, Tangent Cones, and Normal Cones}
\label{sec:polar_tangent_normal_cones}
\begin{definition}[Faces, facets, and vertices]
\label{def:polyhedral_faces}
Let $\Xc\subseteq\Rb^t$ be a nonempty polyhedron.
A nonempty subset $\Gc\subseteq\Xc$ is a \emph{face} of $\Xc$
if there exists $\bq\in\Rb^t$ such that
\[
\Gc=\operatorname*{arg\,max}_{\bx\in\Xc}\bq^\top\bx.
\]
We say that $\bq$ \emph{exposes} $\Gc$.
A face $\Gc$ is \emph{proper} if $\Gc\neq\Xc$ and is a
\emph{facet} if $\affdim(\Gc)=\affdim(\Xc)-1$.
A point $\bx\in\Xc$ is a \emph{vertex} if $\{\bx\}$ is a face
of $\Xc$.
\end{definition}


\begin{lemma}[Face stratification of a polyhedron]
\label{lem:polyhedral_face_stratification}
A nonempty polyhedron $\Xc\subseteq\Rb^t$ has finitely many faces.
Every $\bx\in\Xc$ belongs to the relative interior of a unique
face of $\Xc$. Moreover, this face is contained in every face
of $\Xc$ containing $\bx$.
\end{lemma}

\begin{proof}
Let $\Xc=\{\by\in\Rb^t:\bA\by\preceq\bb\}$ and fix
$\bx\in\Xc$. Let $\Ic(\bx):=\{i:\bA_{i,:}\bx=b_i\}$ denote
the set of inequalities active at $\bx$, and set
\[
\Gc_{\bx}:=
\{\by\in\Xc:\bA_{i,:}\by=b_i
\text{ for every }i\in\Ic(\bx)\}.
\]
Since each inequality $\bA_{i,:}\by\leq b_i$ holds throughout
$\Xc$, the sum of the inequalities indexed by $\Ic(\bx)$
holds with equality precisely on $\Gc_{\bx}$.
Thus, $\Gc_{\bx}$ is a face of $\Xc$.
If $\Ic(\bx)=\emptyset$, then $\Gc_{\bx}=\Xc$, which is
exposed by $\bzero$.

Every inequality active at $\bx$ holds with equality throughout
$\aff(\Gc_{\bx})$. All remaining inequalities are strict at
$\bx$ and, by finiteness, remain strict in a neighborhood of
$\bx$ in $\aff(\Gc_{\bx})$. Hence,
$\bx\in\relint(\Gc_{\bx})$.

Now let $\Gc$ be any face of $\Xc$ with $\bx\in\relint(\Gc)$,
and let $\Hc$ be any face of $\Xc$ containing $\bx$.
Choose $\bq$ exposing $\Hc$. For every $\by\in\Gc$, there exists
$\epsilon>0$ such that $\bx+\epsilon(\bx-\by)\in\Gc$.
Since $\bx$ maximizes $\bq^\top\bz$ over $\bz\in\Xc$,
\[
\bq^\top\by\leq\bq^\top\bx
\quad\text{and}\quad
\bq^\top\bigl(\bx+\epsilon(\bx-\by)\bigr)
\leq\bq^\top\bx.
\]
Together, these inequalities imply
$\bq^\top\by=\bq^\top\bx$, so $\by\in\Hc$.
Therefore, $\Gc\subseteq\Hc$.

In particular, any two faces containing $\bx$ in their relative
interiors must contain each other and hence coincide.
Finally, every nonempty face has a nonempty relative interior
and is therefore equal to $\Gc_{\bx}$ for some $\bx\in\Xc$.
Since there are only finitely many possible active sets
$\Ic(\bx)$, there are only finitely many faces.
\end{proof}

\begin{definition}[Tangent and normal cones]
\label{def:tangent_normal_cones}
Let $\Xc\subseteq\Rb^t$ be a nonempty closed convex set and let
$\bx\in\Xc$. The \emph{tangent cone} and \emph{normal cone}
of $\Xc$ at $\bx$ are, respectively,
\[
\Tc_{\Xc}(\bx):=\overline{\cone}(\Xc-\bx),
\qquad
\Nc_{\Xc}(\bx):=
\{\bq\in\Rb^t:\bq^\top(\by-\bx)\leq0
\text{ for every }\by\in\Xc\}.
\]
\end{definition}

Since $\bq^\top\bd\leq0$ for every $\bd\in\Xc-\bx$ if and
only if the same inequality holds for every
$\bd\in\overline{\cone}(\Xc-\bx)$, we have
$\Nc_{\Xc}(\bx)=\Tc_{\Xc}(\bx)^\circ$.


\begin{lemma}[Tangent and normal cones of a polyhedron]
\label{lem:polyhedral-tangent-normal-cones}
Let $\Xc=\{\by\in\Rb^t:\bA\by\preceq\bb\}$ be a nonempty
polyhedron. For $\bx\in\Xc$, let
$\Ic(\bx):=\{i:\bA_{i,:}\bx=b_i\}$ denote the set of
inequalities active at $\bx$. Then
\[
\begin{aligned}
\Tc_{\Xc}(\bx)
&=\cone(\Xc-\bx)
=\{\bd\in\Rb^t:\bA_{\Ic(\bx),:}\bd\preceq\bzero\},\\
\Nc_{\Xc}(\bx)
&=\Kc_{\bA_{\Ic(\bx),:}}.
\end{aligned}
\]
\end{lemma}

\begin{proof}
For every $\by\in\Xc$ and $i\in\Ic(\bx)$, we have
$\bA_{i,:}(\by-\bx)=\bA_{i,:}\by-b_i\leq0$.
Hence, $\bA_{\Ic(\bx),:}\bd\preceq\bzero$ for every
$\bd\in\cone(\Xc-\bx)$.

Conversely, suppose that $\bA_{\Ic(\bx),:}\bd\preceq\bzero$.
For every $i\in\Ic(\bx)$, we have
$\bA_{i,:}(\bx+\epsilon\bd)\leq b_i$ for all $\epsilon\geq0$.
For every $i\notin\Ic(\bx)$, the inequality
$\bA_{i,:}\bx<b_i$ is strict. Since there are finitely many
such inequalities, they remain strict at $\bx+\epsilon\bd$
for sufficiently small $\epsilon>0$. Thus,
$\bx+\epsilon\bd\in\Xc$, and consequently
$\bd\in\cone(\Xc-\bx)$.

It follows that $\cone(\Xc-\bx)$ is polyhedral and hence
closed, so $\Tc_{\Xc}(\bx)=\cone(\Xc-\bx)$.
Finally, since
$-\Tc_{\Xc}(\bx)=\Hc_{\bA_{\Ic(\bx),:}}$,
Proposition~\ref{prop:v_h_duality} gives
\[
\Nc_{\Xc}(\bx)
=\Tc_{\Xc}(\bx)^\circ
=(-\Tc_{\Xc}(\bx))^*
=\Kc_{\bA_{\Ic(\bx),:}}.
\qedhere
\]
\end{proof}


For a nonempty face $\Gc$ of a polyhedron $\Xc\subseteq\Rb^t$,
the \emph{normal cone} of $\Xc$ at $\Gc$ is
\[
\Nc_{\Xc}(\Gc)
:=
\left\{\bq\in\Rb^t:
\Gc\subseteq
\operatorname*{arg\,max}_{\by\in\Xc}\bq^\top\by\right\}.
\]
The collection of normal cones of all nonempty faces of $\Xc$
is the \emph{normal fan} of $\Xc$.


\begin{lemma}[Normal cones of faces of a polyhedron]
\label{lem:polytope_normal_cones}
Let $\Xc\subseteq\Rb^t$ be a nonempty polyhedron and let
$\Gc$ be a nonempty face of $\Xc$.
\begin{enumerate}
\item For every $\bx\in\relint(\Gc)$,
$\Nc_{\Xc}(\Gc)=\Nc_{\Xc}(\bx)$.

\item A vector $\bq$ exposes $\Gc$ if and only if
$\bq\in\relint(\Nc_{\Xc}(\Gc))$.

\item If $\Hc$ is a face of $\Xc$ and $\Hc\subseteq\Gc$, then
$\Nc_{\Xc}(\Gc)\subseteq\Nc_{\Xc}(\Hc)$.

\item If $\Xc=\{\by\in\Rb^t:\bA\by\preceq\bb\}$ and
$\Ic(\Gc)$ denotes the set of inequalities active throughout
$\Gc$, then
\begin{equation}
\label{eq:normal-cone-active-rows}
\Nc_{\Xc}(\Gc)=\Kc_{\bA_{\Ic(\Gc),:}}.
\end{equation}
\end{enumerate}
\end{lemma}

\begin{proof}
Fix $\bx\in\relint(\Gc)$. Since $\bx\in\Gc$,
$\Nc_{\Xc}(\Gc)\subseteq\Nc_{\Xc}(\bx)$.
Conversely, if $\bq\in\Nc_{\Xc}(\bx)$, then the maximizing
face of $\bq$ contains $\bx$ and hence contains $\Gc$ by
Lemma~\ref{lem:polyhedral_face_stratification}.
Thus, $\bq\in\Nc_{\Xc}(\Gc)$, proving the first claim.

To prove the second claim, we first show that
\[
\lineality(\Tc_{\Xc}(\bx))=\linear(\Gc).
\]
Since $\bx\in\relint(\Gc)$, for every $\bd\in\linear(\Gc)$
and sufficiently small $\epsilon>0$, both
$\bx+\epsilon\bd$ and $\bx-\epsilon\bd$ belong to $\Gc$.
Hence, $\bd,-\bd\in\Tc_{\Xc}(\bx)$.
Conversely, let $\bd\in\lineality(\Tc_{\Xc}(\bx))$.
By Lemma~\ref{lem:polyhedral-tangent-normal-cones},
$\Tc_{\Xc}(\bx)=\cone(\Xc-\bx)$, so
$\bx+\epsilon\bd,\bx-\epsilon\bd\in\Xc$ for sufficiently
small $\epsilon>0$. Since $\bx$ is the midpoint of these two
points and belongs to $\Gc$, both points must belong to $\Gc$.
Indeed, any linear functional exposing $\Gc$ attains its
maximum at their midpoint and therefore at both points.
Thus, $\bd\in\linear(\Gc)$.

By the first claim,
$\Nc_{\Xc}(\Gc)=\Tc_{\Xc}(\bx)^\circ
=(-\Tc_{\Xc}(\bx))^*$.
Applying Lemma~\ref{lem:relative-interior-dual-cone} to
$-\Tc_{\Xc}(\bx)$, we conclude that
$\bq\in\relint(\Nc_{\Xc}(\Gc))$ if and only if
$\bq\in\Nc_{\Xc}(\Gc)$ and
\[
\bq^\top\bd<0
\quad\text{for every }\bd\in
\Tc_{\Xc}(\bx)\setminus\linear(\Gc).
\]
Since $\Gc$ is a face,
$\Xc\cap\aff(\Gc)=\Gc$. Hence, for $\by\in\Xc$,
$\by-\bx\in\linear(\Gc)$ if and only if $\by\in\Gc$.
Moreover, every nonzero vector in $\Tc_{\Xc}(\bx)$ is a
positive multiple of $\by-\bx$ for some $\by\in\Xc$.
Thus, for $\bq\in\Nc_{\Xc}(\Gc)$, the strict inequality
above is equivalent to
$\bq^\top\by<\bq^\top\bx$ for every $\by\in\Xc\setminus\Gc$,
which is precisely the condition that $\bq$ exposes $\Gc$.

The third claim follows from the definition of the normal cone
of a face, since every linear functional maximized throughout
$\Gc$ is also maximized throughout $\Hc$.

Finally, every inequality active throughout $\Gc$ is active
at $\bx$. Conversely, if $i\in\Ic(\bx)$, then
$\{\by\in\Xc:\bA_{i,:}\by=b_i\}$ is a face of $\Xc$
containing $\bx$. By
Lemma~\ref{lem:polyhedral_face_stratification}, this face
contains $\Gc$. Thus, $\Ic(\bx)=\Ic(\Gc)$, and the first
claim together with
Lemma~\ref{lem:polyhedral-tangent-normal-cones} gives
\[
\Nc_{\Xc}(\Gc)
=\Nc_{\Xc}(\bx)
=\Kc_{\bA_{\Ic(\bx),:}}
=\Kc_{\bA_{\Ic(\Gc),:}}.
\qedhere
\]
\end{proof}


\subsection{Extreme Rays, Minimal V-Representations, and Simplicial Cones}

\begin{definition}[Extreme ray]
\label{def:extreme_ray}
Let $\Kc\subseteq\Rb^d$ be a convex cone. A nonzero vector
$\ba\in\Kc$ generates an \emph{extreme ray} of $\Kc$ if,
whenever $\ba=\bx+\by$ with $\bx,\by\in\Kc$, both
$\bx$ and $\by$ belong to $\Rb_+\ba$.
We denote the set of extreme rays of $\Kc$ by
$\ExtRays(\Kc)$, with the convention that
$\ExtRays(\{\bzero\})=\emptyset$.
\end{definition}

We use the convention that $\ExtRays(\{\bzero\})=\emptyset$.

\begin{definition}[Irredundant and cardinality-minimal V-representations]
\label{def:irredundant_cardinality_minimal_vrep}
A V-representation $\Kc=\cone(\ba_1,\ldots,\ba_n)$ is
\emph{irredundant} if
$\ba_i\notin\cone(\ba_j:j\neq i)$ for every $i\in[n]$.
It is \emph{cardinality-minimal} if no V-representation of
$\Kc$ uses fewer nonzero generators.
\end{definition}

\begin{lemma}[Extreme-ray representation of pointed polyhedral cones]
\label{lem:pointed_polyhedral_extreme_rays}
Let $\Kc\subseteq\Rb^d$ be a pointed polyhedral cone.
Then $\ExtRays(\Kc)$ is finite, and every V-representation
of $\Kc$ contains a nonzero generator on each extreme ray.
Moreover, if $\br_1,\ldots,\br_s$ are representatives of the
distinct extreme rays of $\Kc$, then
$\Kc=\cone(\br_1,\ldots,\br_s)$.
\end{lemma}

\begin{proof}
By the Minkowski--Weyl theorem, $\Kc$ admits a finite
V-representation. Let $\Kc=\cone(\ba_1,\ldots,\ba_n)$
be any such representation with nonzero generators.
For every extreme ray $\Rb_+\ba$ of $\Kc$, write
$\ba=\sum_{i=1}^n\lambda_i\ba_i$ with $\lambda_i\geq0$.
For each $i$ with $\lambda_i>0$, the decomposition
\[
\ba=\lambda_i\ba_i+\sum_{j\neq i}\lambda_j\ba_j
\]
and extremality of $\Rb_+\ba$ imply that
$\ba_i\in\Rb_+\ba$. Thus, every extreme ray contains at
least one generator, and $\ExtRays(\Kc)$ is finite.

Now choose a cardinality-minimal V-representation
$\Kc=\cone(\ba_1,\ldots,\ba_n)$ with nonzero generators.
We show that each $\ba_i$ generates an extreme ray.
Suppose that $\ba_i=\bx+\by$ with $\bx,\by\in\Kc$.
Write $\bx=\sum_{j=1}^n\alpha_j\ba_j$ and
$\by=\sum_{j=1}^n\beta_j\ba_j$ with
$\alpha_j,\beta_j\geq0$. Then
\[
(1-\alpha_i-\beta_i)\ba_i
=\sum_{j\neq i}(\alpha_j+\beta_j)\ba_j.
\]
If $\alpha_i+\beta_i<1$, then $\ba_i$ is a conic
combination of the remaining generators, contradicting
minimality. If $\alpha_i+\beta_i>1$, the generators admit
a nontrivial nonnegative dependence, contradicting
pointedness by Lemma~\ref{lem:nonpointed_dependence}.
Thus, $\alpha_i+\beta_i=1$, and the same lemma implies
that $\alpha_j=\beta_j=0$ for every $j\neq i$.
Hence, $\bx=\alpha_i\ba_i$ and $\by=\beta_i\ba_i$,
so $\ba_i$ generates an extreme ray.

Since every generator in this representation lies on an
extreme ray and every extreme ray contains a generator,
choosing one representative of each extreme ray generates
$\Kc$.
\end{proof}

\begin{lemma}[Irredundant V-representations of pointed cones]
\label{lem:minVrep_extrays_pointed}
Let $\Kc\subseteq\Rb^d$ be a pointed polyhedral cone.
A V-representation of $\Kc$ with nonzero generators is
irredundant if and only if it consists of exactly one
representative of each extreme ray of $\Kc$.
Consequently, every irredundant V-representation of $\Kc$
is cardinality-minimal and has $|\ExtRays(\Kc)|$ generators.
\end{lemma}

\begin{proof}
By Lemma~\ref{lem:pointed_polyhedral_extreme_rays},
every V-representation of $\Kc$ contains a representative
of each extreme ray, and one representative of each extreme
ray suffices to generate $\Kc$. Hence, any additional
generator is redundant. Conversely, if the representation
consists of exactly one representative of each extreme ray,
deleting any generator leaves an extreme ray without a
representative and thus changes the generated cone.
\end{proof}


Algorithm~\ref{alg:minimal_pointed_vrep} in
Section~\ref{sec:algorithmic_vrep_cones} computes an irredundant
V-representation of a pointed cone directly from any finite
V-representation.


\begin{definition}[Simplicial cone]
\label{def:simplicial_cone}
Let $\Kc\subseteq\Rb^d$ be a pointed polyhedral cone, and let
$\br_1,\dots,\br_s$ be representatives of the rays in $\ExtRays(\Kc)$. The
cone $\Kc$ is \emph{simplicial} if the vectors
$\br_1,\dots,\br_s$ are linearly independent. Equivalently,
$\Kc$ is simplicial if
\[
|\ExtRays(\Kc)|=\dim(\spann(\Kc)).
\]
\end{definition}

\begin{remark}[Exact generation versus containment]
A pointed polyhedral cone $\Kc$ of dimension $r$ requires
$|\ExtRays(\Kc)|$ generators for exact generation.
In contrast, every closed pointed convex cone of dimension
$r\geq1$ is contained in a simplicial cone generated by
$r$ linearly independent vectors in the same span.
See Lemma~\ref{lem:order-normalized-outer-simplicial-app}.
\end{remark}


\subsection{Lineality Decomposition}
\label{sec:lineality_decomposition}

\begin{proposition}[Canonical lineality decomposition]
\label{prop:decomposition_cone}
Let $\Kc\subseteq\Rb^t$ be a convex cone. Set
$\Tc:=\lineality(\Kc)$ and $\Kcpt:=\Kc\cap\Tc^\perp$.
Then $\Kcpt$ is pointed and every $\bx\in\Kc$ admits a unique
decomposition $\bx=\bu+\bv$ with $\bu\in\Tc$ and $\bv\in\Kcpt$.
We write
\[
\Kc=\Tc\oplus\Kcpt.
\]
Moreover, $\Kcpt$ is the unique cone $\Cc\subseteq\Tc^\perp$
satisfying $\Kc=\Tc+\Cc$.
\end{proposition}

\begin{proof}
Let $\bx\in\Kc$ and write its orthogonal decomposition as
$\bx=\bu+\bv$, with $\bu\in\Tc$ and $\bv\in\Tc^\perp$.
Since $\bu\in\lineality(\Kc)$, we have $-\bu\in\Kc$ and hence
$\bv=\bx-\bu\in\Kc$. Thus, $\bv\in\Kcpt$.
Conversely, every sum of an element of $\Tc$ and an element
of $\Kcpt$ belongs to $\Kc$, since $\Kc$ is closed under
addition. Uniqueness follows from the uniqueness of the
orthogonal decomposition.

If $\bv\in\lineality(\Kcpt)$, then
$\bv,-\bv\in\Kcpt\subseteq\Kc$, so $\bv\in\Tc$.
Since also $\bv\in\Tc^\perp$, we have $\bv=\bzero$.
Hence, $\Kcpt$ is pointed.

Finally, suppose that $\Kc=\Tc+\Cc$ for some cone
$\Cc\subseteq\Tc^\perp$. Since $\bzero\in\Tc$,
$\Cc\subseteq\Kc\cap\Tc^\perp=\Kcpt$.
Conversely, for any $\bx\in\Kcpt$, write $\bx=\bu+\bc$
with $\bu\in\Tc$ and $\bc\in\Cc$. Since
$\bx,\bc\in\Tc^\perp$, we have
$\bu=\bx-\bc\in\Tc\cap\Tc^\perp=\{\bzero\}$.
Thus, $\bx=\bc\in\Cc$, proving $\Cc=\Kcpt$.
\end{proof}


\begin{lemma}[Projection onto a lineality complement]
\label{lem:projection_lineality_subspace}
Let $\Kc\subseteq\Rb^t$ be a convex cone and let
$\Uc\subseteq\lineality(\Kc)$ be a linear subspace.
Then the orthogonal projection of $\Kc$ onto $\Uc^\perp$
satisfies
\[
\proj_{\Uc^\perp}\Kc=\Kc\cap\Uc^\perp.
\]
Consequently, if $\Kc=\Kc_{\bB}$ with
$\bB=[\bb_1,\ldots,\bb_m]^\top$ and
$\bB'=[\proj_{\Uc^\perp}\bb_1,\ldots,
\proj_{\Uc^\perp}\bb_m]^\top$, then
$\Kc_{\bB'}=\Kc\cap\Uc^\perp$.
\end{lemma}

\begin{proof}
Let $\bx\in\Kc$ and write
$\bx=\bu+\proj_{\Uc^\perp}\bx$ with $\bu\in\Uc$.
Since $\Uc\subseteq\lineality(\Kc)$, we have $-\bu\in\Kc$
and hence $\proj_{\Uc^\perp}\bx=\bx-\bu\in\Kc$.
Thus, $\proj_{\Uc^\perp}\Kc\subseteq\Kc\cap\Uc^\perp$.
The reverse inclusion follows from
$\proj_{\Uc^\perp}\bx=\bx$ for every $\bx\in\Kc\cap\Uc^\perp$.

Finally, by linearity of the projection,
\[
\Kc_{\bB'}
=\cone(\proj_{\Uc^\perp}\bb_1,\ldots,\proj_{\Uc^\perp}\bb_m)
=\proj_{\Uc^\perp}\Kc_{\bB}
=\Kc\cap\Uc^\perp.
\qedhere
\]
\end{proof}


\begin{remark}[Finite generation of the pointed component]
\label{rem:finite_generation_pointed_component}
If $\Kc$ is finitely generated, then so is its pointed
component $\Kcpt$. Indeed, applying
Lemma~\ref{lem:projection_lineality_subspace} with
$\Uc=\lineality(\Kc)$ shows that projecting the generators
of $\Kc$ onto $\lineality(\Kc)^\perp$ yields a
V-representation of $\Kcpt$.
\end{remark}


\subsection{Minimal V-Representations of Nonpointed Cones}

\begin{definition}
\label{def:positive_spanning}
A finite set $\{\bu_1,\dots,\bu_q\}\subseteq\Tc$ \emph{positively spans}
a linear space $\Tc$ if $\Tc=\cone(\bu_1,\dots,\bu_q)$.
\end{definition}

An $\ell$-dimensional linear space $\Tc$, with $\ell\geq1$,
cannot be positively spanned by fewer than $\ell+1$ nonzero
vectors~\cite[Thm.~3.8]{davis1954theory}.
Indeed, any spanning set of $\ell$ vectors is a basis of $\Tc$
and hence generates a pointed cone by
Corollary~\ref{cor:independent_generators_pointed}.
Conversely, if $\bu_1,\dots,\bu_\ell$ is a basis of $\Tc$ and
$\bu_0:=-\sum_{j=1}^\ell\bu_j$, then
$\bu_0,\bu_1,\dots,\bu_\ell$ positively span $\Tc$.


The preceding pointed result describes exact generation by extreme rays.
For nonpointed cones, the lineality space must also be generated conically,
which requires a positive spanning set.

\begin{lemma}
\label{lem:minVrep_nonpointed}
Let $\Kc\subseteq\Rb^d$ be a nonpointed polyhedral cone. Set
$\Tc:=\lineality(\Kc)$, let $\ell:=\dim(\Tc)$, and define
$\Kcpt:=\Kc\cap\Tc^\perp$. Let $s:=|\ExtRays(\Kcpt)|$. Then every
V-representation of $\Kc$ has at least $\ell+1+s$ nonzero generators, and this
bound is attainable. More precisely, if $\bu_0,\bu_1,\dots,\bu_\ell$ positively
span $\Tc$ and $\br_1,\dots,\br_s$ are representatives of the rays in
$\ExtRays(\Kcpt)$, then
\[
\Kc=\cone(\bu_0,\bu_1,\dots,\bu_\ell,\br_1,\dots,\br_s)
\]
is a cardinality-minimal V-representation of $\Kc$.
\end{lemma}

\begin{proof}
Let $\Kc=\cone(\ba_1,\dots,\ba_n)$ be any V-representation
with nonzero generators, and let
$\bv_i:=\proj_{\Tc^\perp}\ba_i$ for every $i\in[n]$.
By Lemma~\ref{lem:projection_lineality_subspace},
$\Kcpt=\cone(\bv_1,\dots,\bv_n)$.

Let $I_0:=\{i:\bv_i=\bzero\}$. We claim that
$\{\ba_i:i\in I_0\}$ positively spans $\Tc$.
Indeed, for any $\bu\in\Tc$, write
$\bu=\sum_i\lambda_i\ba_i$ with $\lambda_i\geq0$.
Projecting onto $\Tc^\perp$ gives
$\bzero=\sum_i\lambda_i\bv_i$.
Since $\Kcpt$ is pointed, each summand must be zero.
Otherwise, a nonzero summand would belong to
$\Kcpt\cap(-\Kcpt)$.
Thus, $\lambda_i=0$ for every $i\notin I_0$, and hence
$\Tc=\cone(\ba_i:i\in I_0)$.
It follows that $|I_0|\geq\ell+1$.

By Lemma~\ref{lem:pointed_polyhedral_extreme_rays},
each extreme ray of $\Kcpt$ contains at least one nonzero
projection $\bv_i$. Hence, at least $s$ generators have
nonzero projections, giving $n\geq\ell+1+s$.

The bound is achieved by choosing any basis
$\bu_1,\dots,\bu_\ell$ of $\Tc$, setting
$\bu_0:=-\sum_{j=1}^\ell\bu_j$, and taking one representative
$\br_1,\dots,\br_s$ of each extreme ray of $\Kcpt$.
The vectors $\bu_0,\bu_1,\dots,\bu_\ell$ positively span
$\Tc$, and $\br_1,\dots,\br_s$ generate $\Kcpt$.
Since $\Kc=\Tc\oplus\Kcpt$, their union generates $\Kc$
and has $\ell+1+s$ elements.
\end{proof}


\begin{corollary}[Minimum number of generators for exact cone generation]
\label{cor:min_generators_exact_cone}
Let $\Kc\subseteq\Rb^d$ be a polyhedral cone, and let $\mu(\Kc)$ denote the
minimum number of nonzero generators in a V-representation of $\Kc$. Then
\[
\mu(\Kc)=
\begin{cases}
0, & \Kc=\{\bzero\},\\
|\ExtRays(\Kc)|, & \Kc\neq\{\bzero\}\text{ and }\Kc\text{ is pointed},\\
\ell+1+|\ExtRays(\Kcpt)|, & \Kc\text{ is nonpointed},
\end{cases}
\]
where, in the nonpointed case,
$\Tc:=\lineality(\Kc)$, $\ell:=\dim(\Tc)$, and
$\Kcpt:=\Kc\cap\Tc^\perp$.
\end{corollary}

\begin{proof}
The case $\Kc=\{\bzero\}$ follows from the empty-generator convention.
If $\Kc$ is nonzero and pointed, the claim follows from
Lemma~\ref{lem:minVrep_extrays_pointed}. If $\Kc$ is nonpointed, the claim
follows from Lemma~\ref{lem:minVrep_nonpointed}.
\end{proof}


\subsection{Compact Bases and Strict Cone Separation}
\label{sec:compact_bases_separation}

Let $\Kc\subseteq\Rb^t$ be a nonzero pointed cone.
A convex set $\Bc\subseteq\Kc\setminus\{\bzero\}$ is a
\emph{base} of $\Kc$ if every nonzero vector in $\Kc$ is a
positive multiple of a unique point of $\Bc$.


\begin{lemma}[Compact bases of pointed polyhedral cones]
\label{lem:cone-base-generator-correspondence}
Let $\Kc\subseteq\Rb^t$ be a nonzero pointed polyhedral cone
and fix $\bw\in\relint(\Kc^*)$. For every nonzero polyhedral
cone $\Qc\subseteq\Kc$, define
\[
\Bc_{\Qc}:=\{\bq\in\Qc:\bw^\top\bq=1\}.
\]
Then $\Bc_{\Qc}$ is a compact polytope and a base of $\Qc$.
Moreover, for every $\bq\in\Qc\setminus\{\bzero\}$,
\begin{equation}
\label{eq:cone-base-relative-interior}
\bq\in\relint(\Qc)
\quad\Longleftrightarrow\quad
\frac{\bq}{\bw^\top\bq}\in\relint(\Bc_{\Qc}).
\end{equation}
The extreme rays of $\Qc$ correspond bijectively to the
vertices of $\Bc_{\Qc}$, and hence
\begin{equation}
\label{eq:cone-base-generator-count}
\mu(\Qc)=|\operatorname{vert}(\Bc_{\Qc})|.
\end{equation}
For any two nonzero polyhedral cones
$\Qc_1,\Qc_2\subseteq\Kc$,
\[
\begin{aligned}
\Qc_1\subseteq\Qc_2
&\quad\Longleftrightarrow\quad
\Bc_{\Qc_1}\subseteq\Bc_{\Qc_2},\\
\Qc_1\setminus\{\bzero\}\subseteq\relint(\Qc_2)
&\quad\Longleftrightarrow\quad
\Bc_{\Qc_1}\subseteq\relint(\Bc_{\Qc_2}).
\end{aligned}
\]
\end{lemma}


\begin{proof}
Since $\Kc$ is pointed,
Lemma~\ref{lem:relative-interior-dual-cone} gives
$\bw^\top\bq>0$ for every $\bq\in\Kc\setminus\{\bzero\}$.
Thus, for every nonzero $\bq\in\Qc$, the ray $\Rb_+\bq$
intersects $\Bc_{\Qc}$ at the unique point
$\bq/(\bw^\top\bq)$. Since $\Bc_{\Qc}$ is convex, it is a
base of $\Qc$.

Let $\br_1,\ldots,\br_s$ be representatives of the distinct
extreme rays of $\Qc$, normalized so that
$\bw^\top\br_i=1$ for every $i\in[s]$.
By Lemma~\ref{lem:pointed_polyhedral_extreme_rays},
$\Qc=\cone(\br_1,\ldots,\br_s)$.
For any $\bq=\sum_{i=1}^s\lambda_i\br_i$ with
$\lambda_i\geq0$, we have
$\bw^\top\bq=\sum_{i=1}^s\lambda_i$. Hence,
\[
\Bc_{\Qc}=\conv\{\br_1,\ldots,\br_s\},
\]
so $\Bc_{\Qc}$ is a compact polytope.

By Lemma~\ref{lem:relative-interior-finitely-generated-cone},
$\bq\in\relint(\Qc)$ if and only if $\bq$ admits a
representation $\bq=\sum_{i=1}^s\lambda_i\br_i$ with
$\lambda_i>0$ for every $i\in[s]$.
Similarly, $\relint(\Bc_{\Qc})$ consists of the convex
combinations of $\br_1,\ldots,\br_s$ with all coefficients
strictly positive. Indeed, $\Bc_{\Qc}$ is the image of the
standard simplex under the linear map
$\blambda\mapsto\sum_{i=1}^s\lambda_i\br_i$, and linear maps
preserve relative interiors of convex sets.
Since $\bw^\top\bq=\sum_{i=1}^s\lambda_i$, normalizing the
coefficients by $\bw^\top\bq$ proves
Eq.~\eqref{eq:cone-base-relative-interior}.

Every vertex of $\Bc_{\Qc}$ belongs to
$\{\br_1,\ldots,\br_s\}$. Conversely, if some $\br_i$ were
not a vertex, it would belong to the convex hull of the
remaining generators and hence to their conic hull.
This contradicts the irredundancy of the extreme-ray
representation established in
Lemma~\ref{lem:minVrep_extrays_pointed}.
Thus, the vertices of $\Bc_{\Qc}$ are precisely
$\br_1,\ldots,\br_s$, and
Eq.~\eqref{eq:cone-base-generator-count} follows from
Corollary~\ref{cor:min_generators_exact_cone}.

Finally, $\Qc_1\subseteq\Qc_2$ implies
$\Bc_{\Qc_1}\subseteq\Bc_{\Qc_2}$ by definition.
The converse follows by taking conic hulls, since
$\Qc_j=\cone(\Bc_{\Qc_j})$ for $j=1,2$.
Similarly, by Eq.~\eqref{eq:cone-base-relative-interior},
a nonzero vector in $\Qc_1$ belongs to $\relint(\Qc_2)$
if and only if its normalization belongs to
$\relint(\Bc_{\Qc_2})$. Since the normalized nonzero vectors
in $\Qc_1$ constitute $\Bc_{\Qc_1}$, the second equivalence
follows.
\end{proof}

\begin{lemma}[Strict cone separation modulo lineality]
\label{lem:polyhedral-strict-separation}
Let $\Dc,\Hc\subseteq\Rb^t$ be polyhedral cones. Then
\begin{equation}
\label{eq:polyhedral-strict-separation}
\Dc\cap\bigl(\Hc\setminus\lineality(\Hc)\bigr)
=\varnothing
\quad\Longleftrightarrow\quad
\Dc^\circ\cap\relint(\Hc^*)\neq\varnothing.
\end{equation}
\end{lemma}

\begin{proof}
Suppose that $\bq\in\Dc^\circ\cap\relint(\Hc^*)$.
Then $\bq^\top\bd\leq0$ for every $\bd\in\Dc$, whereas
Lemma~\ref{lem:relative-interior-dual-cone} gives
$\bq^\top\bh>0$ for every
$\bh\in\Hc\setminus\lineality(\Hc)$.
Hence, $\Dc\cap(\Hc\setminus\lineality(\Hc))=\varnothing$.

Conversely, set $\Lc:=\lineality(\Hc)$ and suppose that
$\Dc\cap(\Hc\setminus\Lc)=\varnothing$.
If $\Hc=\Lc$, then $\Hc^*=\Lc^\perp$, so
$\bzero\in\Dc^\circ\cap\relint(\Hc^*)$.

Suppose now that $\Hc\neq\Lc$.
By Proposition~\ref{prop:decomposition_cone},
\[
\Hc=\Lc\oplus(\Hc\cap\Lc^\perp),
\]
where $\Hc\cap\Lc^\perp$ is a nonzero pointed polyhedral cone.
Choose a compact convex base $\Bc$ of $\Hc\cap\Lc^\perp$
as in Lemma~\ref{lem:cone-base-generator-correspondence}.

We claim that $(\Dc+\Lc)\cap\Bc=\varnothing$.
Indeed, if $\bd+\bu\in\Bc$ for some $\bd\in\Dc$ and
$\bu\in\Lc$, then $\bd=(\bd+\bu)-\bu\in\Hc$ since
$\Bc\subseteq\Hc$ and $-\bu\in\Hc$.
Moreover, $\bd\notin\Lc$ since
$\bd+\bu\in\Lc^\perp\setminus\{\bzero\}$.
This contradicts $\Dc\cap(\Hc\setminus\Lc)=\varnothing$.

Since $\Dc+\Lc$ is a polyhedral cone, it is closed.
Strong separation of $\Dc+\Lc$ and the compact convex set
$\Bc$ gives $\bq\in\Rb^t$ such that
\[
\sup_{\bd\in\Dc+\Lc}\bq^\top\bd
<
\inf_{\bh\in\Bc}\bq^\top\bh.
\]
The supremum on the left is zero, since $\Dc+\Lc$ is a cone
containing $\bzero$ and any strictly positive value could be
made arbitrarily large by scaling.
Consequently, $\bq\in\Dc^\circ$ and $\bq\in\Lc^\perp$,
since both $\bu$ and $-\bu$ belong to $\Dc+\Lc$ for every
$\bu\in\Lc$.

Finally, every $\bh\in\Hc\setminus\Lc$ can be written as
$\bh=\bu+\lambda\bv$ with $\bu\in\Lc$, $\lambda>0$, and
$\bv\in\Bc$. Hence,
$\bq^\top\bh=\lambda\bq^\top\bv>0$.
Since $\bq\in\Lc^\perp$,
Lemma~\ref{lem:relative-interior-dual-cone} gives
$\bq\in\relint(\Hc^*)$, completing the proof.
\end{proof}


\subsection{Algorithmic Remarks for V-Represented Cones}
\label{sec:algorithmic_vrep_cones}

The preceding results are geometric. This subsection describes algorithms for pruning pointed
V-representations, testing pointedness, and computing the
lineality decomposition of a polyhedral cone given by a finite
V-representation. These procedures use only linear feasibility
and standard linear algebra.


\subsubsection{Pruning Pointed V-Representations}
\label{sec:pruning_pointed_vrep}

Let $\bA=[\ba_1,\dots,\ba_m]^\top$ be a V-representation
of a pointed polyhedral cone. A row $\ba_i^\top$ is redundant
if $\ba_i\in\cone\{\ba_j:j\in[m]\setminus\{i\}\}$.
Algorithm~\ref{alg:minimal_pointed_vrep} repeatedly deletes
redundant rows until the remaining V-representation is
irredundant.

\begin{algorithm}[h]
\caption{$\MinimalPointedVRep$}
\label{alg:minimal_pointed_vrep}

\KwIn{A matrix
$\bA=[\ba_1,\dots,\ba_m]^\top\in\Rb^{m\times t}$ with nonzero rows
such that $\Kc_{\bA}$ is pointed}

\KwOut{A submatrix $\bR$ containing one representative of each extreme
ray of $\Kc_{\bA}$}

\BlankLine

$I\gets[m]$\;

\While{there exists $i\in I$ such that
$\ba_i\in\cone\{\ba_j:j\in I\setminus\{i\}\}$}{
    Choose any such $i$\;
    $I\gets I\setminus\{i\}$\;
}

$\bR\gets\bA_{I,:}$\;

\Return{$\bR$}\;

\end{algorithm}

The redundancy test for $i\in I$ is the linear feasibility problem
\[
\ba_i
=
\sum_{j\in I\setminus\{i\}}\lambda_j\ba_j,
\qquad
\lambda_j\geq0.
\]

\begin{theorem}[Correctness and complexity of
$\MinimalPointedVRep$]
\label{thm:minimal_pointed_vrep_correct}
Let $\bA\in\Rb^{m\times t}$ have nonzero rows and suppose
that $\Kc_{\bA}$ is pointed.
Algorithm~\ref{alg:minimal_pointed_vrep} terminates and returns
a submatrix $\bR$ such that $\Kc_{\bR}=\Kc_{\bA}$.
The rows of $\bR$ form an irredundant V-representation of
$\Kc_{\bA}$ and contain exactly one representative of each
extreme ray. In particular, $\bR$ has
$|\ExtRays(\Kc_{\bA})|$ rows, independently of the order of
deletion. 

The algorithm solves at most $m^2$ linear feasibility problems,
each with at most $m-1$ nonnegative variables and $t$ equality
constraints.
\end{theorem}

\begin{proof}
Each deletion preserves the generated cone, since the deleted
row is a conic combination of the remaining rows.
The algorithm terminates after at most $m$ deletions,
and at termination no remaining row belongs to the cone
generated by the other remaining rows.
Thus, $\Kc_{\bR}=\Kc_{\bA}$ and the returned V-representation
is irredundant.

Since $\Kc_{\bA}$ is pointed,
Lemma~\ref{lem:minVrep_extrays_pointed} implies that the rows
of $\bR$ contain exactly one representative of each extreme
ray, regardless of the order of deletion.
If several input rows lie on the same extreme ray, the
particular representative retained may depend on the deletion
order.

Each redundancy test is a linear feasibility problem with at
most $m-1$ nonnegative variables and $t$ equality constraints.
A direct implementation performs at most $m$ scans of at most
$m$ rows and hence solves at most $m^2$ such feasibility
problems. 
\end{proof}


\subsubsection{Testing Pointedness}
\label{sec:testing_pointedness}

The next algorithm tests pointedness by checking for a nontrivial
nonnegative dependence among the generators.

\begin{algorithm}[!htbp]
\caption{Pointedness test for $\Kc_\bA$}
\label{alg:is_cone_pointed}
\KwIn{$\bA=[\ba_1,\dots,\ba_m]^\top\in\Rb^{m\times t}$ with no zero rows}
\KwOut{Either \textsc{Pointed}, or \textsc{Nonpointed} with a certificate
$\blambda^\ast$}

Solve \eqref{eq:lp_pointed}:
\begin{equation}
\tag{LP-1}
\label{eq:lp_pointed}
\begin{aligned}
\text{find }  \blambda\in\Rb^m \qquad 
\text{s.t. }&
\bA^\top\blambda=\bzero,\qquad
\blambda\succeq\bzero,\qquad
\blambda^\top\bone=1 .
\end{aligned}
\end{equation}

\lIf{\eqref{eq:lp_pointed} is feasible with solution $\blambda^\ast$}
{\Return{\textsc{Nonpointed} with certificate $\blambda^\ast$}}
\Return{\textsc{Pointed}}\;
\end{algorithm}

\begin{lemma}[Correctness and complexity of the pointedness test]
\label{lem:pointedness_test_correct}
Let $\bA=[\ba_1,\dots,\ba_m]^\top\in\Rb^{m\times t}$ have no zero rows.
Algorithm~\ref{alg:is_cone_pointed} returns \textsc{Pointed} if and only if
$\Kc_\bA$ is pointed. If it returns \textsc{Nonpointed}, then the returned
certificate $\blambda^\ast$ satisfies
$\bA^\top\blambda^\ast=\bzero$,
$\blambda^\ast\succeq\bzero$, and
$(\blambda^\ast)^\top\bone=1$. The algorithm solves one linear feasibility problem with $m$
nonnegative variables and $t+1$ equality constraints.
\end{lemma}

\begin{proof}
By Lemma~\ref{lem:nonpointed_dependence}, $\Kc_\bA$ is nonpointed if and only
if there is a nonzero $\blambda\succeq\bzero$ with
$\bA^\top\blambda=\bzero$. Since every such vector satisfies
$\blambda^\top\bone>0$, this condition is equivalent, after rescaling, to
feasibility of \eqref{eq:lp_pointed}. Thus the algorithm returns
\textsc{Pointed} exactly when $\Kc_\bA$ is pointed, and the certificate claim
follows from the constraints of \eqref{eq:lp_pointed}. The complexity claim follows directly from
Eq.~\eqref{eq:lp_pointed}.
\end{proof}


\subsubsection{Computing the Lineality Decomposition}
\label{sec:computing_lineality_decomposition}

Algorithm~\ref{alg:cone_lineality_decomposition} computes the canonical
lineality decomposition of a cone given by a finite V-representation. It
repeatedly identifies lineality directions through a nontrivial
nonnegative dependence and projects the residual generators onto the
orthogonal complement of the accumulated lineality space.

\begin{algorithm}[!htbp]
\caption{$\textsc{LinealityDecomposition}(\bA)$}
\label{alg:cone_lineality_decomposition}
\KwIn{$\bA=[\ba_1,\dots,\ba_m]^\top\in\Rb^{m\times t}$ with no zero rows}
\KwOut{Matrices $\bL$ and $\bP$ such that, with
$\Tc:=\rowspan(\bL)$, one has
$\Tc=\lineality(\Kc_\bA)$ and
$\Kc_\bP=\Kc_\bA\cap\Tc^\perp$. The matrix $\bP$ is either empty or
has no zero rows, and $\Kc_\bP$ is pointed.}

Initialize $\round{\bL}{0}\gets[\,]$ and $\round{\bP}{0}\gets\bA$\;
Set $\ell\gets0$\;

\While{true}{
Delete zero rows from $\round{\bP}{\ell}$ and relabel the remaining rows\;
\lIf{$\round{\bP}{\ell}$ has no rows}{\textbf{break}}

Let $m_\ell$ be the number of rows of $\round{\bP}{\ell}$\;
Solve \eqref{eq:lp_lineality_decomp}:
\begin{equation}
\tag{LP-2}
\label{eq:lp_lineality_decomp}
\begin{aligned}
\text{find }  \balpha\in\Rb^{m_\ell} \qquad 
\text{s.t. }&
(\round{\bP}{\ell})^\top\balpha=\bzero,\qquad
\balpha\succeq\bzero,\qquad
\balpha^\top\bone=1 .
\end{aligned}
\end{equation}

\lIf{\eqref{eq:lp_lineality_decomp} is infeasible}{\textbf{break}}

Let $\balpha^\ast$ be a feasible solution and set
$I_\ell:=\{i\in[m_\ell]:\alpha_i^\ast>0\}$\;

Set
\[
\round{\bL}{\ell+1}
\gets
\begin{bmatrix}
\round{\bL}{\ell}\\
\round{\bP}{\ell}_{I_\ell,:}
\end{bmatrix}.
\]

Let $\bZ_\ell$ have orthonormal columns spanning
$\rowspan(\round{\bL}{\ell+1})$\tcp*[r]{see Remark~\ref{rem:basis_accumulated_row_space}}

Set
\[
\round{\bP}{\ell+1}
\gets
\round{\bP}{\ell}(\bI-\bZ_\ell\bZ_\ell^\top).
\]

Set $\ell\gets\ell+1$\;
}

\Return{$\bL\gets\round{\bL}{\ell}$ and
$\bP\gets\round{\bP}{\ell}$}\;
\end{algorithm}

\begin{remark}
\label{rem:basis_accumulated_row_space}
The matrix $\bZ_\ell$ in
Algorithm~\ref{alg:cone_lineality_decomposition} must have
orthonormal columns spanning
$\rowspan(\round{\bL}{\ell+1})$.
Such a matrix can be obtained from a compact SVD or a
rank-revealing QR factorization of
$(\round{\bL}{\ell+1})^\top$.
In particular, if
$\round{\bL}{\ell+1}=\bU_r\bSigma_r\bV_r^\top$
is a compact SVD, then the columns of $\bV_r$ form an
orthonormal basis of $\rowspan(\round{\bL}{\ell+1})$,
so one may take $\bZ_\ell=\bV_r$.
\end{remark}

\begin{remark}
\label{rem:cone_decomposition_geometric}
Algorithm~\ref{alg:cone_lineality_decomposition} iteratively extracts the
maximal linear subspace contained in $\Kc_\bA$. A feasible nonnegative
dependence identifies directions in the current residual lineality space; the
projection step removes those directions from the residual generators. The
process stops exactly when the residual cone is pointed.
\end{remark}

\begin{theorem}
\label{thm:cone_lineality_decomposition_correct}
Let $\bA=[\ba_1,\dots,\ba_m]^\top\in\Rb^{m\times t}$ have
no zero rows, and let Algorithm~\ref{alg:cone_lineality_decomposition}
return $(\bL,\bP)$. Define $\Tc:=\rowspan(\bL)$.
Then the algorithm terminates after at most $t$ feasible
iterations, the returned matrix $\bP$ is either empty or has
no zero rows, and
\[
\Tc=\lineality(\Kc_\bA),
\qquad
\Kc_\bP=\Kc_\bA\cap\Tc^\perp.
\]
Consequently, $\Kc_\bP$ is pointed and
$\Kc_\bA=\Tc\oplus\Kc_\bP$.

The algorithm solves at most $t+1$ linear feasibility problems,
each with at most $m$ nonnegative variables and $t+1$ equality
constraints, and can be implemented using $O(mt^3)$ additional
arithmetic operations.
\end{theorem}
\begin{proof}
Let $\Tc_\ell:=\rowspan(\round{\bL}{\ell})$. We prove by induction that,
after zero rows are removed at the beginning of iteration $\ell$,
\[
\Tc_\ell\subseteq\lineality(\Kc_\bA),
\qquad
\Kc_{\round{\bP}{\ell}}=\Kc_\bA\cap\Tc_\ell^\perp .
\]
The claim is immediate for $\ell=0$. 
Suppose that the claim holds at iteration $\ell$ and that
Eq.~\eqref{eq:lp_lineality_decomp} admits a feasible solution.
For each $i\in I_\ell$,
\[
-\bp_i
=
\sum_{j\neq i}\frac{\alpha_j^\ast}{\alpha_i^\ast}\bp_j
\in \Kc_{\round{\bP}{\ell}},
\]
where $\bp_i$ denotes the $i$th row of $\round{\bP}{\ell}$. Since
$\bp_i\in\Kc_{\round{\bP}{\ell}}$, every row indexed by $I_\ell$ lies in
$\lineality(\Kc_{\round{\bP}{\ell}})$, and hence in
$\lineality(\Kc_\bA)$. Therefore
$\Tc_{\ell+1}\subseteq\lineality(\Kc_\bA)$.

Let
$\Sc_\ell:=\rowspan(\round{\bP}{\ell}_{I_\ell,:})$. Then
$\Sc_\ell\subseteq\lineality(\Kc_{\round{\bP}{\ell}})$. Since the rows of
$\round{\bP}{\ell}$ lie in $\Tc_\ell^\perp$, projection onto
$\Tc_{\ell+1}^\perp$, with
$\Tc_{\ell+1}=\Tc_\ell+\Sc_\ell$, is the same on these rows as removing the
component in $\Sc_\ell$. Since $\Sc_\ell\subseteq\Tc_\ell^\perp$, the sum
$\Tc_{\ell+1}=\Tc_\ell\oplus\Sc_\ell$ is orthogonal. Lemma~\ref{lem:projection_lineality_subspace} gives
\[
\Kc_{\round{\bP}{\ell+1}}
=
\Kc_{\round{\bP}{\ell}}\cap\Sc_\ell^\perp
=
\Kc_\bA\cap\Tc_{\ell+1}^\perp .
\]
Thus the invariant is preserved.

At each feasible iteration, $I_\ell$ is nonempty and its rows are nonzero.
Moreover, the rows of $\round{\bP}{\ell}$ lie in $\Tc_\ell^\perp$, so any
nonzero row added to $\round{\bL}{\ell}$ is outside $\Tc_\ell$. Hence
$\dim(\Tc_{\ell+1})>\dim(\Tc_\ell)$. Since $\dim(\Tc_\ell)\le t$, there can
be at most $t$ feasible iterations.

At termination, zero rows have just been removed from the current residual
matrix. Hence, the returned matrix $\bP$ is either empty or has no zero
rows. If $\bP$ is empty, then $\Kc_\bP=\{\bzero\}$ is pointed. 
Otherwise, Eq.~\eqref{eq:lp_lineality_decomp} is infeasible
for the final residual matrix $\bP$.
In the latter case, Lemma~\ref{lem:nonpointed_dependence}
implies that $\Kc_\bP$ is pointed. The invariant gives
$\Kc_\bP=\Kc_\bA\cap\Tc^\perp$ and
$\Tc\subseteq\lineality(\Kc_\bA)$. If
$\bu\in\lineality(\Kc_\bA)$, decompose
$\bu=\bu_\Tc+\bu_\perp$ with $\bu_\Tc\in\Tc$ and
$\bu_\perp\in\Tc^\perp$. Since $\bu_\Tc\in\lineality(\Kc_\bA)$, also
$\bu_\perp\in\lineality(\Kc_\bA)$. Thus
$\bu_\perp,-\bu_\perp\in\Kc_\bA\cap\Tc^\perp=\Kc_\bP$. Pointedness of
$\Kc_\bP$ gives $\bu_\perp=\bzero$, so $\bu\in\Tc$. Therefore
$\Tc=\lineality(\Kc_\bA)$. The decomposition
$\Kc_\bA=\Tc+\Kc_\bP$ follows from
Proposition~\ref{prop:decomposition_cone}.

Finally, the algorithm solves at most $t+1$ linear feasibility
problems, including at most one infeasible instance of
Eq.~\eqref{eq:lp_lineality_decomp}. Each problem has at most
$m$ nonnegative variables and $t+1$ equality constraints.

Every residual row appended to $\round{\bL}{\ell}$ is
projected to zero in the same iteration and removed at the
beginning of the next iteration. Hence, the accumulated
matrix and the residual matrix each have at most $m$ rows
throughout the algorithm. Computing an orthonormal basis
of the accumulated row space by QR factorization requires
$O(mt^2)$ arithmetic operations. The projection update
$\round{\bP}{\ell+1}
=\round{\bP}{\ell}
-(\round{\bP}{\ell}\bZ_\ell)\bZ_\ell^\top$
also requires $O(mt^2)$ arithmetic operations.
Since there are at most $t$ feasible iterations, the total
number of arithmetic operations outside the linear feasibility
problems is $O(mt^3)$.
\end{proof}

We conclude with a computational caveat concerning conversion between
V- and H-representations.

\begin{remark}[Representation conversion]
For a pointed polyhedral cone, converting an H-representation
to a minimal V-representation amounts to enumerating its
extreme rays. For a nonpointed cone, one must additionally
account for its lineality space, as described in
Corollary~\ref{cor:min_generators_exact_cone}.
The reverse conversion involves facet enumeration in the
span of the cone.

In either direction, the output representation may be
exponentially larger than the input. Consequently, explicit
conversion cannot, in general, be performed in time polynomial
in the input size alone. For standard algorithms and a discussion
of their complexity, see~\cite{avis1995good,fukuda1995double,avis1991pivoting}.
\end{remark}

\section{Proofs and Algorithms for Exact Improvement}

\subsection{Unrestricted Linear Design}
\label{app:improvement-linear}

\paragraph{Row-space reduction.}

\begin{lemma}
\label{lem:rowspace_reduction}
Let $\bS\in\Rb^{s\times d}$ satisfy
$\Kc_{\bC\bZ}\subseteq\Kc_{\bS\bZ}$. Then there exists
$\widehat{\bS}\in\Rb^{s\times d}$ such that
$\Kc_{\bC\bZ}\subseteq\Kc_{\widehat{\bS}\bZ}$ and
$\rowspan(\widehat{\bS}\bZ)
\subseteq\rowspan(\bC\bZ)$. Consequently, the minimum defining
$\sCont(\Fc,\Cc;\mathsf{lin})$ may be restricted to score matrices
satisfying
$\rowspan(\bS\bZ)\subseteq\rowspan(\bC\bZ)$.
\end{lemma}

\begin{proof}
By the finite-cone containment criterion, there exists
$\bLambda\in\Rb_+^{m\times s}$ such that
$\bC\bZ=\bLambda\bS\bZ$. Let $\bP$ be the orthogonal projector onto
$\rowspan(\bC\bZ)$, and set
$\widehat{\bS}:=\bS\bZ\bP\bZ^\dagger$. Since
$\bZ^\dagger\bZ=\bI_t$, one has
$\widehat{\bS}\bZ=\bS\bZ\bP$, and hence
$\rowspan(\widehat{\bS}\bZ)
\subseteq\rowspan(\bC\bZ)$. Moreover,
$\bC\bZ\bP=\bC\bZ$, so
$\bC\bZ=\bLambda\bS\bZ\bP
=\bLambda\widehat{\bS}\bZ$. The cone-containment criterion therefore
gives
$\Kc_{\bC\bZ}\subseteq\Kc_{\widehat{\bS}\bZ}$.
Since $\widehat{\bS}$ has $s$ rows, the final claim follows.
\end{proof}


\paragraph{Weaker conditions for cone-containment necessity.}
The relative-interior assumption in
Proposition~\ref{prop:improvement-cone-containment} is sufficient but
not necessary. The following result identifies weaker conditions based
only on the score-improving directions realized by $\Fc$.

\begin{proposition}[Ray-richness conditions]
\label{prop:improvement-ray-richness}
Let $S(\bff)=\bS\bff$ satisfy the exact improvement objective. If
\begin{equation}
\label{eq:score-dependent-conic-richness}
\Hc_{\bS\bZ}
=
\overline{\cone\!\left(
\Dc\cap\Hc_{\bS\bZ}
\right)},
\end{equation}
then
$\Hc_{\bS\bZ}\subseteq\Hc_{\bC\bZ}$, equivalently
$\Kc_{\bC\bZ}\subseteq\Kc_{\bS\bZ}$.

In particular, condition~\eqref{eq:score-dependent-conic-richness}
holds if every nonzero ray of $\Hc_{\bS\bZ}$ intersects $\Dc$; that is,
if, for every
$\bx\in\Hc_{\bS\bZ}\setminus\{\bzero\}$, there exists $\alpha>0$ such
that $\alpha\bx\in\Dc$. Consequently, cone containment is necessary for
every exact-improvement score if every nonzero ray of $\Rb^t$
intersects $\Dc$.
\end{proposition}

\begin{proof}
Proposition~\ref{prop:movement_improvement} gives
$\Dc\cap\Hc_{\bS\bZ}\subseteq\Hc_{\bC\bZ}$. Since
$\Hc_{\bC\bZ}$ is a closed convex cone, it contains the closed conic
hull of this set. Under
\eqref{eq:score-dependent-conic-richness}, this yields
$\Hc_{\bS\bZ}\subseteq\Hc_{\bC\bZ}$. Cone duality gives the equivalent
row-cone containment.

Suppose now that every nonzero ray of $\Hc_{\bS\bZ}$ intersects
$\Dc$. For any
$\bx\in\Hc_{\bS\bZ}\setminus\{\bzero\}$, choose $\alpha>0$ such that
$\alpha\bx\in\Dc$. Since $\Hc_{\bS\bZ}$ is a cone,
$\alpha\bx\in\Dc\cap\Hc_{\bS\bZ}$, and hence
$\bx\in\cone(\Dc\cap\Hc_{\bS\bZ})$. The reverse inclusion is immediate,
so~\eqref{eq:score-dependent-conic-richness} holds without taking the
closure.

Finally, if every nonzero ray of $\Rb^t$ intersects $\Dc$, then the
preceding ray condition holds for every reduced score-improvement cone.
\end{proof}

The relative-interior assumption used in
Proposition~\ref{prop:improvement-cone-containment} implies the final
score-independent condition because it ensures that $\Dc$ contains a
neighborhood of the origin. The ray-richness condition is weaker: it
requires $\Dc$ to reach every reduced direction, but not to contain a
uniform neighborhood of $\bzero$.



\paragraph{The box LP and interior dual bases.}
\label{app:box-lp-interior-basis}

We first prove the pointedness certificate used by
Algorithm~\ref{alg:interior_dual_basis}.

\begin{proof}[Proof of Lemma~\ref{lem:LP_boxed_interior}]
For fixed $\bx\in[-1,1]^m$, the largest feasible value of $\delta$ is
$\min_{i\in[m]}(\bA\bA^\top\bx)_i$. Hence, an optimal solution exists
by continuity and compactness. Since $(\bzero,0)$ is feasible,
$\delta^\star\geq0$.

Suppose first that $\delta^\star>0$, and set
$\bv_0:=\bA^\top\bx^\star$. Then
$\bv_0\in\rowspan(\bA)$ and
$\bA\bv_0=\bA\bA^\top\bx^\star
\succeq\delta^\star\bone\gg\bzero$.
Since
$\Kc_{\bA}^*\cap\rowspan(\bA)
=\{\bv\in\rowspan(\bA):\bA\bv\succeq\bzero\}$,
strict satisfaction of its defining inequalities gives
$\bv_0\in
\relint\!\bigl(\Kc_{\bA}^*\cap\rowspan(\bA)\bigr)$.

To prove pointedness, let
$\bu\in\Kc_{\bA}\cap(-\Kc_{\bA})$. Write
$\bu=\bA^\top\balpha$ and
$-\bu=\bA^\top\bbeta$ for some
$\balpha,\bbeta\succeq\bzero$. Then
$0=(\balpha+\bbeta)^\top\bA\bv_0$. Because
$\bA\bv_0\gg\bzero$ and
$\balpha+\bbeta\succeq\bzero$, this implies
$\balpha+\bbeta=\bzero$, and hence $\bu=\bzero$. Thus,
$\Kc_{\bA}$ is pointed.

Conversely, suppose that $\Kc_{\bA}$ is pointed. By Gordan's theorem
of alternatives
\cite[Prop.~5.6.1]{Bertsekas2009}, originally due to Gordan
\cite{Gordan1873}, either there exists $\bh\in\Rb^t$ such that
$\bA\bh\gg\bzero$, or there exists
$\blambda\in\Rb_+^m\setminus\{\bzero\}$ such that
$\bA^\top\blambda=\bzero$. The second alternative is excluded by
Lemma~\ref{lem:nonpointed_dependence}, because $\bA$ has no zero rows
and $\Kc_{\bA}$ is pointed. Hence, some $\bh\in\Rb^t$ satisfies
$\bA\bh\gg\bzero$.

Let $\bh_\parallel$ be the orthogonal projection of $\bh$ onto
$\rowspan(\bA)$. Since $\bA$ vanishes on
$\rowspan(\bA)^\perp$, one has
$\bA\bh_\parallel=\bA\bh\gg\bzero$. Write
$\bh_\parallel=\bA^\top\bz$ for some $\bz\in\Rb^m$, and set
$\bx:=\bz/\max\{1,\lVert\bz\rVert_\infty\}$. Then
$-\bone\preceq\bx\preceq\bone$ and
$\bA\bA^\top\bx\gg\bzero$. Therefore,
$\delta:=\min_{i\in[m]}(\bA\bA^\top\bx)_i>0$, and
$(\bx,\delta)$ is feasible in~\eqref{eq:LP_find_interior}. Hence,
$\delta^\star\geq\delta>0$.
\end{proof}


We next prove the guarantee of the interior-dual-basis routine.

\begin{proof}[Proof of Proposition~\ref{prop:interior-dual-basis}]
By Lemma~\ref{lem:LP_boxed_interior},
$\delta^\star>0$ if and only if $\Kc_{\bA}$ is pointed. Since
Algorithm~\ref{alg:interior_dual_basis} returns $\FAIL$ exactly when
$\delta^\star\leq0$, the failure claim follows.

Suppose that $\Kc_{\bA}$ is pointed. Set
$\bv_0:=\bA^\top\bx^\star$. The LP constraints give
$\bA\bv_0\succeq\delta^\star\bone\gg\bzero$. Let
$\bw_1,\ldots,\bw_r$ be the basis of $\rowspan(\bA)$ chosen by the
algorithm. Each $\bv_k=\bw_k+t_k\bv_0$ belongs to
$\rowspan(\bA)$, and, for every $j\in[m]$, the definition of $t_k$
gives
$(\bA\bv_k)_j
=(\bA\bw_k)_j+t_k(\bA\bv_0)_j
\geq(\bA\bv_0)_j>0$.
Hence, $\bA\bv_k\gg\bzero$ for every $k\in[r]$. If the correction
step replaces $\bv_\ell$ by $\bv_\ell+\bv_0$, strict positivity is
preserved.

Since
$\Kc_{\bA}^*\cap\rowspan(\bA)
=\{\bv\in\rowspan(\bA):\bA\bv\succeq\bzero\}$,
it follows that
$\bv_k\in
\relint\!\bigl(\Kc_{\bA}^*\cap\rowspan(\bA)\bigr)$
for every $k\in[r]$.

It remains to prove linear independence. Write
$\bv_0=\sum_{k=1}^r\beta_k\bw_k$ and set
$\bt:=(t_1,\ldots,t_r)^\top$. Since
$\bA\bv_0\gg\bzero$, one has $\bv_0\neq\bzero$, and hence
$\bbeta\neq\bzero$. Define the effective final shift vector by
$\widehat{\bt}:=\bt$ if no correction is made and
$\widehat{\bt}:=\bt+\be_\ell$ if the algorithm replaces
$\bv_\ell$ by $\bv_\ell+\bv_0$. In the latter case,
$1+\bbeta^\top\bt=0$ and $\beta_\ell\neq0$, so
$1+\bbeta^\top\widehat{\bt}=\beta_\ell\neq0$; in the former case,
$1+\bbeta^\top\widehat{\bt}\neq0$ by the correction test.

Let
$\bW=[\bw_1^\top;\ldots;\bw_r^\top]$ and let $\bV$ denote the matrix
returned by the algorithm. Since
$\bv_0^\top=\bbeta^\top\bW$, the final vectors satisfy
\[
\bV
=
\bW+\widehat{\bt}\bv_0^\top
=
(\bI_r+\widehat{\bt}\bbeta^\top)\bW.
\]
By the matrix determinant lemma,
$\det(\bI_r+\widehat{\bt}\bbeta^\top)
=1+\bbeta^\top\widehat{\bt}\neq0$.
Thus, $\bI_r+\widehat{\bt}\bbeta^\top$ is nonsingular. Since $\bW$
has full row rank, so does $\bV$. Its $r$ rows therefore form a basis
of the $r$-dimensional space $\rowspan(\bA)$.

The algorithm solves~\eqref{eq:LP_find_interior} once; all remaining
steps are standard linear-algebraic operations.
\end{proof}

\paragraph{Correctness of the unified construction.}
\label{app:improv-linear-correctness}

\begin{proposition}[Correctness of Algorithm~\ref{alg:improv-linear}]
\label{prop:improv-linear-algorithm-correctness}
Let $r:=\rank(\bC\bZ)$. Algorithm~\ref{alg:improv-linear} returns a
matrix $\bS$ satisfying
$\Kc_{\bC\bZ}\subseteq\Kc_{\bS\bZ}
\subseteq\spann(\Kc_{\bC\bZ})$. Its number of rows is zero if
$\bC\bZ=\bzero$, is $r$ if $\Kc_{\bC\bZ}$ is nonzero and pointed,
and is $r+1$ if $\Kc_{\bC\bZ}$ is nonpointed. The algorithm solves at
most $t+2$ linear programs and otherwise performs standard
linear-algebraic operations.
\end{proposition}

\begin{proof}
Let $\bA$ be obtained from $\bC\bZ$ by deleting its zero rows. Then
$\Kc_{\bA}=\Kc_{\bC\bZ}$,
$\rowspan(\bA)=\rowspan(\bC\bZ)$, and $\rank(\bA)=r$.
If $\bA$ is empty, the algorithm returns the empty score matrix, and
$\Kc_{\bS\bZ}=\{\bzero\}=\Kc_{\bC\bZ}$.

Suppose that $\bA$ is nonempty. Let $(\bL,\bP)$ be returned by
Algorithm~\ref{alg:cone_lineality_decomposition}, and set
$\Tc:=\rowspan(\bL)$. By
Theorem~\ref{thm:cone_lineality_decomposition_correct},
\[
\Tc=\lineality(\Kc_{\bA}),
\qquad
\Kc_{\bP}=\Kc_{\bA}\cap\Tc^\perp,
\qquad
\Kc_{\bA}=\Tc\oplus\Kc_{\bP}.
\]
Moreover, $\bP$ is either empty or has no zero rows, and
$\Kc_{\bP}$ is pointed.

We first verify the lineality block. If $\Tc=\{\bzero\}$, this block
is empty. Otherwise, let $\bu_1,\ldots,\bu_\ell$ be the basis of
$\Tc$ chosen by the algorithm, where $\ell:=\dim(\Tc)$, and set
$\bu_0:=-\sum_{j=1}^{\ell}\bu_j$. These vectors lie in $\Tc$.
Conversely, for
$\bx=\sum_{j=1}^{\ell}c_j\bu_j\in\Tc$, choose
$\alpha\geq\max\{0,-c_1,\ldots,-c_\ell\}$. Then
$\bx=\alpha\bu_0+\sum_{j=1}^{\ell}(c_j+\alpha)\bu_j$ with
nonnegative coefficients. Hence,
$\Tc= \cone\{\bu_0,\bu_1,\ldots,\bu_\ell\}$.

If $\bP$ is empty, no pointed block is required. Otherwise,
Algorithm~\ref{alg:interior_dual_basis} returns $\bV$. Applying
Theorem~\ref{thm:improv-linear-pointed} with
$\bC=\bP$ and $\bZ=\bI_t$ shows that the pointed block
$(\bV\bV^\top)^{-1}\bV$ has $\rank(\bP)$ rows and generates a cone
containing $\Kc_{\bP}$. Its row span is $\rowspan(\bP)$.

Let $\bB$ be obtained by stacking the nonempty blocks. The lineality
block generates $\Tc$, while the pointed block contains $\Kc_{\bP}$;
hence,
$\Kc_{\bA}=\Tc+\Kc_{\bP}\subseteq\Kc_{\bB}$.
Moreover, every row of $\bB$ belongs to
$\Tc+\rowspan(\bP)=\spann(\Kc_{\bA})$, so
$\Kc_{\bB}\subseteq\spann(\Kc_{\bA})$.
The algorithm returns $\bS=\bB\bZ^\dagger$, and
$\bZ^\dagger\bZ=\bI_t$ gives $\bS\bZ=\bB$. Therefore,
$\Kc_{\bC\bZ}\subseteq\Kc_{\bS\bZ}
\subseteq\spann(\Kc_{\bC\bZ})$.

It remains to count the rows. If $\Kc_{\bC\bZ}$ is pointed, then
$\Tc=\{\bzero\}$ and $\rank(\bP)=r$, so the algorithm returns only
the $r$-row pointed block. If $\Kc_{\bC\bZ}$ is nonpointed, then
$\ell:=\dim(\Tc)>0$. The lineality block has $\ell+1$ rows, while
$\rank(\bP)=r-\ell$; thus, the pointed block has $r-\ell$ rows when
nonempty and no rows when $r=\ell$. In either case, the total is
$r+1$.

Finally, Algorithm~\ref{alg:cone_lineality_decomposition} solves at
most $t+1$ linear programs, and
Algorithm~\ref{alg:interior_dual_basis} solves one additional linear
program when $\bP$ is nonempty. All remaining steps are standard
linear-algebraic operations.
\end{proof}


\paragraph{Strict improvement reflection.}

\begin{proposition}
\label{prop:improv-linear-strict}
Let $\bS\in\Rb^{s\times d}$ be returned by
Algorithm~\ref{alg:improv-linear}, and let
$S(\bff)=\bS\bff$. Then, for all $\bff,\bff'\in\Fc$,
$S(\bff')\succ_{\Rb_+^s}S(\bff)$ implies
$\bff'\succ_{\Cc}\bff$.

If $\Kc_{\bC\bZ}$ is nonzero and pointed, then
$S(\bff')\succ_{\Rb_+^s}S(\bff)$ further implies
$\bc_i^\top\bff'>\bc_i^\top\bff$ for every $i\in[m]$ such that
$\bc_i^\top\bZ\neq\bzero$.
\end{proposition}

\begin{proof}
Write $\bff'-\bff=\bZ\bx$. By
Proposition~\ref{prop:improv-linear-algorithm-correctness},
$\Kc_{\bC\bZ}\subseteq\Kc_{\bS\bZ}
\subseteq\spann(\Kc_{\bC\bZ})$. Consequently,
$\Hc_{\bS\bZ}\subseteq\Hc_{\bC\bZ}$,
$\spann(\Kc_{\bS\bZ})=\spann(\Kc_{\bC\bZ})$ and hence
$\ker(\bS\bZ)=\ker(\bC\bZ)$.

Strict score improvement means
$\bS\bZ\bx\in\Rb_+^s\setminus\{\bzero\}$. Thus,
$\bC\bZ\bx\succeq\bzero$. Moreover,
$\bC\bZ\bx\neq\bzero$, since otherwise the equality of the kernels
would imply $\bS\bZ\bx=\bzero$. Therefore,
$\bC(\bff'-\bff)\in\Rb_+^m\setminus\{\bzero\}$, which gives
$\bff'\succ_{\Cc}\bff$.

Now suppose that $\Kc_{\bC\bZ}$ is nonzero and pointed. Let $\bA$ be
the matrix of nonzero rows of $\bC\bZ$. In this branch, the lineality
decomposition returns $\bP$ with $\Kc_{\bP}=\Kc_{\bA}$, and the
algorithm sets
$\bS\bZ=\bB:=(\bV\bV^\top)^{-1}\bV$, where
$\bV=\IntDualBasis(\bP)$.

By Proposition~\ref{prop:interior-dual-basis},
$\bP\bv_k\gg\bzero$ for every row $\bv_k^\top$ of $\bV$. Every row
of $\bA$ is a nonzero conic combination of the rows of $\bP$, so
$\bA\bV^\top$ is entrywise positive. Moreover,
$\bV^\top\bB$ is the orthogonal projector onto
$\rowspan(\bP)=\rowspan(\bA)$, and hence
$\bA=\bA\bV^\top\bB$. Since the strict-score hypothesis gives
$\bB\bx\in\Rb_+^r\setminus\{\bzero\}$, it follows that
$\bA\bx=\bA\bV^\top\bB\bx\gg\bzero$.

Thus, every nonzero row $\bc_i^\top\bZ$ of $\bC\bZ$ satisfies
$\bc_i^\top\bZ\bx>0$. Since $\bff'-\bff=\bZ\bx$, this is equivalent to
$\bc_i^\top\bff'>\bc_i^\top\bff$.
\end{proof}



\subsection{Linear--Monotone Design}
\label{app:improvement-linear-monotone}

\paragraph{Correctness of the exact-generation construction.}

The minimum-generator formula is established in
Corollary~\ref{cor:min_generators_exact_cone}. It remains to verify that
Algorithm~\ref{alg:improv-linear-monotone} constructs the corresponding
generator blocks and lifts them to a score matrix without changing the
reduced cone.

\begin{proposition}[Correctness of the exact-generation algorithm]
\label{prop:improv-linear-monotone-algorithm-correctness}
Algorithm~\ref{alg:improv-linear-monotone} returns a score matrix
$\bS$ satisfying
$\Kc_{\bS\bZ}=\Kc_{\bC\bZ}$ and having exactly
$\mu(\Kc_{\bC\bZ})$ rows. The algorithm uses one call to
Algorithm~\ref{alg:cone_lineality_decomposition}, at most one call to
Algorithm~\ref{alg:minimal_pointed_vrep}, and otherwise standard
linear-algebraic operations.
\end{proposition}

\begin{proof}
Let $\bA$ be obtained from $\bC\bZ$ by deleting its zero rows. Then
$\Kc_{\bA}=\Kc_{\bC\bZ}$.

If $\bA$ has no rows, then $\bC\bZ=\bzero$. The algorithm returns the
empty score matrix, for which
$\Kc_{\bS\bZ}=\{\bzero\}=\Kc_{\bC\bZ}$. Its row count is
$\mu(\{\bzero\})=0$.

Suppose that $\bA$ has at least one row. Let $(\bL,\bP)$ be the output
of Algorithm~\ref{alg:cone_lineality_decomposition}, and set
$\Tc:=\rowspan(\bL)$. By
Theorem~\ref{thm:cone_lineality_decomposition_correct},
$\Tc=\lineality(\Kc_{\bC\bZ})$,
$\Kc_{\bP}=\Kc_{\bC\bZ}\cap\Tc^\perp$, and
$\Kc_{\bC\bZ}=\Tc\oplus\Kc_{\bP}$. Moreover, $\bP$ is either empty or
has no zero rows, and $\Kc_{\bP}$ is pointed.

We first consider the rows appended for the lineality space. If
$\Tc=\{\bzero\}$, the algorithm appends no such rows. Otherwise, let
$\bu_1,\ldots,\bu_\ell$ be the selected basis of $\Tc$, where
$\ell=\dim(\Tc)$, and set
$\bu_0=-\sum_{j=1}^{\ell}\bu_j$. Their conic hull is contained in
$\Tc$. Conversely, for
$\bx=\sum_{j=1}^{\ell}c_j\bu_j\in\Tc$, choose
$\alpha\geq\max\{0,-c_1,\ldots,-c_\ell\}$. Then
\[
\bx
=
\alpha\bu_0+
\sum_{j=1}^{\ell}(c_j+\alpha)\bu_j,
\]
with all coefficients nonnegative. Hence, the lineality rows appended
by the algorithm generate exactly $\Tc$.

If $\bP$ is empty, then $\Kc_{\bP}=\{\bzero\}$ and the algorithm
appends no pointed rows. Otherwise,
Algorithm~\ref{alg:minimal_pointed_vrep} returns a submatrix $\bR$ whose
rows contain exactly one representative of each extreme ray of
$\Kc_{\bP}$. By
Theorem~\ref{thm:minimal_pointed_vrep_correct},
$\Kc_{\bR}=\Kc_{\bP}$.

Let $\bB$ be the matrix obtained by stacking the lineality and pointed
blocks. Since the cone generated by a stacked matrix is the sum of the
cones generated by its row blocks,
\[
\Kc_{\bB}
=
\Tc+\Kc_{\bP}
=
\Kc_{\bC\bZ}.
\]
The algorithm returns $\bS=\bB\bZ^\dagger$. Since
$\bZ^\dagger\bZ=\bI_t$, one has $\bS\bZ=\bB$, and therefore
$\Kc_{\bS\bZ}=\Kc_{\bC\bZ}$.

It remains to count the rows. If $\Kc_{\bC\bZ}$ is pointed, then
$\Tc=\{\bzero\}$, and the algorithm returns one row for each extreme
ray of $\Kc_{\bC\bZ}$. If $\Kc_{\bC\bZ}$ is nonpointed, the lineality
block has $\dim(\Tc)+1$ rows, while the pointed block has
$\left|\ExtRays(\Kc_{\bC\bZ}\cap\Tc^\perp)\right|$ rows. Together with
the zero case, Corollary~\ref{cor:min_generators_exact_cone} shows that
the returned row count is exactly $\mu(\Kc_{\bC\bZ})$.

The final computational statement follows directly from the steps of
Algorithm~\ref{alg:improv-linear-monotone}.
\end{proof}


\subsection{Finite Feature Spaces}
\label{app:improvement-nonrich}

This subsection proves the finite-feature results of
Section~\ref{sec:improvement-nonrich}. We first derive rowwise
conditions for exact improvement and linear--monotonicity. These yield
the zero- and one-dimensional characterizations for arbitrary feature
spaces under both design classes and the finite
zero--one--two theorem for unrestricted linear design. We then formulate finite linear--monotone
design as a set-cover problem over attainable rejection patterns,
derive two general upper bounds, and prove an unbounded separation from
unrestricted linear design.


\paragraph{Realized-movement characterization.}

Recall the
partition of the realized movements into the weak-improvement movements
$\Gc_{\mathrm{imp}}:=(\Fc-\Fc)\cap\Cc$ and the non-improvement
movements
$\Gc_{\mathrm{non}}:=(\Fc-\Fc)\setminus\Cc$.
The following lemma gives the corresponding rowwise conditions for
exact improvement and linear--monotonicity.

\begin{lemma}
\label{lem:improvement-rowwise-characterization}
Let $s\in\Zb_{\geq0}$,
$\bS=[\bu_1^\top;\ldots;\bu_s^\top]\in\Rb^{s\times d}$, with $\bS$
empty when $s=0$, and let $S(\bff)=\bS\bff$. Then:
\begin{enumerate}
\item
$S$ satisfies exact improvement if and only if, for every
$\bg\in\Gc_{\mathrm{non}}$, some $j\in[s]$ satisfies
$\bu_j^\top\bg<0$.

\item
$\bS\in\Sc_s^{\mathsf{lm}}(\Fc,\Cc)$ if and only if
$\bu_j^\top\bh\geq0$ for every $\bh\in\Gc_{\mathrm{imp}}$ and
$j\in[s]$.
\end{enumerate}
For $s=0$, part~1 holds if and only if
$\Gc_{\mathrm{non}}=\varnothing$, while part~2 is vacuous.
\end{lemma}


\begin{proof}
For $\bff,\bff'\in\Fc$, let $\bg:=\bff'-\bff$. Then
$S(\bff')\succeq_{\Rb_+^s}S(\bff)$ if and only if
$\bS\bg\succeq\bzero$. Hence, exact improvement holds if and only if
$\bS\bg\not\succeq\bzero$ for every
$\bg\in\Gc_{\mathrm{non}}$, which is equivalent to
$\bu_j^\top\bg<0$ for some $j\in[s]$. This proves part~1.

Similarly, $\bS\in\Sc_s^{\mathsf{lm}}(\Fc,\Cc)$ if and only if
$\bS\bh\succeq\bzero$ for every
$\bh\in\Gc_{\mathrm{imp}}$, or equivalently,
$\bu_j^\top\bh\geq0$ for every $\bh\in\Gc_{\mathrm{imp}}$ and
$j\in[s]$. This proves part~2. When $s=0$, the first condition holds
exactly when $\Gc_{\mathrm{non}}=\varnothing$, while the second is
vacuous.
\end{proof}


Thus, exact improvement requires the rejection patterns of the score
rows to cover $\Gc_{\mathrm{non}}$, while linear--monotonicity requires
each row to be nonnegative on $\Gc_{\mathrm{imp}}$.


\paragraph{Zero- and one-dimensional scores.}

Both design classes have the same zero- and one-dimensional cases, and
these characterizations do not require $\Fc$ to be finite.


\begin{proposition}
\label{prop:improvement-zero-one}
For every $\delta\in\Dfr$, the following statements hold.
\begin{enumerate}
\item
$\sImp(\Fc,\Cc;\delta)=0$ if and only if
$\Gc_{\mathrm{non}}=\varnothing$, equivalently,
$\bff\sim_{\Cc}\bff'$ for all $\bff,\bff'\in\Fc$.

\item
$\sImp(\Fc,\Cc;\delta)=1$ if and only if
$\Gc_{\mathrm{non}}\neq\varnothing$ and
$\Gc_{\mathrm{non}}\cap(-\Gc_{\mathrm{non}})=\varnothing$.
Equivalently, $\succeq_{\Cc}$ is total on $\Fc$, but not all points of
$\Fc$ are comparison-equivalent.
\end{enumerate}
\end{proposition}


\begin{proof}
Fix $\delta\in\Dfr$. 

\textbf{Part~1.} For $s=0$, the unique score
map satisfies $S(\bff')\succeq_{\Rb_+^0}S(\bff)$ for every
$\bff,\bff'\in\Fc$. It therefore satisfies exact improvement if and
only if $\Fc-\Fc\subseteq\Cc$, equivalently,
$\Gc_{\mathrm{non}}=\varnothing$. Since $\Fc-\Fc$ is symmetric, this
inclusion is equivalent to
$\Fc-\Fc\subseteq\Cc\cap(-\Cc)=\lineality(\Cc)$, which holds precisely
when all points of $\Fc$ are comparison-equivalent.

\textbf{Part~2.} First, the two stated characterizations are
equivalent. Recall that $\succeq_{\Cc}$ is total on $\Fc$ if, for every
$\bff,\bff'\in\Fc$, either
$\bff'\succeq_{\Cc}\bff$ or $\bff\succeq_{\Cc}\bff'$, possibly both.
For $\bg=\bff'-\bff$, this is equivalent to requiring that at least one
of $\bg$ and $-\bg$ belong to $\Cc$ for every
$\bg\in\Fc-\Fc$, or equivalently,
$\Gc_{\mathrm{non}}\cap(-\Gc_{\mathrm{non}})=\varnothing$.
By part~1, $\Gc_{\mathrm{non}}\neq\varnothing$ is equivalent to not all
points of $\Fc$ being comparison-equivalent.

For necessity, suppose that $\sImp(\Fc,\Cc;\delta)=1$, and let
$S:\Rb^d\to\Rb$ be a feasible scalar score. A scalar score always induces a total preorder; i.e., for any
$\bff,\bff'\in\Fc$, either $S(\bff')\geq S(\bff)$ or
$S(\bff)\geq S(\bff')$. Exact improvement therefore implies,
respectively, $\bff'\succeq_{\Cc}\bff$ or
$\bff\succeq_{\Cc}\bff'$. Hence, every pair in $\Fc$ is comparable and
$\succeq_{\Cc}$ is total on $\Fc$. Part~1 rules out complete comparison
equivalence.

For sufficiency, suppose that $\succeq_{\Cc}$ is total on $\Fc$ but not
all points are comparison-equivalent. We construct a one-dimensional
linear--monotone exact-improvement score. Choose
$\blambda\in\Rb_{++}^m$ and set $\bu:=\bC^\top\blambda$. For every
$\bh\in\Gc_{\mathrm{imp}}$,
$\bu^\top\bh=\blambda^\top\bC\bh\geq0$, so
$S(\bff)=\bu^\top\bff$ is linear--monotone by
Lemma~\ref{lem:improvement-rowwise-characterization}.

It remains to verify exact improvement. Let
$\bg\in\Gc_{\mathrm{non}}$. Totality gives $-\bg\in\Cc$, and
$-\bg\notin\lineality(\Cc)$ because otherwise $\bg\in\Cc$. Since
$\lineality(\Cc)=\ker(\bC)$,
$\bC(-\bg)\in\Rb_+^m\setminus\{\bzero\}$, and therefore
$\bu^\top\bg=-\blambda^\top\bC(-\bg)<0$. By
Lemma~\ref{lem:improvement-rowwise-characterization}, $S$ satisfies
exact improvement. Thus, a one-dimensional feasible score exists under
linear--monotone design, and hence under both design classes. Part~1
excludes dimension zero, so $\sImp(\Fc,\Cc;\delta)=1$.
\end{proof}


\paragraph{Finite unrestricted linear design.}

\begin{proof}[Proof of Theorem~\ref{thm:finite-linear-improvement}]
We construct a two-dimensional score satisfying exact improvement for finite $\Fc$ to prove $\sImp(\Fc,\Cc;\mathsf{lin})\leq2$. Since $\Fc$ is
finite, $\Gc_{\mathrm{non}}$ is finite. Moreover,
$\bzero\notin\Gc_{\mathrm{non}}$ because $\bzero\in\Cc$. Hence,
$\bg^\perp$ is a proper subspace of $\Rb^d$ for every
$\bg\in\Gc_{\mathrm{non}}$. A finite union of proper subspaces cannot
cover $\Rb^d$, so choose
$\bu\notin\bigcup_{\bg\in\Gc_{\mathrm{non}}}\bg^\perp$ and set
$\bS:=[\bu^\top;-\bu^\top]$.

For every $\bg\in\Gc_{\mathrm{non}}$, one has
$\bu^\top\bg\neq0$; hence, one component of
$\bS\bg=(\bu^\top\bg,-\bu^\top\bg)^\top$ is strictly negative.
Lemma~\ref{lem:improvement-rowwise-characterization} therefore implies
that the associated score map satisfies exact improvement. 

Thus, $\sImp(\Fc,\Cc;\mathsf{lin})\leq2$. Proposition~\ref{prop:improvement-zero-one}
gives the first two cases of~\eqref{eq:finite-linear-improvement-dimension}
and, when $\succeq_{\Cc}$ is not total on $\Fc$, rules out dimensions
zero and one. Hence, the minimum dimension is two in the remaining
case, completing the proof.
\end{proof}

\paragraph{Finite linear--monotone design.}

A score row $\bu^\top$ is \emph{admissible} if
$\bu^\top\bh\geq0$ for every $\bh\in\Gc_{\mathrm{imp}}$. By
Lemma~\ref{lem:improvement-rowwise-characterization}, this is exactly
the rowwise condition for linear--monotonicity. For admissible $\bu$,
define
$R(\bu):=\{\bg\in\Gc_{\mathrm{non}}:\bu^\top\bg<0\}$.
This rejection pattern records the non-improvement movements for which
the row $\bu^\top$ enforces exact improvement. Consequently, a score
matrix is linear--monotone and satisfies exact improvement if and only
if its rows are admissible and their rejection patterns cover
$\Gc_{\mathrm{non}}$.

Let $\mathfrak R_{\mathrm{lm}}$ denote the family of distinct nonempty
rejection patterns $R(\bu)$ generated by admissible rows. Since
$\Gc_{\mathrm{non}}$ is finite, so is
$\mathfrak R_{\mathrm{lm}}$.


\paragraph{Exact set-cover characterization.}

For each $T\in\mathfrak R_{\mathrm{lm}}$, fix an admissible vector
$\bu_T$ such that $R(\bu_T)=T$. Because feasibility depends on a row
only through its admissibility and rejection pattern, one representative
row per pattern suffices. Let $y_T\in\{0,1\}$ indicate whether the row
$\bu_T^\top$ is included in the score matrix. Then part~1 of
Theorem~\ref{thm:finite-linear-monotone} is equivalent to
\begin{equation}
\label{eq:finite-linear-monotone-set-cover}
\begin{aligned}
\sImp(\Fc,\Cc;\mathsf{lm})
=
\min_{(y_T)_{T\in\mathfrak R_{\mathrm{lm}}}}
\quad
& \sum_{T\in\mathfrak R_{\mathrm{lm}}} y_T
\\
\text{\rm subject to}\quad
& \sum_{\substack{T\in\mathfrak R_{\mathrm{lm}}\\ \bg\in T}}
y_T
\geq1,
&& \bg\in\Gc_{\mathrm{non}},
\\
& y_T\in\{0,1\},
&& T\in\mathfrak R_{\mathrm{lm}}.
\end{aligned}
\end{equation}
The objective counts the included score rows, and each covering
constraint requires the corresponding
$\bg\in\Gc_{\mathrm{non}}$ to be rejected by at least one such row.
An optimal solution yields an optimal score matrix by stacking the rows
$\bu_T^\top$ for which $y_T=1$. If
$\Gc_{\mathrm{non}}=\varnothing$, the empty score matrix is feasible
and the optimal value is zero.

\begin{proof}[Proof of part~1 of
Theorem~\ref{thm:finite-linear-monotone}]
If $\Gc_{\mathrm{non}}=\varnothing$, then
$\mathfrak R_{\mathrm{lm}}=\varnothing$, and the empty score matrix is
linear--monotone and satisfies exact improvement. Hence, both the
minimum score dimension and the set-cover value are zero. Assume
henceforth that $\Gc_{\mathrm{non}}\neq\varnothing$.

We first show that $\mathfrak R_{\mathrm{lm}}$ covers
$\Gc_{\mathrm{non}}$. For any $\bg\in\Gc_{\mathrm{non}}$, one has
$\bg\notin\Cc=\Hc_{\bC}$, so some row $\bc_i^\top$ of $\bC$ satisfies
$\bc_i^\top\bg<0$. Moreover, $\bc_i^\top\bh\geq0$ for every
$\bh\in\Gc_{\mathrm{imp}}$, so $\bc_i$ is admissible. Thus,
$\bg\in R(\bc_i)\in\mathfrak R_{\mathrm{lm}}$.

Now let $\bS=[\bu_1^\top;\ldots;\bu_s^\top]$ be a linear--monotone
score matrix satisfying exact improvement. By
Lemma~\ref{lem:improvement-rowwise-characterization}, each $\bu_j$ is
admissible, and for every $\bg\in\Gc_{\mathrm{non}}$, some $j\in[s]$
satisfies $\bg\in R(\bu_j)$. Hence,
$\Gc_{\mathrm{non}}=\bigcup_{j=1}^s R(\bu_j)$. After removing empty and
repeated patterns, these rows yield a cover of
$\Gc_{\mathrm{non}}$ by at most $s$ members of
$\mathfrak R_{\mathrm{lm}}$. Therefore, the set-cover optimum in
\eqref{eq:finite-linear-monotone-set-cover} is at most
$\sImp(\Fc,\Cc;\mathsf{lm})$.

Conversely, let $T_1,\ldots,T_q\in\mathfrak R_{\mathrm{lm}}$ cover
$\Gc_{\mathrm{non}}$, and form
$\bS=[\bu_{T_1}^\top;\ldots;\bu_{T_q}^\top]$ from the fixed
representative rows. Each $\bu_{T_k}$ is admissible, so $\bS$ is
linear--monotone. Moreover, for every $\bg\in\Gc_{\mathrm{non}}$, the
covering property gives some $k\in[q]$ such that
$\bg\in T_k=R(\bu_{T_k})$, and hence
$\bu_{T_k}^\top\bg<0$. By
Lemma~\ref{lem:improvement-rowwise-characterization}, $\bS$ satisfies
exact improvement. Thus,
$\sImp(\Fc,\Cc;\mathsf{lm})\leq q$.

Minimizing over all covers proves that
$\sImp(\Fc,\Cc;\mathsf{lm})$ equals the set-cover value in
\eqref{eq:finite-linear-monotone-set-cover}.
\end{proof}


\paragraph{Feasibility of a rejection pattern.}
For an explicitly given finite $\Fc$, the sets
$\Gc_{\mathrm{imp}}$ and $\Gc_{\mathrm{non}}$ are obtained by
enumerating $\Fc-\Fc$ and testing $\bC\bg\succeq\bzero$ for each
movement $\bg$. To enumerate the candidate rejection patterns in
\eqref{eq:finite-linear-monotone-set-cover}, it remains to determine
which subsets of $\Gc_{\mathrm{non}}$ are attainable. The following
lemma reduces this question to linear feasibility and provides a
corresponding admissible score row.

\begin{lemma}
\label{lem:finite-linear-monotone-pattern-feasibility}
Suppose that $\Fc$ is finite, and let
$\varnothing\neq T\subseteq\Gc_{\mathrm{non}}$. Then
$T\in\mathfrak R_{\mathrm{lm}}$ if and only if there exists
$\bu\in\Rb^d$ satisfying
\begin{equation}
\label{eq:finite-linear-monotone-pattern-feasibility}
\begin{aligned}
\bu^\top\bh &\geq0,
&& \bh\in\Gc_{\mathrm{imp}},\\
\bu^\top\bg &\leq-1,
&& \bg\in T,\\
\bu^\top\bg &\geq0,
&& \bg\in\Gc_{\mathrm{non}}\setminus T.
\end{aligned}
\end{equation}
\end{lemma}

\begin{proof}
Suppose first that $T\in\mathfrak R_{\mathrm{lm}}$. Choose an
admissible $\bu\in\Rb^d$ such that $R(\bu)=T$. Admissibility gives the
first family of inequalities in
\eqref{eq:finite-linear-monotone-pattern-feasibility}, while
$R(\bu)=T$ gives $\bu^\top\bg<0$ for $\bg\in T$ and
$\bu^\top\bg\geq0$ for
$\bg\in\Gc_{\mathrm{non}}\setminus T$. Since $T$ is finite and
nonempty, $\eta:=\min_{\bg\in T}(-\bu^\top\bg)>0$. Replacing $\bu$ by
$\bu/\eta$ preserves all nonnegative inequalities and gives
$\bu^\top\bg\leq-1$ for every $\bg\in T$. Thus,
\eqref{eq:finite-linear-monotone-pattern-feasibility} is feasible.

Conversely, suppose that
\eqref{eq:finite-linear-monotone-pattern-feasibility} is feasible. The
first family of inequalities makes $\bu$ admissible, while the second
and third imply that $\bu^\top\bg<0$ exactly for
$\bg\in T$. Hence, $R(\bu)=T$, so
$T\in\mathfrak R_{\mathrm{lm}}$.
\end{proof}

The inequalities on $\Gc_{\mathrm{non}}\setminus T$ ensure
$R(\bu)=T$; without them, feasibility would establish only
$T\subseteq R(\bu)$.


\paragraph{Finite exact computation.}

For an explicitly given finite $\Fc$, enumerate the nonempty subsets
$T\subseteq\Gc_{\mathrm{non}}$ and use
Lemma~\ref{lem:finite-linear-monotone-pattern-feasibility} to retain
exactly those in $\mathfrak R_{\mathrm{lm}}$, together with a witnessing
admissible row for each pattern. Solving
\eqref{eq:finite-linear-monotone-set-cover} then yields an optimal
subfamily, and stacking the corresponding witness rows gives an optimal
linear--monotone score matrix. Thus,
$\sImp(\Fc,\Cc;\mathsf{lm})$ and an attaining score are computable by a
finite exact procedure. The pattern enumeration and set-cover problem
may require exponential time; no polynomial-time guarantee is claimed.


\paragraph{Upper bounds on $\sImp(\Fc,\Cc;\mathsf{lm})$.}

The two bounds follow from exact generation of the reduced target cone
and from selecting rows of $\bC$ only as needed to reject the movements
in $\Gc_{\mathrm{non}}$.

\begin{proof}[Proof of part~2 of
Theorem~\ref{thm:finite-linear-monotone}]
Theorem~\ref{thm:improv-linear-monotone} constructs a
linear--monotone exact-improvement score with
$\mu(\Kc_{\bC\bZ})$ rows. Hence,
$\sImp(\Fc,\Cc;\mathsf{lm})\leq\mu(\Kc_{\bC\bZ})$.

For the second bound, the claim is immediate if
$\Gc_{\mathrm{non}}=\varnothing$. Otherwise, for each
$\bg\in\Gc_{\mathrm{non}}$, choose $i(\bg)\in[m]$ such that
$\bc_{i(\bg)}^\top\bg<0$; such an index exists because
$\bg\notin\Cc=\Hc_{\bC}$. Let
$I:=\{i(\bg):\bg\in\Gc_{\mathrm{non}}\}$, and let $\bS$ have rows
$\bc_i^\top$, $i\in I$.

For every $i\in I$ and $\bh\in\Gc_{\mathrm{imp}}$,
$\bc_i^\top\bh\geq0$, so each row of $\bS$ is admissible and $\bS$ is
linear--monotone. Moreover, every $\bg\in\Gc_{\mathrm{non}}$ is
rejected by the row $\bc_{i(\bg)}^\top$. By
Lemma~\ref{lem:improvement-rowwise-characterization}, the associated
score map satisfies exact improvement. Since
$|I|\leq|\Gc_{\mathrm{non}}|$,
$\sImp(\Fc,\Cc;\mathsf{lm})\leq|\Gc_{\mathrm{non}}|$.

Combining the two constructions gives
$\sImp(\Fc,\Cc;\mathsf{lm})
\leq\min\{\mu(\Kc_{\bC\bZ}),|\Gc_{\mathrm{non}}|\}$.
\end{proof}


\begin{proof}[Proof of part~3 of
Theorem~\ref{thm:finite-linear-monotone}]
Fix $n\geq3$. The identity score $S(\bff)=\bff$ is linear--monotone
and satisfies exact improvement on $\Fc_n$, so
$\sImp(\Fc_n,\Rb_+^n;\mathsf{lm})\leq n$.

For each $i\in[n]$, set
$\bg_i:=\bb_i-\ba_i=\bone-2\be_i$. Since
$\bg_i\notin\Rb_+^n$, one has $\bg_i\in\Gc_{\mathrm{non}}$. Hence,
Lemma~\ref{lem:improvement-rowwise-characterization} implies that every
linear--monotone exact-improvement score must contain a row that rejects
$\bg_i$.

No admissible row can reject two distinct movements $\bg_i$ and
$\bg_j$. Indeed, for $i\neq j$,
$\bb_j-\ba_i=\bone-\be_i-\be_j\in\Gc_{\mathrm{imp}}$ and
$\bb_j-\ba_i=(\bg_i+\bg_j)/2$. Thus, admissibility of a row
$\bu^\top$ gives $\bu^\top(\bg_i+\bg_j)\geq0$, whereas rejection of
both movements would give $\bu^\top(\bg_i+\bg_j)<0$. Therefore, each
row rejects at most one of $\bg_1,\ldots,\bg_n$, so at least $n$ rows
are required. Hence,
$\sImp(\Fc_n,\Rb_+^n;\mathsf{lm})=n$.

For unrestricted linear design, neither
$\bb_i-\ba_i=\bone-2\be_i$ nor
$\ba_i-\bb_i=2\be_i-\bone$ belongs to $\Rb_+^n$. Hence,
$\ba_i$ and $\bb_i$ are incomparable, so the componentwise preorder is
not total on $\Fc_n$. Theorem~\ref{thm:finite-linear-improvement}
therefore gives
$\sImp(\Fc_n,\Rb_+^n;\mathsf{lin})=2$.
\end{proof}

\paragraph{Number of preserved comparisons on uniform grids.}
Under componentwise comparison, the two-score
construction in Theorem~\ref{thm:finite-linear-improvement}
renders all distinct feature vectors incomparable.
We next show that, on uniform grids, every
dimension-reducing linear score satisfying exact
improvement preserves only a vanishing fraction
of the original comparisons as the grid becomes finer.

\begin{lemma}
\label{lem:grid-comparisons}
Let $d\geq3$, $n\geq2$, and
$\Fc^{(n)}=\{0,1/n,\ldots,1\}^d$.
Suppose that $S(\bff)=\bS\bff$ satisfies exact
improvement on $\Fc^{(n)}$ for $\Cc=\Rb_+^d$,
where $\bS\in\Rb^{s\times d}$ and $s<d$.
Then
\[
\left|
\left\{
(\bff,\bff')\in\Fc^{(n)}\times\Fc^{(n)}:
\bS\bff'\succeq\bS\bff
\right\}
\right|
\leq
s\left(1+\left\lfloor\frac{3d}{2}\right\rfloor\right)
(n+1)^{2d-1}.
\]
\end{lemma}

\begin{proof}
We first show that every movement satisfying the score
criterion must lie close to the boundary of at least
one of the halfspaces defining $\Hc_{\bS}$.
We then count the ordered pairs of feature vectors
whose differences satisfy this condition.

Delete any zero rows of $\bS$ and normalize each
remaining row $\ba^\top$ so that
$\lVert\ba\rVert_\infty=1$.
These operations preserve all score comparisons.
Since $s<d$, choose $\bk\in\Ker(\bS)$ with
$\lVert\bk\rVert_\infty=1$.
Replacing $\bk$ by $-\bk$ if necessary, we may
assume that $k_i=-1$ for some $i\in[d]$.

Consider any movement
$\bv\in\Fc^{(n)}-\Fc^{(n)}$ satisfying
$\bS\bv\succeq\bzero$.
We first construct a movement that satisfies the
score criterion but violates the original comparison.
This movement need not lie on the grid.
Let
\[
\bz=\frac{\bv+2\bk}{3}.
\]
Then $\bz\in[-1,1]^d$,
$z_i\leq-1/3$, and
$\bS\bz=\bS\bv/3\succeq\bzero$.

Round each coordinate of $\bz$ to the nearest
multiple of $1/n$, obtaining
$\bw\in\Fc^{(n)}-\Fc^{(n)}$ with
$\lVert\bw-\bz\rVert_\infty\leq1/(2n)$.
Since $n\geq2$, we have $w_i<0$.
Exact improvement therefore requires
$\ba^\top\bw<0$ for some row $\ba^\top$ of $\bS$.
For this row,
\[
0\leq\ba^\top\bv
=3\ba^\top\bz
<3\ba^\top(\bz-\bw)
\leq3\lVert\ba\rVert_1
       \lVert\bz-\bw\rVert_\infty
\leq\frac{3d}{2n}.
\]

It remains to count the ordered pairs satisfying
this inequality for each row.
Fix a row $\ba^\top$ and choose $j\in[d]$
such that $|a_j|=1$.
For fixed $\bff$ and fixed coordinates
$f'_k$, $k\neq j$, the condition
\[
0\leq\ba^\top(\bff'-\bff)<\frac{3d}{2n}
\]
restricts $f'_j$ to an interval of length $3d/(2n)$.
This interval contains at most
$1+\lfloor3d/2\rfloor$ grid points.
There are $(n+1)^{2d-1}$ choices of the remaining
coordinates. Summing over at most $s$ rows gives
the claimed bound.
\end{proof}

There are $[(n+1)(n+2)/2]^d$ ordered pairs
$(\bff,\bff')$ in $\Fc^{(n)}$ satisfying
$\bff'\succeq\bff$.
Thus, for fixed $d$, the fraction of original
comparisons preserved by any such score is
$O(1/n)$.

\section{Proofs and Auxiliary Results for Pareto-Optimality Preservation}
\label{app:pareto}

This appendix proves the results deferred from
Section~\ref{sec:pareto-preservation}. After proving the one-sided
retention result, we develop the polyhedral argument from pointwise
scalarization to the normal-fan and minimum-generator characterizations
and the finite exact procedure. We then analyze the fixed-witness inner-cone restriction
and conclude with smooth convex feature spaces.

Throughout the polyhedral development, $\tFc$ denotes the reduced
feature polyhedron defined in Section~\ref{sec:model-feature-space}, and
$\pareto_{\Cc}(\tFc)$ and $\pareto(S;\tFc)$ have the transported
meanings defined in
Section~\ref{sec:pareto-polyhedral-scalarization}. We use the
convex-geometric results collected in
Appendix~\ref{sec:convex_cones}.


\subsection{One-Sided Pareto Guarantees}
\label{app:pareto-one-sided}

\paretoretentionnonconstantlinear*
\begin{proof}
The zero-dimensional score belongs to both design classes and satisfies
$\pareto(S;\Fc)=\Fc$. Hence
$\sRet(\Fc,\Cc;\delta)=0$ for every $\delta\in\Dfr$.

For a scalar score $S(\bff)=\ba^\top\bff$,
$\pareto(S;\Fc)=\argmax_{\bff\in\Fc}\ba^\top\bff$. Such a score is
nonconstant on $\Fc$ if and only if $\ba^\top\bZ\neq\bzero$, and it
satisfies Pareto retention if and only if
$\pareto_{\Cc}(\Fc)\subseteq
\argmax_{\bff\in\Fc}\ba^\top\bff$. Thus, one row suffices exactly under
the condition stated in the theorem.

For the two-dimensional upper bound, choose
$\ba\in\Rb^d$ with $\ba^\top\bZ\neq\bzero$ and set
$\bS=[\ba^\top;-\ba^\top]$. If
$S(\bff')\succeq_{\Rb_+^2}S(\bff)$, then
$\ba^\top(\bff'-\bff)\geq0$ and
$-\ba^\top(\bff'-\bff)\geq0$, and hence
$S(\bff')=S(\bff)$. Thus, no attainable score strictly dominates
another, so $\pareto(S;\Fc)=\Fc$. Moreover,
$\bS\bZ=[\ba^\top\bZ;-\ba^\top\bZ]\neq\bzero$, and therefore $S$ is
nonconstant. If the one-dimensional condition fails, no nonconstant
scalar score satisfies Pareto retention, so this two-dimensional
construction is optimal.
\end{proof}



\subsection{Polyhedral Scalarization}
\label{app:pareto-scalarization}

The proof of
Proposition~\ref{thm:polyhedral-pareto-scalarization} follows by
applying the next lemma to the reduced feature- and score-comparison
cones. The lemma combines
Lemma~\ref{lem:relative-interior-dual-cone} with
Lemma~\ref{lem:polyhedral-strict-separation} applied to the tangent cone.


\begin{lemma}[Scalarization over a polyhedron]
\label{lem:polyhedral-pareto-scalarization-general}
Let $\Xc\subseteq\Rb^t$ be a nonempty polyhedron and let
$\Hc\subseteq\Rb^t$ be a polyhedral cone. Then, for every
$\bx\in\Xc$,
\begin{equation}
\label{eq:app-general-polyhedral-scalarization}
\bx\in\pareto_{\Hc}(\Xc)
\quad\Longleftrightarrow\quad
\Nc_{\Xc}(\bx)\cap\relint(\Hc^*)
\neq\varnothing.
\end{equation}
\end{lemma}
\begin{proof}
Suppose that
$\bq\in\Nc_{\Xc}(\bx)\cap\relint(\Hc^*)$. If $\by\in\Xc$ satisfies
$\by-\bx\in\Hc\setminus\lineality(\Hc)$, then
Lemma~\ref{lem:relative-interior-dual-cone} gives
$\bq^\top(\by-\bx)>0$, whereas
$\bq\in\Nc_{\Xc}(\bx)$ gives
$\bq^\top(\by-\bx)\leq0$. Hence no such $\by$ exists, and
$\bx\in\pareto_{\Hc}(\Xc)$. This direction requires only that $\Xc$ be
nonempty, closed, and convex.

Conversely, suppose that $\bx\in\pareto_{\Hc}(\Xc)$. Since $\Xc$ is a
polyhedron, the tangent cone 
$\Tc_{\Xc}(\bx)=\cone(\Xc-\bx)$ is a closed polyhedral cone. Because
$\Xc-\bx$ is convex and contains $\bzero$, every nonzero
$\bd\in\Tc_{\Xc}(\bx)$ is a positive multiple of
$\by-\bx$ for some $\by\in\Xc$. Therefore, Pareto optimality is
equivalent to

$$
\Tc_{\Xc}(\bx)
\cap
\bigl(\Hc\setminus\lineality(\Hc)\bigr)
=
\varnothing.
$$

This condition states that no feasible direction from $\bx$ is a strict
$\Hc$-improvement direction. Applying
Lemma~\ref{lem:polyhedral-strict-separation} to
$\Tc_{\Xc}(\bx)$ and $\Hc$ gives
$\bq\in\relint(\Hc^*)$ such that
$\bq^\top\bd\leq0$ for every
$\bd\in\Tc_{\Xc}(\bx)$. Since
$\Xc-\bx\subseteq\Tc_{\Xc}(\bx)$, it follows that
$\bq\in\Nc_{\Xc}(\bx)$. Hence
$\Nc_{\Xc}(\bx)\cap\relint(\Hc^*)\neq\varnothing$.
\end{proof}

\polyhedralparetoscalarization*

\begin{proof}
Under the affine bijection
$\bx\mapsto\bff_0+\bZ\bx$, weak and strict feature comparisons on
$\tFc$ are induced by
$\Hc_{\bC\bZ}$ and
$\Hc_{\bC\bZ}\setminus\lineality(\Hc_{\bC\bZ})$, respectively.
Hence
$\pareto_{\Cc}(\tFc)=\pareto_{\Hc_{\bC\bZ}}(\tFc)$.
Since
$\Hc_{\bC\bZ}^*=\Kc_{\bC\bZ}$ by
Proposition~\ref{prop:v_h_duality}, applying
Lemma~\ref{lem:polyhedral-pareto-scalarization-general} with
$\Xc=\tFc$ and $\Hc=\Hc_{\bC\bZ}$ gives
Eq.~\eqref{eq:feature-pareto-normal-cone}.

Similarly, weak and strict score comparisons on $\tFc$ are induced by
$\Hc_{\bS\bZ}$ and
$\Hc_{\bS\bZ}\setminus\lineality(\Hc_{\bS\bZ})$, respectively. Thus,
$\pareto(S;\tFc)=\pareto_{\Hc_{\bS\bZ}}(\tFc)$.
Since $\Hc_{\bS\bZ}^*=\Kc_{\bS\bZ}$, a second application of
Lemma~\ref{lem:polyhedral-pareto-scalarization-general} gives
Eq.~\eqref{eq:score-pareto-normal-cone}.
\end{proof}


\subsection{Facewise Normal-Fan Characterization}
\label{app:pareto-normal-fan-proofs}

By Lemma~\ref{lem:polytope_normal_cones}, the normal cone is constant
on the relative interior of each nonempty face of $\tFc$. Combining
this fact with
Proposition~\ref{thm:polyhedral-pareto-scalarization} gives the
following facewise characterization. We use the face terminology from
Section~\ref{sec:pareto-polyhedral-scalarization}.


\begin{lemma}
\label{lem:pareto-face-normal-characterization}
Let $S(\bff)=\bS\bff$. For every nonempty face $\Dc$ of $\tFc$,
\begin{align}
\Dc\subseteq\pareto_{\Cc}(\tFc)
&\Longleftrightarrow
\Nc_{\tFc}(\Dc)\cap\relint(\Kc_{\bC\bZ})
\neq\varnothing,
\label{eq:pareto-face-normal-characterization}
\\
\Dc\subseteq\pareto(S;\tFc)
&\Longleftrightarrow
\Nc_{\tFc}(\Dc)\cap\relint(\Kc_{\bS\bZ})
\neq\varnothing.
\label{eq:score-face-normal-characterization}
\end{align}
Moreover, the maximal Pareto faces cover
$\pareto_{\Cc}(\tFc)$.
\end{lemma}


\begin{proof}
Suppose that
$\Nc_{\tFc}(\Dc)\cap\relint(\Kc_{\bC\bZ})\neq\varnothing$, and choose
$\bq$ in this intersection. By the definition of
$\Nc_{\tFc}(\Dc)$, one has
$\bq\in\Nc_{\tFc}(\bx)$ for every $\bx\in\Dc$. Hence
Eq.~\eqref{eq:feature-pareto-normal-cone} gives
$\Dc\subseteq\pareto_{\Cc}(\tFc)$.

Conversely, suppose that
$\Dc\subseteq\pareto_{\Cc}(\tFc)$, and choose
$\bx\in\relint(\Dc)$. Equation~\eqref{eq:feature-pareto-normal-cone}
gives
$\Nc_{\tFc}(\bx)\cap\relint(\Kc_{\bC\bZ})\neq\varnothing$.
Since
$\Nc_{\tFc}(\bx)=\Nc_{\tFc}(\Dc)$ by
Lemma~\ref{lem:polytope_normal_cones},
Eq.~\eqref{eq:pareto-face-normal-characterization} follows. The same
argument, using Eq.~\eqref{eq:score-pareto-normal-cone}, proves
Eq.~\eqref{eq:score-face-normal-characterization}.

Finally, let $\bx\in\pareto_{\Cc}(\tFc)$, and let $\Dc$ be the unique
face such that $\bx\in\relint(\Dc)$. Equations
\eqref{eq:feature-pareto-normal-cone}
and~\eqref{eq:pareto-face-normal-characterization}, together with
$\Nc_{\tFc}(\bx)=\Nc_{\tFc}(\Dc)$, show that $\Dc$ is Pareto. Since
$\tFc$ has finitely many faces, $\Dc$ is contained in a maximal Pareto
face.
\end{proof}


Since the relative interiors of the nonempty faces partition $\tFc$,
Proposition~\ref{thm:polyhedral-pareto-scalarization} and
Lemma~\ref{lem:pareto-face-normal-characterization} imply that exact
Pareto identification is equivalent to
\begin{equation}
\label{eq:normal-fan-all-face-equivalence}
\Nc_{\tFc}(\Dc)\cap\relint(\Kc_{\bC\bZ})\neq\varnothing
\quad\Longleftrightarrow\quad
\Nc_{\tFc}(\Dc)\cap\relint(\Kc_{\bS\bZ})\neq\varnothing
\qquad
\text{for every nonempty face $\Dc$ of $\tFc$.}
\end{equation}
Proposition~\ref{thm:normal-fan-pareto-preservation} reduces this
facewise characterization of exact Pareto identification to hits on the
maximal Pareto faces and avoidance of the minimal violating faces.


\normalfanparetopreservation*

\begin{proof}
\emph{Retention.}
Suppose that Eq.~\eqref{eq:normal-fan-retention} holds, and let
$\bx\in\pareto_{\Cc}(\tFc)$. By
Lemma~\ref{lem:pareto-face-normal-characterization}, $\bx$ lies in a
maximal Pareto face $\Gc$. Equations~\eqref{eq:normal-fan-retention}
and~\eqref{eq:score-face-normal-characterization} give
$\Gc\subseteq\pareto(S;\tFc)$, and hence
$\bx\in\pareto(S;\tFc)$. Thus, $S$ satisfies Pareto retention.

Conversely, suppose that $S$ satisfies Pareto retention, and let $\Gc$
be a maximal Pareto face. Then
$\Gc\subseteq\pareto_{\Cc}(\tFc)\subseteq\pareto(S;\tFc)$, so
Eq.~\eqref{eq:score-face-normal-characterization} gives
Eq.~\eqref{eq:normal-fan-retention}.

\emph{Soundness.}
Suppose that Eq.~\eqref{eq:normal-fan-soundness} holds, and let
$\bx\in\pareto(S;\tFc)$. By 
Lemma~\ref{lem:polyhedral_face_stratification}, there is a unique face
$\Dc$ such that $\bx\in\relint(\Dc)$. Equation
\eqref{eq:score-pareto-normal-cone} and
Lemma~\ref{lem:polytope_normal_cones} give
$\Nc_{\tFc}(\Dc)\cap\relint(\Kc_{\bS\bZ})\neq\varnothing$.

If $\Dc$ were violating, it would contain a minimal violating face
$\Hc$. Since $\Hc\subseteq\Dc$,
Lemma~\ref{lem:polytope_normal_cones} gives
$\Nc_{\tFc}(\Dc)\subseteq\Nc_{\tFc}(\Hc)$, and hence
\[
\Nc_{\tFc}(\Hc)\cap\relint(\Kc_{\bS\bZ})
\neq\varnothing,
\]
contradicting Eq.~\eqref{eq:normal-fan-soundness}. Thus, $\Dc$ is
Pareto, and therefore $\bx\in\pareto_{\Cc}(\tFc)$. Hence $S$ satisfies
Pareto soundness.

Conversely, suppose that $S$ satisfies Pareto soundness, and let $\Hc$
be a minimal violating face. If
$\Nc_{\tFc}(\Hc)\cap\relint(\Kc_{\bS\bZ})\neq\varnothing$, then
Eq.~\eqref{eq:score-face-normal-characterization} gives
$\Hc\subseteq\pareto(S;\tFc)$. Since $\Hc$ is violating, there exists
$\bx\in\Hc\setminus\pareto_{\Cc}(\tFc)$, contradicting Pareto
soundness. Thus, Eq.~\eqref{eq:normal-fan-soundness} holds.

Exact Pareto identification is equivalent to Pareto retention and
Pareto soundness holding simultaneously.
\end{proof}



No pointedness assumption on $\Kc_{\bS\bZ}$ is needed. If
$\Kc_{\bS\bZ}$ is a linear subspace, then
$\bzero\in\relint(\Kc_{\bS\bZ})$, and every face normal cone contains
$\bzero$. Hence 
$\Nc_{\tFc}(\Dc)\cap\relint(\Kc_{\bS\bZ})\neq\varnothing$ 
for every nonempty face $\Dc$ of $\tFc$. By
Eq.~\eqref{eq:score-face-normal-characterization},
$\Dc\subseteq\pareto(S;\tFc)$ for every such face, and therefore
$\pareto(S;\tFc)=\tFc$.


Since $\tFc$ is full-dimensional,
Lemma~\ref{lem:polytope_normal_cones} implies that the normal cone of a
face is generated by the outward normals of the facets containing it.
A tempting simplification is therefore to test
Eq.~\eqref{eq:normal-fan-retention} only on the corresponding
facet-normal rays. This is insufficient: the intersection
$\Nc_{\tFc}(\Gc)\cap\relint(\Kc_{\bS\bZ})$ may be nonempty even when
$\relint(\Kc_{\bS\bZ})$ misses every incident facet-normal ray.

\begin{example}
Suppose that $t\geq2$, $\tFc=[0,1]^t$, and
$\Hc_{\bC\bZ}=\Rb_+^t$. Then
$\pareto_{\Cc}(\tFc)=\{\bone\}$, so the unique maximal Pareto face is
$\Gc=\{\bone\}$, with
$\Nc_{\tFc}(\Gc)=\Rb_+^t$.

The facets containing $\Gc$ are
$\Dc_i:=\{\bx\in\tFc:x_i=1\}$, $i\in[t]$, with
$\Nc_{\tFc}(\Dc_i)=\cone(\be_i)$. Set
$\bS:=\bone^\top\bZ^\dagger$ and let $S(\bff)=\bS\bff$. Then
$\Kc_{\bS\bZ}=\cone(\bone)$. Since
$\bone\in\Nc_{\tFc}(\Gc)\cap\relint(\Kc_{\bS\bZ})$,
Eq.~\eqref{eq:normal-fan-retention} holds, so $S$ satisfies Pareto
retention. However,
$\relint(\Kc_{\bS\bZ})\cap\Nc_{\tFc}(\Dc_i)=\varnothing$ for every
$i\in[t]$. Thus, the retention witness
$\bone=\sum_{i=1}^t\be_i$ is a conic combination of the incident facet
normals, although no individual facet-normal ray provides a witness.
\end{example}


The next subsection minimizes the number of generators of a reduced
score cone satisfying Eqs.~\eqref{eq:normal-fan-retention}
and~\eqref{eq:normal-fan-soundness} and lifts any such cone to a score
matrix.


\subsection{Minimum Generators and Score Lifting}
\label{app:pareto-minimum-generators}

\paretoexactminimumgenerator*

\begin{proof}
By Proposition~\ref{thm:normal-fan-pareto-preservation}, exact Pareto
identification is equivalent to
$\Kc_{\bS\bZ}\in\Qex$. Since $\Fc$ is a nonempty polyhedron, it has nonempty
relative interior in its affine hull,
and Proposition~\ref{prop:monotonicity_containment} further gives that $S$
is linear--monotone if and only if
$\Kc_{\bS\bZ}\subseteq\Kc_{\bC\bZ}$.

Let $S(\bff)=\bS\bff$ be any exactly identifying score with
$\bS\in\Rb^{s\times d}$. Then
$\Kc_{\bS\bZ}\in\Qex$, and under linear--monotone design also
$\Kc_{\bS\bZ}\subseteq\Kc_{\bC\bZ}$. Since the rows of $\bS\bZ$
generate $\Kc_{\bS\bZ}$, $\mu(\Kc_{\bS\bZ})\leq s$. Hence, the
minimum on the right-hand side of the corresponding characterization
is at most $s$. Minimizing over exactly identifying score matrices
gives the lower bound on $\sEx$.

Conversely, let $\Qc$ satisfy the constraints in either minimization.
Choose $\bB\in\Rb^{\mu(\Qc)\times t}$ with
$\Kc_{\bB}=\Qc$, using the empty matrix if
$\Qc=\{\bzero\}$, and set $\bS:=\bB\bZ^\dagger$. Then
$\Kc_{\bS\bZ}=\Qc\in\Qex$, so $S$ satisfies exact Pareto
identification. In the linear--monotone case,
$\Qc\subseteq\Kc_{\bC\bZ}$ also gives monotonicity by
Proposition~\ref{prop:monotonicity_containment}. Thus, for every
$\Qc$ in either minimization, there exists an admissible score matrix
with $\mu(\Qc)$ rows. Minimizing over $\Qc$ gives the upper bound on $\sEx$.

Finally, $\Qc=\Kc_{\bC\bZ}$ satisfies the constraints in both
minimizations. Since $\mu$ takes values in $\Zb_{\geq0}$, both minima
are attained.
\end{proof}


\paretoexactconeupperbound*

\begin{proof}
Every admissible linear--monotone score is also admissible under
unrestricted linear design. Hence
$\sEx(\Fc,\Cc;\mathsf{lin})
\leq \sEx(\Fc,\Cc;\mathsf{lm})$.
Moreover, $\Kc_{\bC\bZ}$ is polyhedral, belongs to $\Qex$, and satisfies
$\Kc_{\bC\bZ}\subseteq\Kc_{\bC\bZ}$. It is therefore feasible in
Eq.~\eqref{eq:pareto-exact-minimum-generator-monotone}, and choosing
$\Qc=\Kc_{\bC\bZ}$ gives
$\sEx(\Fc,\Cc;\mathsf{lm})
\leq\mu(\Kc_{\bC\bZ})$.
\end{proof}


The second inequality in
Corollary~\ref{cor:pareto-exact-cone-upper-bound} can be strict, even
under linear--monotone design: exact Pareto identification may be
achieved by a score whose reduced cone is a proper subcone of
$\Kc_{\bC\bZ}$.


\begin{example}
\label{ex:triangle-normal-fan-exact}
Suppose that
$\tFc=\conv\{(0,0),(1,0),(0,1)\}$ and
$\Hc_{\bC\bZ}=\Kc_{\bC\bZ}=\Rb_+^2$. Every point on the edge
$x_1+x_2=1$ is Pareto optimal, whereas every point with
$x_1+x_2<1$ is strictly dominated. Hence,
\[
\pareto_{\Cc}(\tFc)
=
\{(x_1,x_2)\in\tFc:x_1+x_2=1\}.
\]

Let $\bB:=[1\ \ 1]$ and set $\bS:=\bB\bZ^\dagger$. Since
$\bS\bZ=\bB$,
\[
S(\bff_0+\bZ\bx)
=
S(\bff_0)+x_1+x_2.
\]
Thus, the score is constant on the Pareto edge, where it attains its
maximum over $\tFc$, and is strictly smaller at every other point.
Therefore, $S$ satisfies exact Pareto identification.

The face normal cone of the Pareto edge is
$\cone([1\ \ 1]^\top)=\Kc_{\bS\bZ}$. Thus, one score direction exposes
the entire Pareto edge. This suffices because exact Pareto
identification requires equality of the feature and score Pareto sets,
not equality of the underlying preorders. By contrast,
\[
\Kc_{\bC\bZ}
=
\Rb_+^2
=
\cone([1\ \ 0]^\top,[0\ \ 1]^\top)
\]
has two extreme rays. Moreover,
$\Kc_{\bS\bZ}\subsetneq\Kc_{\bC\bZ}$, so
Proposition~\ref{prop:monotonicity_containment} implies that $S$ is
linear--monotone.

The construction gives
$\sEx(\Fc,\Cc;\mathsf{lm})\leq1$. Since
$\pareto_{\Cc}(\tFc)\subsetneq\tFc$, the zero-dimensional score, whose
Pareto set is all of $\tFc$, does not satisfy exact Pareto
identification under either design class. Consequently,
\[
\sEx(\Fc,\Cc;\mathsf{lin})
=
\sEx(\Fc,\Cc;\mathsf{lm})
=
1,
\qquad
\mu(\Kc_{\bC\bZ})=2.
\]
Hence, the second inequality in
Eq.~\eqref{eq:pareto-exact-cone-upper-bound} is strict.
\end{example}


\subsection{Algorithm for Polyhedral Feature Spaces}
\label{app:pareto-finite-procedure}

The minimum-generator characterization reduces the minimum-dimension
problem to finding a polyhedral cone in $\Qex$, but does not itself give
a finite procedure for finding one. Since a polyhedron has finitely many
faces, the normal-fan conditions can be encoded by finitely many linear
and bilinear feasibility systems. We work from a finite
$H$-representation of $\Fc$; a finite $V$-representation may first be
converted to this form by standard polyhedral procedures.

The procedure has four stages. First, it computes a full-dimensional
reduced $H$-representation of $\tFc$ and enumerates its nonempty faces
using their exact active sets. Second, it classifies these faces and
extracts the maximal Pareto and minimal violating faces. Third, for a
fixed row count $s$, it formulates the existence of a reduced generator
matrix $\bB$ as a feasibility system encoding the retention-hit and
soundness-avoidance conditions and, under linear--monotone design, the
cone-containment condition. Finally, it tests row counts in increasing
order up to $\mu(\Kc_{\bC\bZ})$ and, at the first feasible row count,
lifts a corresponding matrix $\bB$ to $\bS=\bB\bZ^\dagger$.

\paragraph{Reduced representation and face enumeration.}
Polyhedral preprocessing computes $\bff_0\in\Fc$, a full-column-rank
matrix $\bZ\in\Rb^{d\times t}$ with $\colspan(\bZ)=\Lc$, and an
$H$-representation of the full-dimensional reduced polyhedron $\tFc$:
\begin{equation}
\label{eq:algorithm-reduced-polyhedron-hrep}
\tFc=\{\bx\in\Rb^t:\bA\bx\preceq\bb\},
\qquad
\bA\in\Rb^{p\times t},\quad \bb\in\Rb^p.
\end{equation}

For $\Ic\subseteq[p]$, $\bA_{\Ic,:}$ denotes the submatrix of $\bA$
formed by the rows indexed by $\Ic$, and $\bb_{\Ic}$ denotes the
corresponding subvector of $\bb$.

For $\bx\in\tFc$, define the \textit{active set} of $\bx$ by
\[
\Ic(\bx):=\{i\in[p]:\bA_{i,:}\bx=b_i\}.
\]
The following lemma makes the correspondence between faces and active
sets precise.

\begin{lemma}
\label{lem:face-exact-active-set}
Let $\Dc$ be a nonempty face of $\tFc$ and
$\bx\in\relint(\Dc)$. Define the active set of $\Dc$ by
\[
\Ic(\Dc)
:=
\{i\in[p]:
\bA_{i,:}\by=b_i
\text{ for every }\by\in\Dc\}.
\]
Then $\Ic(\bx)=\Ic(\Dc)$, and
\begin{equation}
\label{eq:face-from-exact-active-set}
\Dc
=
\{\by\in\tFc:
\bA_{\Ic(\Dc),:}\by=\bb_{\Ic(\Dc)}\}.
\end{equation}
Consequently, $\Ic(\Dc)$ uniquely determines $\Dc$. Moreover, if
$\Dc_{\Jc}$ and $\Dc_{\Mc}$ are nonempty faces whose active sets are
$\Jc$ and $\Mc$, respectively, then
$\Dc_{\Jc}\subseteq\Dc_{\Mc}$ if and only if
$\Mc\subseteq\Jc$.
\end{lemma}

\begin{proof}
The inclusion $\Ic(\Dc)\subseteq\Ic(\bx)$ is immediate. Conversely,
suppose that $i\in\Ic(\bx)$ but $i\notin\Ic(\Dc)$. Then some
$\by\in\Dc$ satisfies $\bA_{i,:}\by<b_i$. Since
$\bx\in\relint(\Dc)$, there exists $\eta>0$ such that
$\bz:=\bx+\eta(\bx-\by)$ belongs to $\Dc$. Hence,
\[
\bA_{i,:}\bz
=
b_i+\eta\bigl(b_i-\bA_{i,:}\by\bigr)
>
b_i,
\]
contradicting $\bz\in\tFc$. Thus,
$\Ic(\bx)=\Ic(\Dc)$.

Let
\[
\widehat{\Dc}
:=
\{\by\in\tFc:
\bA_{\Ic(\Dc),:}\by=\bb_{\Ic(\Dc)}\}.
\]
For each $i\in\Ic(\Dc)$, the set
$\{\by\in\tFc:\bA_{i,:}\by=b_i\}$ is a face of $\tFc$.
Therefore, $\widehat{\Dc}$ is a face of $\tFc$, and it contains $\bx$.

Let
$L:=\{\by:\bA_{\Ic(\Dc),:}\by=\bb_{\Ic(\Dc)}\}$.
For every $i\notin\Ic(\Dc)$, the equality
$\Ic(\bx)=\Ic(\Dc)$ gives $\bA_{i,:}\bx<b_i$. Since there are finitely
many such inequalities, there exists a neighborhood of $\bx$ relative
to $L$ on which they all remain strict. This neighborhood is contained
in $\widehat{\Dc}$. Since $\widehat{\Dc}\subseteq L$, it follows that
$\aff(\widehat{\Dc})=L$ and
$\bx\in\relint(\widehat{\Dc})$. Since also
$\bx\in\relint(\Dc)$, the uniqueness assertion in
Lemma~\ref{lem:polyhedral_face_stratification} gives
$\widehat{\Dc}=\Dc$, proving
Eq.~\eqref{eq:face-from-exact-active-set}.

If $\Mc\subseteq\Jc$, then
$\Dc_{\Jc}\subseteq\Dc_{\Mc}$ follows directly from
Eq.~\eqref{eq:face-from-exact-active-set}. Conversely, suppose that
$\Dc_{\Jc}\subseteq\Dc_{\Mc}$. Then every constraint indexed by $\Mc$
is active throughout $\Dc_{\Mc}$, and hence throughout its subset
$\Dc_{\Jc}$. Therefore, $\Mc\subseteq\Jc$.
\end{proof}


Let
$\mathfrak I_{\tFc}
:=
\{\Ic(\Dc):\Dc\text{ is a nonempty face of }\tFc\}$.
By Lemma~\ref{lem:face-exact-active-set}, the map
$\Jc\mapsto\Dc_{\Jc}$ is a bijection from
$\mathfrak I_{\tFc}$ to the nonempty faces of $\tFc$. To compute
$\mathfrak I_{\tFc}$, test each candidate
$\Jc\subseteq[p]$. With $\Jc^c:=[p]\setminus\Jc$, solve
\begin{equation}
\label{eq:face-active-set-enumeration}
\begin{aligned}
\max_{\bx,\varepsilon}\quad & \varepsilon\\
\text{s.t.}\quad
& \bA_{\Jc,:}\bx=\bb_{\Jc},\\
& \bA_{\Jc^c,:}\bx
   \preceq \bb_{\Jc^c}-\varepsilon\bone,\\
& 0\leq\varepsilon\leq1.
\end{aligned}
\end{equation}
The equality constraints make the indices in $\Jc$ active, while
$\varepsilon>0$ forces every remaining constraint to be strict.

\begin{corollary}[Face enumeration by active sets]
\label{cor:face-active-set-enumeration}
For every $\Jc\subseteq[p]$,
Eq.~\eqref{eq:face-active-set-enumeration} has positive optimal value
if and only if $\Jc\in\mathfrak I_{\tFc}$. In that case, the
corresponding face is
$\Dc_{\Jc}
=\{\by\in\tFc:\bA_{\Jc,:}\by=\bb_{\Jc}\}$.
Consequently, solving
Eq.~\eqref{eq:face-active-set-enumeration} for all
$\Jc\subseteq[p]$ enumerates every nonempty face exactly once.
\end{corollary}
\begin{proof}
Suppose that
Eq.~\eqref{eq:face-active-set-enumeration} has positive optimal value.
Then it admits a feasible point $(\bx,\varepsilon)$ with
$\varepsilon>0$. The constraints give
$\bA_{\Jc,:}\bx=\bb_{\Jc}$ and
$\bA_{\Jc^c,:}\bx\ll\bb_{\Jc^c}$, so
$\Ic(\bx)=\Jc$. Let $\Dc$ be the unique face such that
$\bx\in\relint(\Dc)$. Lemma~\ref{lem:face-exact-active-set} gives
$\Ic(\Dc)=\Ic(\bx)=\Jc$ and $\Dc=\Dc_{\Jc}$.

Conversely, suppose that $\Jc=\Ic(\Dc)$ for some nonempty face
$\Dc$, and choose $\bx\in\relint(\Dc)$. By
Lemma~\ref{lem:face-exact-active-set}, $\Ic(\bx)=\Jc$, so
$\bA_{i,:}\bx<b_i$ for every $i\in\Jc^c$. If
$\Jc^c\neq\varnothing$, choose $\varepsilon\in(0,1]$ no larger than
the minimum of these slacks; if $\Jc^c=\varnothing$, take
$\varepsilon=1$. Then $(\bx,\varepsilon)$ is feasible in
Eq.~\eqref{eq:face-active-set-enumeration}, so its optimal value is
positive. The final assertion follows from the bijection
$\Jc\mapsto\Dc_{\Jc}$.
\end{proof}

\paragraph{Classification of Pareto and violating faces.}
For each nonempty face $\Dc$, define its \textit{active-row matrix} by
$\bA_{\Dc}:=\bA_{\Ic(\Dc),:}$. By
Eq.~\eqref{eq:normal-cone-active-rows},
$\Nc_{\tFc}(\Dc)=\Kc_{\bA_{\Dc}}$, so $\bA_{\Dc}$ is a generator
matrix for the normal cone used to classify $\Dc$. Although
$\Ic(\Dc)$ and $\bA_{\Dc}$ depend on the chosen $H$-representation of
$\tFc$, the generated cone
$\Kc_{\bA_{\Dc}}=\Nc_{\tFc}(\Dc)$ is intrinsic. Thus, different finite
$H$-representations may change the active sets and associated
certificate variables, but not the resulting admissible reduced score
cones or the minimum row count.
\begin{lemma}
\label{lem:linear-pareto-face-classification}
A nonempty face $\Dc$ is Pareto if and only if there exist
$\balpha\in\Rb^m$ and $\bmu\in\Rb^{|\Ic(\Dc)|}$ such that
\begin{equation}
\label{eq:pareto-face-classification-feasibility}
(\bC\bZ)^\top\balpha
=
\bA_{\Dc}^\top\bmu,
\qquad
\balpha\succeq\bone,
\qquad
\bmu\succeq\bzero.
\end{equation}
\end{lemma}

\begin{proof}
By Eq.~\eqref{eq:pareto-face-normal-characterization}, $\Dc$ is Pareto
if and only if
$\Kc_{\bA_{\Dc}}\cap\relint(\Kc_{\bC\bZ})\neq\varnothing$.
By Eq.~\eqref{eq:relative-interior-positive-coefficients} and the
definition of $\Kc_{\bA_{\Dc}}$, this is equivalent to the existence of
$\balpha\gg\bzero$ and $\bmu\succeq\bzero$ satisfying
$(\bC\bZ)^\top\balpha=\bA_{\Dc}^\top\bmu$. These conditions are
invariant under common positive scaling of $\balpha$ and $\bmu$, so
$\balpha\gg\bzero$ can equivalently be normalized to
$\balpha\succeq\bone$. This gives
Eq.~\eqref{eq:pareto-face-classification-feasibility}.
\end{proof}

Applying Lemma~\ref{lem:linear-pareto-face-classification} to
$\Dc_{\Jc}$ for each $\Jc\in\mathfrak I_{\tFc}$ classifies every
nonempty face as Pareto or violating. By
Lemma~\ref{lem:face-exact-active-set},
$\Dc_{\Jc}\subseteq\Dc_{\Mc}$ if and only if
$\Mc\subseteq\Jc$. Hence, active-set inclusion tests identify the
maximal Pareto faces $\Gc_1,\ldots,\Gc_M$ and the minimal violating
faces $\Hc_1,\ldots,\Hc_R$.


\paragraph{Feasibility at a fixed row count.}
Fix $s\geq1$ and let
$\bB=[\bb_1^\top;\ldots;\bb_s^\top]\in\Rb^{s\times t}$ be an unknown
reduced generator matrix. We seek algebraic conditions on $\bB$
equivalent to retention and soundness and, under linear--monotone
design, to the additional containment
$\Kc_{\bB}\subseteq\Kc_{\bC\bZ}$.

The retention condition in
Eq.~\eqref{eq:normal-fan-retention} is already existential, whereas the
soundness condition in Eq.~\eqref{eq:normal-fan-soundness} requires
certifying that each relevant normal cone avoids
$\relint(\Kc_{\bB})$. The next lemma gives an existential certificate
for this avoidance.

\begin{lemma}
\label{lem:normal-cone-avoidance-certificate}
Let $\bD\in\Rb^{r\times t}$ and
$\bB\in\Rb^{s\times t}$, where $r\geq0$ and $s\geq1$. Then
$\Kc_{\bD}\cap\relint(\Kc_{\bB})=\varnothing$
if and only if there exists $\by\in\Rb^t$ such that
\begin{equation}
\label{eq:normal-cone-avoidance-certificate-system}
\bD\by\preceq\bzero,
\qquad
\bB\by\succeq\bzero,
\qquad
\bone^\top\bB\by\geq1.
\end{equation}
\end{lemma}

\begin{proof}
By Lemma~\ref{lem:relative-interior-finitely-generated-cone} and the
definition of $\Kc_{\bD}$,
$\Kc_{\bD}\cap\relint(\Kc_{\bB})\neq\varnothing$ if and only if
$\bB^\top\blambda=\bD^\top\bmu$ for some
$\blambda\in\Rb_{++}^s$ and $\bmu\in\Rb_+^r$. Since this equality is
homogeneous in $(\blambda,\bmu)$, we may equivalently impose
$\blambda\succeq\bone$. Writing $\blambda=\bone+\bu$, nonemptiness of
the intersection is therefore equivalent to feasibility of
$\bB^\top\bu-\bD^\top\bmu=-\bB^\top\bone$ with
$\bu\succeq\bzero$ and $\bmu\succeq\bzero$.

By Farkas' lemma, this system is infeasible if and only if there exists
$\by\in\Rb^t$ such that
$\bD\by\preceq\bzero$, $\bB\by\succeq\bzero$, and
$\bone^\top\bB\by>0$. Positive rescaling of $\by$ replaces the last
inequality by $\bone^\top\bB\by\geq1$, proving the claim.
\end{proof}

Geometrically, the vector $\by$ in
Eq.~\eqref{eq:normal-cone-avoidance-certificate-system} separates
$\Kc_{\bD}$ from $\relint(\Kc_{\bB})$: every
$\bq\in\Kc_{\bD}$ satisfies $\bq^\top\by\leq0$, whereas every
$\bq\in\relint(\Kc_{\bB})$ satisfies $\bq^\top\by>0$.

\begin{lemma}
\label{lem:pareto-fixed-row-conditions}
Fix $\bB\in\Rb^{s\times t}$, $s\geq1$.

\begin{enumerate}
\item
$\Kc_{\bB}$ satisfies the Pareto-retention condition if and only if,
for every $j\in[M]$, there exist
$\blambda_j\in\Rb^s$ and
$\bmu_j\in\Rb^{|\Ic(\Gc_j)|}$ such that
\begin{equation}
\label{eq:fixed-row-hit-constraints}
\bB^\top\blambda_j
=
\bA_{\Gc_j}^\top\bmu_j,
\qquad
\blambda_j\succeq\bone,
\qquad
\bmu_j\succeq\bzero.
\end{equation}

\item
$\Kc_{\bB}$ satisfies the Pareto-soundness condition if and only if,
for every $i\in[R]$, there exists $\by_i\in\Rb^t$ such that
\begin{equation}
\label{eq:fixed-row-avoid-constraints}
\bA_{\Hc_i}\by_i\preceq\bzero,
\qquad
\bB\by_i\succeq\bzero,
\qquad
\bone^\top\bB\by_i\geq1.
\end{equation}

\item
$\Kc_{\bB}\subseteq\Kc_{\bC\bZ}$ if and only if, for every
$\ell\in[s]$, there exists $\bnu_\ell\in\Rb_+^m$ such that
\begin{equation}
\label{eq:fixed-row-monotonicity-constraints}
\bb_\ell=(\bC\bZ)^\top\bnu_\ell.
\end{equation}
\end{enumerate}
\end{lemma}


\begin{proof}
For each maximal Pareto face $\Gc_j$,
Eq.~\eqref{eq:normal-fan-retention} requires
$\Nc_{\tFc}(\Gc_j)\cap\relint(\Kc_{\bB})\neq\varnothing$. Since
$\Nc_{\tFc}(\Gc_j)=\Kc_{\bA_{\Gc_j}}$,
Eq.~\eqref{eq:relative-interior-positive-coefficients} makes this
equivalent to
$\bB^\top\blambda_j=\bA_{\Gc_j}^\top\bmu_j$ for some
$\blambda_j\gg\bzero$ and $\bmu_j\succeq\bzero$.
Common positive scaling of $(\blambda_j,\bmu_j)$ gives the equivalent
normalization $\blambda_j\succeq\bone$, yielding
Eq.~\eqref{eq:fixed-row-hit-constraints}. The vector
$\bA_{\Gc_j}^\top\bmu_j$ may be any conic combination of the active
constraint normals of $\Gc_j$.

For each minimal violating face $\Hc_i$,
Eq.~\eqref{eq:normal-fan-soundness} requires
$\Kc_{\bA_{\Hc_i}}\cap\relint(\Kc_{\bB})=\varnothing$.
Lemma~\ref{lem:normal-cone-avoidance-certificate} gives exactly
Eq.~\eqref{eq:fixed-row-avoid-constraints}.

Finally, $\Kc_{\bB}\subseteq\Kc_{\bC\bZ}$ if and only if every
generating vector $\bb_\ell$ belongs to $\Kc_{\bC\bZ}$. By the
V-representation of $\Kc_{\bC\bZ}$, this is equivalent to
Eq.~\eqref{eq:fixed-row-monotonicity-constraints}.
\end{proof}






\begin{corollary}[Fixed-row feasibility]
\label{cor:pareto-fixed-row-feasibility}
Fix $s\geq1$ and $\delta\in\Dfr$. There exists
$\bS\in\Sc_s^\delta(\Fc,\Cc)$ satisfying exact Pareto identification if
and only if
Eqs.~\eqref{eq:fixed-row-hit-constraints}
and~\eqref{eq:fixed-row-avoid-constraints} are jointly feasible in
$\bB$ and the certificate variables, with
Eq.~\eqref{eq:fixed-row-monotonicity-constraints} imposed when
$\delta=\mathsf{lm}$. If $\bB$ is part of a feasible solution, then
$\bS:=\bB\bZ^\dagger$ belongs to $\Sc_s^\delta(\Fc,\Cc)$ and
satisfies exact Pareto identification.
\end{corollary}

\begin{proof}
By Lemma~\ref{lem:pareto-fixed-row-conditions}, the hit and avoidance
systems are equivalent to $\Kc_{\bB}\in\Qex$, and the additional system
for $\delta=\mathsf{lm}$ is equivalent to
$\Kc_{\bB}\subseteq\Kc_{\bC\bZ}$. By the score-cone characterization
established in the proof of
Theorem~\ref{thm:pareto-exact-minimum-generator}, every
$\bS\in\Sc_s^\delta(\Fc,\Cc)$ satisfying exact Pareto identification
therefore yields a feasible $\bB=\bS\bZ$. Conversely, if $\bB$ is
feasible, then $\bS:=\bB\bZ^\dagger$ satisfies $\bS\bZ=\bB$, so the
same characterization gives $\bS\in\Sc_s^\delta(\Fc,\Cc)$ and exact
Pareto identification.
\end{proof}

For fixed $s$, the resulting constraints form a bilinear feasibility
system in $\bB$ and the certificate variables. The only nonlinear terms
are $\bB^\top\blambda_j$ and $\bB\by_i$, so all constraints have degree
at most two. The row count is searched in an outer loop; for each fixed
$s$, exact semialgebraic-feasibility procedures decide feasibility and,
when the system is feasible, construct a solution containing
$\bB$~\cite[Sec.~13.1]{basu2006algorithms}.

\paragraph{Row-count search and score lifting.}
To bound the search, compute a cardinality-minimal generator matrix
$\bB_0\in\Rb^{u\times t}$ of $\Kc_{\bC\bZ}$, where
$u:=\mu(\Kc_{\bC\bZ})$, using the cone-decomposition procedures in
Appendix~\ref{sec:convex_cones}. Set
$\bS_0:=\bB_0\bZ^\dagger$. Then
$\Kc_{\bS_0\bZ}=\Kc_{\bC\bZ}$, so
Proposition~\ref{thm:normal-fan-pareto-preservation} gives exact Pareto
identification and
Proposition~\ref{prop:monotonicity_containment} gives
linear--monotonicity. Thus, an exactly identifying linear--monotone
score with $u$ rows is available. After handling the zero-dimensional
case, only $s=1,\ldots,u-1$ need be tested, in increasing order.
At the first feasible row count, a corresponding generator matrix
$\bB$ is lifted by $\bS:=\bB\bZ^\dagger$; if none of these row counts
is feasible, the procedure returns $\bS_0$.

Algorithm~\ref{alg:minimum-exact-pareto-score} combines the reduced
preprocessing and face enumeration, face classification, fixed-row
feasibility tests, and row-count search with score lifting.
We use the convention $\varepsilon_{\Jc}^\star=-\infty$ when
Eq.~\eqref{eq:face-active-set-enumeration} is infeasible.


\begin{algorithm}[!htbp]
\caption{$\MinExactParetoScore$}
\label{alg:minimum-exact-pareto-score}

\KwIn{$\bC\in\Rb^{m\times d}$, an $H$-representation of
$\Fc\subseteq\Rb^d$, and $\delta\in\Dfr$}

\KwOut{Minimum score dimension $s$ and a corresponding score matrix
$\bS$}

\BlankLine

Compute $\bff_0$, $\bZ$, and
$\tFc=\{\bx\in\Rb^t:\bA\bx\preceq\bb\}$ as in
Eq.~\eqref{eq:algorithm-reduced-polyhedron-hrep}\;

$\Ipareto\gets\varnothing$\;
$\Iviol\gets\varnothing$\;

\ForEach{$\Jc\subseteq[p]$}{
    $\varepsilon_{\Jc}^\star\gets$ optimal value of
    Eq.~\eqref{eq:face-active-set-enumeration} for $\Jc$\;

    \If{$\varepsilon_{\Jc}^\star>0$}{
        \eIf{Eq.~\eqref{eq:pareto-face-classification-feasibility}
        is feasible for $\Jc$}{
            $\Ipareto\gets\Ipareto\cup\{\Jc\}$\;
        }{
            $\Iviol\gets\Iviol\cup\{\Jc\}$\;
        }
    }
}

$\{\Jc_1^{\Psf},\ldots,\Jc_M^{\Psf}\}
\gets
\{\Jc\in\Ipareto:
\nexists\,\Mc\in\Ipareto
\text{ with }\Mc\subsetneq\Jc\}$\;

$\{\Jc_1^{\Vsf},\ldots,\Jc_R^{\Vsf}\}
\gets
\{\Jc\in\Iviol:
\nexists\,\Mc\in\Iviol
\text{ with }\Jc\subsetneq\Mc\}$\;

\lIf{$R=0$}{\Return{$(0,\bzero_{0\times d})$}}

\lIf{$M=0$}{\Return{$(1,\bone^\top\bC)$}}

\BlankLine

$\bS_0\gets\ImprovLinMonotone(\bC,\bZ)$
\tcp*[r]{Algorithm~\ref{alg:improv-linear-monotone}}

$u\gets$ number of rows of $\bS_0$\;

\For{$s\gets1$ \KwTo $u-1$}{
    Decide joint feasibility of
    Eqs.~\eqref{eq:fixed-row-hit-constraints}
    and~\eqref{eq:fixed-row-avoid-constraints}, adding
    Eq.~\eqref{eq:fixed-row-monotonicity-constraints} if
    $\delta=\mathsf{lm}$\;

    \lIf{feasible with matrix $\bB$}{
        \Return{$(s,\bB\bZ^\dagger)$}
    }
}

\Return{$(u,\bS_0)$}\;
\end{algorithm}

\begin{theorem}
\label{thm:minimum-exact-pareto-score-correctness}
Algorithm~\ref{alg:minimum-exact-pareto-score} terminates and returns
$(s,\bS)$ such that
$s=\sEx(\Fc,\Cc;\delta)$,
$\bS\in\Sc_{s}^{\delta}(\Fc,\Cc)$, and, for
$S(\bff)=\bS\bff$,
$\pareto(S;\Fc)=\pareto_{\Cc}(\Fc)$.
\end{theorem}

\begin{proof}
By Corollary~\ref{cor:face-active-set-enumeration}, the first loop
retains exactly the active sets in $\mathfrak I_{\tFc}$, one for each
nonempty face of $\tFc$. Lemma~\ref{lem:linear-pareto-face-classification}
classifies the corresponding faces exactly, so the loop constructs
$\Ipareto$ and $\Iviol$. Moreover,
Lemma~\ref{lem:face-exact-active-set} gives
$\Dc_{\Jc}\subseteq\Dc_{\Mc}$ if and only if
$\Mc\subseteq\Jc$. Hence, the subsequent assignments recover precisely
the exact active sets of the maximal Pareto and minimal violating faces.

Recall that $M$ and $R$ denote the numbers of maximal Pareto and
minimal violating faces, respectively. If $R=0$, no violating face
exists, so $\pareto_{\Cc}(\tFc)=\tFc$. The zero-dimensional score is
therefore exactly identifying and optimal.

If $M=0$, the maximal-Pareto-face cover in
Lemma~\ref{lem:pareto-face-normal-characterization} gives
$\pareto_{\Cc}(\tFc)=\varnothing$. By
Theorem~\ref{thm:pareto-soundness-dimension}, the scalar score
$S_0(\bff)=\bone^\top\bC\bff$ is linear--monotone and Pareto sound.
Hence $\pareto(S_0;\Fc)=\varnothing$, so $S_0$ satisfies exact Pareto
identification. Since every zero-dimensional score satisfies
$\pareto(S;\Fc)=\Fc\neq\varnothing$, one row is optimal.

Suppose henceforth that $M\geq1$ and $R\geq1$. In particular,
$\pareto_{\Cc}(\tFc)\neq\tFc$, so no zero-dimensional score satisfies
exact Pareto identification.

By Theorem~\ref{thm:improv-linear-monotone},
Algorithm~\ref{alg:improv-linear-monotone} returns a matrix $\bS_0$
with $\Kc_{\bS_0\bZ}=\Kc_{\bC\bZ}$. This conclusion holds whether
$\Kc_{\bC\bZ}$ is pointed or nonpointed. Consequently, the feature and
score preorders coincide on $\Fc$, so $\bS_0$ is linear--monotone and
exactly identifies the Pareto set. Let $u$ be the number of rows of
$\bS_0$. Then $\bS_0$ is a valid $u$-row output under either design
class.

For each $s\in\{1,\ldots,u-1\}$,
Corollary~\ref{cor:pareto-fixed-row-feasibility} shows that the system
tested by the algorithm is feasible if and only if there exists
$\bS\in\Sc_s^\delta(\Fc,\Cc)$ satisfying exact Pareto identification.
If $\bB$ is part of a feasible solution, the lifting
$\bS=\bB\bZ^\dagger$ gives such a score matrix.

There are finitely many candidate active sets and finitely many row
counts $s<u$, and each invoked feasibility procedure terminates.
The algorithm tests the row counts in increasing order. It therefore
returns the smallest row count admitting an exactly identifying score;
if no $s<u$ is feasible, it returns the exactly identifying matrix
$\bS_0$ with $u$ rows. Consequently, the returned pair
$(s,\bS)$ satisfies
$s=\sEx(\Fc,\Cc;\delta)$,
$\bS\in\Sc_{s}^\delta(\Fc,\Cc)$, and
$\pareto(S;\Fc)=\pareto_{\Cc}(\Fc)$.
\end{proof}




In addition to the polyhedral preprocessing and computation of the
fallback score $\bS_0$ when needed, the procedure solves at most $2^p$
face-enumeration linear programs, one linear feasibility problem for
each enumerated face, and at most $\max\{u-1,0\}$ bilinear
feasibility problems.
For a fixed row count $s$, the corresponding system contains $M$ hit
certificates, $R$ avoidance certificates, and, under linear--monotone
design, $s$ cone-membership certificates. No polynomial-time guarantee
is asserted.

The next subsection studies a stronger fixed-witness restriction with a
strict nested-polytope formulation. 
The final subsection treats smooth convex feature spaces
and shows that exact Pareto identification forces
$\Kc_{\bS\bZ}=\Kc_{\bC\bZ}$ when
$\Kc_{\bC\bZ}$ is not a linear subspace.


\subsection{Fixed-Witness Inner-Cone Restriction and Nested Polytopes}
\label{app:pareto-nested-polytope}

The general minimum-generator formulation permits retention
witnesses to depend on the candidate score cone $\Qc$.
Here we fix a witness for each maximal Pareto face before
choosing $\Qc$ and require it to belong to $\relint(\Qc)$.
We also impose
$\Qc\setminus\{\bzero\}\subseteq\relint(\Kc_{\bC\bZ})$,
which ensures soundness.
These stronger sufficient conditions yield exactly identifying
linear--monotone scores and a strict nested-polytope formulation.

Assume throughout that $\Kc_{\bC\bZ}$ is nonzero and pointed
and that $\pareto_{\Cc}(\tFc)\neq\varnothing$.



\subsubsection{Fixed-Witness Inner-Cone Restriction}

Enumerate the maximal Pareto faces of $\tFc$ as
$\Gc_1,\ldots,\Gc_M$. For each $j\in[M]$, fix
\begin{equation}
\label{eq:fixed-pareto-witness}
\bq_j
\in
\Nc_{\tFc}(\Gc_j)
\cap
\relint(\Kc_{\bC\bZ}).
\end{equation}
Such a witness exists by
Eq.~\eqref{eq:pareto-face-normal-characterization}. Moreover, $\bq_j$
exposes $\Gc_j$ exactly. Indeed, the maximizing face
$\Dc_j:=\argmax_{\bx\in\tFc}\bq_j^\top\bx$ contains $\Gc_j$ and is a
Pareto face by Eq.~\eqref{eq:pareto-face-normal-characterization}; the
maximality of $\Gc_j$ therefore gives $\Dc_j=\Gc_j$.

For the fixed witnesses in Eq.~\eqref{eq:fixed-pareto-witness}, define
\begin{equation}
\label{eq:fixed-witness-inner-cone-dimension}
\begin{aligned}
s_{\mathrm{fw}}^\star(\bq_1,\ldots,\bq_M)
:=
\min\Bigl\{
\mu(\Qc):\,
&\Qc\subseteq\Rb^t\text{ is a polyhedral cone},\\
&\bq_j\in\relint(\Qc)
\quad\forall\,j\in[M],\\
&\Qc\setminus\{\bzero\}
\subseteq\relint(\Kc_{\bC\bZ})
\Bigr\}.
\end{aligned}
\end{equation}
The constraints $\bq_j\in\relint(\Qc)$ enforce
Eq.~\eqref{eq:normal-fan-retention}.
Every feasible $\Qc$ is nonzero and pointed, so
$\relint(\Qc)\subseteq\Qc\setminus\{\bzero\}
\subseteq\relint(\Kc_{\bC\bZ})$.
By Eq.~\eqref{eq:pareto-face-normal-characterization},
$\relint(\Qc)$ therefore avoids the normal cones of
violating faces, giving
Eq.~\eqref{eq:normal-fan-soundness}.

\begin{proposition}
\label{prop:fixed-witness-inner-cone-exact}
Let $\Qc$ be feasible in
Eq.~\eqref{eq:fixed-witness-inner-cone-dimension}, choose a
minimum-row generator matrix $\bB$ of $\Qc$, and set
$\bS:=\bB\bZ^\dagger$. Then $S(\bff)=\bS\bff$ is linear--monotone and
satisfies exact Pareto identification. Consequently,
\begin{equation}
\label{eq:fixed-witness-exact-upper-bound}
\sEx(\Fc,\Cc;\mathsf{lin})
\leq
\sEx(\Fc,\Cc;\mathsf{lm})
\leq
s_{\mathrm{fw}}^\star(\bq_1,\ldots,\bq_M).
\end{equation}
\end{proposition}

\begin{proof}
The identity $\bS\bZ=\bB$ gives $\Kc_{\bS\bZ}=\Qc$. For every
$j\in[M]$, Eq.~\eqref{eq:fixed-pareto-witness} and feasibility of
$\Qc$ give
$\bq_j\in\Nc_{\tFc}(\Gc_j)\cap\relint(\Qc)$, so
Eq.~\eqref{eq:normal-fan-retention} holds.

To verify Eq.~\eqref{eq:normal-fan-soundness}, let $\Hc$ be a minimal
violating face and suppose that there exists
$\bq\in\Nc_{\tFc}(\Hc)\cap\relint(\Qc)$. The inner-cone
condition implies $\Qc\subseteq\Kc_{\bC\bZ}$. Since
$\Kc_{\bC\bZ}$ is pointed and $\Qc$ contains the nonzero witnesses,
$\Qc$ is nonzero and pointed; hence,
$\bzero\notin\relint(\Qc)$. In particular, $\bq\neq\bzero$, so the
inner-cone condition gives $\bq\in\relint(\Kc_{\bC\bZ})$.
Together with $\bq\in\Nc_{\tFc}(\Hc)$,
Eq.~\eqref{eq:pareto-face-normal-characterization} gives
$\Hc\subseteq\pareto_{\Cc}(\tFc)$, contradicting
$\Hc\not\subseteq\pareto_{\Cc}(\tFc)$ because $\Hc$ is violating.
Thus, Eq.~\eqref{eq:normal-fan-soundness} holds, and
Proposition~\ref{thm:normal-fan-pareto-preservation} gives exact Pareto
identification.

Finally, $\Qc\subseteq\Kc_{\bC\bZ}$ implies monotonicity by
Proposition~\ref{prop:monotonicity_containment}. The matrix $\bB$ has
$\mu(\Qc)$ rows. Minimizing over the feasible cones in
Eq.~\eqref{eq:fixed-witness-inner-cone-dimension} and using
$\Sc_s^{\mathsf{lm}}(\Fc,\Cc)
\subseteq
\Sc_s^{\mathsf{lin}}(\Fc,\Cc)$ proves
Eq.~\eqref{eq:fixed-witness-exact-upper-bound}.
\end{proof}

\subsubsection{Compact Bases and Strict Nested Polytopes}

Intersecting the candidate cones with a common affine hyperplane
converts the minimum-generator problem into a minimum-vertex problem
for compact polytopes.
Choose $\bw\in\relint(\Kc_{\bC\bZ}^*)$, and define
\begin{equation}
\label{eq:comparison-cone-compact-base}
\Bc_{\mathrm{out}}
:=
\{\bq\in\Kc_{\bC\bZ}:\bw^\top\bq=1\}.
\end{equation}
By Lemma~\ref{lem:cone-base-generator-correspondence},
$\Bc_{\mathrm{out}}$ is a compact polytope and a base of
$\Kc_{\bC\bZ}$.

Normalize the witnesses in Eq.~\eqref{eq:fixed-pareto-witness} by
$\widehat{\bq}_j:=\bq_j/(\bw^\top\bq_j)$, and set
\begin{equation}
\label{eq:normalized-witness-polytope}
\Pc_{\mathrm{in}}
:=
\conv\{\widehat{\bq}_1,\ldots,\widehat{\bq}_M\}.
\end{equation}
Eq.~\eqref{eq:cone-base-relative-interior} gives
$\widehat{\bq}_j\in\relint(\Bc_{\mathrm{out}})$ for every $j$, and
the convexity of relative interiors yields
$\Pc_{\mathrm{in}}\subseteq\relint(\Bc_{\mathrm{out}})$.
For every nonzero polyhedral cone
$\Qc\subseteq\Kc_{\bC\bZ}$, write
$\Bc_{\Qc}:=\{\bq\in\Qc:\bw^\top\bq=1\}$.

\begin{proposition}[Strict nested-polytope formulation]
\label{thm:fixed-witness-nested-polytope}
Under the assumptions of this subsection,
\begin{equation}
\label{eq:fixed-witness-nested-polytope}
\begin{aligned}
s_{\mathrm{fw}}^\star(\bq_1,\ldots,\bq_M)
=
\min\Bigl\{
&|\operatorname{vert}(\Bc)|:\,
\Bc\subseteq\Rb^t\text{ is a nonempty polytope},
\\&
\Pc_{\mathrm{in}}\subseteq\relint(\Bc),
\qquad
\Bc\subseteq\relint(\Bc_{\mathrm{out}})
\Bigr\}.
\end{aligned}
\end{equation}
\end{proposition}

\begin{proof}
Let $\Qc$ be feasible in
Eq.~\eqref{eq:fixed-witness-inner-cone-dimension} and set
$\Bc:=\Bc_{\Qc}$. By
Eqs.~\eqref{eq:cone-base-relative-interior}
and~\eqref{eq:cone-base-generator-count},
$\bq_j\in\relint(\Qc)$ if and only if
$\widehat{\bq}_j\in\relint(\Bc)$, and
$\mu(\Qc)=|\operatorname{vert}(\Bc)|$. Since
$\relint(\Bc)$ is convex, the witness conditions are equivalent to
$\Pc_{\mathrm{in}}\subseteq\relint(\Bc)$. The inner-cone condition
implies $\Bc\subseteq\relint(\Bc_{\mathrm{out}})$ by
Lemma~\ref{lem:cone-base-generator-correspondence}. Thus, every feasible
cone yields a feasible intermediate polytope with the same objective
value.

Conversely, let $\Bc$ be feasible in
Eq.~\eqref{eq:fixed-witness-nested-polytope}, and set
$\Qc:=\cone(\Bc)$. Then $\Qc$ is a nonzero polyhedral cone contained
in $\Kc_{\bC\bZ}$. Since $\Bc$ is convex and
$\bw^\top\bq=1$ for every $\bq\in\Bc$, one has
$\Bc=\Bc_{\Qc}$. The inclusion
$\Bc\subseteq\relint(\Bc_{\mathrm{out}})$ and
Eq.~\eqref{eq:cone-base-relative-interior} give
$\Bc\subseteq\relint(\Kc_{\bC\bZ})$. Every nonzero vector in $\Qc$
is a positive multiple of a point of $\Bc$, so
$\Qc\setminus\{\bzero\}\subseteq\relint(\Kc_{\bC\bZ})$.
Moreover, $\Pc_{\mathrm{in}}\subseteq\relint(\Bc)$ gives
$\widehat{\bq}_j\in\relint(\Bc_{\Qc})$ and therefore
$\bq_j\in\relint(\Qc)$ for every $j$ by
Eq.~\eqref{eq:cone-base-relative-interior}. Hence, $\Qc$ is feasible in
Eq.~\eqref{eq:fixed-witness-inner-cone-dimension}. Finally,
Eq.~\eqref{eq:cone-base-generator-count} gives
$\mu(\Qc)=|\operatorname{vert}(\Bc)|$. Taking minima in both
directions proves Eq.~\eqref{eq:fixed-witness-nested-polytope}.
\end{proof}
In Eq.~\eqref{eq:fixed-witness-nested-polytope}, the condition
$\Pc_{\mathrm{in}}\subseteq\relint(\Bc)$ enforces retention through the
fixed witnesses, while
$\Bc\subseteq\relint(\Bc_{\mathrm{out}})$ is the normalized inner-cone
restriction.

For a feasible $\Bc$ with vertices $\bv_1,\ldots,\bv_s$, let
$\bV\in\Rb^{s\times t}$ have rows $\bv_1^\top,\ldots,\bv_s^\top$ and
set $\bS:=\bV\bZ^\dagger$. Then
$\Kc_{\bS\bZ}=\cone(\Bc)$, and
Proposition~\ref{prop:fixed-witness-inner-cone-exact} shows that $S$ is
linear--monotone and exactly identifies the Pareto set.

\begin{corollary}
\label{cor:fixed-witness-dimension-bounds}
The restricted dimension satisfies
\begin{equation}
\label{eq:fixed-witness-dimension-bounds}
\affdim(\Pc_{\mathrm{in}})+1
\leq
s_{\mathrm{fw}}^\star(\bq_1,\ldots,\bq_M)
\leq
\min\bigl\{
|\operatorname{vert}(\Pc_{\mathrm{in}})|,
\mu(\Kc_{\bC\bZ})
\bigr\}.
\end{equation}
In particular, if $\Pc_{\mathrm{in}}$ is a simplex, then
$s_{\mathrm{fw}}^\star(\bq_1,\ldots,\bq_M)
=\affdim(\Pc_{\mathrm{in}})+1$.
\end{corollary}

\begin{proof}
Let $\Bc$ be feasible in
Eq.~\eqref{eq:fixed-witness-nested-polytope}. Since
$\Pc_{\mathrm{in}}\subseteq\relint(\Bc)$,
$\affdim(\Bc)\geq\affdim(\Pc_{\mathrm{in}})$. Every nonempty
$r$-dimensional polytope has at least $r+1$ vertices, which proves the
lower bound in Eq.~\eqref{eq:fixed-witness-dimension-bounds}.

For the first upper bound, choose
$\bz\in\relint(\Pc_{\mathrm{in}})$. Since
$\Pc_{\mathrm{in}}$ is compact and 
$\Pc_{\mathrm{in}}\subseteq\relint(\Bc_{\mathrm{out}})$, for some $\eta>1$ sufficiently close to
one, the homothetic expansion
$\Bc_{\eta}:=\bz+\eta(\Pc_{\mathrm{in}}-\bz)$ satisfies 
$\Bc_{\eta}\subseteq \relint(\Bc_{\mathrm{out}})$. For every
$\bp\in\Pc_{\mathrm{in}}$, 
$\bz+\eta^{-1}(\bp-\bz)\in \relint(\Pc_{\mathrm{in}})$; hence,
$\bp\in\relint(\Bc_{\eta})$ and $\Pc_{\mathrm{in}}\subseteq \relint(\Bc_{\eta})$. The homothety preserves the number of
vertices, so $\Bc_{\eta}$ is feasible in
Eq.~\eqref{eq:fixed-witness-nested-polytope} and has
$|\operatorname{vert}(\Pc_{\mathrm{in}})|$ vertices.

For the second upper bound, choose
$\by\in\relint(\Bc_{\mathrm{out}})$. Since
$\Pc_{\mathrm{in}}$ is compact and 
$\Pc_{\mathrm{in}}\subseteq \relint(\Bc_{\mathrm{out}})$, choose $\lambda\in(0,1)$ sufficiently
close to one that
$\by+\lambda^{-1}(\Pc_{\mathrm{in}}-\by)
\subseteq\relint(\Bc_{\mathrm{out}})$.
Then $\Bc_{\lambda}:=\by+\lambda(\Bc_{\mathrm{out}}-\by)$ satisfies
$\Pc_{\mathrm{in}}\subseteq\relint(\Bc_{\lambda})$. Since
$\lambda<1$ and $\by\in\relint(\Bc_{\mathrm{out}})$, one also has
$\Bc_{\lambda}\subseteq\relint(\Bc_{\mathrm{out}})$. The homothety
preserves the number of vertices, and
Eq.~\eqref{eq:cone-base-generator-count} gives
$|\operatorname{vert}(\Bc_{\mathrm{out}})|
=\mu(\Kc_{\bC\bZ})$. This proves the second upper bound. The simplex
claim follows because a simplex has
$\affdim(\Pc_{\mathrm{in}})+1$ vertices.
\end{proof}


The general minimizations in
Eqs.~\eqref{eq:pareto-exact-minimum-generator-linear}
and~\eqref{eq:pareto-exact-minimum-generator-monotone} allow the
retention witnesses to vary with $\Qc$ and impose
Eq.~\eqref{eq:normal-fan-soundness} for soundness, without requiring
$\Qc\setminus\{\bzero\}\subseteq\relint(\Kc_{\bC\bZ})$.
Linear--monotone design additionally requires
$\Qc\subseteq\Kc_{\bC\bZ}$.

Therefore, $s_{\mathrm{fw}}^\star(\bq_1,\ldots,\bq_M)$ gives a
generally conservative upper bound on both
$\sEx(\Fc,\Cc;\mathsf{lin})$ and $\sEx(\Fc,\Cc;\mathsf{lm})$, as stated
in Eq.~\eqref{eq:fixed-witness-exact-upper-bound}. Its value may also
depend on the chosen witnesses; optimizing their selection is not
part of the restricted formulation above.

Pointedness is used to obtain the compact base in
Eq.~\eqref{eq:comparison-cone-compact-base}. If $\Kc_{\bC\bZ}$ is
nonpointed, this strict nested-polytope representation is unavailable,
and the general normal-fan and minimum-generator formulations remain the
appropriate characterizations.


\subsection{Smooth Convex Feature Spaces}
\label{app:pareto-smooth-strictly-convex}

Theorem~\ref{thm:exact-pareto-smooth-strictly-convex} follows
from a characterization of the outer unit normals at
Pareto-optimal points.
Let $\Xc\subseteq\Rb^t$ be compact, full-dimensional,
and convex, with $C^1$ boundary, and write
$\Sb^{t-1}:=\{\bn\in\Rb^t:\lVert\bn\rVert_2=1\}$.
The Gauss map
$\bn_{\Xc}:\partial\Xc\to\Sb^{t-1}$
assigns to each $\bx\in\partial\Xc$ its unique outer unit
normal, the unit vector in $\Nc_{\Xc}(\bx)$.


\begin{lemma}
\label{lem:pareto-smooth-strictly-convex-body}
Let $\Hc\subseteq\Rb^t$ be a closed convex cone, with
strict dominance induced by
$\Hc\setminus\lineality(\Hc)$.
If $\Hc^*$ is a linear subspace, then
$\pareto_{\Hc}(\Xc)=\Xc$.
Otherwise, $\pareto_{\Hc}(\Xc)\subseteq\partial\Xc$
and
\begin{equation}
\label{eq:pareto-smooth-strictly-convex-body}
\bn_{\Xc}\bigl(\pareto_{\Hc}(\Xc)\bigr)
=
\Hc^*\cap\Sb^{t-1}.
\end{equation}
\end{lemma}

\begin{proof}
If $\Hc^*$ is a linear subspace, biduality gives
$\Hc=(\Hc^*)^\perp$, so $\Hc$ is also a linear subspace.
There are then no strict $\Hc$-improvements, and every
point of $\Xc$ is Pareto optimal.

Suppose $\Hc^*$ is not a linear subspace.
Then $\Hc$ contains a strict improvement direction.
No interior point of $\Xc$ can therefore be Pareto
optimal, so $\pareto_{\Hc}(\Xc)\subseteq\partial\Xc$.
We first show that the outer unit normal at every
Pareto-optimal point belongs to $\Hc^*$.
For the reverse inclusion, we show that every unit
vector in $\Hc^*$ exposes a face of $\Xc$ containing
at least one Pareto-optimal point.

\paragraph{Normals at Pareto-optimal points.}
Let $\bx\in\pareto_{\Hc}(\Xc)$.
Since $\Hc$ is not a linear subspace, every vector in
$\relint(\Hc)$ belongs to
$\Hc\setminus\lineality(\Hc)$.
Pareto optimality therefore implies
\[
\interior(\Xc-\bx)\cap\relint(\Hc)=\varnothing.
\]
By separation of these two convex sets, there exists
a nonzero vector $\bq$ defining a separating hyperplane.
Since both closures contain $\bzero$, the separating
hyperplane passes through the origin.
Taking closures and choosing the orientation of $\bq$
accordingly gives
\[
\bq^\top(\by-\bx)\leq0
\quad\text{for every }\by\in\Xc,
\qquad
\bq^\top\bh\geq0
\quad\text{for every }\bh\in\Hc.
\]
Thus, $\bq\in\Nc_{\Xc}(\bx)\cap\Hc^*$.
Since $\bx$ has a unique outer unit normal,
$\bn_{\Xc}(\bx)=\bq/\|\bq\|_2\in\Hc^*$.

\paragraph{Pareto-optimal points on exposed faces.}
Conversely, fix $\bq\in\Hc^*\cap\Sb^{t-1}$.
We seek a Pareto-optimal point whose outer unit normal
is $\bq$.
Consider the exposed face
\[
F(\bq):=\argmax_{\by\in\Xc}\bq^\top\by.
\]
By compactness of $\Xc$, the face $F(\bq)$ is nonempty
and compact.
For every $\bx\in F(\bq)$, the optimality of $\bx$
implies that $\bq^\top(\by-\bx)\leq0$ for every
$\by\in\Xc$, so $\bq\in\Nc_{\Xc}(\bx)$.
Since $\partial\Xc$ is $C^1$, each boundary point
has a unique outer unit normal.
Thus, $\|\bq\|_2=1$ implies
$\bn_{\Xc}(\bx)=\bq$ for every $\bx\in F(\bq)$.
It therefore suffices to show that $F(\bq)$ contains
at least one Pareto-optimal point.

First, observe that any point in $\Xc$ dominating a
point in $F(\bq)$ must itself belong to $F(\bq)$.
Indeed, let $\bx\in F(\bq)$ and suppose that
$\by-\bx\in\Hc$ for some $\by\in\Xc$.
Since $\bq\in\Hc^*$, we have
$\bq^\top\by\geq\bq^\top\bx$.
On the other hand, since $\bx$ maximizes
$\bq^\top\by$ over $\Xc$, the reverse inequality
holds as well.
Thus, $\bq^\top\by=\bq^\top\bx$, so $\by\in F(\bq)$.

Consequently, it suffices to find a point in $F(\bq)$
that is not strictly dominated by any other point
in $F(\bq)$.
To do so, we maximize a second linear functional over
$F(\bq)$ that is strictly increasing along every
strict $\Hc$-improvement.

Choose $\bw\in\relint(\Hc^*)$.
We first verify that
\[
\bw^\top\bh>0
\qquad\text{for every }
\bh\in\Hc\setminus\lineality(\Hc).
\]
Fix such a vector $\bh$.
Since $-\bh\notin\Hc=(\Hc^*)^*$, there exists
$\bv\in\Hc^*$ such that $\bv^\top(-\bh)<0$,
or equivalently, $\bv^\top\bh>0$.
Moreover, since $\bw\in\relint(\Hc^*)$ and
$\bv\in\spann(\Hc^*)$, we have
$\bw-\epsilon\bv\in\Hc^*$ for all sufficiently
small $\epsilon>0$.
It follows that
$(\bw-\epsilon\bv)^\top\bh\geq0$, and hence
$\bw^\top\bh\geq\epsilon\bv^\top\bh>0$.

Now choose
$\bx\in\argmax_{\by\in F(\bq)}\bw^\top\by$,
which exists by compactness of $F(\bq)$.
If some $\by\in\Xc$ strictly dominated $\bx$,
then $\by$ would belong to $F(\bq)$ by the preceding
argument. Since
$\by-\bx\in\Hc\setminus\lineality(\Hc)$,
we would have $\bw^\top\by>\bw^\top\bx$,
contradicting the choice of $\bx$.
Thus, $\bx$ is Pareto optimal and
$\bn_{\Xc}(\bx)=\bq$, proving
\eqref{eq:pareto-smooth-strictly-convex-body}.
\end{proof}



\exactparetosmoothstrictlyconvex*

\begin{proof}
By Proposition~\ref{prop:v_h_duality}, the dual of
$\Hc_{\bC\bZ}$ is $\Kc_{\bC\bZ}$. If this cone is a linear
subspace, Lemma~\ref{lem:pareto-smooth-strictly-convex-body}
gives $\pareto_{\Cc}(\tFc)=\tFc$. The zero-dimensional score
induces the same Pareto set and is admissible under both design
classes, proving the first case of
Eq.~\eqref{eq:pareto-exact-smooth-strictly-convex-dimension}.

Suppose instead that $\Kc_{\bC\bZ}$ is not a linear subspace,
and let $\bS\in\Rb^{s\times d}$ satisfy exact Pareto
identification. The same lemma gives
$\pareto_{\Cc}(\tFc)\subseteq\partial\tFc\subsetneq\tFc$.
The cone $\Kc_{\bS\bZ}$ cannot be a linear subspace, since
otherwise the lemma would give $\pareto(S;\tFc)=\tFc$.
Since exact Pareto identification gives
$\pareto(S;\tFc)=\pareto_{\Cc}(\tFc)$, the outer unit
normals at the score-Pareto points coincide with those
at the feature-Pareto points.
Applying~\eqref{eq:pareto-smooth-strictly-convex-body}
to the two comparison cones therefore gives
\begin{equation}
\label{eq:pareto-exact-smooth-spherical-sections}
\begin{aligned}
\Kc_{\bS\bZ}\cap\Sb^{t-1}
&=\bn_{\tFc}\bigl(\pareto(S;\tFc)\bigr)\\
&=\bn_{\tFc}\bigl(\pareto_{\Cc}(\tFc)\bigr)\\
&=\Kc_{\bC\bZ}\cap\Sb^{t-1}.
\end{aligned}
\end{equation}

Every nonzero cone is generated by its intersection with
$\Sb^{t-1}$, so
$\Kc_{\bS\bZ}=\Kc_{\bC\bZ}$, proving
Eq.~\eqref{eq:pareto-exact-smooth-strictly-convex-cone-equality}.
Since the rows of $\bS\bZ$ generate this cone, necessarily
$s\geq\mu(\Kc_{\bC\bZ})$.

For the matching upper bound, choose
$\bB\in\Rb^{\mu(\Kc_{\bC\bZ})\times t}$ with
$\Kc_{\bB}=\Kc_{\bC\bZ}$, and set
$\bS:=\bB\bZ^\dagger$. Then $\bS\bZ=\bB$, so
$\Kc_{\bS\bZ}=\Kc_{\bC\bZ}$ and, by cone duality,
$\Hc_{\bS\bZ}=\Hc_{\bC\bZ}$.
Thus, the feature and score preorders coincide on $\Fc$,
and the resulting score is linear--monotone and satisfies
exact Pareto identification. Its dimension is
$\mu(\Kc_{\bC\bZ})$, establishing the second case of
Eq.~\eqref{eq:pareto-exact-smooth-strictly-convex-dimension}.
\end{proof}


\section{Proofs and Auxiliary Results for Relaxed Improvement}
\label{app:relaxed-improvement}
This appendix proves the results of
Section~\ref{sec:relaxed-improvement}. We first establish the
reduced-space characterization, basis invariance, and realization of
finitely generated reduced score cones. We then follow the order of the
main text. The order-normalized subsection proves the shifted-dual-cone
representation, the direct and inverse dimension frontiers, the boundary
cases, the facet-normalized formulation, and the square-to-triangle
example. The absolute-deviation subsection establishes the distance and
comparison-witness representations, the recession and radial results,
the unrestricted and linear--monotone frontiers, and the aligned and
norm-ball specializations.


\subsection{Reduced-Space Equivalences}
\label{sec:app-relaxed-reduced-coordinates}

The relaxed objective is stated on the feature set $\Fc$, but it depends
only on realized differences in $\Lc$. The following result verifies the
reduced inclusion used throughout the section and the corresponding cone
representation of monotonicity.

\begin{proposition}[Reduced-space characterization]
\label{prop:relaxed-reduced-monotonicity-app}
Fix $\epsilon\geq0$. For every $\bS\in\Rb^{s\times d}$,
Eq.~\eqref{eq:relaxed-improvementobj} is equivalent to
Eq.~\eqref{eq:relaxed-improvement-reduced}.
Moreover, the score map associated with $\bS$ is monotone on $\Fc$
if and only if
$\Dc\cap\Hc_{\bC\bZ}\subseteq\Hc_{\bS\bZ}$.
If $\Fc$ is directionally rich, this is equivalent to
$\Hc_{\bC\bZ}\subseteq\Hc_{\bS\bZ}$, or, dually,
$\Kc_{\bS\bZ}\subseteq\Kc_{\bC\bZ}$.
\end{proposition}
\begin{proof}
Let $\bff,\bff'\in\Fc$. Since
$\bff'-\bff\in\Lc$, there is a unique $\bx\in\Rb^t$ such that
$\bff'-\bff=\bZ\bx$. The score declares this movement weakly improving
if and only if
$\bS\bZ\bx\succeq\bzero$, equivalently
$\bx\in\Hc_{\bS\bZ}$. Under the reduced-space convention of
Section~\ref{sec:relaxed-reduced-formulation}, the movement is accepted
at tolerance $\epsilon$ if and only if $\bx\in\Ac_\epsilon$.
As $\bff,\bff'$ vary over $\Fc$, the corresponding reduced movements
range over $\Dc$. Hence,
Eq.~\eqref{eq:relaxed-improvementobj} is equivalent to
Eq.~\eqref{eq:relaxed-improvement-reduced}.

Similarly, $\bff'\succeq_{\Cc}\bff$ if and only if
$\bC\bZ\bx\succeq\bzero$, equivalently
$\bx\in\Hc_{\bC\bZ}$.
Thus, the score map is monotone on $\Fc$ if and only if
$\Dc\cap\Hc_{\bC\bZ}\subseteq\Hc_{\bS\bZ}$.

If $\Fc$ is directionally rich,
Proposition~\ref{prop:monotonicity_containment} shows that this condition
is equivalent to
$\Hc_{\bC\bZ}\subseteq\Hc_{\bS\bZ}$, or, equivalently,
$\Kc_{\bS\bZ}\subseteq\Kc_{\bC\bZ}$.
\end{proof}


\begin{lemma}
\label{lem:relaxed-basis-invariance-app}
Let $\bR\in\Rb^{t\times t}$ be invertible and set
$\widehat{\bZ}:=\bZ\bR$.
Let $\widehat{\Dc}$ denote the reduced movement set induced by
$\widehat{\bZ}$. For every $\epsilon\geq0$, define the corresponding
reduced acceptance set by
\[
\widehat{\Ac}_\epsilon
:=
\left\{
\bx\in\Rb^t:
\widehat{\bZ}\bx\in\Ac_\epsilon
\right\},
\]
where $\Ac_\epsilon$ on the right denotes the ambient acceptance set.
Then, in the coordinates induced by $\widehat{\bZ}$,
\begin{equation}
\label{eq:relaxed-basis-transformations-app}
\begin{aligned}
\widehat{\Dc}
&=\bR^{-1}\Dc,
&
\widehat{\Ac}_\epsilon
&=\bR^{-1}\Ac_\epsilon,
\\
\Hc_{\bS\widehat{\bZ}}
&=\bR^{-1}\Hc_{\bS\bZ},
&
\Kc_{\bS\widehat{\bZ}}
&=\bR^\top\Kc_{\bS\bZ},
\end{aligned}
\end{equation}
with the same cone identities for $\bC$ in place of $\bS$.
Consequently, relaxed-improvement feasibility, linear--monotone feasibility,
and the direct and inverse dimension--tolerance frontiers are independent of
the chosen basis matrix for $\Lc$.
\end{lemma}
\begin{proof}
The identities for $\Dc$ and $\Ac_\epsilon$ follow from
$\widehat{\bZ}\bx=\bZ(\bR\bx)$. Likewise,
$\bS\widehat{\bZ}\bx\succeq\bzero$ if and only if
$\bR\bx\in\Hc_{\bS\bZ}$, which gives the transformation of the
score-improvement cone. Right multiplication by $\bR$ applies the
invertible map $\bR^\top$ to every row generator, proving the
transformation of the row-generated cone. The same arguments apply to
$\bC$. Each reduced feasibility inclusion is therefore transported by an
invertible linear map, and the admissible ambient score matrices and their
row counts are unchanged.
\end{proof}


The following lifting fact relates score dimension to the number of
generators of a reduced score cone.

\begin{proposition}[Realization of reduced score cones]
\label{prop:relaxed-score-cone-realization-app}
Let $\Kc\subseteq\Rb^t$ be a finitely generated cone. There exists a
score matrix $\bS$ with $\mu(\Kc)$ rows such that
$\Kc_{\bS\bZ}=\Kc$. If
$\Kc\subseteq\Kc_{\bC\bZ}$, the score is linear--monotone.
Conversely, every $s$-row score matrix satisfies
$\mu(\Kc_{\bS\bZ})\leq s$.
\end{proposition}
\begin{proof}
Let $\bB$ be a cardinality-minimal generator matrix of $\Kc$, and
set $\bS:=\bB\bZ^\dagger$. Since
$\bZ^\dagger\bZ=\bI_t$,
\[
\bS\bZ=\bB,
\qquad
\Kc_{\bS\bZ}=\Kc_{\bB}=\Kc.
\]
If $\Kc\subseteq\Kc_{\bC\bZ}$, then
Proposition~\ref{prop:relaxed-reduced-monotonicity-app} shows that the
score is linear--monotone. Conversely, the rows of $\bS\bZ$ generate
$\Kc_{\bS\bZ}$, so this cone has at most $s$ generators.
\end{proof}

Proposition~\ref{prop:relaxed-score-cone-realization-app} shows that
model-specific score-design problems can be formulated directly as
minimum-generator problems over feasible reduced cones.


\subsection{Order-Normalized Deviation Model}
\label{sec:app-relaxed-order-normalized}

This subsection proves the order-normalized results of
Section~\ref{sec:relaxed-order-normalized}. 
We first derive the reduced representation and shifted-cone geometry,
then develop the cone constructions used to characterize the direct and
inverse dimension frontiers and the corresponding optimal scores. We
conclude with the boundary cases, facet-normalized specialization, and
square-to-triangle example.

Throughout, $\Fc$ is directionally rich, as assumed in
Section~\ref{sec:relaxed-reduced-formulation}, and
$r:=\rank(\bC\bZ)$. 

\subsubsection{Reduced Representation and Shifted-Cone Geometry}

\paragraph{Reduced representation.}

\begin{lemma}[Reduced order-normalized model]
\label{lem:order-normalized-reduction-app}
Let $\Bc^{\mathrm{amb}}\subseteq\Cc^*$ be compact and convex, with
$\bzero\in\Bc^{\mathrm{amb}}$ and
$\cone(\Bc^{\mathrm{amb}})=\Cc^*$, and let
$\bh^{\mathrm{amb}}\in\relint(\Cc^*)$. Set
$\Bc:=\bZ^\top\Bc^{\mathrm{amb}}$ and
$\bh:=\bZ^\top\bh^{\mathrm{amb}}$. Then $\Bc$ is compact and convex,
contains $\bzero$, and satisfies
$\Bc\subseteq\Kc_{\bC\bZ}$,
$\cone(\Bc)=\Kc_{\bC\bZ}$, and
$\bh\in\relint(\Kc_{\bC\bZ})$. Moreover, for every $\epsilon\geq0$, the ambient acceptance set in
Eq.~\eqref{eq:order-normalized-ambient-acceptance} induces the reduced
acceptance set in Eq.~\eqref{eq:order-normalized-acceptance}.
\end{lemma}

\begin{proof}
Compactness, convexity, and containment of $\bzero$ are preserved by the
linear map $\bZ^\top$. Since $\Cc^*=\Kc_{\bC}$,
$\bZ^\top\Cc^*
=\{\bZ^\top\bC^\top\blambda:\blambda\succeq\bzero\}
=\Kc_{\bC\bZ}$.
Thus, $\Bc\subseteq\Kc_{\bC\bZ}$, and
\[
\cone(\Bc)
= \bZ^\top\cone(\Bc^{\mathrm{amb}})
= \bZ^\top\Cc^*
=\Kc_{\bC\bZ}.\]
The linear-image identity
$\bZ^\top\relint(\Cc^*)
=\relint(\bZ^\top\Cc^*)$
gives $\bh\in\relint(\Kc_{\bC\bZ})$.

Fix $\epsilon\geq0$ and $\bx\in\Rb^t$. Under the reduced-space
convention of Section~\ref{sec:relaxed-reduced-formulation},
$\bx\in\Ac_\epsilon$ if and only if $\bZ\bx$ belongs to the ambient
acceptance set in
Eq.~\eqref{eq:order-normalized-ambient-acceptance}. Substituting
$\bg=\bZ\bx$ into that equation gives
$(\bZ^\top\bb^{\mathrm{amb}})^\top\bx
\geq
-\epsilon\bh^\top\bx$
for every 
$\bb^{\mathrm{amb}}\in\Bc^{\mathrm{amb}}$.
Since $\bZ^\top\Bc^{\mathrm{amb}}=\Bc$, these inequalities are
equivalent to Eq.~\eqref{eq:order-normalized-acceptance}.
\end{proof}

\paragraph{Violation sublevels.}

Recall that
$\phi_{\Bc}(\bx)=\max_{\bb\in\Bc}(-\bb^\top\bx)$ and that
$\nu_{\Bc,\bh}$ is defined in
Eq.~\eqref{eq:order-normalized-violation}.

\begin{lemma}
\label{lem:order-normalized-basic-app}
The function $\phi_{\Bc}$ is finite, continuous, and sublinear. The
order-normalized deviation function is invariant under positive scaling:
$\nu_{\Bc,\bh}(\alpha\bx)=\nu_{\Bc,\bh}(\bx)$ for every
$\alpha>0$, and, for
every $\epsilon\geq0$,
\[
\Ac_\epsilon
=\left\{\bx\in\Rb^t:
\nu_{\Bc,\bh}(\bx)\leq\epsilon\right\}.
\]
Consequently, $\Ac_0=\Hc_{\bC\bZ}$. The family
$(\Ac_\epsilon)_{\epsilon\geq0}$ is nested, each $\Ac_\epsilon$ is a
closed convex cone, and
$\lineality(\Ac_\epsilon)=\lineality(\Hc_{\bC\bZ})$.
\end{lemma}

\begin{proof}
The function $\phi_{\Bc}$ is the support function of the compact set
$-\Bc$, and is therefore finite, continuous, and sublinear. Since
$\bzero\in\Bc$, it is nonnegative. Moreover,
$\phi_{\Bc}(\bx)=0$ if and only if
$\bb^\top\bx\geq0$ for every $\bb\in\Bc$, equivalently
$\bx\in\Hc_{\bC\bZ}$, because
$\cone(\Bc)=\Kc_{\bC\bZ}$. Since
$\bh\in\relint(\Kc_{\bC\bZ})$,
Lemma~\ref{lem:relative-interior-dual-cone} gives
$\Hc_{\bC\bZ}\cap\bh^\perp
=
\lineality(\Hc_{\bC\bZ})$.

For $\alpha>0$,
$\phi_{\Bc}(\alpha\bx)=\alpha\phi_{\Bc}(\bx)$ and
$\bh^\top(\alpha\bx)=\alpha\bh^\top\bx$, while
$\alpha\bx\in\lineality(\Hc_{\bC\bZ})$ if and only if
$\bx\in\lineality(\Hc_{\bC\bZ})$. Thus,
Eq.~\eqref{eq:order-normalized-violation} gives
$\nu_{\Bc,\bh}(\alpha\bx)=\nu_{\Bc,\bh}(\bx)$.

Fix $\epsilon\geq0$ and $\bx\in\Rb^t$. If $\bh^\top\bx>0$, then
Eq.~\eqref{eq:order-normalized-acceptance} is equivalent to
$\phi_{\Bc}(\bx)\leq\epsilon\bh^\top\bx$, and hence to
$\nu_{\Bc,\bh}(\bx)\leq\epsilon$. If $\bh^\top\bx=0$, acceptance is
equivalent to $\phi_{\Bc}(\bx)=0$, or
$\bx\in
\Hc_{\bC\bZ}\cap\bh^\perp
=
\lineality(\Hc_{\bC\bZ})$,
which is precisely the zero-valued case in
Eq.~\eqref{eq:order-normalized-violation}.
Finally, if
$\bh^\top\bx<0$, then $\bh\in\Kc_{\bC\bZ}$ implies
$\bx\notin\Hc_{\bC\bZ}$, so $\phi_{\Bc}(\bx)>0$, whereas
$\epsilon\bh^\top\bx\leq0$. Hence, $\bx\notin\Ac_\epsilon$ and
$\nu_{\Bc,\bh}(\bx)=+\infty$. This proves the sublevel identity, which
at $\epsilon=0$ gives $\Ac_0=\Hc_{\bC\bZ}$.

Nestedness follows from the sublevel representation. By
Eq.~\eqref{eq:order-normalized-acceptance}, $\Ac_\epsilon$ is the
intersection, over $\bb\in\Bc$, of the closed halfspaces
\[\left\{\bx\in\Rb^t:
(\bb+\epsilon\bh)^\top\bx\geq0\right\},\]
and is therefore a closed convex cone.

To prove
$\lineality(\Ac_\epsilon)=\lineality(\Hc_{\bC\bZ})$, let
$\bx\in\lineality(\Ac_\epsilon)$. Then
$\bx,-\bx\in\Ac_\epsilon$, so
\[
\phi_{\Bc}(\bx)\leq\epsilon\bh^\top\bx,
\qquad
\phi_{\Bc}(-\bx)\leq-\epsilon\bh^\top\bx.
\]
Adding the inequalities and using the nonnegativity of $\phi_{\Bc}$
shows that both terms vanish. Thus,
$\bx,-\bx\in\Hc_{\bC\bZ}$, and hence
$\bx\in\lineality(\Hc_{\bC\bZ})$. Conversely, if
$\bx\in\lineality(\Hc_{\bC\bZ})$, then
$\bx\perp\Kc_{\bC\bZ}$. Since
$\Bc\cup\{\bh\}\subseteq\Kc_{\bC\bZ}$, both $\bx$ and $-\bx$ satisfy
every defining inequality of $\Ac_\epsilon$ with equality. Therefore,
$\bx\in\lineality(\Ac_\epsilon)$.
\end{proof}

In the following results, assume that
$\Kc_{\bC\bZ}$ is not a linear subspace. The linear-subspace case is
treated separately in
Proposition~\ref{prop:order-normalized-linear-space-app}.

\paragraph{Shifted dual geometry.}

\begin{lemma}
\label{lem:order-normalized-shifted-cone-app}
For every $\epsilon\geq0$,
$\cone(\Bc+\epsilon\bh)$ is closed and
$
\Ac_\epsilon
=
\bigl[\cone(\Bc+\epsilon\bh)\bigr]^*$.
Consequently,
\[
\Ac_\epsilon^*
=
\cone(\Bc+\epsilon\bh).
\]
\end{lemma}

\begin{proof}
By Eq.~\eqref{eq:order-normalized-acceptance}, a vector belongs to
$\Ac_\epsilon$ if and only if it has nonnegative inner product with
every element of $\Bc+\epsilon\bh$. Since this condition is unchanged
under nonnegative linear combinations,
$\Ac_\epsilon
=
\bigl[\cone(\Bc+\epsilon\bh)\bigr]^*$.

It remains to prove that $\cone(\Bc+\epsilon\bh)$ is closed. For
$\epsilon=0$, this cone is
$\cone(\Bc)=\Kc_{\bC\bZ}$, which is polyhedral and hence closed.

Now suppose that $\epsilon>0$. The set $\Bc+\epsilon\bh$ is compact
and convex and does not contain $\bzero$. Indeed, otherwise
$-\bh\in\Kc_{\bC\bZ}$. For any $\bq\in\Kc_{\bC\bZ}$,
$\bh\in\relint(\Kc_{\bC\bZ})$ gives some $\tau>0$ such that
$\bh-\tau\bq\in\Kc_{\bC\bZ}$. Hence
$-\tau\bq\in\Kc_{\bC\bZ}$, so
$-\bq\in\Kc_{\bC\bZ}$. Thus, $\Kc_{\bC\bZ}$ would be a linear
subspace, contrary to assumption.

Compactness and exclusion of $\bzero$ give $\delta>0$ such that
$\lVert\bu\rVert_2\geq\delta$ for every
$\bu\in\Bc+\epsilon\bh$. Let
$\bq_n=\alpha_n\bu_n\in\cone(\Bc+\epsilon\bh)$ satisfy
$\bq_n\to\bq$, where $\alpha_n\geq0$ and
$\bu_n\in\Bc+\epsilon\bh$. Since $(\bq_n)$ is bounded,
$\alpha_n\delta\leq\lVert\bq_n\rVert_2$ shows that
$(\alpha_n)$ is bounded. By compactness, a subsequence satisfies
$\alpha_n\to\alpha\geq0$ and
$\bu_n\to\bu\in\Bc+\epsilon\bh$. Therefore,
$\bq=\alpha\bu\in\cone(\Bc+\epsilon\bh)$, proving closedness.

Lemma~\ref{lem:bipolar_cone} now gives
$\Ac_\epsilon^*
=
\bigl[\cone(\Bc+\epsilon\bh)\bigr]^{**}
=
\cone(\Bc+\epsilon\bh)$.
\end{proof}


\ordernormalizedshiftedcone*

\begin{proof}

\textbf{Part~(i).}
Lemma~\ref{lem:order-normalized-basic-app} gives the sublevel
representation and all stated properties of $\Ac_\epsilon$.
Lemma~\ref{lem:order-normalized-shifted-cone-app} gives
\[
\Qc_\epsilon
=
\Ac_\epsilon^*
=
\cone(\Bc+\epsilon\bh),
\]
proving Eq.~\eqref{eq:order-normalized-shifted-cone}.



\textbf{Part~(ii).}
Setting $\epsilon=0$ in
Eq.~\eqref{eq:order-normalized-shifted-cone} and using
$\cone(\Bc)=\Kc_{\bC\bZ}$ gives
$\Qc_0=\Kc_{\bC\bZ}$.

Set $\Ec:=\spann(\Kc_{\bC\bZ})$. Since
$\bh\in\Kc_{\bC\bZ}=\cone(\Bc)$,
$\Bc+\epsilon\bh\subseteq\spann(\Bc)$, and hence
$\spann(\Qc_\epsilon)\subseteq\spann(\Bc)$. Conversely,
$\bzero\in\Bc$ implies
$\epsilon\bh\in\Bc+\epsilon\bh\subseteq\Qc_\epsilon$. Thus, for every
$\bb\in\Bc$, both $\bb+\epsilon\bh$ and $\epsilon\bh$ belong to
$\Qc_\epsilon$, so
$\bb=(\bb+\epsilon\bh)-\epsilon\bh\in\spann(\Qc_\epsilon)$. Therefore,

$$
\spann(\Qc_\epsilon)
=
\spann(\Bc)
=
\spann(\Kc_{\bC\bZ})
=
\Ec.
$$

Lemma~\ref{lem:cone_dim} now gives
$\dim(\Ec)=\rank(\bC\bZ)=r$.

We first note that
$\by^\top\bh>0$ for every nonzero
$\by\in\Kc_{\bC\bZ}^*\cap\Ec$. Indeed,
$\by^\top\bh\geq0$ because
$\bh\in\Kc_{\bC\bZ}$. If $\by^\top\bh=0$, then, for each
$\bv\in\Ec$, the inclusion
$\bh\in\relint(\Kc_{\bC\bZ})$ gives some $\delta>0$ such that
$\bh\pm\delta\bv\in\Kc_{\bC\bZ}$. Hence,

$$
0
\leq
\by^\top(\bh\pm\delta\bv)
=
\pm\delta\by^\top\bv,
$$

which implies $\by^\top\bv=0$. Thus, $\by\perp\Ec$, and
$\by\in\Ec$ gives $\by=\bzero$, a contradiction.

Fix $\epsilon>0$. Since $\Kc_{\bC\bZ}$ is not a linear subspace,
$\Kc_{\bC\bZ}\subsetneq\Ec$. Separation in $\Ec$ therefore gives
$\bw\in\Kc_{\bC\bZ}^*\cap\Ec\setminus\{\bzero\}$. By the preceding
observation, $\bw^\top\bh>0$; rescale $\bw$ so that
$\bw^\top\bh=1$. For every $\bb\in\Bc$,

$$
\bw^\top(\bb+\epsilon\bh)\geq\epsilon.
$$

Now let $\bq\in\Qc_\epsilon\setminus\{\bzero\}$. By
Eq.~\eqref{eq:order-normalized-shifted-cone},
$
\bq
=
\sum_i\alpha_i(\bb_i+\epsilon\bh)$, for some 
$\alpha_i\geq0$ and  $\bb_i\in\Bc$.
Since $\bq\neq\bzero$, one has $\sum_i\alpha_i>0$, and therefore

$$
\bw^\top\bq
\geq
\epsilon\sum_i\alpha_i
>
0.
$$

Thus, no nonzero $\bq$ can satisfy
$\bq,-\bq\in\Qc_\epsilon$, proving that $\Qc_\epsilon$ is pointed.

It remains to show that $\bh\in\relint(\Qc_\epsilon)$. For
$\epsilon=0$, this follows from
$\Qc_0=\Kc_{\bC\bZ}$ and
$\bh\in\relint(\Kc_{\bC\bZ})$. Now let $\epsilon>0$. Since
$\bzero\in\Bc$, one has
$\epsilon\bh\in\Bc+\epsilon\bh\subseteq\Qc_\epsilon$, and conicity gives
$\bh\in\Qc_\epsilon$.

Suppose, to the contrary, that
$\bh\notin\relint(\Qc_\epsilon)$. Since $\Qc_\epsilon$ is a closed
convex cone spanning $\Ec$, the supporting-hyperplane theorem in $\Ec$
gives $\by\in\Ec\setminus\{\bzero\}$ such that

$$
\by^\top\bq
\geq
\by^\top\bh
\qquad
\text{for every }\bq\in\Qc_\epsilon.
$$

Taking $\bq=\bzero$ and $\bq=2\bh$ gives
$\by^\top\bh=0$, and hence
$\by^\top\bq\geq0$ for every $\bq\in\Qc_\epsilon$. In particular, for
each $\bb\in\Bc$,

$$
\by^\top\bb
=
\by^\top(\bb+\epsilon\bh)
\geq0.
$$

Since $\cone(\Bc)=\Kc_{\bC\bZ}$, it follows that
$\by\in\Kc_{\bC\bZ}^*$. Thus,
$\by\in\Kc_{\bC\bZ}^*\cap\Ec\setminus\{\bzero\}$ and
$\by^\top\bh=0$, contradicting the strict-positivity property proved
above. Therefore,
$\bh\in\relint(\Qc_\epsilon)$.


\textbf{Part~(iii).}
Let $0\leq\epsilon_1<\epsilon_2$. By part~(ii),
$\bh\in\relint(\Qc_{\epsilon_1})$, and hence
$(\epsilon_2-\epsilon_1)\bh\in\relint(\Qc_{\epsilon_1})$.
For any convex cone $\Kc$,
$\Kc+\relint(\Kc)\subseteq\relint(\Kc)$, because translating a
relative neighborhood contained in $\Kc$ by an element of $\Kc$
leaves it in $\Kc$. Therefore, for every $\bb\in\Bc$,
$$
\bb+\epsilon_2\bh
=
(\bb+\epsilon_1\bh)
+
(\epsilon_2-\epsilon_1)\bh
\in
\relint(\Qc_{\epsilon_1}),
$$

where $\bb+\epsilon_1\bh\in\Qc_{\epsilon_1}$.

Now let
$\bq\in\Qc_{\epsilon_2}\setminus\{\bzero\}$. Since
$\Bc+\epsilon_2\bh$ is convex, part~(i) gives
$\bq
=
\alpha(\bb+\epsilon_2\bh)$

for some $\alpha>0$ and $\bb\in\Bc$. Positive scaling preserves the
relative interior of a cone, so
$\bq\in\relint(\Qc_{\epsilon_1})$. Thus,

$$
\Qc_{\epsilon_2}\setminus\{\bzero\}
\subseteq
\relint(\Qc_{\epsilon_1}),
$$

and consequently
$\Qc_{\epsilon_2}\subseteq\Qc_{\epsilon_1}$.

Suppose that $r\geq2$. By parts~(i) and~(ii),
$\Qc_{\epsilon_1}$ is closed and spans $\Ec$. It is also a strict
subset of $\Ec$: for $\epsilon_1=0$, this follows from the standing
assumption that $\Kc_{\bC\bZ}$ is not a linear subspace, while for
$\epsilon_1>0$, it follows from the pointedness of
$\Qc_{\epsilon_1}$. A closed convex cone that spans but does not equal
a vector space of dimension at least two has a nonzero relative-boundary
point. Such a point cannot belong to $\Qc_{\epsilon_2}$ by the preceding
inclusion. Hence,

$$
\Qc_{\epsilon_2}\subsetneq\Qc_{\epsilon_1}.
$$

It remains to identify the intersection. Recall from the pointedness
argument in part~(ii) that
$\bw\in\Kc_{\bC\bZ}^*\cap\Ec$ was normalized so that
$\bw^\top\bh=1$ and satisfies
$
\bw^\top\bq>0$
for every 
$\epsilon>0$
and 
$\bq\in\Qc_\epsilon\setminus\{\bzero\}$.

Let
$\bq\in\bigcap_{\epsilon\geq0}\Qc_\epsilon$ be nonzero. For each
$\epsilon>0$, convexity of $\Bc+\epsilon\bh$ gives
$\alpha_\epsilon>0$ and $\bb_\epsilon\in\Bc$ such that

$$
\bq
=
\alpha_\epsilon(\bb_\epsilon+\epsilon\bh).
$$

Since
$\bw^\top\bq=
\alpha_\epsilon(\bw^\top\bb_\epsilon+\epsilon)$, we obtain

$$
\frac{\bq}{\bw^\top\bq}-\bh
=
\frac{
\bb_\epsilon-(\bw^\top\bb_\epsilon)\bh
}{
\bw^\top\bb_\epsilon+\epsilon
}.
$$

Compactness of $\Bc$ gives $M<\infty$ such that
$\lVert\bb-(\bw^\top\bb)\bh\rVert_2\leq M$ for every $\bb\in\Bc$.
Moreover, $\bw^\top\bb_\epsilon\geq0$ because
$\bb_\epsilon\in\Kc_{\bC\bZ}$ and
$\bw\in\Kc_{\bC\bZ}^*$. Hence,
\[
\left\lVert
\frac{\bq}{\bw^\top\bq}-\bh
\right\rVert_2
\leq\frac{M}{\epsilon}
\qquad\text{for every }\epsilon>0.
\]
Letting $\epsilon\to\infty$ gives
$\bq/(\bw^\top\bq)=\bh$. Since $\bw^\top\bq>0$, one has
$\bq\in\Rb_+\bh$. Including $\bq=\bzero$ yields
$\bigcap_{\epsilon\geq0}\Qc_\epsilon\subseteq\Rb_+\bh$.

Conversely,
$\bh\in\Qc_0=\Kc_{\bC\bZ}$. For every $\epsilon>0$,
$\bzero\in\Bc$ implies
$\epsilon\bh\in\Bc+\epsilon\bh\subseteq\Qc_\epsilon$, and hence
$\bh\in\Qc_\epsilon$. Since every $\Qc_\epsilon$ is a cone,

$$
\Rb_+\bh
\subseteq
\bigcap_{\epsilon\geq0}\Qc_\epsilon.
$$

Therefore,
$\bigcap_{\epsilon\geq0}\Qc_\epsilon
=\Rb_+\bh$.
\end{proof}



When $\Fc$ is directionally rich, a conic acceptance set permits the
realized-movement condition to be extended to the full score-improvement
cone.


\begin{corollary}
\label{cor:relaxed-conic-acceptance-app}
Fix $\epsilon\geq0$. Suppose that $\Fc$ is directionally rich and that
$\Ac_\epsilon$ is a closed convex cone. A score matrix $\bS$ satisfies
relaxed improvement at tolerance $\epsilon$ if and only if
$\Hc_{\bS\bZ}\subseteq\Ac_\epsilon$, or equivalently,
$\Ac_\epsilon^*\subseteq\Kc_{\bS\bZ}$. It is feasible under
linear--monotone design if and only if
\begin{equation}
\label{eq:relaxed-conic-score-sandwich-app}
\Ac_\epsilon^*
\subseteq
\Kc_{\bS\bZ}
\subseteq
\Kc_{\bC\bZ}.
\end{equation}
\end{corollary}

\begin{proof}
By Proposition~\ref{prop:relaxed-reduced-monotonicity-app}, relaxed
improvement is equivalent to
$\Dc\cap\Hc_{\bS\bZ}\subseteq\Ac_\epsilon$. Hence,
$\Hc_{\bS\bZ}\subseteq\Ac_\epsilon$ is sufficient.

Conversely, suppose that relaxed improvement holds and let
$\bx\in\Hc_{\bS\bZ}$. Directional richness gives $\alpha>0$ such that
$\alpha\bx\in\Dc$. Since $\Hc_{\bS\bZ}$ is a cone,
$\alpha\bx\in\Dc\cap\Hc_{\bS\bZ}\subseteq\Ac_\epsilon$. Conicity of
$\Ac_\epsilon$ then gives $\bx\in\Ac_\epsilon$, and therefore
$\Hc_{\bS\bZ}\subseteq\Ac_\epsilon$.

Since $\Ac_\epsilon$ is a closed convex cone, conic duality makes this
inclusion equivalent to
$\Ac_\epsilon^*\subseteq\Kc_{\bS\bZ}$. Finally, under directional
richness, Proposition~\ref{prop:relaxed-reduced-monotonicity-app} gives
that $\bS$ is monotone on $\Fc$ if and only if
$\Kc_{\bS\bZ}\subseteq\Kc_{\bC\bZ}$. Combining the two conditions proves
Eq.~\eqref{eq:relaxed-conic-score-sandwich-app}.
\end{proof}



\subsubsection{Outer and Inner Cone Constructions}

The cone-sandwich characterization reduces the dimension problem to
constructing finitely generated cones containing $\Qc_\epsilon$, with
the additional containment in $\Kc_{\bC\bZ}$ under linear--monotone
design.

\paragraph{Minimum-generator outer cones.}

Under unrestricted design, feasibility requires a finitely generated
cone containing $\Qc_\epsilon$. Although $\Qc_\epsilon$ need not be
polyhedral, the minimum generator count depends only on its span
dimension and pointedness. The next lemma extends the geometric argument
of Theorem~\ref{thm:improv-linear} to this setting.

\begin{lemma}
\label{lem:order-normalized-outer-simplicial-app}
Let $\Qc$ be a nonzero closed convex cone, and set
$r:=\dim\spann(\Qc)$. Then
\begin{equation}
\label{eq:minimum-generator-outer-cone-app}
\min\left\{
\mu(\Kc):
\Qc\subseteq\Kc,\
\Kc\text{ finitely generated}
\right\}
=
\begin{cases}
r,
& \Qc\text{ is pointed},\\
r+1,
& \Qc\text{ is nonpointed}.
\end{cases}
\end{equation}
An optimal containing cone may be chosen in $\spann(\Qc)$.
\end{lemma}
\begin{proof}
Every feasible $\Kc$ satisfies
$\mu(\Kc)\geq\dim\spann(\Kc)\geq r$. If $\Qc$ is nonpointed and
$\mu(\Kc)=r$, both inequalities are equalities, so any
cardinality-minimal set of $r$ generators of $\Kc$ is linearly
independent. The cone $\Kc$ would then be pointed, which is impossible
because it contains the nonpointed cone $\Qc$. Thus, the lower bound is
$r+1$ in the nonpointed case.

Suppose first that $\Qc$ is pointed, and set
$\Ec:=\spann(\Qc)$. Since $\Qc$ is closed and pointed,
$\Qc^*\cap\Ec$ is full-dimensional in $\Ec$. Choose a basis
$\bv_1,\ldots,\bv_r$ of $\Ec$ contained in $\Qc^*\cap\Ec$, and let
$\bu_1,\ldots,\bu_r$ be its dual basis. Every $\bq\in\Qc$ then satisfies
$\bq=\sum_{i=1}^r(\bv_i^\top\bq)\bu_i$, with
$\bv_i^\top\bq\geq0$. Hence,
$\Qc\subseteq\cone{\bu_1,\ldots,\bu_r}\subseteq\Ec$, which attains the
lower bound.

Now suppose that $\Qc$ is nonpointed. Set
$\Tc:=\lineality(\Qc)$, $\ell:=\dim(\Tc)$, and
$\Kcpt:=\Qc\cap\Tc^\perp$. By
Proposition~\ref{prop:decomposition_cone},
$\Qc=\Tc\oplus\Kcpt$, where $\Kcpt$ is pointed. Taking spans gives
$\dim\spann(\Kcpt)=r-\ell$. A basis
$\bw_1,\ldots,\bw_\ell$ of $\Tc$, together with
$\bw_0:=-\sum_{i=1}^{\ell}\bw_i$, positively spans $\Tc$. If
$\Kcpt\neq{\bzero}$, the pointed construction above gives a cone in
$\spann(\Kcpt)$ containing $\Kcpt$ and generated by $r-\ell$ vectors;
if $\Kcpt={\bzero}$, no additional generator is needed.
Combining these generators yields a cone in $\spann(\Qc)$ containing
$\Qc$ and generated by $(\ell+1)+(r-\ell)=r+1$ vectors.
This attains the nonpointed lower bound.
\end{proof}


\paragraph{Inner simplicial cones.}

Under linear--monotone design, feasibility requires
$\Qc_\epsilon\subseteq\Kc_{\bS\bZ}\subseteq\Kc_{\bC\bZ}$. The next
proposition constructs an $r$-generator inner cone with $\bh$ in its
relative interior and gives the exact threshold beyond which it contains
$\Qc_\epsilon$; hence, the rank lower bound is attained for all
sufficiently large tolerances.

\begin{proposition}
\label{prop:order-normalized-inner-simplicial-app}
Suppose that $\Kc_{\bC\bZ}$ is nonzero and is not a linear subspace, and
set $\Ec:=\spann(\Kc_{\bC\bZ})$ and $r:=\dim(\Ec)$. There exists an
$r$-dimensional simplicial cone
$\Kc_{\mathrm{in}}=\cone(\bv_1,\cdots,\bv_r)$ such that
$\Kc_{\mathrm{in}}\setminus\{\bzero\}
\subseteq\relint(\Kc_{\bC\bZ})$ and
$\bh\in\relint(\Kc_{\mathrm{in}})$.

Fix such a cone, and let $\bg_1,\ldots,\bg_r\in\Ec$ be the basis dual
to $\bv_1,\ldots,\bv_r$, so that
$\bg_j^\top\bv_i=\delta_{ij}$. Define
\begin{equation}
\label{eq:order-normalized-inner-simplicial-threshold-app}
\overline{\epsilon}(\Kc_{\mathrm{in}})
:=
\max_{j\in[r]}
\frac{
\max_{\bb\in\Bc}(-\bg_j^\top\bb)
}{
\bg_j^\top\bh
}.
\end{equation}
Then $\overline{\epsilon}(\Kc_{\mathrm{in}})$ is finite and nonnegative,
and, for every $\epsilon\geq0$,
$\Qc_\epsilon\subseteq\Kc_{\mathrm{in}}$ if and only if
$\epsilon\geq\overline{\epsilon}(\Kc_{\mathrm{in}})$.

Consequently, with
$\bV:=[\bv_1^\top;\ldots;\bv_r^\top]$, the lifted score
$\bS:=\bV\bZ^\dagger$ is an optimal $r$-row linear--monotone score for
every $\epsilon\geq\overline{\epsilon}(\Kc_{\mathrm{in}})$.
\end{proposition}

\begin{proof}
Since $\bh\in\relint(\Kc_{\bC\bZ})$ and
$\Kc_{\bC\bZ}$ is not a linear subspace, $\bh\neq\bzero$. Indeed, if
$\bh=\bzero$, a relative neighborhood of $\bzero$ in $\Ec$ would lie
in $\Kc_{\bC\bZ}$, and positive scaling would give
$\Kc_{\bC\bZ}=\Ec$.

The space $\Ec\cap\bh^\perp$ has dimension $r-1$. Choose a basis
$\bu_1,\ldots,\bu_{r-1}$ of this space, with the list empty when
$r=1$. 
Since $\relint(\Kc_{\bC\bZ})$ is relatively open in $\Ec$ and contains
$\bh$, for all sufficiently small $\eta>0$, the vectors
$\bv_i:=\bh+\eta\bu_i$, $i\in[r-1]$, and
$\bv_r:=\bh-\eta\sum_{i=1}^{r-1}\bu_i$ belong to
$\relint(\Kc_{\bC\bZ})$.

The vectors $\bv_1,\ldots,\bv_r$ are linearly independent. Indeed, if
$\sum_{i=1}^r\alpha_i\bv_i=\bzero$, then taking inner products with
$\bh$ gives
$0=\lVert\bh\rVert_2^2\sum_{i=1}^r\alpha_i$, and hence
$\sum_{i=1}^r\alpha_i=0$. Substituting the definitions of the $\bv_i$
then gives
$\sum_{i=1}^{r-1}(\alpha_i-\alpha_r)\bu_i=\bzero$. Since
$\bu_1,\ldots,\bu_{r-1}$ are linearly independent,
$\alpha_i=\alpha_r$ for every $i<r$. Together with
$\sum_{i=1}^r\alpha_i=0$, this yields
$\alpha_i=0$ for every $i\in[r]$. Thus, the $\bv_i$ form a basis of
$\Ec$, and
$\Kc_{\mathrm{in}}:=\cone(\bv_1,\ldots,\bv_r)$ is an
$r$-dimensional simplicial cone.

Let
$\bq=\sum_i\alpha_i\bv_i\in
\Kc_{\mathrm{in}}\setminus\{\bzero\}$, where $\alpha_i\geq0$, and set
$\tau:=\sum_i\alpha_i>0$. Then
$\bq/\tau=\sum_i(\alpha_i/\tau)\bv_i$ is a convex combination of points
in $\relint(\Kc_{\bC\bZ})$. Since the relative interior of a convex set
is convex, $\bq/\tau\in\relint(\Kc_{\bC\bZ})$. Positive scaling
preserves the relative interior of a cone, so
$\bq\in\relint(\Kc_{\bC\bZ})$.  Hence, $\Kc_{\mathrm{in}}\setminus\{\bzero\}
\subseteq\relint(\Kc_{\bC\bZ})$.

Moreover,
$\bh=r^{-1}\sum_{i=1}^r\bv_i$. Since all coefficients are positive,
Lemma~\ref{lem:relative-interior-finitely-generated-cone} gives
$\bh\in\relint(\Kc_{\mathrm{in}})$. This proves the existence claim.

Now fix any such generating basis $\bv_1,\ldots,\bv_r$, and let
$\bg_1,\ldots,\bg_r$ be its dual basis in $\Ec$. Every $\by\in\Ec$
has the unique representation
$\by=\sum_{j=1}^r(\bg_j^\top\by)\bv_j$. Therefore,
$\by\in\Kc_{\mathrm{in}}$ if and only if
$\bg_j^\top\by\geq0$ for every $j\in[r]$. Moreover,
$\bh\in\relint(\Kc_{\mathrm{in}})$ if and only if all of its
coordinates in this basis are positive, so
$\bg_j^\top\bh>0$ for every $j\in[r]$.

By Lemma~\ref{lem:order-normalized-shifted-cone-app},
$\Qc_\epsilon=\cone(\Bc+\epsilon\bh)$. Since
$\Kc_{\mathrm{in}}$ is a cone,
$\Qc_\epsilon\subseteq\Kc_{\mathrm{in}}$ if and only if
$\bb+\epsilon\bh\in\Kc_{\mathrm{in}}$ for every $\bb\in\Bc$. By the
dual-basis characterization, this is equivalent to
$\bg_j^\top\bb+\epsilon\bg_j^\top\bh\geq0$ for every
$\bb\in\Bc$ and $j\in[r]$. Since $\bg_j^\top\bh>0$, these inequalities
hold if and only if
$\epsilon\geq
\max_{\bb\in\Bc}(-\bg_j^\top\bb)/(\bg_j^\top\bh)$ for every
$j\in[r]$, or equivalently,
$\epsilon\geq\overline{\epsilon}(\Kc_{\mathrm{in}})$.

Compactness of $\Bc$ makes each maximum finite, while
$\bzero\in\Bc$ makes each numerator nonnegative. Thus,
$\overline{\epsilon}(\Kc_{\mathrm{in}})$ is finite and nonnegative.

Fix $\epsilon\geq\overline{\epsilon}(\Kc_{\mathrm{in}})$, let
$\bV:=[\bv_1^\top;\ldots;\bv_r^\top]$, and set
$\bS:=\bV\bZ^\dagger$. Since $\bZ^\dagger\bZ=\bI_t$,
$\bS\bZ=\bV$ and
$\Kc_{\bS\bZ}=\Kc_{\mathrm{in}}$. Therefore,
$\Qc_\epsilon\subseteq\Kc_{\bS\bZ}\subseteq\Kc_{\bC\bZ}$, and
Corollary~\ref{cor:relaxed-conic-acceptance-app} gives feasibility under
linear--monotone design.

If $\widetilde{\bS}$ is any feasible $s$-row score at the same
tolerance, then
$\Qc_\epsilon\subseteq\Kc_{\widetilde{\bS}\bZ}$. By
Proposition~\ref{prop:order-normalized-shifted-cone} and
Lemma~\ref{lem:cone_dim},
$r=\dim\spann(\Qc_\epsilon)
\leq\dim\spann(\Kc_{\widetilde{\bS}\bZ})
=\rank(\widetilde{\bS}\bZ)\leq s$.
The score $\bS$ has $r$ rows and is therefore optimal.
\end{proof}


\subsubsection{Direct Frontiers and Optimal Scores}

\paragraph{Direct dimension frontiers.}

The cone-sandwich characterization and the preceding outer- and
inner-cone results now yield the direct dimension frontiers.


\ordernormalizedfrontiers*

\begin{proof}
Fix $\epsilon\geq0$. By
Proposition~\ref{prop:order-normalized-shifted-cone},
$\Ac_\epsilon$ is a closed convex cone and
$\Qc_\epsilon=\Ac_\epsilon^*$. Hence,
Corollary~\ref{cor:relaxed-conic-acceptance-app} shows that an
unrestricted score is feasible if and only if
$\Qc_\epsilon\subseteq\Kc_{\bS\bZ}$; under linear--monotone design, one
additionally requires
$\Kc_{\bS\bZ}\subseteq\Kc_{\bC\bZ}$.

Proposition~\ref{prop:relaxed-score-cone-realization-app} therefore
gives
\[
\begin{aligned}
s_{\epsilon,\mathrm{lin}}^\star
&=
\min\left\{
\mu(\Kc):
\Qc_\epsilon\subseteq\Kc,\ 
\Kc\text{ finitely generated}
\right\},\\
s_{\epsilon,\mathrm{lm}}^\star
&=
\min\left\{
\mu(\Kc):
\Qc_\epsilon\subseteq\Kc\subseteq\Kc_{\bC\bZ},\
\Kc\text{ finitely generated}
\right\}.
\end{aligned}
\]

For unrestricted design, apply
Lemma~\ref{lem:order-normalized-outer-simplicial-app}. At
$\epsilon=0$, one has
$\Qc_0=\Kc_{\bC\bZ}$, so
$s_{0,\mathrm{lin}}^\star=r$ when
$\Kc_{\bC\bZ}$ is pointed and
$s_{0,\mathrm{lin}}^\star=r+1$ when it is nonpointed. For
$\epsilon>0$,
Proposition~\ref{prop:order-normalized-shifted-cone} gives that
$\Qc_\epsilon$ is pointed and
$\dim\spann(\Qc_\epsilon)=r$. Hence,
$s_{\epsilon,\mathrm{lin}}^\star=r$.

For linear--monotone design, at $\epsilon=0$ the containments
$\Qc_0\subseteq\Kc\subseteq\Kc_{\bC\bZ}$ force
$\Kc=\Kc_{\bC\bZ}$. Therefore,
$s_{0,\mathrm{lm}}^\star=\mu(\Kc_{\bC\bZ})$.

For every $\epsilon\geq0$ and every feasible intermediate cone $\Kc$,
Lemma~\ref{lem:cone_dim} gives 
\[
\mu(\Kc)
\geq
\dim\spann(\Kc)
\geq
\dim\spann(\Qc_\epsilon)
=
r.
\]
Moreover,
Proposition~\ref{prop:order-normalized-shifted-cone} gives
$\Qc_\epsilon\subseteq\Qc_0=\Kc_{\bC\bZ}$, so
$\Kc_{\bC\bZ}$ is feasible and
$s_{\epsilon,\mathrm{lm}}^\star
\leq\mu(\Kc_{\bC\bZ})$. Thus,
$r\leq s_{\epsilon,\mathrm{lm}}^\star
\leq\mu(\Kc_{\bC\bZ})$.

Finally,
Proposition~\ref{prop:order-normalized-inner-simplicial-app} gives an
$r$-generator cone $\Kc_{\mathrm{in}}$ satisfying
$\Qc_\epsilon\subseteq\Kc_{\mathrm{in}}
\subseteq\Kc_{\bC\bZ}$ for every
$\epsilon\geq
\overline{\epsilon}(\Kc_{\mathrm{in}})$.
Hence,
$s_{\epsilon,\mathrm{lm}}^\star\leq r$ for all such $\epsilon$.
Together with the lower bound,
$s_{\epsilon,\mathrm{lm}}^\star=r$ for all sufficiently large
$\epsilon$.
\end{proof}

\paragraph{Optimal score constructions.}

The preceding theorem determines the minimum dimensions. The next
proposition gives score matrices attaining them.

\begin{proposition}
\label{prop:order-normalized-optimal-scores-app}
Fix $\epsilon\geq0$.

Under unrestricted design, if $\epsilon=0$, then
Algorithm~\ref{alg:improv-linear} with inputs $(\bC,\bZ)$ returns an
optimal score. If $\epsilon>0$, set
$\Ec:=\spann(\Qc_\epsilon)$, choose a basis
$\bv_1,\ldots,\bv_r$ of $\Ec$ contained in
$\relint(\Qc_\epsilon^*\cap\Ec)$, and let
$\bu_1,\ldots,\bu_r$ be its dual basis. With
$\bU_\epsilon:=[\bu_1^\top;\ldots;\bu_r^\top]$, the lifted matrix
$\bS_\epsilon:=\bU_\epsilon\bZ^\dagger$ is an optimal unrestricted
score.

Under linear--monotone design, let $\Kc_\epsilon$ attain the minimum in
Theorem~\ref{thm:order-normalized-frontiers}, and let $\bB_\epsilon$ be
a cardinality-minimal generator matrix satisfying
$\Kc_{\bB_\epsilon}=\Kc_\epsilon$. Then the lifted matrix
$\bS_\epsilon:=\bB_\epsilon\bZ^\dagger$ is optimal. At $\epsilon=0$,
Algorithm~\ref{alg:improv-linear-monotone} with inputs $(\bC,\bZ)$
returns such an optimal score directly.
\end{proposition}

\begin{proof}
Suppose first that $\epsilon=0$. By
Proposition~\ref{prop:order-normalized-shifted-cone},
$\Qc_0=\Kc_{\bC\bZ}$. Hence, unrestricted feasibility is equivalent to
$\Kc_{\bC\bZ}\subseteq\Kc_{\bS\bZ}$, while linear--monotone
feasibility is equivalent to
$\Kc_{\bS\bZ}=\Kc_{\bC\bZ}$. The two algorithmic claims therefore
follow from Theorems~\ref{thm:improv-linear} and
\ref{thm:improv-linear-monotone}, respectively.

Now suppose that $\epsilon>0$. By
Proposition~\ref{prop:order-normalized-shifted-cone},
$\Qc_\epsilon$ is pointed and spans the $r$-dimensional space $\Ec$.
Thus, $\Qc_\epsilon^*\cap\Ec$ is full-dimensional in $\Ec$, and its
relative interior contains a basis of $\Ec$. For every
$\bq\in\Qc_\epsilon$, dual-basis expansion gives
$\bq=\sum_{i=1}^r(\bv_i^\top\bq)\bu_i$. Since
$\bv_i\in\Qc_\epsilon^*$, all coefficients are nonnegative, and hence
$\Qc_\epsilon\subseteq\cone(\bu_1,\ldots,\bu_r)$.

Since $\bZ^\dagger\bZ=\bI_t$, one has
$\bS_\epsilon\bZ=\bU_\epsilon$ and therefore
$\Kc_{\bS_\epsilon\bZ}=\cone(\bu_1,\ldots,\bu_r)$. Thus,
$\Qc_\epsilon\subseteq\Kc_{\bS_\epsilon\bZ}$, so
Corollary~\ref{cor:relaxed-conic-acceptance-app} gives unrestricted
feasibility. The score has $r$ rows, and
Theorem~\ref{thm:order-normalized-frontiers} gives
$s_{\epsilon,\mathrm{lin}}^\star=r$; hence, it is optimal.

Finally, consider linear--monotone design at any $\epsilon\geq0$.
Since $\bB_\epsilon$ is cardinality-minimal, it has
$\mu(\Kc_\epsilon)$ rows. Moreover,
$\bS_\epsilon\bZ=\bB_\epsilon$, and hence
$\Kc_{\bS_\epsilon\bZ}=\Kc_\epsilon$. By the choice of
$\Kc_\epsilon$,
$\Qc_\epsilon\subseteq\Kc_\epsilon\subseteq\Kc_{\bC\bZ}$.
Corollary~\ref{cor:relaxed-conic-acceptance-app} therefore gives
linear--monotone feasibility, while
Theorem~\ref{thm:order-normalized-frontiers} gives
$\mu(\Kc_\epsilon)=s_{\epsilon,\mathrm{lm}}^\star$. Thus,
$\bS_\epsilon$ is optimal.
\end{proof}


\paragraph{Alternative witness normalization.}

\begin{remark}
The cone $\Kc_{\mathrm{in}}$ from
Proposition~\ref{prop:order-normalized-inner-simplicial-app} can itself
arise as the shifted dual cone at any prescribed positive tolerance
under a different admissible witness set.
 Fix $\epsilon_0>0$, write
$\Kc_{\mathrm{in}}=\cone(\bv_1,\ldots,\bv_r)$, and let
$\ba_1^\top,\ldots,\ba_m^\top$ be the rows of $\bC\bZ$, so that
$\Kc_{\bC\bZ}=\cone(\ba_1,\ldots,\ba_m)$.

For each $i\in[r]$, relative openness at
$\bv_i\in\relint(\Kc_{\bC\bZ})$ gives $\tau_i>0$ such that
$\bv_i-\tau_i\bh\in\Kc_{\bC\bZ}$. Set
$\lambda_i:=\epsilon_0/\tau_i$ and
$\bb_i:=\lambda_i\bv_i-\epsilon_0\bh$. Then
$\bb_i=\lambda_i(\bv_i-\tau_i\bh)\in\Kc_{\bC\bZ}$. Moreover,
$\epsilon_0\bh\in\relint(\Kc_{\mathrm{in}})$, and
$\ba_k\in\Kc_{\bC\bZ}\subseteq\spann(\Kc_{\mathrm{in}})$ for every $k\in[m]$. Hence, for
each $k$, one may choose $\rho_k>0$ such that
$\epsilon_0\bh+\rho_k\ba_k\in\Kc_{\mathrm{in}}$.

\[
\widetilde{\Bc}
:=
\conv\left(
\{\bzero\}
\cup
\{\bb_i:i\in[r]\}
\cup
\{\rho_k\ba_k:k\in[m]\}
\right).
\]
Then $\widetilde{\Bc}$ is compact and convex, contains $\bzero$, and
is contained in $\Kc_{\bC\bZ}$. Since it contains
$\rho_k\ba_k$ for every $k$ and each $\rho_k$ is positive,
$\cone(\widetilde{\Bc})=\Kc_{\bC\bZ}$.

Furthermore, $\epsilon_0\bh\in\Kc_{\mathrm{in}}$,
$\bb_i+\epsilon_0\bh=\lambda_i\bv_i\in\Kc_{\mathrm{in}}$, and
$\rho_k\ba_k+\epsilon_0\bh\in\Kc_{\mathrm{in}}$. Convexity therefore
gives
$\widetilde{\Bc}+\epsilon_0\bh\subseteq\Kc_{\mathrm{in}}$, and hence
$\cone(\widetilde{\Bc}+\epsilon_0\bh)\subseteq\Kc_{\mathrm{in}}$.
Conversely, $\lambda_i\bv_i\in
\widetilde{\Bc}+\epsilon_0\bh$ for every $i$, so
$\Kc_{\mathrm{in}}\subseteq
\cone(\widetilde{\Bc}+\epsilon_0\bh)$. Thus,
\[
\cone(\widetilde{\Bc}+\epsilon_0\bh)
=
\Kc_{\mathrm{in}}.
\]

This reduced construction admits an ambient realization. Let
$\bc_1^\top,\ldots,\bc_m^\top$ be the rows of $\bC$, so that
$\Cc^*=\cone(\bc_1,\ldots,\bc_m)$ and
$\ba_k=\bZ^\top\bc_k$. For each $i\in[r]$, choose
$\widetilde{\bb}_i^{\mathrm{amb}}\in\Cc^*$ satisfying
$\bZ^\top\widetilde{\bb}_i^{\mathrm{amb}}=\bb_i$, and define
\[
\widetilde{\Bc}^{\mathrm{amb}}
:=
\conv\left(
\{\bzero\}
\cup
\{\widetilde{\bb}_i^{\mathrm{amb}}:i\in[r]\}
\cup
\{\rho_k\bc_k:k\in[m]\}
\right).
\]
Then $\widetilde{\Bc}^{\mathrm{amb}}\subseteq\Cc^*$ is compact and
convex, contains $\bzero$, and satisfies
$\cone(\widetilde{\Bc}^{\mathrm{amb}})=\Cc^*$ and
$\bZ^\top\widetilde{\Bc}^{\mathrm{amb}}=\widetilde{\Bc}$. Together
with the original progress vector $\bh^{\mathrm{amb}}$, it therefore
induces $\Kc_{\mathrm{in}}$ as the reduced shifted dual cone at
tolerance $\epsilon_0$.
\end{remark}


\subsubsection{Inverse Frontiers and Attainment}

The direct frontier determines the inverse-frontier values, but
attainment under linear--monotone design requires a separate compactness
argument.


\paragraph{Attainment for pointed comparison-dual cones.}

\begin{lemma}
\label{lem:order-normalized-attainment-app}
Suppose that $\Kc_{\bC\bZ}$ is nonzero and pointed, and let
$r:=\rank(\bC\bZ)$. Under linear--monotone design, for every $s\geq r$,
the inverse threshold $\epsilon_s^{\mathrm{lm}}$ is finite and attained.
\end{lemma}

\begin{proof}
Fix $s\geq r$ and set
$\epsilon_*:=\epsilon_s^{\mathrm{lm}}$. By
Proposition~\ref{prop:order-normalized-inner-simplicial-app}, an
$r$-row linear--monotone score is feasible at some finite tolerance.
Hence, $\epsilon_*<+\infty$.

Set $\Ec:=\spann(\Kc_{\bC\bZ})$. Choose
$\bw\in\relint(\Kc_{\bC\bZ}^*)$. Since
$\Kc_{\bC\bZ}$ is nonzero and pointed and
$\bh\in\relint(\Kc_{\bC\bZ})$,
Lemma~\ref{lem:relative-interior-dual-cone} gives
$\bw^\top\bh>0$. Rescale $\bw$ so that $\bw^\top\bh=1$, and define

$$
\Pc_{\bw}
:=
\left\{
\bv\in\Kc_{\bC\bZ}:
\bw^\top\bv=1
\right\}.
$$

By Lemma~\ref{lem:cone-base-generator-correspondence},
$\Pc_{\bw}$ is compact.

By the definition of $\epsilon_*$, for each $n\geq1$ there exists
$\epsilon_n\geq0$ such that

$$
\epsilon_*
\leq
\epsilon_n
<
\epsilon_*+\frac{1}{n},
\qquad
s_{\epsilon_n,\mathrm{lm}}^\star
\leq s.
$$

Choose a linear--monotone score matrix
$\bS_n\in\Rb^{s\times d}$ that is feasible at tolerance $\epsilon_n$,
padding it with zero rows if necessary, and set
$\Kc_n:=\Kc_{\bS_n\bZ}$. By
Corollary~\ref{cor:relaxed-conic-acceptance-app},
$\Qc_{\epsilon_n}
\subseteq
\Kc_n
\subseteq
\Kc_{\bC\bZ}$.

Let $\bq_{n,j}^\top$ be the $j$th row of $\bS_n\bZ$. Since
$\bq_{n,j}\in\Kc_{\bC\bZ}$ and $\bw$ is strictly positive on
$\Kc_{\bC\bZ}\setminus\{\bzero\}$, define

$$
\bv_{n,j}
:=
\begin{cases}
\dfrac{\bq_{n,j}}{\bw^\top\bq_{n,j}},
& \bq_{n,j}\neq\bzero,\\[0.8em]
\bzero,
& \bq_{n,j}=\bzero.
\end{cases}
$$

Then $\bv_{n,j}\in\Pc_{\bw}\cup\{\bzero\}$ and
$\Kc_n=\cone(\bv_{n,1},\ldots,\bv_{n,s})$. Because
$\Pc_{\bw}\cup\{\bzero\}$ is compact, after passing to a subsequence
there exist $\bv_1,\ldots,\bv_s\in\Pc_{\bw}\cup\{\bzero\}$ such that
$\bv_{n,j}\to\bv_j$ for every $j\in[s]$. Set
$\Kc_*:=\cone(\bv_1,\ldots,\bv_s)$. Then
$\Kc_*\subseteq\Kc_{\bC\bZ}$.

We next show that $\Qc_{\epsilon_*}\subseteq\Kc_*$. Fix $\bb\in\Bc$.
Since
$\bb+\epsilon_n\bh\in\Qc_{\epsilon_n}\subseteq\Kc_n$, there exist
$\alpha_{n,1},\ldots,\alpha_{n,s}\geq0$ such that

$$
\bb+\epsilon_n\bh
=
\sum_{j=1}^s\alpha_{n,j}\bv_{n,j}.
$$

The coefficients may be chosen so that
$\alpha_{n,j}=0$ whenever $\bv_{n,j}=\bzero$. Taking inner products
with $\bw$ and using
$\bw^\top\bv_{n,j}=1$ for every nonzero $\bv_{n,j}$ gives

$$
\sum_{j=1}^s\alpha_{n,j}
=
\bw^\top\bb+\epsilon_n.
$$

Thus, the sequence
$(\alpha_{n,1},\ldots,\alpha_{n,s})$ is bounded. For this fixed
$\bb$, pass to a further subsequence such that
$\alpha_{n,j}\to\alpha_j\geq0$ for every $j\in[s]$. Taking limits
yields

$$
\bb+\epsilon_*\bh
=
\sum_{j=1}^s\alpha_j\bv_j
\in
\Kc_*.
$$

Since $\bb\in\Bc$ was arbitrary,
$\Bc+\epsilon_*\bh\subseteq\Kc_*$. Therefore,
Lemma~\ref{lem:order-normalized-shifted-cone-app} gives
$\Qc_{\epsilon_*}\subseteq\Kc_*$.

Let $\bB_*:=[\bv_1^\top;\ldots;\bv_s^\top]$ and set
$\bS_*:=\bB_*\bZ^\dagger$. Since
$\bZ^\dagger\bZ=\bI_t$, one has
$\Kc_{\bS_*\bZ}=\Kc_{\bB_*}=\Kc_*$. Consequently,

$$
\Qc_{\epsilon_*}
\subseteq
\Kc_{\bS_*\bZ}
\subseteq
\Kc_{\bC\bZ}.
$$

Corollary~\ref{cor:relaxed-conic-acceptance-app} shows that
$\bS_*$ is linear--monotone and feasible at tolerance $\epsilon_*$.
Hence, $\epsilon_s^{\mathrm{lm}}$ is attained.
\end{proof}

\paragraph{Endpoint classification.}

The direct frontier and the preceding attainment lemma give the following
inverse-frontier classification.

\begin{corollary}
\label{cor:order-normalized-inverse-frontiers}
Suppose that $\Kc_{\bC\bZ}$ is nonzero and is not a linear subspace.
For every $s\in\Zb_{\geq0}$ and $\delta\in\Dfr$,
$\epsilon_s^\delta=+\infty$ when $s<r$.

If $\Kc_{\bC\bZ}$ is pointed, then
$\epsilon_s^{\mathrm{lin}}=0$ for every $s\geq r$, and the infimum is
attained at zero tolerance. Under linear--monotone design,
$\epsilon_s^{\mathrm{lm}}$ is finite and attained for every $s\geq r$;
it is strictly positive for
$r\leq s<\mu(\Kc_{\bC\bZ})$ and equals zero for
$s\geq\mu(\Kc_{\bC\bZ})$.

If $\Kc_{\bC\bZ}$ is nonpointed, then
$\epsilon_r^{\mathrm{lin}}=0$, but the infimum is not attained, whereas
$\epsilon_s^{\mathrm{lin}}=0$ is attained for every $s\geq r+1$.
Under linear--monotone design,
$\epsilon_s^{\mathrm{lm}}<+\infty$ for every $s\geq r$, and
$\epsilon_s^{\mathrm{lm}}=0$ is attained for
$s\geq\mu(\Kc_{\bC\bZ})$. No attainment assertion is made for
$r\leq s<\mu(\Kc_{\bC\bZ})$.
\end{corollary}

\begin{proof}
By Theorem~\ref{thm:order-normalized-frontiers}, both direct minimum
dimensions are at least $r$ for every finite tolerance. Hence, for
$s<r$, the feasible set in
Eq.~\eqref{eq:relaxed-inverse-frontier} is empty, and
$\epsilon_s^\delta=+\infty$ for both design classes.

Suppose first that $\Kc_{\bC\bZ}$ is pointed. Under unrestricted
design, Theorem~\ref{thm:order-normalized-frontiers} gives
$s_{\epsilon,\mathrm{lin}}^\star=r$ for every $\epsilon\geq0$.
Therefore, $\epsilon_s^{\mathrm{lin}}=0$ is attained for every
$s\geq r$.

Under linear--monotone design,
Proposition~\ref{prop:order-normalized-inner-simplicial-app} gives a
finite feasible tolerance for every $s\geq r$, and
Lemma~\ref{lem:order-normalized-attainment-app} shows that the infimum
is attained. Moreover,
Theorem~\ref{thm:order-normalized-frontiers} gives
$s_{0,\mathrm{lm}}^\star=\mu(\Kc_{\bC\bZ})$. Hence,
$\epsilon_s^{\mathrm{lm}}=0$ is attained when
$s\geq\mu(\Kc_{\bC\bZ})$. If
$r\leq s<\mu(\Kc_{\bC\bZ})$ and
$\epsilon_s^{\mathrm{lm}}=0$, attainment would imply
$s_{0,\mathrm{lm}}^\star\leq s$, contradicting
$s_{0,\mathrm{lm}}^\star=\mu(\Kc_{\bC\bZ})$. Thus,
$\epsilon_s^{\mathrm{lm}}>0$ in this range.

Now suppose that $\Kc_{\bC\bZ}$ is nonpointed. Under unrestricted
design, Theorem~\ref{thm:order-normalized-frontiers} gives
$s_{0,\mathrm{lin}}^\star=r+1$ and
$s_{\epsilon,\mathrm{lin}}^\star=r$ for every $\epsilon>0$. Therefore,
$\epsilon_r^{\mathrm{lin}}=0$, but zero tolerance is not feasible with
$r$ rows, so the infimum is not attained. For $s\geq r+1$, zero
tolerance is feasible, and hence
$\epsilon_s^{\mathrm{lin}}=0$ is attained.

Finally, under linear--monotone design,
Proposition~\ref{prop:order-normalized-inner-simplicial-app} gives a
finite feasible tolerance with $r$ rows. Thus,
$\epsilon_s^{\mathrm{lm}}<+\infty$ for every $s\geq r$. Since
$s_{0,\mathrm{lm}}^\star=\mu(\Kc_{\bC\bZ})$,
zero tolerance is feasible whenever
$s\geq\mu(\Kc_{\bC\bZ})$, and therefore
$\epsilon_s^{\mathrm{lm}}=0$ is attained for all such $s$.
\end{proof}


\subsubsection{Boundary Cases}

The preceding results assume that $\Kc_{\bC\bZ}$ is nonzero and is not
a linear subspace. We now treat the excluded cases.

If $\Kc_{\bC\bZ}=\{\bzero\}$, then
$\Bc=\{\bzero\}$, $\bh=\bzero$, and
$\Ac_\epsilon=\Rb^t$ for every $\epsilon\geq0$. Hence,
$\Qc_\epsilon=\{\bzero\}$ and
$s_{\epsilon,\mathrm{lin}}^\star
=s_{\epsilon,\mathrm{lm}}^\star=0$.

\begin{proposition}
\label{prop:order-normalized-linear-space-app}
Suppose that $\Kc_{\bC\bZ}$ is a nonzero linear subspace of dimension
$r$. For $\epsilon\geq0$, set
\[\Qc_\epsilon:=\Ac_\epsilon^*
=\overline{\cone(\Bc+\epsilon\bh)}.\]
Then
$\spann(\Qc_\epsilon)=\Kc_{\bC\bZ}$ and
\begin{equation}
\label{eq:order-normalized-linear-space-frontier-app}
s_{\epsilon,\mathrm{lin}}^\star
=
s_{\epsilon,\mathrm{lm}}^\star
=
\begin{cases}
r,
& \Qc_\epsilon\text{ is pointed},\\
r+1,
& \Qc_\epsilon\text{ is nonpointed}.
\end{cases}
\end{equation}
In particular,
$s_{0,\mathrm{lin}}^\star
=s_{0,\mathrm{lm}}^\star=r+1$.

If $\bh=\bzero$, then
$\Qc_\epsilon=\Kc_{\bC\bZ}$ and
$s_{\epsilon,\mathrm{lin}}^\star
=s_{\epsilon,\mathrm{lm}}^\star=r+1$
for every $\epsilon\geq0$. If $\bh\neq\bzero$, define
$M:=\max_{\bb\in\Bc}(-\bh^\top\bb)$. Then, for every
$\epsilon>M/\lVert\bh\rVert_2^2$, the cone $\Qc_\epsilon$ is pointed
and
$s_{\epsilon,\mathrm{lin}}^\star
=s_{\epsilon,\mathrm{lm}}^\star=r$.
\end{proposition}

\begin{proof}
By Eq.~\eqref{eq:order-normalized-acceptance},
$\Ac_\epsilon=[\cone(\Bc+\epsilon\bh)]^*$. Hence,
Lemma~\ref{lem:bipolar_cone} gives
$\Qc_\epsilon
=\overline{\cone(\Bc+\epsilon\bh)}$.

Since $\Bc\cup\{\bh\}\subseteq\Kc_{\bC\bZ}$ and
$\Kc_{\bC\bZ}$ is a linear subspace,
$\spann(\Qc_\epsilon)\subseteq\Kc_{\bC\bZ}$. Conversely,
$\bzero\in\Bc$ implies
$\epsilon\bh\in\Bc+\epsilon\bh$. Thus, for every $\bb\in\Bc$, both
$\bb+\epsilon\bh$ and $\epsilon\bh$ belong to $\Qc_\epsilon$, and hence
$\bb=(\bb+\epsilon\bh)-\epsilon\bh\in\spann(\Qc_\epsilon)$. Since
$\cone(\Bc)=\Kc_{\bC\bZ}$, it follows that
$\Kc_{\bC\bZ}\subseteq\spann(\Qc_\epsilon)$. Therefore,
$\spann(\Qc_\epsilon)=\Kc_{\bC\bZ}$.

Corollary~\ref{cor:relaxed-conic-acceptance-app} shows that unrestricted
feasibility is equivalent to
$\Qc_\epsilon\subseteq\Kc_{\bS\bZ}$, while linear--monotone feasibility
additionally requires
$\Kc_{\bS\bZ}\subseteq\Kc_{\bC\bZ}$. By
Lemma~\ref{lem:order-normalized-outer-simplicial-app}, the minimum
number of generators of a finitely generated cone containing
$\Qc_\epsilon$ is $r$ when $\Qc_\epsilon$ is pointed and $r+1$
otherwise. Moreover, an optimal containing cone may be chosen in
$\spann(\Qc_\epsilon)=\Kc_{\bC\bZ}$. Hence, the same minimum is
attainable under linear--monotone design. Proposition~\ref{prop:relaxed-score-cone-realization-app}
then gives Eq.~\eqref{eq:order-normalized-linear-space-frontier-app}.

At $\epsilon=0$,
$\Qc_0=\overline{\cone(\Bc)}=\Kc_{\bC\bZ}$. Since a nonzero linear
subspace is nonpointed,
$s_{0,\mathrm{lin}}^\star
=s_{0,\mathrm{lm}}^\star=r+1$.

If $\bh=\bzero$, then
$\Qc_\epsilon=\overline{\cone(\Bc)}=\Kc_{\bC\bZ}$ for every
$\epsilon\geq0$, so the same conclusion holds at every tolerance.

Now suppose that $\bh\neq\bzero$. Compactness of $\Bc$ gives
$M<+\infty$, and $\bzero\in\Bc$ gives $M\geq0$. Fix
$\epsilon>M/\lVert\bh\rVert_2^2$ and set
$\gamma:=\epsilon\lVert\bh\rVert_2^2-M>0$. Then
$\bh^\top(\bb+\epsilon\bh)\geq\gamma$ for every $\bb\in\Bc$.

We first show that $\cone(\Bc+\epsilon\bh)$ is closed. Let
$\bq_n\in\cone(\Bc+\epsilon\bh)$ satisfy $\bq_n\to\bq$. Since
$\Bc+\epsilon\bh$ is convex, write
$\bq_n=\alpha_n\bu_n$, where $\alpha_n\geq0$ and
$\bu_n\in\Bc+\epsilon\bh$. Then
$\alpha_n\gamma\leq\bh^\top\bq_n$, so $(\alpha_n)$ is bounded.
Compactness of $\Bc+\epsilon\bh$ therefore yields a subsequence such
that $\alpha_n\to\alpha\geq0$ and
$\bu_n\to\bu\in\Bc+\epsilon\bh$. Hence,
$\bq=\alpha\bu\in\cone(\Bc+\epsilon\bh)$.

Thus, $\Qc_\epsilon=\cone(\Bc+\epsilon\bh)$. Every nonzero
$\bq\in\Qc_\epsilon$ can be written as
$\bq=\alpha(\bb+\epsilon\bh)$ with $\alpha>0$ and $\bb\in\Bc$, and
therefore $\bh^\top\bq\geq\alpha\gamma>0$. Hence, $\Qc_\epsilon$ is
pointed. Equation~\eqref{eq:order-normalized-linear-space-frontier-app}
now gives
$s_{\epsilon,\mathrm{lin}}^\star
=s_{\epsilon,\mathrm{lm}}^\star=r$.
\end{proof}



\subsubsection{Facet-Normalized Specialization}
\label{sec:app-relaxed-facet-normalized}

The normalized facet normals give explicit matrix representations of
$\Ac_\epsilon$ and $\Qc_\epsilon$. These representations express
linear--monotone feasibility as a nonnegative matrix factorization.


\begin{lemma}[Facet-normalized representation]
\label{lem:facet-normalized-cones-app}
Suppose that $\Kc_{\bC\bZ}$ is nonzero and pointed, and set
$r:=\rank(\bC\bZ)$. 
Let
$\widehat{\bA}:=[\widehat{\ba}_1,\ldots,\widehat{\ba}_p]^\top
\in\Rb^{p\times t}$ satisfy
$\Hc_{\widehat{\bA}}=\Hc_{\bC\bZ}$, with its rows in one-to-one
correspondence with the facets of $\Hc_{\bC\bZ}$ and normalized to unit
norm with respect to a fixed norm on $\spann(\Kc_{\bC\bZ})$.
Choose
$\blambda\in\Rb_{++}^p$ such that
$\bone^\top\blambda=1$, and set
$\Bc:=\conv\{\bzero,\widehat{\ba}_1,\ldots,\widehat{\ba}_p\}$ and
$\bh:=\widehat{\bA}^\top\blambda$.
For $\epsilon\geq0$, define
$\widehat{\bA}_\epsilon
:=\widehat{\bA}+\epsilon\bone\bh^\top$.

Then $p=\mu(\Kc_{\bC\bZ})$,
$\cone(\Bc)=\Kc_{\bC\bZ}$, and
$\bh\in\relint(\Kc_{\bC\bZ})$. Moreover,
$\phi_{\Bc}(\bx)
=\max_{i\in[p]}(-\widehat{\ba}_i^\top\bx)_+$
for every $\bx\in\Rb^t$. For every $\epsilon\geq0$,
$\Ac_\epsilon=\Hc_{\widehat{\bA}_\epsilon}$,
$\Qc_\epsilon=\Kc_{\widehat{\bA}_\epsilon}$, and
$\rank(\widehat{\bA}_\epsilon)=r$.
\end{lemma}

\begin{proof}
Since $\Kc_{\bC\bZ}$ is pointed, its dual
$\Hc_{\bC\bZ}$ is full-dimensional. Facet--extreme-ray duality
therefore shows that
$\widehat{\ba}_1,\ldots,\widehat{\ba}_p$ represent the distinct extreme
rays of $\Kc_{\bC\bZ}$. Positive row normalization preserves these
rays, so
$\Kc_{\widehat{\bA}}=\Kc_{\bC\bZ}$. By
Corollary~\ref{cor:min_generators_exact_cone},
$p=\mu(\Kc_{\bC\bZ})$. Since
$\Bc=\conv\{\bzero,\widehat{\ba}_1,\ldots,\widehat{\ba}_p\}$, it also
follows that $\cone(\Bc)=\Kc_{\bC\bZ}$.

Because
$\bh=\widehat{\bA}^\top\blambda$ with
$\blambda\in\Rb_{++}^p$,
Lemma~\ref{lem:relative-interior-finitely-generated-cone} gives
$\bh\in\relint(\Kc_{\widehat{\bA}})
=\relint(\Kc_{\bC\bZ})$.

The pair $(\Bc,\bh)$ admits an ambient realization.
Since $\bZ^\top\Cc^*=\Kc_{\bC\bZ}$, choose
$\bb_i\in\Cc^*$ such that
$\bZ^\top\bb_i=\widehat{\ba}_i$ for every $i\in[p]$.
Let $\bc_1^\top,\ldots,\bc_m^\top$ be the rows of
$\bC$. Since $\cone(\Bc)=\Kc_{\bC\bZ}$ and
$\bzero\in\Bc$, we may choose $\rho>0$ sufficiently
small that $\rho\bZ^\top\bc_j\in\Bc$ for every
$j\in[m]$. Set
\[
\Bc^{\mathrm{amb}}
:=
\conv\{\bzero,\bb_1,\ldots,\bb_p,
\rho\bc_1,\ldots,\rho\bc_m\}.
\]
Then $\cone(\Bc^{\mathrm{amb}})=\Cc^*$ and
$\bZ^\top\Bc^{\mathrm{amb}}=\Bc$.
Finally, the identity
$\bZ^\top\relint(\Cc^*)=\relint(\Kc_{\bC\bZ})$
gives $\bh^{\mathrm{amb}}\in\relint(\Cc^*)$
such that $\bZ^\top\bh^{\mathrm{amb}}=\bh$.

For every $\bx\in\Rb^t$, maximizing
$-\bb^\top\bx$ over
$\Bc=\conv\{\bzero,\widehat{\ba}_1,\ldots,\widehat{\ba}_p\}$ gives
$\phi_{\Bc}(\bx)
=\max_{i\in[p]}(-\widehat{\ba}_i^\top\bx)_+$.

Fix $\epsilon\geq0$. If $\bx\in\Ac_\epsilon$, then
$\widehat{\ba}_i\in\Bc$ implies
$(\widehat{\ba}_i+\epsilon\bh)^\top\bx\geq0$ for every $i\in[p]$.
Hence, $\bx\in\Hc_{\widehat{\bA}_\epsilon}$.

Conversely, suppose that
$\bx\in\Hc_{\widehat{\bA}_\epsilon}$. Multiplying the inequalities
$(\widehat{\ba}_i+\epsilon\bh)^\top\bx\geq0$ by $\lambda_i$ and
summing over $i$ gives
$(1+\epsilon)\bh^\top\bx\geq0$, and hence
$\bh^\top\bx\geq0$. Thus, the defining acceptance inequality holds for
$\bb=\bzero$ and for
$\bb=\widehat{\ba}_i$, $i\in[p]$. Since it is affine in $\bb$, it holds
for every
$\bb\in\Bc=\conv\{\bzero,\widehat{\ba}_1,\ldots,\widehat{\ba}_p\}$.
Therefore, $\bx\in\Ac_\epsilon$, proving
$\Ac_\epsilon=\Hc_{\widehat{\bA}_\epsilon}$. Taking duals gives
$\Qc_\epsilon=\Kc_{\widehat{\bA}_\epsilon}$.

Finally,
$\widehat{\bA}_\epsilon
=(\bI_p+\epsilon\bone\blambda^\top)\widehat{\bA}$. By the
matrix-determinant lemma and $\bone^\top\blambda=1$,
$\det(\bI_p+\epsilon\bone\blambda^\top)=1+\epsilon>0$. Hence, $(\bI_p+\epsilon\bone\blambda^\top)$ is invertible and
$\rank(\widehat{\bA}_\epsilon)=\rank(\widehat{\bA})$. Since
$\Kc_{\widehat{\bA}}=\Kc_{\bC\bZ}$,
$\rank(\widehat{\bA})
=\dim\spann(\Kc_{\bC\bZ})=r$, completing the proof.
\end{proof}



We retain the assumptions and notation of
Lemma~\ref{lem:facet-normalized-cones-app}. Its cone representations
give the following score constructions and factorization criterion.

\facetnormalizedformulation*

\begin{proof}
Fix $\epsilon\geq0$. Lemma~\ref{lem:facet-normalized-cones-app} gives
$\Ac_\epsilon=\Hc_{\widehat{\bA}_\epsilon}$,
$\Qc_\epsilon=\Kc_{\widehat{\bA}_\epsilon}$, and
$\rank(\widehat{\bA}_\epsilon)=r$.

Since $\widehat{\ba}_i,\bh\in\Kc_{\bC\bZ}$, every row generator of
$\widehat{\bA}_\epsilon$ belongs to $\Kc_{\bC\bZ}$. Thus,
$\Qc_\epsilon\subseteq\Kc_{\bC\bZ}$, so $\Qc_\epsilon$ is pointed.
It is nonzero because $\rank(\widehat{\bA}_\epsilon)=r\geq1$.
The pointed-cone construction of
Theorem~\ref{thm:improv-linear-pointed}, applied to
$\widehat{\bA}_\epsilon$ in reduced coordinates with basis matrix
$\bI_t$, therefore produces an $r$-row matrix $\bB_\epsilon$
satisfying
$\Kc_{\widehat{\bA}_\epsilon}\subseteq\Kc_{\bB_\epsilon}$.

Set $\bS_\epsilon:=\bB_\epsilon\bZ^\dagger$. Since
$\bZ^\dagger\bZ=\bI_t$, one has
$\bS_\epsilon\bZ=\bB_\epsilon$, and hence
$\Qc_\epsilon\subseteq\Kc_{\bS_\epsilon\bZ}$. Therefore,
Corollary~\ref{cor:relaxed-conic-acceptance-app} gives unrestricted
feasibility. Theorem~\ref{thm:order-normalized-frontiers} gives
$s_{\epsilon,\mathrm{lin}}^\star=r$, so $\bS_\epsilon$ is optimal.

For linear--monotone design,
Lemma~\ref{lem:facet-normalized-cones-app} gives
$p=\mu(\Kc_{\bC\bZ})$, while
Theorem~\ref{thm:order-normalized-frontiers} gives
$r\leq s_{\epsilon,\mathrm{lm}}^\star\leq p$.

Fix $s\in\{r,\ldots,p\}$. By
Corollary~\ref{cor:relaxed-conic-acceptance-app}, an $s$-row score
$\bS$ is feasible under linear--monotone design if and only if
$\Kc_{\widehat{\bA}_\epsilon}
\subseteq\Kc_{\bS\bZ}
\subseteq\Kc_{\widehat{\bA}}$.
Expressing each row generator as a nonnegative combination of the
containing cone's generators, these inclusions are equivalent to
$\widehat{\bA}_\epsilon=\bLambda\bS\bZ$ and
$\bS\bZ=\bGamma\widehat{\bA}$ for some
$\bLambda\in\Rb_+^{p\times s}$ and
$\bGamma\in\Rb_+^{s\times p}$.
Hence,
$\widehat{\bA}_\epsilon
=\bLambda\bGamma\widehat{\bA}$.

Conversely, suppose that
$\widehat{\bA}_\epsilon
=\bLambda\bGamma\widehat{\bA}$ for some
$\bLambda\in\Rb_+^{p\times s}$ and
$\bGamma\in\Rb_+^{s\times p}$, and set
$\bS:=\bGamma\widehat{\bA}\bZ^\dagger$. Since
$\bZ^\dagger\bZ=\bI_t$,
$\bS\bZ=\bGamma\widehat{\bA}$. Thus,
$\Kc_{\bS\bZ}\subseteq\Kc_{\widehat{\bA}}
=\Kc_{\bC\bZ}$, while
$\widehat{\bA}_\epsilon=\bLambda\bS\bZ$ gives
$\Kc_{\widehat{\bA}_\epsilon}\subseteq\Kc_{\bS\bZ}$.
Hence, $\bS$ is feasible under linear--monotone design.

Therefore, $s_{\epsilon,\mathrm{lm}}^\star$ is the smallest
$s\in\{r,\ldots,p\}$ for which such a factorization exists. The
feasible set is nonempty because, for $s=p$,
$\bGamma=\bI_p$ and
$\bLambda=\bI_p+\epsilon\bone\blambda^\top$ satisfy
$\widehat{\bA}_\epsilon
=\bLambda\bGamma\widehat{\bA}$. For
$s=s_{\epsilon,\mathrm{lm}}^\star$, the corresponding score is
optimal.
\end{proof}


\paragraph{Finite exact construction.}

Fix $\epsilon\geq0$. For $s=r,\ldots,p$ in increasing order, test
whether there exist
$\bLambda\in\Rb_+^{p\times s}$ and
$\bGamma\in\Rb_+^{s\times p}$ satisfying
$\widehat{\bA}_\epsilon=\bLambda\bGamma\widehat{\bA}$.
For each $s$, this is a finite system of polynomial equations of degree
at most two and nonnegativity inequalities. An exact real-algebraic
feasibility algorithm can decide the system and return a solution when
one exists; see~\cite[Ch.~13]{basu2006algorithms}.

At the first feasible $s$, return
$\bS:=\bGamma\widehat{\bA}\bZ^\dagger$.
The search terminates after at most $p-r+1$ tests because
$s=p$ admits
$\bGamma=\bI_p$ and
$\bLambda=\bI_p+\epsilon\bone\blambda^\top$.
Corollary~\ref{cor:facet-normalized-formulation} gives
$s=s_{\epsilon,\mathrm{lm}}^\star$ and proves that $\bS$ is optimal.

\begin{remark}
For a nonnegative matrix $\bM$, let $\rank_+(\bM)$ denote the smallest
inner dimension of a factorization of $\bM$ into two nonnegative
matrices. Corollary~\ref{cor:facet-normalized-formulation} identifies
$s_{\epsilon,\mathrm{lm}}^\star$ with the minimum of
$\rank_+(\bM)$ over $\bM\in\Rb_+^{p\times p}$ satisfying
$\bM\widehat{\bA}=\widehat{\bA}_\epsilon$. Indeed, any feasible pair
$(\bLambda,\bGamma)$ gives $\bM=\bLambda\bGamma$, while a nonnegative
factorization of an admissible $\bM$ gives a feasible pair.

Only the action of $\bM$ on $\widehat{\bA}$ is prescribed.
Fixing $\bM=\bI_p+\epsilon\bone\blambda^\top$ would force
$\rank_+(\bM)=p$, since this matrix is nonnegative and invertible.
Allowing other nonnegative matrices satisfying
$\bM\widehat{\bA}=\widehat{\bA}_\epsilon$ can reduce the score
dimension below $p$. Indeed, if $p>r$,
Theorem~\ref{thm:order-normalized-frontiers} gives
$s_{\epsilon,\mathrm{lm}}^\star=r<p$ for all sufficiently large
$\epsilon$, whereas $s_{0,\mathrm{lm}}^\star=p$.

Vavasis~\cite{vavasis2009complexity} proves that exact nonnegative
matrix factorization is NP-hard in general. This result does not
establish hardness of the present problem, which minimizes nonnegative
rank over the structured family
$\bM\widehat{\bA}
=(\bI_p+\epsilon\bone\blambda^\top)\widehat{\bA}$.
\end{remark}

\paragraph{Normalized cross-sections.}

The following correspondence converts the minimum-generator cone
problem into a minimum-vertex polytope problem.

\begin{proposition}[Cone sandwiches and normalized cross-sections]
\label{prop:cone-sandwich-cross-sections-app}
Let $\Kc_0\subseteq\Ec$ be a nonzero pointed closed cone spanning
$\Ec$, and choose $\bw\in\relint(\Kc_0^*)$.
For every nonzero closed cone $\Tc\subseteq\Kc_0$, define
\[
P_{\bw}(\Tc)
:=
\left\{
\by\in\Tc:
\bw^\top\by=1
\right\}.
\]
If $\Qc,\Kc\subseteq\Kc_0$ are nonzero closed cones, then
\[
\Qc\subseteq\Kc\subseteq\Kc_0
\quad\Longleftrightarrow\quad
P_{\bw}(\Qc)
\subseteq
P_{\bw}(\Kc)
\subseteq
P_{\bw}(\Kc_0).
\]
If $\Kc$ is polyhedral, its extreme rays correspond bijectively to the
vertices of $P_{\bw}(\Kc)$; in particular,
\[
\mu(\Kc)
=
\left|
\operatorname{vert}
\bigl(
P_{\bw}(\Kc)
\bigr)
\right|.
\]
Consequently, if $\dim(\Ec)=3$ and $\spann(\Qc)=\Ec$, then an
intermediate cone generated by three vectors corresponds to a triangle
lying between the two planar cross-sections, and conversely.
\end{proposition}
\begin{proof}
Since $\bw\in\relint(\Kc_0^*)$, one has
$\bw^\top\by>0$ for every nonzero $\by\in\Kc_0$. Hence, every
nonzero ray of any subcone of $\Kc_0$ intersects the hyperplane
$\{\by:\bw^\top\by=1\}$ exactly once. Cone inclusion therefore implies
inclusion of the normalized cross-sections.

Conversely, suppose
$P_{\bw}(\Qc)\subseteq P_{\bw}(\Kc)$. For every nonzero
$\by\in\Qc$, the normalized point
$\by/(\bw^\top\by)$ belongs to $P_{\bw}(\Qc)$ and hence to
$P_{\bw}(\Kc)$. Conicity gives $\by\in\Kc$. The second
containment is identical.

For a pointed polyhedral cone, normalization maps each extreme ray to a
vertex of its compact base, and every vertex generates an extreme ray.
The generator-count identity follows.
\end{proof}

\paragraph{Optimal scores when $r=3$.}

Suppose that $\rank(\bC\bZ)=3$. At $\epsilon=0$,
$\bS=\widehat{\bA}\bZ^\dagger$ is an optimal $p$-row
linear--monotone score. 
Fix $\epsilon>0$. Since $\Kc_{\widehat{\bA}}$ is pointed, choose
$\bw\in\Rb^t$ such that $\widehat{\bA}\bw\gg\bzero$, and normalize it
so that $\bw^\top\bh=1$. This normalization is well defined because
$\bw^\top\bh
=\blambda^\top\widehat{\bA}\bw>0$.

The outer and inner normalized sections are
\[
\begin{aligned}
P_{\bw}(\Kc_{\bC\bZ})
&=
\conv\left\{
\frac{\widehat{\ba}_i}{\bw^\top\widehat{\ba}_i}:
i\in[p]
\right\},
\\
P_{\bw}(\Qc_\epsilon)
&=
\conv\left\{
\frac{\widehat{\ba}_i+\epsilon\bh}
{\bw^\top\widehat{\ba}_i+\epsilon}:
i\in[p]
\right\}.
\end{aligned}
\]
All denominators are positive. Both sections are two-dimensional
polytopes in the affine plane
$\{\by\in\spann(\Kc_{\bC\bZ}):\bw^\top\by=1\}$.

Express these sections in a common affine coordinate system on this
plane, compute their convex hulls, and order their vertices cyclically.
Apply the minimum-vertex nested-polygon algorithm of
Aggarwal et al.~\cite{aggarwal1989nested}, described in
\cite[Sec.~2.2.1]{gillis2012geometric}, with
$P_{\bw}(\Qc_\epsilon)$ as the inner polygon and
$P_{\bw}(\Kc_{\bC\bZ})$ as the outer polygon.
Map the returned vertices back to the original affine plane and denote
them by $\bv_1,\ldots,\bv_s$. The algorithm minimizes $s$ subject to
$P_{\bw}(\Qc_\epsilon)
\subseteq\conv\{\bv_1,\ldots,\bv_s\}
\subseteq P_{\bw}(\Kc_{\bC\bZ})$.

Set $\bB:=[\bv_1^\top;\ldots;\bv_s^\top]$ and return
$\bS:=\bB\bZ^\dagger$. Proposition~\ref{prop:cone-sandwich-cross-sections-app}
gives
$\Qc_\epsilon\subseteq\Kc_{\bB}\subseteq\Kc_{\bC\bZ}$,
so $\bS$ is feasible under linear--monotone design. Conversely, every
feasible score with fewer than $s$ rows would give an intermediate
polygon with fewer than $s$ vertices, contradicting the algorithm's
optimality. Therefore, $s=s_{\epsilon,\mathrm{lm}}^\star$ and
$\bS$ is optimal.


\subsubsection{A Square-to-Triangle Cone Sandwich}
\label{sec:app-square-triangle-cone-sandwich}

We now specialize Proposition~\ref{prop:cone-sandwich-cross-sections-app}.
Work in reduced coordinates with $t=3$. For concreteness, take
$\bZ=\bI_3$, $\bC=\widehat{\bA}$, and
$\Fc=[-1/2,1/2]^3$, so
$\Dc=[-1,1]^3$ and $\Fc$ is directionally rich.
More generally, for this fixed comparison model, the same dimension
frontiers hold for every directionally rich feature space with
$\Lc=\Rb^3$; the radial shape of $\Dc$ is irrelevant because the
acceptance sets are conic.

Consider the $\ell_\infty$-normalized facet matrix
\begin{equation}
\label{eq:square-cone-facet-matrix-app}
\widehat{\bA}
=
\begin{bmatrix}
-1 & -1 & 1\\
 1 & -1 & 1\\
 1 &  1 & 1\\
-1 &  1 & 1
\end{bmatrix},
\qquad
\blambda
=
\frac14\bone.
\end{equation}
Its rows generate
\[
\Kc_{\bC\bZ}
=
\cone\{(\pm1,\pm1,1)^\top\},
\]
which is a pointed three-dimensional cone with four extreme rays. Thus,
$r=3$ and
$\mu(\Kc_{\bC\bZ})=4$. Moreover,
$\bh=\widehat{\bA}^\top\blambda=(0,0,1)^\top$, and
$\Bc$ is the convex hull of the origin and the transposes of the
four rows of $\widehat{\bA}$.

The primal comparison cone is
\begin{equation}
\label{eq:square-example-comparison-cone-app}
\Hc_{\bC\bZ}
=
\left\{
\bx\in\Rb^3:
x_3
\geq
|x_1|+|x_2|
\right\}.
\end{equation}
Thus, a movement is improving when progress in the third coordinate dominates
the total magnitude of its changes in the first two coordinates. The
order-normalized relaxation permits the same lateral change with proportionally
less progress:
\begin{equation}
\label{eq:square-example-acceptance-cone-app}
\Ac_\epsilon
=
\left\{
\bx\in\Rb^3:
(1+\epsilon)x_3
\geq
|x_1|+|x_2|
\right\}.
\end{equation}
Indeed,
\[
\widehat{\bA}_\epsilon
=
\widehat{\bA}
+
\epsilon\bone\bh^\top
=
\begin{bmatrix}
-1 & -1 & 1+\epsilon\\
 1 & -1 & 1+\epsilon\\
 1 &  1 & 1+\epsilon\\
-1 &  1 & 1+\epsilon
\end{bmatrix}.
\]

Let $\bw=(0,0,1)^\top$ and
$P:=[-1,1]^2$. 
Identify the plane $x_3=1$ with $\Rb^2$ through
$(x_1,x_2,1)\mapsto(x_1,x_2)$.
In these coordinates, the normalized cross-sections of the original and shifted
dual cones are
\begin{equation}
\label{eq:square-example-cross-sections-app}
P_{\bw}(\Kc_{\bC\bZ})
=
P,
\qquad
P_{\bw}(\Qc_\epsilon)
=
c_\epsilon P,
\qquad
c_\epsilon
:=
\frac{1}{1+\epsilon}.
\end{equation}
Thus, increasing the tolerance contracts the square cross-section
homothetically toward its center. By
Proposition~\ref{prop:cone-sandwich-cross-sections-app}, a three-generator
linear--monotone score exists exactly when the contracted square
$c_\epsilon P$ fits inside a triangle contained in $P$.

The following elementary planar fact determines the optimal transition.


\begin{lemma}
\label{lem:square-triangle-normalization-app}
Let $P=[-1,1]^2$, let $0<c<1$, and suppose that
$cP\subseteq T\subseteq P$ for some triangle $T$. Then there exists a
triangle $\widetilde T$ satisfying
\[
T
\subseteq
\widetilde T
\subseteq
P
\]
such that, after applying a symmetry of $P$, its vertices have the form
\[
A=(-1,\gamma),
\qquad
B=(u,1),
\qquad
C=(v,-1),
\]
where $-1\leq\gamma,u,v\leq1$ and $u\geq v$.
\end{lemma}
\begin{proof}
Since $cP\subseteq T$ and $c>0$, the triangle $T$ is nondegenerate.
If a vertex $\bz_i$ lies in $\interior(P)$, let $\bm_i$ be the
midpoint of the opposite side and extend the segment from $\bm_i$
through $\bz_i$ to a point $\bz_i'\in\partial P$.
Replacing $\bz_i$ by $\bz_i'$ enlarges the triangle within $P$:
the original vertex lies on $[\bm_i,\bz_i']$, and $\bm_i$ belongs
to the unchanged opposite side.
Repeating this operation places all three vertices on $\partial P$.

If two vertices lie on the same side of $P$, replace them by the
endpoints of that side. This again enlarges the triangle within
$P$. Since the third vertex is not on that side, the three vertices
can be assigned to three distinct sides of $P$, with each corner
assigned to one of its incident sides.
If no two vertices share a side, this assignment already exists.
A symmetry of $P$ maps the three sides to the left, upper, and lower
sides, giving vertices $(-1,\gamma)$, $(u,1)$, and $(v,-1)$.
Reflection across the horizontal axis, if needed, gives $u\geq v$.
The resulting triangle satisfies the claimed containments.
\end{proof}

The following lemma is the square case of a result
of Fawzi and Parrilo~\cite{fawzi2016self}.
\begin{lemma}
\label{lem:optimal-square-triangle-app}
Let $P=[-1,1]^2$ and $c\in[0,1]$.
There exists a triangle $T$ satisfying
$cP\subseteq T\subseteq P$ if and only if $c\leq\sqrt2-1$.
\end{lemma}

\begin{proof}
Set $a:=\sqrt2-1$, so $a^2+2a=1$.
The triangle
$T_\star:=\conv\{(-1,0),(a,1),(a,-1)\}$
lies in $P$ and has the halfspace representation
$T_\star=\{(x_1,x_2):x_1\leq a,\ 
(1+a)|x_2|\leq x_1+1\}$.
Since $a(1+a)=1-a$, it contains $aP$ and hence $cP$ for every
$0\leq c\leq a$.

Conversely, suppose that $c>a$ and $cP\subseteq T\subseteq P$.
Then $aP\subseteq\interior(T)$.
Apply Lemma~\ref{lem:square-triangle-normalization-app} with $a$
in place of $c$. Enlarging $T$ and applying a symmetry of $P$,
we may assume that its vertices are
$A=(-1,\gamma)$, $B=(u,1)$, and $C=(v,-1)$, where
$-1\leq\gamma,u,v\leq1$ and $u\geq v$.
The strict containment $aP\subseteq\interior(T)$ is preserved.

The corner $(a,-a)$ lies strictly to the left of the edge $BC$,
so
\begin{equation}
\label{eq:square-triangle-right-condition-app}
(1-a)u+(1+a)v>2a,
\qquad\text{equivalently}\qquad
v>1-a-au.
\end{equation}
Since $v\leq u\leq1$, this gives $a<u\leq1$ and
$v>1-2a=a^2>0$.
The corners $(-a,a)$ and $(-a,-a)$ lie strictly below $AB$ and
above $AC$, respectively. Their halfspace inequalities give
\begin{equation}
\label{eq:square-triangle-left-condition-app}
a\frac{u-a}{u+a}
<
\gamma
<
-a\frac{v-a}{v+a}.
\end{equation}
The denominators are positive, so this implies $uv<a^2$.
On the other hand,
Eq.~\eqref{eq:square-triangle-right-condition-app} gives
\[
uv
>
u(1-a-au)
=
a^2+a(1-u)(u-a)
\geq a^2,
\]
a contradiction. Therefore, $c\leq a$.
\end{proof}


\begin{proposition}
\label{prop:square-cone-exact-frontier-app}
For the model in
Eqs.~\eqref{eq:square-cone-facet-matrix-app}--
\eqref{eq:square-example-cross-sections-app},
\begin{equation}
\label{eq:square-example-exact-frontier-app}
s_{\epsilon,\mathrm{lin}}^\star
=
3,
\qquad
s_{\epsilon,\mathrm{lm}}^\star
=
\begin{cases}
4,
& 0\leq\epsilon<\sqrt2,\\
3,
& \epsilon\geq\sqrt2.
\end{cases}
\end{equation}
In particular, $\epsilon_3^{\mathrm{lm}}=\sqrt2$, and the inverse
threshold is attained.

Set $c_\epsilon:=(1+\epsilon)^{-1}$. For every $\epsilon\geq0$, an
optimal unrestricted reduced score matrix is
\begin{equation}
\label{eq:square-example-unrestricted-score-app}
\bB_{\mathrm{out},\epsilon}
=
\begin{bmatrix}
-3c_\epsilon & -c_\epsilon & 1\\
 3c_\epsilon & -c_\epsilon & 1\\
 0           &  2c_\epsilon & 1
\end{bmatrix}.
\end{equation}
For $0\leq\epsilon<\sqrt2$, the matrix
$\widehat{\bA}_\epsilon$ is an optimal linear--monotone reduced score
matrix. For $\epsilon\geq\sqrt2$, set $a:=\sqrt2-1$ and define
\begin{equation}
\label{eq:square-example-optimal-monotone-score-app}
\bB_\star
=
\begin{bmatrix}
-1 & 0  & 1\\
 a & 1  & 1\\
 a & -1 & 1
\end{bmatrix}.
\end{equation}
Then $\bB_\star$ is an optimal three-row linear--monotone reduced score
matrix. The corresponding ambient score matrices are obtained by
lifting the reduced rows:
\[
\bS_{\mathrm{out},\epsilon}
=
\bB_{\mathrm{out},\epsilon}\bZ^\dagger,
\qquad
\bS_\star
=
\bB_\star\bZ^\dagger.
\]
\end{proposition}

\begin{proof}
First consider unrestricted design. The normalized cross-section of
$\Kc_{\bB_{\mathrm{out},\epsilon}}$ is
\[
T_{\mathrm{out},\epsilon}
=
c_\epsilon
\conv\{(-3,-1),(3,-1),(0,2)\}.
\]
Since $[-1,1]^2$ is contained in
$\conv\{(-3,-1),(3,-1),(0,2)\}$, one has
$c_\epsilon P\subseteq T_{\mathrm{out},\epsilon}$.
Both $\Qc_\epsilon$ and
$\Kc_{\bB_{\mathrm{out},\epsilon}}$ are generated by their sections
in the plane $x_3=1$. Hence,
$c_\epsilon P\subseteq T_{\mathrm{out},\epsilon}$ implies
$\Qc_\epsilon\subseteq\Kc_{\bB_{\mathrm{out},\epsilon}}$.
Corollary~\ref{cor:relaxed-conic-acceptance-app} therefore gives a
feasible three-row unrestricted score.
Since $\Qc_\epsilon$ spans $\Rb^3$ for every finite $\epsilon$, every
feasible score cone containing $\Qc_\epsilon$ has dimension three and
therefore requires at least three generators. Hence,
$s_{\epsilon,\mathrm{lin}}^\star=3$.

Now consider linear--monotone design. A three-row feasible score must
generate an intermediate cone
$\Qc_\epsilon\subseteq\Kc\subseteq\Kc_{\bC\bZ}$.
By Proposition~\ref{prop:cone-sandwich-cross-sections-app}, such a
three-generator cone exists if and only if there is a triangle $T$
satisfying
\[
c_\epsilon P
\subseteq
T
\subseteq
P.
\]
Lemma~\ref{lem:optimal-square-triangle-app} shows that this occurs if
and only if
$c_\epsilon\leq\sqrt2-1$, equivalently
$\epsilon\geq\sqrt2$.

For $\epsilon\geq\sqrt2$, the cross-section of
$\Kc_{\bB_\star}$ is
\[
T_\star
=
\conv\{(-1,0),(a,1),(a,-1)\},
\qquad
a=\sqrt2-1.
\]
Lemma~\ref{lem:optimal-square-triangle-app} gives
$aP\subseteq T_\star\subseteq P$, and
$c_\epsilon\leq a$ implies
$c_\epsilon P\subseteq T_\star$.
Thus,
$\Qc_\epsilon\subseteq\Kc_{\bB_\star}
\subseteq\Kc_{\bC\bZ}$, so $\bB_\star$ yields a feasible
linear--monotone score with three rows. The rank lower bound gives
$s_{\epsilon,\mathrm{lm}}^\star=3$.

If $0\leq\epsilon<\sqrt2$, the same lemma rules out every
three-generator intermediate cone. Since any feasible score requires
at least three rows, at least four rows are therefore necessary.
The rows of $\widehat{\bA}_\epsilon$ generate
$\Qc_\epsilon\subseteq\Kc_{\bC\bZ}$, so
$\widehat{\bA}_\epsilon$ gives a feasible four-row linear--monotone
score. Hence, $s_{\epsilon,\mathrm{lm}}^\star=4$.

Finally, $\bZ^\dagger\bZ=\bI_3$ implies that lifting either reduced
generator matrix through $\bZ^\dagger$ preserves its reduced score
cone. The stated ambient matrices therefore inherit the corresponding
feasibility and optimality guarantees.
\end{proof}

In the concrete coordinates $\bZ=\bI_3$, the three score differences
defined by $\bB_\star$ are
\[
-x_1+x_3,
\qquad
(\sqrt2-1)x_1+x_2+x_3,
\qquad
(\sqrt2-1)x_1-x_2+x_3.
\]
These three criteria are not obtained by simply selecting three of the
four original comparison criteria. Their row transposes belong to
$\Kc_{\bC\bZ}$, so every original comparison remains score-improving.
For $\epsilon\geq\sqrt2$, their generated cone also contains
$\Qc_\epsilon$, so every movement declared improving by the score lies
in the order-normalized acceptance cone $\Ac_\epsilon$.

%

\subsection{Absolute Deviation Model}
\label{sec:app-relaxed-absolute-deviation}

Throughout this subsection, set $r:=\rank(\bC\bZ)$.
This subsection proves the results of
Section~\ref{sec:relaxed-absolute-deviation}.
In the general analysis, $\Uc\subseteq\Rb^d$ denotes the unit ball
of the ambient norm $\lVert\cdot\rVert_{\Uc}$,
$\nu_{\Uc}$ is defined by Eq.~\eqref{eq:absolute-deviation-model},
and the ambient acceptance sets are
$\Ac_\epsilon=\Cc+\epsilon\Uc$.
For the aligned and norm-ball specializations, we use the
reduced-distance representation assumed in
Section~\ref{sec:relaxed-aligned-parallelotopes}: $\Uc$ then denotes
the reduced norm ball in $\Rb^t$ for which distance to
$\Hc_{\bC\bZ}$ represents the same function $\nu_{\Uc}$.
We first establish the regularity, zero set, and comparison-witness
representation of $\nu_{\Uc}$.

No boundedness assumption on $\Dc$ is imposed in the analysis of
recession directions: Proposition~\ref{prop:absolute-unbounded-directions}
requires only that $\Dc$ be closed and convex. Beginning with the compact radial analysis, we assume in addition that $\Dc$ is compact. Together with
$\Dc=-\Dc$ and directional richness of $\Fc$, this makes $\Dc$ the unit
ball of the norm $\lVert\cdot\rVert_{\Dc}$.

Under these assumptions, we establish the radial acceptance criterion,
the unrestricted $q_\epsilon$-versus-$q_\epsilon+1$ frontier, the
comparison-witness formulation for linear--monotone design, and the
endpoint and attainment results. The final two subsubsections give the
exact frontier for aligned parallelotopes and constructive bounds for
general norm-ball geometry. The polar-covering reduction is introduced
in the comparison-witness subsection, where it is first used.


\subsubsection{Distance and Witness Representations}
\label{sec:app-relaxed-absolute-representations}

Recall that $\Uc\subseteq\Rb^d$ is the unit ball of the ambient norm
$\lVert\cdot\rVert_{\Uc}$ and that the ambient acceptance set $\Ac_\epsilon$ is
$\Cc+\epsilon\Uc$. Under the reduced-space convention, its pullback
under $\bZ$ is also denoted by $\Ac_\epsilon$. The absolute-deviation
function $\nu_{\Uc}$ has complementary distance and comparison-witness
representations. The distance representation in
Eq.~\eqref{eq:absolute-deviation-model} yields the acceptance and
zero-set identities in Eq.~\eqref{eq:absolute-sublevels-app}, while the
witness representation in Eq.~\eqref{eq:absolute-support-app} is used
in the dual approximation results below.
Recall from Definition~\ref{def:ordinary-polar} that the ordinary polar
of a nonempty set $\Xc\subseteq\Rb^d$ is
$\Xc^\circ
=\{\by\in\Rb^d:\sup_{\bz\in\Xc}\by^\top\bz\leq1\}$, which is distinct from the conic dual
$\Xc^*$.

\begin{lemma}
\label{lem:absolute-violation-support-app}
For $\bx\in\Rb^t$, recall that
$\nu_{\Uc}(\bx)=\dist_{\Uc}(\bZ\bx,\Cc)$.
This distance is attained at a point of $\Cc$ for every
$\bx\in\Rb^t$, and the function
$\nu_{\Uc}:\Rb^t\to\Rb_+$ is finite, continuous, sublinear, and
positively homogeneous.
Moreover,
for every $\epsilon\geq0$,
\begin{equation}
\label{eq:absolute-sublevels-app}
\Ac_\epsilon
=
\left\{
\bx\in\Rb^t:
\nu_{\Uc}(\bx)\leq\epsilon
\right\},
\qquad
\nu_{\Uc}(\bx)=0
\quad\Longleftrightarrow\quad
\bx\in\Hc_{\bC\bZ}.
\end{equation}

The normalized comparison-witness set from
Eq.~\eqref{eq:absolute-dual-truncation},
$\Bc_{\Uc}:=\bZ^\top(\Kc_{\bC}\cap\Uc^\circ)$, is compact and convex
and contains $\bzero$. The following identities hold, with the first
valid for every $\bx\in\Rb^t$:
\begin{equation}
\label{eq:absolute-support-app}
\nu_{\Uc}(\bx)
=
\max_{\bb\in\Bc_{\Uc}}
(-\bb^\top\bx),
\qquad
\cone(\Bc_{\Uc})
=
\Kc_{\bC\bZ}.
\end{equation}
\end{lemma}

\begin{proof}
Fix $\bx\in\Rb^t$. Since $\bzero\in\Cc$,
$0\leq\nu_{\Uc}(\bx)\leq\lVert\bZ\bx\rVert_{\Uc}<+\infty$.
Choose a sequence $(\bc_n)\subseteq\Cc$ such that
$\lVert\bZ\bx-\bc_n\rVert_{\Uc}\to\nu_{\Uc}(\bx)$. The sequence
$(\bc_n)$ is bounded because
\[
\lVert\bc_n\rVert_{\Uc}
\leq
\lVert\bZ\bx-\bc_n\rVert_{\Uc}
+
\lVert\bZ\bx\rVert_{\Uc}.
\]
Hence, some subsequence converges to a vector $\bc_\star$. Since
$\Cc$ is closed, $\bc_\star\in\Cc$, and continuity of the norm gives
$\lVert\bZ\bx-\bc_\star\rVert_{\Uc}=\nu_{\Uc}(\bx)$. Thus, the
infimum defining $\nu_{\Uc}(\bx)$ is attained.

Now let $\bx,\by\in\Rb^t$. For every $\bc\in\Cc$,
\[
\nu_{\Uc}(\bx)
\leq
\lVert\bZ\bx-\bc\rVert_{\Uc}
\leq
\lVert\bZ(\bx-\by)\rVert_{\Uc}
+
\lVert\bZ\by-\bc\rVert_{\Uc}.
\]
Taking the infimum over $\bc\in\Cc$ and then interchanging $\bx$ and
$\by$ gives
$\lvert\nu_{\Uc}(\bx)-\nu_{\Uc}(\by)\rvert
\leq\lVert\bZ(\bx-\by)\rVert_{\Uc}$.
Thus, $\nu_{\Uc}$ is continuous.

For $\alpha>0$, conicity of $\Cc$ gives $\alpha\Cc=\Cc$, and hence
$\nu_{\Uc}(\alpha\bx)=\alpha\nu_{\Uc}(\bx)$. The same identity holds
for $\alpha=0$ because $\nu_{\Uc}(\bzero)=0$. Moreover, for any
$\bc_x,\bc_y\in\Cc$, one has $\bc_x+\bc_y\in\Cc$, and the triangle
inequality gives
\[
\nu_{\Uc}(\bx+\by)
\leq
\lVert\bZ\bx-\bc_x\rVert_{\Uc}
+
\lVert\bZ\by-\bc_y\rVert_{\Uc}.
\]
Taking the infimum over $\bc_x,\bc_y\in\Cc$ proves subadditivity,
$\nu_{\Uc}(\bx+\by)
\leq\nu_{\Uc}(\bx)+\nu_{\Uc}(\by)$.
Thus, $\nu_{\Uc}$ is sublinear and positively homogeneous.

By attainment and the definition of $\Uc$ as the unit ball,
$\nu_{\Uc}(\bx)\leq\epsilon$ if and only if
$\bZ\bx\in\Cc+\epsilon\Uc$. Under the reduced-space convention, this
is equivalent to $\bx\in\Ac_\epsilon$, proving the sublevel-set
identity in Eq.~\eqref{eq:absolute-sublevels-app}. At $\epsilon=0$,
the same equivalence gives
$\nu_{\Uc}(\bx)=0$ if and only if $\bZ\bx\in\Cc$, or equivalently,
$\bC\bZ\bx\succeq\bzero$. This proves the zero-set identity.

We next prove the comparison-witness representation in
Eq.~\eqref{eq:absolute-support-app}. Since $\Cc$ and $\Uc$ are convex,
so is $\Cc+\Uc$. This sum is closed because $\Cc$ is closed and
$\Uc$ is compact. Moreover, $\Uc\subseteq\Cc+\Uc$, so
$\Cc+\Uc$ contains a neighborhood of $\bzero$.

For every $\lambda>0$, conicity of $\Cc$ gives
$\lambda(\Cc+\Uc)=\Cc+\lambda\Uc$. Hence, for every
$\bg\in\Rb^d$, the Minkowski functional of $\Cc+\Uc$ is
\[
\inf\{\lambda>0:\bg\in\lambda(\Cc+\Uc)\}
=
\dist_{\Uc}(\bg,\Cc).
\]

We next identify the ordinary polar of $\Cc+\Uc$. For
$\by\in\Rb^d$, $\sup_{\bc\in\Cc} \by^\top\bc =0$ 
when $\by\in-\Cc^*=-\Kc_{\bC}$ and is $+\infty$ otherwise. It follows
from the definition of the ordinary polar that
$(\Cc+\Uc)^\circ=-\Kc_{\bC}\cap\Uc^\circ$.

Since $\Uc$ is the unit ball of a norm, $\Uc^\circ$ is the unit ball
of the dual norm. In particular, it is compact and convex, contains
$\bzero$, and satisfies $\Uc^\circ=-\Uc^\circ$. 
For every $\lambda>0$,
Lemma~\ref{lem:bipolar-ordinary-polar} gives
$\bZ\bx\in\lambda(\Cc+\Uc)$ if and only if
$\by^\top\bZ\bx\leq\lambda$ for every
$\by\in(\Cc+\Uc)^\circ$.
Taking the infimum over $\lambda>0$, using
$(\Cc+\Uc)^\circ=-\Kc_{\bC}\cap\Uc^\circ$, and substituting
$\by=-\ba$ gives
\[
\begin{aligned}
\nu_{\Uc}(\bx)
&=
\max_{\by\in(\Cc+\Uc)^\circ}
\by^\top\bZ\bx
\\
&=
\max_{\ba\in\Kc_{\bC}\cap\Uc^\circ}
(-\ba^\top\bZ\bx)
\\
&=
\max_{\bb\in\Bc_{\Uc}}
(-\bb^\top\bx),
\end{aligned}
\]
where
$\Bc_{\Uc}=\bZ^\top(\Kc_{\bC}\cap\Uc^\circ)$.
This proves the support representation in
Eq.~\eqref{eq:absolute-support-app}. Since
$\Kc_{\bC}\cap\Uc^\circ$ is compact and convex and contains
$\bzero$, its linear image $\Bc_{\Uc}$ has the same properties.

It remains to identify the conic hull of $\Bc_{\Uc}$. Since
$\Bc_{\Uc}\subseteq\bZ^\top\Kc_{\bC}
=\Kc_{\bC\bZ}$,
$\cone(\Bc_{\Uc})\subseteq\Kc_{\bC\bZ}$. Conversely, let
$\bq\in\Kc_{\bC\bZ}$ and choose $\ba\in\Kc_{\bC}$ such that
$\bq=\bZ^\top\ba$. Because $\Uc^\circ$ contains a neighborhood of
$\bzero$, there exists $\tau>0$ such that
$\tau\ba\in\Uc^\circ$. Therefore,
$\tau\bq=\bZ^\top(\tau\ba)\in\Bc_{\Uc}$, and hence
$\bq\in\cone(\Bc_{\Uc})$. Thus,
$\cone(\Bc_{\Uc})=\Kc_{\bC\bZ}$.
\end{proof}

\begin{remark}
\label{rem:absolute-unbounded-error-set-app}
Boundedness of $\Uc$ ensures that zero deviation recovers exact
improvement. This can fail when the ambient norm is replaced by the
gauge of an unbounded set.
Let $\Uc\subseteq\Rb^d$ now be closed and convex with
$\bzero\in\interior(\Uc)$, but not necessarily bounded.
Retain the ambient acceptance sets
$\Ac_\epsilon:=\Cc+\epsilon\Uc$ for $\epsilon\geq0$, and define
$\gamma_{\Uc}(\bu)
:=\inf\{\lambda>0:\bu\in\lambda\Uc\}$ and
$\nu_{\Uc}(\bx)
:=\inf_{\bc\in\Cc}\gamma_{\Uc}(\bZ\bx-\bc)$.

By these definitions,
$\nu_{\Uc}(\bx)
=\inf\{\lambda>0:\bZ\bx\in\Cc+\lambda\Uc\}$.
Since $\bzero\in\Uc$ and $\Uc$ is convex, the sets
$\Cc+\lambda\Uc$ increase with $\lambda$. Hence,
\[
\nu_{\Uc}(\bx)=0
\quad\Longleftrightarrow\quad
\bZ\bx\in
\bigcap_{\lambda>0}(\Cc+\lambda\Uc).
\]
Thus, the zero-deviation set equals $\Hc_{\bC\bZ}$ if and only if
$\bigl(\bigcap_{\lambda>0}(\Cc+\lambda\Uc)\bigr)\cap\Lc
=\Cc\cap\Lc$.

For example, take $d=t=2$, $\bZ=\bI_2$,
$\Cc=\spann(\be_2)$, and
$\Uc=\{\bu\in\Rb^2:u_2\geq u_1^2-1\}$.
This set is closed and convex with
$\bzero\in\interior(\Uc)$, and
$\rec(\Uc)=\Rb_+\be_2\subseteq\Cc$.
Nevertheless, $\Cc+\lambda\Uc=\Rb^2$ for every $\lambda>0$:
the first coordinate of a point in $\lambda\Uc$ is arbitrary,
and adding $\Cc$ makes its second coordinate arbitrary.
Consequently, $\nu_{\Uc}$ vanishes everywhere, although
$\Ac_0=\Cc\neq\Rb^2$.
In particular, $\rec(\Uc)\subseteq\Cc$ does not suffice to recover
exact improvement, even when $\Cc+\Uc$ is closed.

In contrast, if $\Uc$ is bounded and
$\bg\in\bigcap_{\lambda>0}(\Cc+\lambda\Uc)$, write
$\bg=\bc_n+n^{-1}\bu_n$ with $\bc_n\in\Cc$ and $\bu_n\in\Uc$.
Then $\bc_n\to\bg$, so $\bg\in\Cc$ by closedness.
Since $\bzero\in\Uc$, the reverse inclusion also holds, giving
$\bigcap_{\lambda>0}(\Cc+\lambda\Uc)=\Cc$.
This recovers the zero-deviation identity for the norm-ball model
in Lemma~\ref{lem:absolute-violation-support-app}.
\end{remark}



\subsubsection{Realized-Movement Geometry}
\label{sec:app-relaxed-absolute-movements}

Because
$\nu_{\Uc}(\alpha\bx)=\alpha\nu_{\Uc}(\bx)$ for
$\alpha\geq0$, feasibility depends on the radial extent of $\Dc$ along
each direction. We first derive the exact-improvement constraint imposed
on score-improving recession directions. We then record the mixed
geometry of partially unbounded realized-movement sets before
specializing to compact $\Dc$.

For any cone $\Hc\subseteq\Rb^t$,
$\Dc\cap\Hc
=\bigcup_{\bx\in\Hc}(\Dc\cap\Rb_+\bx)$.
Hence, $\Dc\cap\Hc\subseteq\Ac_\epsilon$ if and only if
$\Dc\cap\Rb_+\bx\subseteq\Ac_\epsilon$ for every
$\bx\in\Hc$. In particular, since $\Hc_{\bS\bZ}$ is a cone, the
reduced feasibility condition in
Eq.~\eqref{eq:relaxed-improvement-reduced} can be checked separately on
each score-improving ray. This equivalence does not require $\Dc$ or
$\Ac_\epsilon$ to be convex.

\paragraph{Unbounded realized directions.}

\absoluteunboundeddirections*

\begin{proof}
Fix $\epsilon\geq0$, let $\bS$ be feasible at tolerance $\epsilon$,
and take
$\bx\in\rec(\Dc)\cap\Hc_{\bS\bZ}$. Since
$\bzero\in\Dc$ and $\bx\in\rec(\Dc)$,
$\alpha\bx\in\Dc$ for every $\alpha\geq0$. Moreover,
$\Hc_{\bS\bZ}$ is a cone, so
$\alpha\bx\in\Hc_{\bS\bZ}$. Equations
\eqref{eq:relaxed-improvement-reduced}
and~\eqref{eq:absolute-sublevels-app}, together with positive
homogeneity of $\nu_{\Uc}$, therefore give
$\alpha\nu_{\Uc}(\bx)
=\nu_{\Uc}(\alpha\bx)\leq\epsilon$
for every $\alpha\geq0$. 
Hence,
$\nu_{\Uc}(\bx)=0$, and
Lemma~\ref{lem:absolute-violation-support-app} yields
$\bx\in\Hc_{\bC\bZ}$. This proves
Eq.~\eqref{eq:absolute-recession-exactness}.

If $\Dc=\Rb^t$, then $\rec(\Dc)=\Rb^t$, so
Eq.~\eqref{eq:absolute-recession-exactness} gives
$\Hc_{\bS\bZ}\subseteq\Hc_{\bC\bZ}$. By
Eq.~\eqref{eq:relaxed-improvement-reduced} at zero tolerance, this is
exact improvement. Conversely, every exact-improvement score is
feasible at tolerance $\epsilon$ because
$\Ac_0=\Hc_{\bC\bZ}\subseteq\Ac_\epsilon$. Thus, after imposing either
design restriction $\delta\in\Dfr$, the relaxed and exact feasible score
classes coincide, and
$s_\epsilon^\star(\Fc,\Afr;\delta)
=\sImp(\Fc,\Cc;\delta)$.

Finally, $\Dc=-\Dc$ by definition. Let
$\bx\in\rec(\Dc)$. For any $\by\in\Dc$, symmetry gives
$-\by\in\Dc$. By the definition of $\rec(\Dc)$,
$-\by+\alpha\bx\in\Dc$ for every $\alpha\geq0$.
Negating and using $\Dc=-\Dc$ again gives
$\by-\alpha\bx\in\Dc$. Hence,
$-\bx\in\rec(\Dc)$.
Since $\rec(\Dc)$ is a convex cone, it is a linear
subspace. The standard recession-cone criterion for nonempty closed
convex sets now gives that $\Dc$ is bounded if and only if
$\rec(\Dc)=\{\bzero\}$.
\end{proof}
\begin{remark}[Partially unbounded realized movements]
\label{rem:absolute-partially-unbounded-movements-app}
Suppose that $\Fc$ is convex, $\Fc-\Fc$ is closed, and
$\{\bzero\}\subsetneq\Tc:=\rec(\Dc)\subsetneq\Rb^t$. Then $\Dc$ is
closed and convex, and
Proposition~\ref{prop:absolute-unbounded-directions} shows that $\Tc$
is a linear subspace. The preceding proposition describes the constraint
imposed on score-improving directions in $\Tc$. Here we show that
$\Dc$ decomposes into $\Tc$ and a compact transverse section, and
characterize when a finite $\epsilon$ satisfying
$\Dc\subseteq\Ac_\epsilon$ exists. Such a tolerance exists if and only
if $\Tc\subseteq\Ker(\bC\bZ)$; in that case, the smallest one is
$\max_{\bx\in\Dc\cap\Tc^\perp}\nu_{\Uc}(\bx)$.

For every $\bt\in\Tc$, the recession property gives
$\Dc+\bt\subseteq\Dc$. Applying the same inclusion to
$-\bt\in\Tc$ gives the reverse containment, and hence
$\Dc+\Tc=\Dc$. Therefore, every $\bx\in\Dc$ has a unique orthogonal
decomposition with one component in $\Tc$ and the other in
$\Dc\cap\Tc^\perp$, so
$\Dc=\Tc\oplus(\Dc\cap\Tc^\perp)$.

The transverse section $\Dc\cap\Tc^\perp$ is closed and convex, and
its recession cone is
$\rec(\Dc)\cap\Tc^\perp
=\Tc\cap\Tc^\perp
=\{\bzero\}$.
It is therefore compact. The standing directional-richness assumption
gives $\bzero\in\interior(\Dc)$, and hence
$\bzero\in\relint(\Dc\cap\Tc^\perp)$ relative to $\Tc^\perp$.

The Minkowski functional
$\gamma_{\Dc}(\bx):=
\inf\{\lambda>0:\bx\in\lambda\Dc\}$
is a continuous seminorm with unit ball $\Dc$ and kernel $\Tc$. If
$\bx\notin\Tc$, then
$\Dc\cap\Rb_+\bx
=\{\alpha\bx:
0\leq\alpha\leq1/\gamma_{\Dc}(\bx)\}$, whereas
$\Dc\cap\Rb_+\bx=\Rb_+\bx$ for $\bx\in\Tc$. Positive homogeneity of
$\nu_{\Uc}$ therefore gives, for every $\epsilon\geq0$ and
$\bx\in\Rb^t$,
$\Dc\cap\Rb_+\bx\subseteq\Ac_\epsilon$ if and only if
$\nu_{\Uc}(\bx)\leq\epsilon\gamma_{\Dc}(\bx)$.
For $\bx\in\Tc$, this criterion reduces to
$\nu_{\Uc}(\bx)=0$, equivalently
$\bx\in\Hc_{\bC\bZ}$.

Although $\nu_{\Uc}$ is finite at every point, it need not be bounded
over the unbounded set $\Dc$. A finite $\epsilon$ satisfying
$\Dc\subseteq\Ac_\epsilon$ exists if and only if
$\Tc\subseteq\Ker(\bC\bZ)$. Indeed, if
$\Dc\subseteq\Ac_\epsilon$, then the zero-dimensional score is feasible
at tolerance $\epsilon$. Since its score-improvement cone is $\Rb^t$,
Eq.~\eqref{eq:absolute-recession-exactness} gives
$\Tc\subseteq\Hc_{\bC\bZ}$. Because $\Tc$ is a linear subspace,
$\Tc\subseteq\lineality(\Hc_{\bC\bZ})
=\Ker(\bC\bZ)$.

Conversely, suppose that $\Tc\subseteq\Ker(\bC\bZ)$. Then
$\bZ\bt\in\lineality(\Cc)$ for every $\bt\in\Tc$, so
$\Cc+\bZ\bt=\Cc$ and
$\nu_{\Uc}(\bx+\bt)=\nu_{\Uc}(\bx)$. The orthogonal decomposition of
$\Dc$ therefore gives
\[
\sup_{\bx\in\Dc}\nu_{\Uc}(\bx)
=
\max_{\bx\in\Dc\cap\Tc^\perp}\nu_{\Uc}(\bx).
\]
The maximum is finite and attained because
$\Dc\cap\Tc^\perp$ is compact and $\nu_{\Uc}$ is continuous. Thus, for
every $\epsilon\geq0$,
$\Dc\subseteq\Ac_\epsilon$ if and only if
$\Tc\subseteq\Ker(\bC\bZ)$ and
$\max_{\bx\in\Dc\cap\Tc^\perp}\nu_{\Uc}(\bx)\leq\epsilon$.
\end{remark}

\paragraph{Compact radial geometry.}

We now impose the stronger assumption that $\Dc$ is compact and convex
for the remainder of the absolute-deviation analysis. Since
$\Dc=-\Dc$ and $\bzero\in\interior(\Dc)$, it is a centrally symmetric
convex body. Hence, its Minkowski functional
$\lVert\cdot\rVert_{\Dc}$, defined in
Section~\ref{sec:relaxed-absolute-compact-movements}, is a norm with
unit ball $\Dc$.


\absoluteradialgeometry*

\begin{proof}
Fix $\epsilon\geq0$ and $\bx\in\Rb^t$. If $\bx=\bzero$, then
$\Dc\cap\Rb_+\bx=\{\bzero\}$, and
Eq.~\eqref{eq:absolute-sublevels-app} together with
$\nu_{\Uc}(\bzero)=0$ gives
$\bzero\in\Ac_\epsilon$. Thus, the claimed equivalence holds.

Now suppose that $\bx\neq\bzero$. Since $\Dc$ is the unit ball of
$\lVert\cdot\rVert_{\Dc}$, for $\alpha\geq0$ one has
$\alpha\bx\in\Dc$ if and only if
$\alpha\lVert\bx\rVert_{\Dc}\leq1$. Therefore,
$\Dc\cap\Rb_+\bx
=\{\alpha\bx:
0\leq\alpha\leq1/\lVert\bx\rVert_{\Dc}\}$.
Positive homogeneity and nonnegativity of $\nu_{\Uc}$ then give
$\max_{\by\in\Dc\cap\Rb_+\bx}\nu_{\Uc}(\by)
=\nu_{\Uc}(\bx)/\lVert\bx\rVert_{\Dc}$.

By Eq.~\eqref{eq:absolute-sublevels-app},
$\Dc\cap\Rb_+\bx\subseteq\Ac_\epsilon$ if and only if this maximum is
at most $\epsilon$, which is equivalent to
$\nu_{\Uc}(\bx)\leq
\epsilon\lVert\bx\rVert_{\Dc}$.
\end{proof}


\subsubsection{Unrestricted Linear Frontier}
\label{sec:app-relaxed-absolute-linear}

Recall from Eq.~\eqref{eq:absolute-largest-safe-subspace} that
$q_\epsilon$ is the codimension of a maximum-dimensional acceptable
subspace, namely, a subspace $\Wc\subseteq\Rb^t$ satisfying
$\Dc\cap\Wc\subseteq\Ac_\epsilon$. For every feasible $s$-row score
$\bS$, the subspace $\Ker(\bS\bZ)$ is acceptable, which yields the
lower bound $s\geq q_\epsilon$. Conversely, when $q_\epsilon>0$, a
maximum-dimensional acceptable subspace $\Wc$ yields a
$(q_\epsilon+1)$-row feasible score by applying the unrestricted
exact-improvement construction to the linear cone $\Wc^\perp$. It
remains to characterize when $q_\epsilon$ rows suffice.


\absolutedeviationdimensionfrontier*

\begin{proof}
Fix $\epsilon\geq0$. Call a linear subspace
$\Wc\subseteq\Rb^t$ \emph{acceptable} if
$\Dc\cap\Wc\subseteq\Ac_\epsilon$.

Let $\bS\in\Rb^{s\times d}$ be feasible under unrestricted linear
design at tolerance $\epsilon$. By
Eq.~\eqref{eq:relaxed-improvement-reduced},
$\Dc\cap\Hc_{\bS\bZ}\subseteq\Ac_\epsilon$. Since
$\Ker(\bS\bZ)\subseteq\Hc_{\bS\bZ}$, the subspace
$\Ker(\bS\bZ)$ is acceptable. Hence,
$\dim\Ker(\bS\bZ)\leq t-q_\epsilon$, and rank--nullity gives
$q_\epsilon\leq\rank(\bS\bZ)\leq s$. Therefore,
$s_{\epsilon,\mathrm{lin}}^\star\geq q_\epsilon$.

If $q_\epsilon=0$, then
Eq.~\eqref{eq:absolute-largest-safe-subspace} gives
$\Dc\subseteq\Ac_\epsilon$. Hence, the zero-dimensional score is
feasible and
$s_{\epsilon,\mathrm{lin}}^\star=0$.

Suppose henceforth that $q_\epsilon>0$, and let $\Wc$ be an acceptable
subspace with $\dim(\Wc)=t-q_\epsilon$.
Choose a basis
$\bu_1,\ldots,\bu_{q_\epsilon}$ of $\Wc^\perp$, set
$\bu_0:=-\sum_{i=1}^{q_\epsilon}\bu_i$, and define
$\bB_{\Wc}:=
[\bu_0^\top;\bu_1^\top;\ldots;\bu_{q_\epsilon}^\top]$ and
$\bS_{\Wc}:=\bB_{\Wc}\bZ^\dagger$.

The vectors
$\bu_0,\bu_1,\ldots,\bu_{q_\epsilon}$ positively span $\Wc^\perp$.
Thus, $\Kc_{\bB_{\Wc}}=\Wc^\perp$. Since
$\bZ^\dagger\bZ=\bI_t$,
$\Kc_{\bS_{\Wc}\bZ}=\Wc^\perp$, and
Proposition~\ref{prop:v_h_duality} gives
$\Hc_{\bS_{\Wc}\bZ}=(\Wc^\perp)^*=\Wc$. Therefore,
$\Dc\cap\Hc_{\bS_{\Wc}\bZ}
=\Dc\cap\Wc\subseteq\Ac_\epsilon$.
Hence, $\bS_{\Wc}$ is feasible with $q_\epsilon+1$ rows, so
$s_{\epsilon,\mathrm{lin}}^\star\leq q_\epsilon+1$.

It remains to determine when $q_\epsilon$ rows suffice. Suppose that a
closed polyhedral cone $\Hc\subseteq\Rb^t$ satisfies
\begin{equation}
\label{eq:absolute-lower-value-condition}
\Dc\cap\Hc\subseteq\Ac_\epsilon,
\qquad
\mu(\Hc^*)=q_\epsilon.
\end{equation}
Let $\bB$ be a
cardinality-minimal generator matrix of $\Hc^*$ and set
$\bS_{\Hc}:=\bB\bZ^\dagger$. Then
$\Kc_{\bS_{\Hc}\bZ}=\Hc^*$ and, by
Proposition~\ref{prop:v_h_duality} and
Lemma~\ref{lem:bipolar_cone},
$\Hc_{\bS_{\Hc}\bZ}=(\Hc^*)^*=\Hc$.
Thus, $\bS_{\Hc}$ is feasible and has
$\mu(\Hc^*)=q_\epsilon$ rows. The lower bound therefore gives
$s_{\epsilon,\mathrm{lin}}^\star=q_\epsilon$.

Conversely, suppose that a feasible score matrix $\bS$ has exactly
$q_\epsilon$ rows, and set $\Hc:=\Hc_{\bS\bZ}$. Then $\Hc$ is a
closed polyhedral cone and
$\Dc\cap\Hc\subseteq\Ac_\epsilon$. The rank lower bound and the row
count give $\rank(\bS\bZ)=q_\epsilon$. Moreover,
$\Hc^*=\Kc_{\bS\bZ}$ is generated by the $q_\epsilon$ rows of
$\bS\bZ$, so $\mu(\Hc^*)\leq q_\epsilon$. By
Lemma~\ref{lem:cone_dim},
$\dim\spann(\Hc^*)=\rank(\bS\bZ)=q_\epsilon$, and hence every
generating set of $\Hc^*$ contains at least $q_\epsilon$ vectors.
Therefore, $\mu(\Hc^*)=q_\epsilon$, and $\Hc$ satisfies
Eq.~\eqref{eq:absolute-lower-value-condition}.

When this condition holds, $\lineality(\Hc)$ is automatically a
maximum-dimensional acceptable subspace. Indeed, it is acceptable, and
Lemma~\ref{lem:lineality_dual_orthogonal} gives
$\dim\lineality(\Hc)
=t-\dim\spann(\Hc^*)\geq t-q_\epsilon$; the definition of
$q_\epsilon$ gives the reverse inequality.

Thus, the lower value is attained exactly under the stated cone
condition. Otherwise, the lower bound is unattainable, while the
construction above gives a feasible $(q_\epsilon+1)$-row score. Hence,
$s_{\epsilon,\mathrm{lin}}^\star=q_\epsilon+1$.
\end{proof}


\paragraph{Necessity of the additional coordinate.}

Consider $d=t=2$, $\bZ=\bI_2$,
$\Fc=[-1/2,1/2]^2$, and
$\bC=[\be_1^\top;-\be_1^\top]$. 
Hence, $\bx\succeq_{\Cc} \bzero$ when $x_1=0$.
Let
$\lVert\cdot\rVert_{\Uc}$ be the $\ell_\infty$ norm, so that
$\Uc=[-1,1]^2$. 
Then
$\Dc=\Fc-\Fc=[-1,1]^2$,
$\Hc_{\bC\bZ}=\spann(\be_2)$, and
$\nu_{\Uc}(\bx)=|x_1|$. Consequently,
$\Ac_\epsilon=\{\bx\in\Rb^2:|x_1|\leq\epsilon\}$.

Fix $0<\epsilon<1$ and set $\Wc:=\spann(\be_2)$. Then
$\Dc\cap\Wc\subseteq\Ac_\epsilon$, whereas
$\be_1\in\Dc\setminus\Ac_\epsilon$. Thus, $\Wc$ is acceptable but
$\Rb^2$ is not, and hence $q_\epsilon=1$.

Let $\ba^\top$ be any one-row reduced score. Its score-improvement cone
$\{\bx\in\Rb^2:\ba^\top\bx\geq0\}$ contains at least one of
$\be_1$ and $-\be_1$. Both vectors belong to $\Dc$ and satisfy
$\nu_{\Uc}(\pm\be_1)=1>\epsilon$. Therefore, no one-row score is
feasible.

Now define
$\bB:=[ \be_1^\top; -\be_1^\top]$.
Then $\Hc_{\bB}=\Wc$. Since $\bZ=\bI_2$, the ambient score matrix
$\bS:=\bB$ satisfies $\bS\bZ=\bB$, and
$\Dc\cap\Hc_{\bS\bZ}
=\Dc\cap\Wc\subseteq\Ac_\epsilon$.
Thus, $\bS$ is feasible with two rows, and
$s_{\epsilon,\mathrm{lin}}^\star
=2=q_\epsilon+1$ for every $0<\epsilon<1$.


\subsubsection{Comparison-Witness Approximation and Linear--Monotone Design}
\label{sec:app-relaxed-absolute-witness-approximation}

For a linear--monotone score matrix $\bS$,
$\Kc_{\bS\bZ}\subseteq\Kc_{\bC\bZ}$. By
Eq.~\eqref{eq:relaxed-improvement-reduced}, relaxed improvement at
tolerance $\epsilon$ is equivalent to
$\Dc\cap\Hc_{\bS\bZ}\subseteq\Ac_\epsilon$.
We show that this primal containment is equivalent to the dual covering
condition
$\Bc_{\Uc}\subseteq\Kc_{\bS\bZ}+\epsilon\Dc^\circ$, where
$\Bc_{\Uc}:=\bZ^\top(\Kc_{\bC}\cap\Uc^\circ)$ is the normalized
comparison-witness set. Recall from
Eq.~\eqref{eq:absolute-support-app} that
$\nu_{\Uc}(\bx)=\max_{\bb\in\Bc_{\Uc}}(-\bb^\top\bx)$ and
$\cone(\Bc_{\Uc})=\Kc_{\bC\bZ}$.

Throughout this subsubsection, $\Dc$ is compact and convex. Since
$\Dc=-\Dc$ and directional richness gives
$\bzero\in\interior(\Dc)$, its Minkowski functional
$\lVert\bx\rVert_{\Dc}
:=\inf\{\lambda>0:\bx\in\lambda\Dc\}$
is a norm with unit ball $\Dc$; see
Section~\ref{sec:app-relaxed-absolute-movements}.
Accordingly, $\Dc^\circ$ is the unit ball of the dual norm
$\lVert\bb\rVert_{\Dc^\circ}
:=\max_{\bx\in\Dc}|\bb^\top\bx|$.
By Lemma~\ref{lem:absolute-violation-support-app},
$\Ac_\epsilon$ is also closed and convex and contains $\bzero$ for every
$\epsilon\geq0$. Hence,
Proposition~\ref{thm:relaxed-polar-covering-app} applies.


\begin{proposition}
\label{thm:relaxed-polar-covering-app}
Fix $\epsilon\geq0$. Suppose that
$\Dc,\Ac_\epsilon\subseteq\Rb^t$, where $\Dc$ is closed and convex,
$\Dc=-\Dc$, and $\bzero\in\interior(\Dc)$, and
$\Ac_\epsilon$ is closed and convex with
$\bzero\in\Ac_\epsilon$. Then, for every closed convex cone
$\Kc\subseteq\Rb^t$,
\begin{equation}
\label{eq:relaxed-polar-covering-app}
\Dc\cap\Kc^*
\subseteq
\Ac_\epsilon
\quad\Longleftrightarrow\quad
-\Ac_\epsilon^\circ
\subseteq
\Dc^\circ+\Kc.
\end{equation}
In particular, an $s$-row score matrix $\bS$ satisfies relaxed
improvement if and only if
$-\Ac_\epsilon^\circ
\subseteq\Dc^\circ+\Kc_{\bS\bZ}$.
\end{proposition}

\begin{proof}
The sets $\Dc\cap\Kc^*$ and $\Ac_\epsilon$ are closed and convex
and contain $\bzero$. Lemma~\ref{lem:bipolar-ordinary-polar}
therefore gives
\[
\Dc\cap\Kc^*
\subseteq
\Ac_\epsilon
\quad\Longleftrightarrow\quad
\Ac_\epsilon^\circ
\subseteq
(\Dc\cap\Kc^*)^\circ.
\]
By Definition~\ref{def:polar_cone} and
Lemma~\ref{lem:bipolar_cone},
$(\Kc^*)^\circ=-(\Kc^*)^*=-\Kc$.
Hence, Lemma~\ref{lem:ordinary-polar-intersection} yields
\[
(\Dc\cap\Kc^*)^\circ
=
\overline{\conv}\bigl(\Dc^\circ\cup(-\Kc)\bigr).
\]
Since $\Dc=-\Dc$, also $\Dc^\circ=-\Dc^\circ$.
Substituting this identity and multiplying the resulting inclusion by
$-1$ gives
\[
\Dc\cap\Kc^*
\subseteq
\Ac_\epsilon
\quad\Longleftrightarrow\quad
-\Ac_\epsilon^\circ
\subseteq
\overline{\conv}\bigl(\Dc^\circ\cup\Kc\bigr).
\]

It remains only to identify the closed convex hull on the right.
Since $\bzero\in\interior(\Dc)$, the polar $\Dc^\circ$ is compact.
Because $\Kc$ is closed, $\Dc^\circ+\Kc$ is therefore closed.
It is convex and, since both sets contain $\bzero$, contains
$\Dc^\circ\cup\Kc$. Thus,
\[
\overline{\conv}\bigl(\Dc^\circ\cup\Kc\bigr)
\subseteq
\Dc^\circ+\Kc.
\]
For the reverse inclusion, let $\bp\in\Dc^\circ$ and $\bk\in\Kc$.
For every $\alpha\in(0,1)$,
\[
(1-\alpha)\bp+\alpha(\bk/\alpha)
\in
\conv\bigl(\Dc^\circ\cup\Kc\bigr),
\]
because $\bk/\alpha\in\Kc$. As $\alpha\downarrow0$, these points
converge to $\bp+\bk$. Hence,
\[
\Dc^\circ+\Kc
\subseteq
\overline{\conv}\bigl(\Dc^\circ\cup\Kc\bigr).
\]
Combining the two inclusions proves
Eq.~\eqref{eq:relaxed-polar-covering-app}.

Finally, take $\Kc=\Kc_{\bS\bZ}$. This cone is finitely generated and
therefore closed, and Proposition~\ref{prop:v_h_duality} gives
$\Kc_{\bS\bZ}^*=\Hc_{\bS\bZ}$. The score characterization then follows
from Eq.~\eqref{eq:relaxed-improvement-reduced}.
\end{proof}



Equation~\eqref{eq:relaxed-polar-covering-app} expresses relaxed
improvement as a dual covering condition:
$\Dc^\circ+\Kc_{\bS\bZ}$ must contain $-\Ac_\epsilon^\circ$.


\begin{proposition}
\label{prop:absolute-polar-covering-app}
For every closed convex cone $\Kc\subseteq\Rb^t$ and every
$\epsilon\geq0$,
\begin{equation}
\label{eq:absolute-polar-covering-app}
\Dc\cap\Kc^*
\subseteq
\Ac_\epsilon
\quad\Longleftrightarrow\quad
\Bc_{\Uc}
\subseteq
\Kc+\epsilon\Dc^\circ
\quad\Longleftrightarrow\quad
\err_{\Uc}(\Kc)
\leq
\epsilon.
\end{equation}
Moreover,
\begin{equation}
\label{eq:absolute-primal-dual-error-app}
\max_{\bx\in\Dc\cap\Kc^*}
\nu_{\Uc}(\bx)
=
\err_{\Uc}(\Kc).
\end{equation}

In particular, an $s$-row score matrix $\bS$ satisfies relaxed
improvement at tolerance $\epsilon$ if and only if
$\Bc_{\Uc}\subseteq\Kc_{\bS\bZ}+\epsilon\Dc^\circ$, or, equivalently,
$\err_{\Uc}(\Kc_{\bS\bZ})\leq\epsilon$.
\end{proposition}

\begin{proof}
Fix a closed convex cone $\Kc\subseteq\Rb^t$.
Suppose first that $\epsilon>0$. By
Eq.~\eqref{eq:absolute-support-app},
\[
\Ac_\epsilon
=
\left\{
\bx:
\max_{\bb\in\Bc_{\Uc}}(-\bb^\top\bx)\leq\epsilon
\right\}
=
\epsilon(-\Bc_{\Uc})^\circ.
\]
Since $\Bc_{\Uc}$ is compact and convex and contains $\bzero$,
Lemma~\ref{lem:bipolar-ordinary-polar} gives
$-\Ac_\epsilon^\circ=\epsilon^{-1}\Bc_{\Uc}$.
Applying Proposition~\ref{thm:relaxed-polar-covering-app} and using
$\epsilon\Kc=\Kc$ therefore yields
\[
\Dc\cap\Kc^*
\subseteq
\Ac_\epsilon
\quad\Longleftrightarrow\quad
\epsilon^{-1}\Bc_{\Uc}
\subseteq
\Dc^\circ+\Kc
\quad\Longleftrightarrow\quad
\Bc_{\Uc}
\subseteq
\Kc+\epsilon\Dc^\circ.
\]

It remains to verify the first equivalence at $\epsilon=0$.
By Eq.~\eqref{eq:absolute-sublevels-app},
$\Ac_0=\Hc_{\bC\bZ}$.
Since $\bzero\in\interior(\Dc)$, every
$\bx\in\Kc^*$ admits some $\alpha>0$ such that
$\alpha\bx\in\Dc\cap\Kc^*$.
Because $\Hc_{\bC\bZ}$ is a cone, it follows that
\[
\Dc\cap\Kc^*
\subseteq
\Hc_{\bC\bZ}
\quad\Longleftrightarrow\quad
\Kc^*
\subseteq
\Hc_{\bC\bZ}.
\]
Using $\Hc_{\bC\bZ}=\Kc_{\bC\bZ}^*$ and conic duality, the latter is
equivalent to
$\Kc_{\bC\bZ}\subseteq\Kc$.
Since $\cone(\Bc_{\Uc})=\Kc_{\bC\bZ}$, this is in turn equivalent to
$\Bc_{\Uc}\subseteq\Kc$.
Thus, the first equivalence in
Eq.~\eqref{eq:absolute-polar-covering-app} holds for every
$\epsilon\geq0$.

 For every $\bb\in\Rb^t$, the distance
$\dist_{\Dc^\circ}(\bb,\Kc)$ is attained because $\Kc$ is
nonempty and closed. Since $\Dc^\circ$ is the unit ball of
$\lVert\cdot\rVert_{\Dc^\circ}$, for every $\epsilon\geq0$,
$\bb\in\Kc+\epsilon\Dc^\circ$ if and only if
$\dist_{\Dc^\circ}(\bb,\Kc)\leq\epsilon$.
Consequently,
$\Bc_{\Uc}\subseteq\Kc+\epsilon\Dc^\circ$ if and only if
$\max_{\bb\in\Bc_{\Uc}}\dist_{\Dc^\circ}(\bb,\Kc)\leq\epsilon$.
By Eq.~\eqref{eq:absolute-covering-error}, this is equivalent to
$\err_{\Uc}(\Kc)\leq\epsilon$, completing the proof of
Eq.~\eqref{eq:absolute-polar-covering-app}.

Finally, set
\[
a
:=
\max_{\bx\in\Dc\cap\Kc^*}
\nu_{\Uc}(\bx),
\qquad
b
:=
\err_{\Uc}(\Kc).
\]
The maximum defining $a$ is attained because
$\Dc\cap\Kc^*$ is compact and $\nu_{\Uc}$ is continuous.
Likewise, $b$ is attained because $\Bc_{\Uc}$ is compact and
$\bb\mapsto\dist_{\Dc^\circ}(\bb,\Kc)$ is continuous.
By Eqs.~\eqref{eq:absolute-sublevels-app}
and~\eqref{eq:absolute-polar-covering-app},
\[
a\leq\epsilon
\quad\Longleftrightarrow\quad
b\leq\epsilon
\]
for every $\epsilon\geq0$.
Since $a,b\geq0$, this implies $a=b$, proving
Eq.~\eqref{eq:absolute-primal-dual-error-app}.

Taking $\Kc=\Kc_{\bS\bZ}$ and using
$\Kc_{\bS\bZ}^*=\Hc_{\bS\bZ}$, the score characterization follows
from Eq.~\eqref{eq:relaxed-improvement-reduced}.
\end{proof}


\absolutedeviationgeometry*

\begin{proof}
By Eq.~\eqref{eq:absolute-primal-dual-error-app} in
Proposition~\ref{prop:absolute-polar-covering-app}, every closed
convex cone $\Kc\subseteq\Rb^t$ satisfies
\begin{equation}
\label{eq:absolute-primal-dual-error}
\max_{\bx\in\Dc\cap\Kc^*}
\nu_{\Uc}(\bx)
=
\err_{\Uc}(\Kc).
\end{equation}

Fix $\epsilon\geq0$, and let $\bS$ be an $s$-row linear--monotone
score satisfying relaxed improvement at tolerance $\epsilon$.
Proposition~\ref{prop:relaxed-reduced-monotonicity-app} gives
$\Kc_{\bS\bZ}\subseteq\Kc_{\bC\bZ}$, while
Proposition~\ref{prop:absolute-polar-covering-app} gives
$\err_{\Uc}(\Kc_{\bS\bZ})\leq\epsilon$.
Since the rows of $\bS\bZ$ generate $\Kc_{\bS\bZ}$, this cone is
finitely generated and satisfies $\mu(\Kc_{\bS\bZ})\leq s$.
Thus, $\Kc_{\bS\bZ}$ is admissible in
Eq.~\eqref{eq:absolute-lm-covering-dimension}, and the minimum on its
right-hand side is at most $s_{\epsilon,\mathrm{lm}}^\star$.

Conversely, let $\Kc\subseteq\Kc_{\bC\bZ}$ be finitely generated with
$\err_{\Uc}(\Kc)\leq\epsilon$. Choose a cardinality-minimal
generator matrix $\bB\in\Rb^{\mu(\Kc)\times t}$ satisfying
$\Kc_{\bB}=\Kc$, and set $\bS:=\bB\bZ^\dagger$. Since
$\bZ^\dagger\bZ=\bI_t$, one has $\bS\bZ=\bB$ and
$\Kc_{\bS\bZ}=\Kc\subseteq\Kc_{\bC\bZ}$.
Thus, $\bS$ is linear--monotone, and
Proposition~\ref{prop:absolute-polar-covering-app} gives relaxed
improvement at tolerance $\epsilon$. Since $\bS$ has $\mu(\Kc)$ rows,
$s_{\epsilon,\mathrm{lm}}^\star\leq\mu(\Kc)$.
Minimizing over the admissible cones gives the reverse inequality,
proving Eq.~\eqref{eq:absolute-lm-covering-dimension}.
\end{proof}

\subsubsection{Frontier Endpoints and Attainment}
\label{sec:app-relaxed-absolute-endpoints}

Equation~\eqref{eq:absolute-lm-covering-dimension} characterizes
linear--monotone feasibility at a prescribed tolerance. The next lemma
shows that the inverse threshold $\epsilon_s^{\mathrm{lm}}$ is
attained when $\Kc_{\bC\bZ}$ is pointed. We then prove
Corollary~\ref{cor:absolute-frontier-endpoints}, including the
zero-row threshold
$\overline{\epsilon}_{\Uc}
=\max_{\bx\in\Dc}\nu_{\Uc}(\bx)$.


\begin{lemma}
\label{lem:absolute-lm-attainment-app}
Suppose that $\Kc_{\bC\bZ}$ is pointed. For every
$s\in\{0,\ldots,\mu(\Kc_{\bC\bZ})\}$,
\begin{equation}
\label{eq:absolute-lm-inverse-minimum-app}
\epsilon_s^{\mathrm{lm}}
=
\min\left\{
\err_{\Uc}(\Kc):
\Kc\subseteq\Kc_{\bC\bZ},\
\Kc\text{ finitely generated},\
\mu(\Kc)\leq s
\right\}.
\end{equation}
\end{lemma}

\begin{proof}
Fix $s\in\{0,\ldots,\mu(\Kc_{\bC\bZ})\}$.
By Eqs.~\eqref{eq:relaxed-inverse-frontier}
and~\eqref{eq:absolute-lm-covering-dimension},
$\epsilon_s^{\mathrm{lm}}$ is the infimum of
$\err_{\Uc}(\Kc)$ over finitely generated cones
$\Kc\subseteq\Kc_{\bC\bZ}$ with $\mu(\Kc)\leq s$.
We prove attainment by parametrizing these cones by normalized
generator tuples in a compact set and showing that the resulting
covering-error objective is lower semicontinuous.

For $s=0$, the only candidate is $\Kc=\{\bzero\}$, so the claim is
immediate. Assume $s\geq1$, set
$\Ec:=\spann(\Kc_{\bC\bZ})$, and choose
$\bw\in\relint(\Kc_{\bC\bZ}^*\cap\Ec)$.
By Lemma~\ref{lem:relative-interior-dual-cone}, applied in $\Ec$,
$\bw^\top\bv>0$ for every
$\bv\in\Kc_{\bC\bZ}\setminus\{\bzero\}$.
Since $\Kc_{\bC\bZ}$ is closed, the section
\[
\Xc_{\bw}
:=
\{\bv\in\Kc_{\bC\bZ}:\bw^\top\bv=1\}
\]
is compact.
Every nonzero $\bv\in\Kc_{\bC\bZ}$ can be normalized to
$\bv/(\bw^\top\bv)\in\Xc_{\bw}$ without changing its ray.
Hence, every subcone of $\Kc_{\bC\bZ}$ generated by at most $s$
vectors can be written as
$\cone(\bv_1,\ldots,\bv_s)$ with
$(\bv_1,\ldots,\bv_s)\in(\Xc_{\bw}\cup\{\bzero\})^s$,
using zero vectors when fewer than $s$ generators are needed.
Thus, the candidate cones are parametrized by the compact set
$(\Xc_{\bw}\cup\{\bzero\})^s$.

It remains to show that
$\err_{\Uc}(\cone(\bv_1,\ldots,\bv_s))$
is lower semicontinuous in the generator tuple.
Let $\bv_{j,n},\bv_j\in\Xc_{\bw}\cup\{\bzero\}$ satisfy
$\bv_{j,n}\to\bv_j$ for every $j\in[s]$, and set
\[
\Kc_n:=\cone(\bv_{1,n},\ldots,\bv_{s,n}),
\qquad
\Kc:=\cone(\bv_1,\ldots,\bv_s).
\]
Fix $\bb\in\Bc_{\Uc}$. For each $n$, choose
$\bk_n\in\Kc_n$ such that
\[
\lVert\bb-\bk_n\rVert_{\Dc^\circ}
=
\dist_{\Dc^\circ}(\bb,\Kc_n).
\]
Such a point exists because $\Kc_n$ is nonempty and closed.
Since $\bzero\in\Kc_n$,
\[
\lVert\bb-\bk_n\rVert_{\Dc^\circ}
\leq
\lVert\bb\rVert_{\Dc^\circ}.
\]
The triangle inequality then gives
$\lVert\bk_n\rVert_{\Dc^\circ}
\leq2\lVert\bb\rVert_{\Dc^\circ}$, so $(\bk_n)$ is bounded.

Write
$\bk_n=\sum_{j=1}^s\lambda_{j,n}\bv_{j,n}$ with
$\lambda_{j,n}\geq0$, taking $\lambda_{j,n}=0$ whenever
$\bv_{j,n}=\bzero$.
Every nonzero $\bv_{j,n}$ belongs to $\Xc_{\bw}$ and therefore
satisfies $\bw^\top\bv_{j,n}=1$. Hence,
$\sum_{j=1}^s\lambda_{j,n}
=
\bw^\top\bk_n$.
Since $(\bk_n)$ is bounded, the right-hand side is bounded, and so
the coefficient vectors
$(\lambda_{1,n},\ldots,\lambda_{s,n})$ are bounded.

Choose a subsequence $n_1<n_2<\cdots$ such that
\[
\dist_{\Dc^\circ}(\bb,\Kc_{n_\ell})
\longrightarrow
\liminf_{n\to\infty}
\dist_{\Dc^\circ}(\bb,\Kc_n).
\]
Passing to a further subsequence if necessary, boundedness of the
coefficient vectors gives
$\lambda_{j,n_\ell}\to\lambda_j\geq0$ for every $j\in[s]$.
Since $\bv_{j,n_\ell}\to\bv_j$,
$
\bk_{n_\ell}
\longrightarrow
\bk
:=
\sum_{j=1}^s\lambda_j\bv_j
\in\Kc$.
Therefore,
\[
\begin{aligned}
\dist_{\Dc^\circ}(\bb,\Kc)
&\leq
\lVert\bb-\bk\rVert_{\Dc^\circ}\\
&=
\lim_{\ell\to\infty}
\lVert\bb-\bk_{n_\ell}\rVert_{\Dc^\circ}\\
&=
\liminf_{n\to\infty}
\dist_{\Dc^\circ}(\bb,\Kc_n).
\end{aligned}
\]
Thus, for each fixed $\bb\in\Bc_{\Uc}$, the distance to the generated
cone is lower semicontinuous in the generator tuple.

By Eq.~\eqref{eq:absolute-covering-error},
$\err_{\Uc}(\Kc)$ is the supremum of these distances over
$\bb\in\Bc_{\Uc}$. Moreover,
$\dist_{\Dc^\circ}(\bb,\Kc_n)\leq\err_{\Uc}(\Kc_n)$ for every
$\bb\in\Bc_{\Uc}$ and every $n$. Hence,
\[
\err_{\Uc}(\Kc)
\leq
\liminf_{n\to\infty}\err_{\Uc}(\Kc_n).
\]
The covering-error objective is therefore lower semicontinuous on the
compact parameter set $(\Xc_{\bw}\cup\{\bzero\})^s$, and consequently
attains its minimum. This proves
Eq.~\eqref{eq:absolute-lm-inverse-minimum-app}.
\end{proof}


The zero-row endpoint in
Corollary~\ref{cor:absolute-frontier-endpoints} does not require
pointedness. The inverse-threshold assertions use
Lemma~\ref{lem:absolute-lm-attainment-app}.


\absolutefrontierendpoints*

\begin{proof}
Compactness of $\Dc$ and continuity of $\nu_{\Uc}$ imply that
$\max_{\bx\in\Dc}\nu_{\Uc}(\bx)$ is finite and attained.
Proposition~\ref{prop:absolute-polar-covering-app}, applied to
$\Kc=\{\bzero\}$, gives
\begin{equation}
\label{eq:absolute-terminal-tolerance}
\overline{\epsilon}_{\Uc}
=
\max_{\bx\in\Dc}\nu_{\Uc}(\bx)
=
\err_{\Uc}(\{\bzero\}).
\end{equation}

A zero-row score has $\Hc_{\bS\bZ}=\Rb^t$ and belongs to both design
classes. It is feasible exactly when $\Dc\subseteq\Ac_\epsilon$,
equivalently when $\epsilon\geq\overline{\epsilon}_{\Uc}$ by
Eq.~\eqref{eq:absolute-sublevels-app}. This proves the zero-dimensional
endpoint.

Now suppose that $\Kc_{\bC\bZ}$ is pointed. For every
$s\in\{0,\ldots,\mu(\Kc_{\bC\bZ})\}$,
Lemma~\ref{lem:absolute-lm-attainment-app} and
Eq.~\eqref{eq:absolute-lm-covering-dimension} give a linear--monotone
score with at most $s$ rows feasible at tolerance
$\epsilon_s^{\mathrm{lm}}$. Since increasing the tolerance preserves feasibility,
Eq.~\eqref{eq:relaxed-inverse-frontier} gives, for every
$\epsilon\geq0$,
\begin{equation}
\label{eq:absolute-lm-direct-inverse-equivalence}
s_{\epsilon,\mathrm{lm}}^\star\leq s
\quad\Longleftrightarrow\quad
\epsilon\geq\epsilon_s^{\mathrm{lm}}.
\end{equation}

For $s=0$, the only candidate cone is $\{\bzero\}$, so
$\epsilon_0^{\mathrm{lm}}=\overline{\epsilon}_{\Uc}$.
For $s=\mu(\Kc_{\bC\bZ})$, the cone $\Kc_{\bC\bZ}$ is admissible in
Eq.~\eqref{eq:absolute-lm-inverse-minimum-app}. 
Since $\Bc_{\Uc}\subseteq\Kc_{\bC\bZ}$,
$\dist_{\Dc^\circ}(\bb,\Kc_{\bC\bZ})=0$
for every $\bb\in\Bc_{\Uc}$.
Equation~\eqref{eq:absolute-covering-error} therefore gives
$\err_{\Uc}(\Kc_{\bC\bZ})=0$.
Nonnegativity of the error therefore implies
$\epsilon_{\mu(\Kc_{\bC\bZ})}^{\mathrm{lm}}=0$.

Finally, suppose that $\Kc_{\bC\bZ}\neq\{\bzero\}$ and that
$\epsilon_s^{\mathrm{lm}}=0$ for some
$s<\mu(\Kc_{\bC\bZ})$. Lemma~\ref{lem:absolute-lm-attainment-app}
gives a finitely generated cone $\Kc\subseteq\Kc_{\bC\bZ}$ with
$\mu(\Kc)\leq s$ and $\err_{\Uc}(\Kc)=0$.
Applying Eq.~\eqref{eq:absolute-polar-covering-app} at
$\epsilon=0$ gives
$\Bc_{\Uc}\subseteq\Kc+0\Dc^\circ=\Kc$.
Since $\Kc$ is a cone,
$\Kc_{\bC\bZ}=\cone(\Bc_{\Uc})\subseteq\Kc$.
Together with $\Kc\subseteq\Kc_{\bC\bZ}$, this gives
$\Kc=\Kc_{\bC\bZ}$, contradicting
$\mu(\Kc)\leq s<\mu(\Kc_{\bC\bZ})$.
\end{proof}

\begin{proof}[Proof of Eq.~\eqref{eq:absolute-l1-frontier-example}]
Here $\Dc=R\Bb_1^t$, $\Hc_{\bC\bZ}=\Rb_+^t$, and
$\nu_{\Uc}(\bx)=\lVert\bx_-\rVert_1$.
The score $\bS=\bI_t$ satisfies exact improvement. If a score has
fewer than $t$ rows, choose
$\bx\in\Ker(\bS)\setminus\{\bzero\}$ and scale it so that
$\lVert\bx\rVert_1=R$. Both $\bx$ and $-\bx$ belong to $\Dc$ and
are tied by the score. Since
$\lVert\bx_-\rVert_1+\lVert(-\bx)_-\rVert_1=R$,
at least one has deviation at least $R/2$. Thus, fewer than $t$ rows
cannot suffice when $\epsilon<R/2$.

The one-row score $\bS=\bone^\top$ is linear--monotone. For
$\bx\in\Dc$ with $\bone^\top\bx\geq0$, one has
$\lVert\bx_-\rVert_1\leq\lVert\bx_+\rVert_1$, so
$2\nu_{\Uc}(\bx)\leq\lVert\bx\rVert_1\leq R$.
Hence, one row suffices for $\epsilon\geq R/2$.
Finally, $\max_{\bx\in\Dc}\nu_{\Uc}(\bx)=R$, attained at
$-R\be_1$, so a zero-row score is feasible exactly when
$\epsilon\geq R$. These bounds prove the stated frontiers.
\end{proof}



\subsubsection{Exact Frontiers for Aligned Parallelotopes}
\label{sec:app-relaxed-aligned-parallelotopes}
We use the aligned model of
Section~\ref{sec:relaxed-aligned-parallelotopes}.
The vectors $\bq_1,\ldots,\bq_t$ are linearly independent,
$\Kc_{\bC\bZ}=\cone(\bq_1,\ldots,\bq_t)$, and
$d_i,w_i>0$ for every $i\in[t]$.
Recall from Eqs.~\eqref{eq:aligned-realized-movements}
and~\eqref{eq:aligned-error-unit-ball} that
$\Dc=\{\bx\in\Rb^t:|\bq_i^\top\bx|\leq d_i,\ i\in[t]\}$
and
$\Uc=\{\bx\in\Rb^t:|\bq_i^\top\bx|\leq w_i,\ i\in[t]\}$.
Here $\Uc$ is the unit ball of the reduced norm, and
$\nu_{\Uc}(\bx)
=\dist_{\Uc}(\bx,\Hc_{\bC\bZ})$
for every $\bx\in\Rb^t$, as assumed in that section.

We prove that the score in Eq.~\eqref{eq:aligned-optimal-score},
whose reduced matrix $\bS_\epsilon\bZ$ has exactly the rows
$\bq_i^\top$ with $d_i/w_i>\epsilon$, is optimal under both design
classes.

Throughout this subsubsection, a maximum over an empty index set is
zero.


\begin{lemma}
\label{lem:aligned-violation-app}
Under the assumptions of
Section~\ref{sec:relaxed-aligned-parallelotopes}, for every
$\bx\in\Rb^t$,
\begin{equation}
\label{eq:aligned-primal-geometry-app}
\begin{aligned}
\lVert\bx\rVert_{\Dc}
&=
\max_{i\in[t]}
\frac{|\bq_i^\top\bx|}{d_i},
\\
\nu_{\Uc}(\bx)
&=
\max_{i\in[t]}
\frac{(-\bq_i^\top\bx)_+}{w_i}.
\end{aligned}
\end{equation}
Moreover,
\begin{equation}
\label{eq:aligned-dual-geometry-app}
\begin{aligned}
\Dc^\circ
&=
\left\{
\sum_{i=1}^t\alpha_i\bq_i:
\alpha_i\in\Rb,\ 
\sum_{i=1}^t d_i|\alpha_i|\leq1
\right\},
\\
\Bc_{\Uc}
&=
\conv\left(
\{\bzero\}
\cup
\left\{
\frac{\bq_i}{w_i}:i\in[t]
\right\}
\right).
\end{aligned}
\end{equation}
For $\Ic\subseteq[t]$, let
$\Kc_{\Ic}:=\cone\{\bq_i:i\in\Ic\}$. Then
\begin{equation}
\label{eq:aligned-polar-error-app}
\err_{\Uc}(\Kc_{\Ic})
=
\max_{j\in[t]\setminus\Ic}\frac{d_j}{w_j}.
\end{equation}
\end{lemma}

\begin{proof}
Fix $\bx\in\Rb^t$. Equations
\eqref{eq:aligned-realized-movements}
and~\eqref{eq:aligned-error-unit-ball} give the stated formula for
$\lVert\bx\rVert_{\Dc}$ and
$\lVert\bx\rVert_{\Uc}
=\max_{i\in[t]}|\bq_i^\top\bx|/w_i$.
Since $\Hc_{\bC\bZ}
=\{\bx\in\Rb^t:\bq_i^\top\bx\geq0,\ i\in[t]\}$,
every $\bc\in\Hc_{\bC\bZ}$ satisfies
$\lVert\bx-\bc\rVert_{\Uc}
\geq\max_{i\in[t]}(-\bq_i^\top\bx)_+/w_i$.
Conversely, linear independence of the $\bq_i$ gives a unique
$\bc\in\Rb^t$ such that
$\bq_i^\top\bc=(\bq_i^\top\bx)_+$ for every $i\in[t]$.
This vector belongs to $\Hc_{\bC\bZ}$ and attains the lower bound,
proving Eq.~\eqref{eq:aligned-primal-geometry-app}.

Every $\by\in\Rb^t$ has a unique representation
$\by=\sum_{i=1}^t\alpha_i\bq_i$.
Since the coordinates $\bq_i^\top\bx$ vary independently over the
defining intervals of $\Dc$ and $\Uc$,
$\sup_{\bx\in\Dc}\by^\top\bx=\sum_i d_i|\alpha_i|$ and
$\sup_{\bx\in\Uc}\by^\top\bx=\sum_i w_i|\alpha_i|$.
The first identity gives the formula for $\Dc^\circ$ and
$\lVert\by\rVert_{\Dc^\circ}=\sum_i d_i|\alpha_i|$.
To identify the witness set from
Eq.~\eqref{eq:absolute-dual-truncation} in reduced coordinates, apply
Lemma~\ref{lem:absolute-violation-support-app} with comparison matrix
$\bC\bZ$ and basis matrix $\bI_t$.
Together with Eq.~\eqref{eq:absolute-support-app}, this gives, for
every $\bx\in\Rb^t$,
\[
\max_{\bb\in\Bc_{\Uc}}(-\bb^\top\bx)
=
\nu_{\Uc}(\bx)
=
\max_{\bb\in\Kc_{\bC\bZ}\cap\Uc^\circ}(-\bb^\top\bx),
\]
where $\Uc^\circ$ is the ordinary polar of the reduced unit ball.
Both witness sets are compact and convex. If they differed, a
separating linear functional would give different maxima for some
$\bx$, contradicting this identity. Hence,
$\Bc_{\Uc}=\Kc_{\bC\bZ}\cap\Uc^\circ$.
For $\by=\sum_{i=1}^t\alpha_i\bq_i$, it follows that
$\by\in\Bc_{\Uc}$ if and only if
$\alpha_i\geq0$ for every $i\in[t]$ and
$\sum_i w_i\alpha_i\leq1$.
This gives the convex-hull representation in
Eq.~\eqref{eq:aligned-dual-geometry-app}.

Fix $\Ic\subseteq[t]$. If $j\in[t]\setminus\Ic$, then for every
$\bk=\sum_{i\in\Ic}\beta_i\bq_i\in\Kc_{\Ic}$, with
$\beta_i\geq0$,
\[
\left\lVert
\frac{\bq_j}{w_j}-\bk
\right\rVert_{\Dc^\circ}
=
\frac{d_j}{w_j}
+
\sum_{i\in\Ic}d_i\beta_i
\geq
\frac{d_j}{w_j}.
\]
Equality holds at $\bk=\bzero$.
The remaining vertices, $\bzero$ and $\bq_i/w_i$ for $i\in\Ic$,
belong to $\Kc_{\Ic}$ and have distance zero.
The function
$\bb\mapsto\dist_{\Dc^\circ}(\bb,\Kc_{\Ic})$ is convex, so its
maximum over $\Bc_{\Uc}$ is the largest of the vertex distances.
By Eq.~\eqref{eq:absolute-covering-error}, this proves
Eq.~\eqref{eq:aligned-polar-error-app}.
\end{proof}

Equation~\eqref{eq:aligned-polar-error-app} gives
$\err_{\Uc}(\Kc_{\Ic})\leq\epsilon$ exactly when
$d_j/w_j\leq\epsilon$ for every $j\in[t]\setminus\Ic$.
The following proof establishes the matching lower bound for arbitrary
linear scores, not only scores with reduced rows selected from
$\bq_1^\top,\ldots,\bq_t^\top$.
\alignedexactfrontier*

\begin{proof}
Fix $\epsilon\geq0$, and write
$\theta_i=d_i/w_i$,
$\Ic_\epsilon=\{i\in[t]:\theta_i>\epsilon\}$, and
$\Jc_\epsilon=[t]\setminus\Ic_\epsilon$.

Let $\Wc\subseteq\Rb^t$ be any acceptable subspace, so that
$\Dc\cap\Wc\subseteq\Ac_\epsilon$. Consider the linear map
$\bx\mapsto(\bq_j^\top\bx)_{j\in\Jc_\epsilon}$ from $\Wc$ to
$\Rb^{|\Jc_\epsilon|}$.
This map is injective. Otherwise, some nonzero $\bx\in\Wc$ would
satisfy $\bq_j^\top\bx=0$ for every $j\in\Jc_\epsilon$.
Since these coordinates vanish,
Eq.~\eqref{eq:aligned-primal-geometry-app} gives
$|\bq_i^\top\bx|/d_i=\lVert\bx\rVert_{\Dc}>0$
for some $i\in\Ic_\epsilon$.
Replacing $\bx$ by $-\bx$ if necessary, assume that
$-\bq_i^\top\bx/d_i=\lVert\bx\rVert_{\Dc}$. Then
$\by:=\bx/\lVert\bx\rVert_{\Dc}$ belongs to $\Dc\cap\Wc$, while
$\nu_{\Uc}(\by)\geq d_i/w_i=\theta_i>\epsilon$, contradicting
acceptability of $\Wc$.
Hence, $\dim(\Wc)\leq|\Jc_\epsilon|$.

Conversely, define
$\Wc_\epsilon
:=\{\bx\in\Rb^t:\bq_i^\top\bx=0,\ i\in\Ic_\epsilon\}$.
Since $\bq_1,\ldots,\bq_t$ are linearly independent,
$\dim(\Wc_\epsilon)=|\Jc_\epsilon|$. Moreover, for every
$\bx\in\Dc\cap\Wc_\epsilon$,
\[
\begin{aligned}
\nu_{\Uc}(\bx)
&=
\max_{j\in\Jc_\epsilon}
\frac{(-\bq_j^\top\bx)_+}{w_j}
\leq
\max_{j\in\Jc_\epsilon}\frac{d_j}{w_j}
\leq\epsilon.
\end{aligned}
\]
Thus, $\Wc_\epsilon$ is acceptable, and
Eq.~\eqref{eq:absolute-largest-safe-subspace} gives
$q_\epsilon=t-|\Jc_\epsilon|=|\Ic_\epsilon|$.

For every feasible $s$-row score matrix $\bS$,
$\Ker(\bS\bZ)$ is acceptable.
Rank--nullity therefore gives
$s\geq\rank(\bS\bZ)\geq q_\epsilon=|\Ic_\epsilon|$.

For the score $\bS_\epsilon$ in
Eq.~\eqref{eq:aligned-optimal-score},
$\bZ^\dagger\bZ=\bI_t$ gives
$\Kc_{\bS_\epsilon\bZ}
=\Kc_{\Ic_\epsilon}\subseteq\Kc_{\bC\bZ}$, so the score is
linear--monotone. By Eq.~\eqref{eq:aligned-polar-error-app},
$\err_{\Uc}(\Kc_{\Ic_\epsilon})
=\max_{j\in\Jc_\epsilon}\theta_j\leq\epsilon$.
Proposition~\ref{prop:absolute-polar-covering-app} therefore gives
relaxed improvement at tolerance $\epsilon$. Since $\bS_\epsilon$
has $|\Ic_\epsilon|$ rows, the lower bound proves
$s_{\epsilon,\mathrm{lin}}^\star
=s_{\epsilon,\mathrm{lm}}^\star
=|\Ic_\epsilon|$.

Finally, for $s\in\{0,\ldots,t\}$, either design class admits a score
with at most $s$ rows at tolerance $\epsilon$ exactly when
$|\Ic_\epsilon|\leq s$.
By the ordering
$\theta_{[1]}\geq\cdots\geq\theta_{[t]}$ and the convention
$\theta_{[t+1]}=0$, this is equivalent to
$\epsilon\geq\theta_{[s+1]}$.
At $\epsilon=\theta_{[s+1]}$, the score in
Eq.~\eqref{eq:aligned-optimal-score} is feasible with at most $s$ rows.
Therefore, for every $s\in\{0,\ldots,t\}$,
\begin{equation}
\label{eq:aligned-explicit-inverse-frontier}
\epsilon_s^{\mathrm{lin}}
=
\epsilon_s^{\mathrm{lm}}
=
\theta_{[s+1]}.
\end{equation}
Both inverse thresholds are attained.
\end{proof}

Given the aligned representation, the thresholds $\theta_i=d_i/w_i$
and the active index set $\Ic_\epsilon$ can be computed in $O(t)$
operations. Sorting the thresholds gives the complete direct and
inverse frontiers in $O(t\log t)$ operations.

\paragraph{Repeated thresholds.}
Let $t=4$, $\bq_i=\be_i$ for $i\in[4]$,
$\Dc=[-4,4]^2\times[-1,1]^2$, and
$\Uc=[-1,1]^4$. The thresholds $\theta_i=d_i/w_i$ are $4,4,1,1$,
so Theorem~\ref{thm:aligned-exact-frontier} gives
\[
s_{\epsilon,\mathrm{lin}}^\star
=
s_{\epsilon,\mathrm{lm}}^\star
=
\begin{cases}
4,
&0\leq\epsilon<1,\\
2,
&1\leq\epsilon<4,\\
0,
&\epsilon\geq4.
\end{cases}
\]
At each of $\epsilon=1$ and $\epsilon=4$, two criteria become
inactive simultaneously, so the minimum score dimension drops by two.
Thus, dimensions three and one are never optimal.
For every $\delta\in\Dfr$,
$(\epsilon_0^\delta,\ldots,\epsilon_4^\delta)=(4,4,1,1,0)$,
and every inverse threshold is attained.

\subsubsection{Constructive Bounds for Norm-Ball Geometry}
\label{sec:app-relaxed-norm-ball-bounds}

Throughout this subsection, retain the assumptions of
Section~\ref{sec:relaxed-norm-ball-bounds}:
$\Dc=R\Vc$ with $R>0$, where $\Vc,\Uc\subseteq\Rb^t$
are norm unit balls, and
$\Kc_{\bC\bZ}\neq\{\bzero\}$.
The deviation satisfies
$\nu_{\Uc}(\bx)=\dist_{\Uc}(\bx,\Hc_{\bC\bZ})$
for every $\bx\in\Rb^t$.
Set $r:=\rank(\bC\bZ)$, and let $\Vc^\circ$ and
$\Uc^\circ$ denote the polar unit balls.
By the reduced-distance assumption and
Lemma~\ref{lem:absolute-violation-support-app}
applied in reduced coordinates,
$\nu_{\Uc}(\bx)$ has the support representation with
witness set $\Kc_{\bC\bZ}\cap\Uc^\circ$.
Comparing with Eq.~\eqref{eq:absolute-support-app}
gives $\Bc_{\Uc}=\Kc_{\bC\bZ}\cap\Uc^\circ$,
since both witness sets are compact and convex.
Define
\[
\Sigma_{\Uc}
:=
\{\bb\in\Kc_{\bC\bZ}:
\lVert\bb\rVert_{\Uc^\circ}=1\},
\qquad
\kappa_{\Vc,\Uc}
:=
\max_{\bb\in\Sigma_{\Uc}}
\lVert\bb\rVert_{\Vc^\circ}.
\]
Since $\Kc_{\bC\bZ}\neq\{\bzero\}$,
$\Sigma_{\Uc}$ is nonempty and compact, and
$\kappa_{\Vc,\Uc}\in(0,\infty)$.

We first establish the finite-ray bounds and
finite-net error certificates, followed by their
$\ell_p$--$\ell_q$ and matched-norm specializations.
The matched-ellipsoid one-row result is proved
separately below.

\paragraph{Finite-ray bounds.}

\begin{lemma}
\label{lem:norm-ball-identities-app}
For every closed convex cone $\Kc\subseteq\Rb^t$,
\begin{equation}
\label{eq:norm-ball-identities-app}
\err_{\Uc}(\Kc)
=
R\max_{\bb\in\Sigma_{\Uc}}
\dist_{\Vc^\circ}(\bb,\Kc),
\qquad
\overline{\epsilon}_{\Uc}
=
R\kappa_{\Vc,\Uc}.
\end{equation}
\end{lemma}
\begin{proof}
By Eq.~\eqref{eq:absolute-covering-error} and
$\Dc^\circ=R^{-1}\Vc^\circ$,
\[
\err_{\Uc}(\Kc)
=
R\max_{\bb\in\Bc_{\Uc}}
\dist_{\Vc^\circ}(\bb,\Kc).
\]
Every $\bb\in\Bc_{\Uc}\setminus\{\bzero\}$ can be written as
$\bb=\rho\bu$, where
$\rho=\lVert\bb\rVert_{\Uc^\circ}\in(0,1]$ and
$\bu\in\Sigma_{\Uc}$.
Since $\Kc$ is a cone,
$\dist_{\Vc^\circ}(\bb,\Kc)
=\rho\dist_{\Vc^\circ}(\bu,\Kc)
\leq\dist_{\Vc^\circ}(\bu,\Kc)$.
The origin has zero distance from $\Kc$, and
$\Sigma_{\Uc}\subseteq\Bc_{\Uc}$.
Thus, the maximum over $\Bc_{\Uc}$ equals that over
$\Sigma_{\Uc}$, proving the first identity.

By Corollary~\ref{cor:absolute-frontier-endpoints},
$\overline{\epsilon}_{\Uc}=\err_{\Uc}(\{\bzero\})$.
Applying the first identity with $\Kc=\{\bzero\}$ gives
$\overline{\epsilon}_{\Uc}
=R\max_{\bb\in\Sigma_{\Uc}}\lVert\bb\rVert_{\Vc^\circ}
=R\kappa_{\Vc,\Uc}$.
\end{proof}


\begin{lemma}
\label{lem:norm-ball-finite-net-app}
For every $\eta\in(0,\kappa_{\Vc,\Uc}]$, there exists an
$\eta$-net $\Nc_\eta\subseteq\Sigma_{\Uc}$ in the
$\Vc^\circ$-norm satisfying
\[
|\Nc_\eta|
\leq
\left(1+\frac{2\kappa_{\Vc,\Uc}}{\eta}\right)^r.
\]
\end{lemma}

\begin{proof}
Set $\Ec:=\spann(\Kc_{\bC\bZ})$, so $\dim(\Ec)=r$.
By the definition of $\kappa_{\Vc,\Uc}$,
$\Sigma_{\Uc}\subseteq
\kappa_{\Vc,\Uc}(\Vc^\circ\cap\Ec)$.
The set $\Vc^\circ\cap\Ec$ is the unit ball of the
restricted $\Vc^\circ$-norm on $\Ec$ and has positive finite
$r$-dimensional volume.

Fix $\eta\in(0,\kappa_{\Vc,\Uc}]$.
Starting with any point of the nonempty set $\Sigma_{\Uc}$,
successively select points whose $\Vc^\circ$-distance from
every previously selected point exceeds $\eta$.
For any $N$ selected points $\bv_1,\ldots,\bv_N$, the sets
\[
\bv_i+\frac{\eta}{2}(\Vc^\circ\cap\Ec),
\qquad i\in[N],
\]
are pairwise disjoint and contained in
$(\kappa_{\Vc,\Uc}+\eta/2)(\Vc^\circ\cap\Ec)$.
Comparing their $r$-dimensional volumes gives
\[
N\left(\frac{\eta}{2}\right)^r
\leq
\left(\kappa_{\Vc,\Uc}+\frac{\eta}{2}\right)^r,
\]
and hence
$N\leq(1+2\kappa_{\Vc,\Uc}/\eta)^r$.

Thus, the selection process terminates after finitely many
points. By maximality, every $\bb\in\Sigma_{\Uc}$ lies within
$\Vc^\circ$-distance $\eta$ of a selected point.
The selected points therefore form an $\eta$-net
$\Nc_\eta$ with the claimed cardinality.
\end{proof}


\normballfiniteray*

\begin{proof}
Fix $0<\epsilon\leq R\kappa_{\Vc,\Uc}$ and set
$\eta:=\epsilon/R$.
By Lemma~\ref{lem:norm-ball-finite-net-app}, there exists an
$\eta$-net
$\Nc_\eta=\{\bv_1,\ldots,\bv_N\}\subseteq\Sigma_{\Uc}$
in the $\Vc^\circ$-norm, with
$N\leq(1+2R\kappa_{\Vc,\Uc}/\epsilon)^r$.
Set $\Kc_\eta:=\cone(\bv_1,\ldots,\bv_N)$.
The net property gives
$\dist_{\Vc^\circ}(\bb,\Kc_\eta)\leq\eta$
for every $\bb\in\Sigma_{\Uc}$, so
Lemma~\ref{lem:norm-ball-identities-app} yields
$\err_{\Uc}(\Kc_\eta)\leq R\eta=\epsilon$.

For $\bS_\epsilon
=[\bv_1,\ldots,\bv_N]^\top\bZ^\dagger$,
the identity $\bZ^\dagger\bZ=\bI_t$ gives
$\Kc_{\bS_\epsilon\bZ}=\Kc_\eta
\subseteq\Kc_{\bC\bZ}$.
Thus, $\bS_\epsilon$ is linear--monotone and, by
Proposition~\ref{prop:absolute-polar-covering-app}, satisfies
relaxed improvement at tolerance $\epsilon$.

Next, let $\bB$ be a cardinality-minimal generator matrix of
$\Kc_{\bC\bZ}$. The score $\bB\bZ^\dagger$ has
$\mu(\Kc_{\bC\bZ})$ rows and reduced score cone
$\Kc_{\bC\bZ}$, so it is linear--monotone and satisfies
exact improvement. It is therefore feasible at every tolerance.
Combining the two constructions with
$s_{\epsilon,\mathrm{lin}}^\star
\leq s_{\epsilon,\mathrm{lm}}^\star$
proves Eq.~\eqref{eq:norm-ball-dimension-bound}.

For an integer budget $s\geq3^r$, apply the first construction
at tolerance
$\epsilon=2R\kappa_{\Vc,\Uc}/(s^{1/r}-1)$.
Since $s^{1/r}\geq3$, this tolerance belongs to
$(0,R\kappa_{\Vc,\Uc}]$, and the construction uses at most
\[
\left(1+\frac{2R\kappa_{\Vc,\Uc}}{\epsilon}\right)^r=s
\]
rows. Hence,
$\epsilon_s^{\mathrm{lin}}
\leq\epsilon_s^{\mathrm{lm}}
\leq2R\kappa_{\Vc,\Uc}/(s^{1/r}-1)$.
The inequality
$s^{1/r}-1\geq(2/3)s^{1/r}$ gives the final bound in
Eq.~\eqref{eq:norm-ball-inverse-bound}.
Finally, the exact-improvement score above gives
$\epsilon_s^{\mathrm{lin}}
=\epsilon_s^{\mathrm{lm}}=0$
for every $s\geq\mu(\Kc_{\bC\bZ})$.
\end{proof}

\paragraph{Error certification.}

For a prescribed score matrix $\bS$, relaxed improvement at
tolerance $\epsilon$ is equivalent to
$\err_{\Uc}(\Kc_{\bS\bZ})\leq\epsilon$ by
Proposition~\ref{prop:absolute-polar-covering-app}.
The following proposition bounds this error using distances from
a finite $\eta$-net of $\Sigma_{\Uc}$ to the score cone.
The bounds differ by $R\eta$: an upper bound at most $\epsilon$
certifies feasibility, while a lower bound exceeding $\epsilon$
certifies infeasibility. Neither establishes optimality of the
number of score rows.

\begin{proposition}
\label{prop:norm-ball-net-certificate-app}
Let $\Kc\subseteq\Rb^t$ be a closed convex cone, and let
$\Nc_\eta\subseteq\Sigma_{\Uc}$ be a finite $\eta$-net
in the $\Vc^\circ$-norm, where $\eta>0$. Then
\begin{equation}
\label{eq:norm-ball-net-certificate-app}
\begin{aligned}
R\max_{\bv\in\Nc_\eta}
\dist_{\Vc^\circ}(\bv,\Kc)
&\leq \err_{\Uc}(\Kc)
\leq
R\max_{\bv\in\Nc_\eta}
\dist_{\Vc^\circ}(\bv,\Kc)+R\eta.
\end{aligned}
\end{equation}
\end{proposition}

\begin{proof}
By Lemma~\ref{lem:norm-ball-identities-app},
$\err_{\Uc}(\Kc)
=R\max_{\bb\in\Sigma_{\Uc}}
\dist_{\Vc^\circ}(\bb,\Kc)$.
Since $\Nc_\eta\subseteq\Sigma_{\Uc}$, restricting the maximum
to $\Nc_\eta$ gives the lower bound.

For every $\bb\in\Sigma_{\Uc}$, choose
$\bv\in\Nc_\eta$ with
$\lVert\bb-\bv\rVert_{\Vc^\circ}\leq\eta$.
Since distance to a set is 1-Lipschitz in the underlying norm,
\[
\dist_{\Vc^\circ}(\bb,\Kc)
\leq
\dist_{\Vc^\circ}(\bv,\Kc)+\eta.
\]
Maximizing over $\bb\in\Sigma_{\Uc}$ and multiplying by $R$
gives the upper bound.
\end{proof}


\paragraph{$\ell_p$--$\ell_q$ specialization.}
We specialize the preceding bounds to $\ell_p$ movement and
$\ell_q$ error balls. For $a\in[1,\infty]$, write
$\Bb_a^t:=\{\bx\in\Rb^t:\lVert\bx\rVert_a\leq1\}$.

\begin{corollary}
\label{cor:lp-lq-norm-ball-bounds}
Suppose that $\Dc=R\Bb_p^t$ and $\Uc=\Bb_q^t$, where
$R>0$ and $p,q\in[1,\infty]$.
Let $p^\ast,q^\ast$ denote the Hölder conjugates, so
$1/p+1/p^\ast=1/q+1/q^\ast=1$, with $1/\infty=0$.
Define
$\kappa_{p,q}
:=\max\{\lVert\bb\rVert_{p^\ast}:
\bb\in\Kc_{\bC\bZ},\ \lVert\bb\rVert_{q^\ast}=1\}$.
Then
$\kappa_{p,q}\leq t^{(1/q-1/p)_+}$ and
$\overline{\epsilon}_{\Uc}=R\kappa_{p,q}$.

Moreover, for $0<\epsilon\leq R\kappa_{p,q}$,
\[
s_{\epsilon,\mathrm{lin}}^\star
\leq
s_{\epsilon,\mathrm{lm}}^\star
\leq
\min\left\{
\mu(\Kc_{\bC\bZ}),
\left(
1+\frac{2R\kappa_{p,q}}{\epsilon}
\right)^r
\right\},
\]
and, for every integer $s\geq3^r$,
\[
\epsilon_s^{\mathrm{lin}}
\leq
\epsilon_s^{\mathrm{lm}}
\leq
\frac{2R\kappa_{p,q}}{s^{1/r}-1}
\leq
3R\kappa_{p,q}s^{-1/r}.
\]
\end{corollary}

\begin{proof}
Here $\Vc=\Bb_p^t$, so
$\Vc^\circ=\Bb_{p^\ast}^t$ and
$\Uc^\circ=\Bb_{q^\ast}^t$.
Thus, $\kappa_{p,q}=\kappa_{\Vc,\Uc}$.

If $p\leq q$, then $p^\ast\geq q^\ast$, and
monotonicity of $\ell_p$ norms gives
$\lVert\bb\rVert_{p^\ast}\leq\lVert\bb\rVert_{q^\ast}$
for every $\bb\in\Rb^t$.
If $p>q$, choose $h\in[1,\infty)$ such that
$1/h=1/p^\ast-1/q^\ast=1/q-1/p$.
Hölder's inequality gives
\[
\lVert\bb\rVert_{p^\ast}
\leq
\lVert\bb\rVert_{q^\ast}\lVert\bone\rVert_h
=
t^{1/q-1/p}\lVert\bb\rVert_{q^\ast}.
\]
Both inequalities hold also at the endpoint exponents, with the
usual convention for $\ell_\infty$ norms.
Maximizing over $\bb\in\Kc_{\bC\bZ}$ with
$\lVert\bb\rVert_{q^\ast}=1$ yields
$\kappa_{p,q}\leq t^{(1/q-1/p)_+}$.

The terminal-tolerance identity follows from
Lemma~\ref{lem:norm-ball-identities-app}, and the direct and
inverse bounds follow from
Theorem~\ref{thm:norm-ball-finite-ray}.
\end{proof}


\paragraph{Matched norm balls.}
Suppose that $\Vc=\Uc$, so $\Dc=R\Uc$ and
$\kappa_{\Vc,\Uc}=1$.
Set $\Ec:=\spann(\Kc_{\bC\bZ})$, with $\dim(\Ec)=r$.
The restriction of $\lVert\cdot\rVert_{\Uc^\circ}$ to $\Ec$
has unit ball $\Uc^\circ\cap\Ec$.

For $\bz\in\Ec$, define the set of metric projections onto
$\Kc_{\bC\bZ}$ by
\[
\Pi_{\Kc_{\bC\bZ}}^{\Uc^\circ}(\bz)
:=
\argmin_{\bp\in\Kc_{\bC\bZ}}
\lVert\bz-\bp\rVert_{\Uc^\circ}.
\]
A minimizer exists because $\Kc_{\bC\bZ}$ is closed;
uniqueness is not required.

Algorithm~\ref{alg:matched-norm-projection-net-score} starts
from a finite $\delta$-net of the unit sphere in $\Ec$, measured
in the $\Uc^\circ$-norm, rather than constructing a net directly
on $\Sigma_{\Uc}$.
The packing argument of
Lemma~\ref{lem:norm-ball-finite-net-app}, applied to
$\Uc^\circ\cap\Ec$, guarantees such a net with at most
$(1+2/\delta)^r$ points.
The algorithm projects these points onto $\Kc_{\bC\bZ}$ and
uses the normalized nonzero projections as score generators.
It treats net construction and metric projection as subroutines;
the computational bound counts projections and generated rows,
not the cost of these subroutines.


\begin{algorithm}[t]
\caption{$\ProjNetScore$}
\label{alg:matched-norm-projection-net-score}

\KwIn{$\bC\in\Rb^{m\times d}$;
a full-column-rank matrix $\bZ\in\Rb^{d\times t}$;
the norm $\lVert\cdot\rVert_{\Uc^\circ}$;
$R>0$, $\epsilon>0$}
\KwOut{A score matrix $\bS$}

\BlankLine

\lIf{$\bC\bZ=\bzero$ or $\epsilon\geq R$}
{\Return{$[\,]\in\Rb^{0\times d}$}}

$\Ec\gets\spann(\Kc_{\bC\bZ})$,
$r\gets\rank(\bC\bZ)$\;
$\eta\gets\epsilon/R$, $\delta\gets\eta/4$\;

Construct a $\delta$-net
$\Nc_\delta\subseteq
\{\bz\in\Ec:\lVert\bz\rVert_{\Uc^\circ}=1\}$
in the $\Uc^\circ$-norm, with
$|\Nc_\delta|\leq(1+2/\delta)^r$\;

$\bB\gets[\,]\in\Rb^{0\times t}$\;

\For{$\bz\in\Nc_\delta$}{
    Choose
    $\bp\in\Pi_{\Kc_{\bC\bZ}}^{\Uc^\circ}(\bz)$\;
    \lIf{$\bp\neq\bzero$}{
        $\bB\gets
        [\bB;(\bp/\lVert\bp\rVert_{\Uc^\circ})^\top]$
    }
}

\While{a row of $\bB$ is a nonnegative combination of its other rows}{
    Delete such a row from $\bB$\;
}

$\bZ^\dagger\gets(\bZ^\top\bZ)^{-1}\bZ^\top$\;
$\bS\gets\bB\bZ^\dagger$\;
\Return{$\bS$}\;

\end{algorithm}


\begin{proposition}
\label{thm:matched-norm-projection-net-app}
Under the assumptions of
Section~\ref{sec:relaxed-norm-ball-bounds}, with $\Vc=\Uc$ and
$\epsilon>0$,
Algorithm~\ref{alg:matched-norm-projection-net-score} returns a
linear--monotone score matrix $\bS$ satisfying relaxed improvement
at tolerance $\epsilon$.
For $0<\epsilon<R$, it computes at most
$(1+8R/\epsilon)^r$ metric projections and generates at most
this many score rows before removing conically redundant rows.
\end{proposition}

\begin{proof}
If $\bC\bZ=\bzero$, the zero-row score satisfies exact improvement.
Otherwise, Lemma~\ref{lem:norm-ball-identities-app} gives
$\overline{\epsilon}_{\Uc}=R$, so the zero-row score is feasible
when $\epsilon\geq R$.

Suppose now that $0<\epsilon<R$ and $\bC\bZ\neq\bzero$.
Set $\delta:=\epsilon/(4R)$, as in the algorithm.
Fix $\bb\in\Sigma_{\Uc}$ and choose $\bz\in\Nc_\delta$ such that
$\lVert\bb-\bz\rVert_{\Uc^\circ}\leq\delta$.
Let $\bp\in\Pi_{\Kc_{\bC\bZ}}^{\Uc^\circ}(\bz)$ be the
projection selected by the algorithm.
Since $\bb\in\Kc_{\bC\bZ}$, optimality of $\bp$ gives
$\lVert\bz-\bp\rVert_{\Uc^\circ}\leq\delta$, and hence
$\lVert\bb-\bp\rVert_{\Uc^\circ}\leq2\delta$.

Because $\lVert\bb\rVert_{\Uc^\circ}=1$, the reverse triangle
inequality gives
$\bigl|\lVert\bp\rVert_{\Uc^\circ}-1\bigr|
\leq2\delta<1$, so $\bp\neq\bzero$.
The algorithm therefore includes
$\bv:=\bp/\lVert\bp\rVert_{\Uc^\circ}\in\Sigma_{\Uc}$
among its generators. Moreover,
\[
\begin{aligned}
\lVert\bb-\bv\rVert_{\Uc^\circ}
&\leq
\lVert\bb-\bp\rVert_{\Uc^\circ}
+\bigl|\lVert\bp\rVert_{\Uc^\circ}-1\bigr|\\
&\leq4\delta=\epsilon/R.
\end{aligned}
\]

Since $\bb$ was arbitrary, every point of $\Sigma_{\Uc}$
lies within $\Uc^\circ$-distance $\epsilon/R$ of a generated
vector. Removing conically redundant rows preserves the
generated cone $\Kc_{\bB}$, so
Lemma~\ref{lem:norm-ball-identities-app} gives
$\err_{\Uc}(\Kc_{\bB})\leq\epsilon$.

Every row transpose of $\bB$ belongs to
$\Kc_{\bC\bZ}$. For the returned score
$\bS=\bB\bZ^\dagger$, the identity
$\bZ^\dagger\bZ=\bI_t$ therefore gives
$\Kc_{\bS\bZ}=\Kc_{\bB}\subseteq\Kc_{\bC\bZ}$.
Thus, $\bS$ is linear--monotone, and
Proposition~\ref{prop:absolute-polar-covering-app} gives
relaxed improvement at tolerance $\epsilon$.

Finally, the algorithm computes one metric projection and
appends at most one row for each point of $\Nc_\delta$.
By the sphere-net cardinality bound, both counts are at most
\[
|\Nc_\delta|
\leq(1+2/\delta)^r
=(1+8R/\epsilon)^r. \qedhere
\]
\end{proof}


\subsubsection{Matched Ellipsoids}

For ellipsoidal norm balls, the metric projections
used in Algorithm~\ref{alg:matched-norm-projection-net-score}
reduce to nonnegative least-squares problems.
Suppose $\Vc=\Uc=\{\bx\in\Rb^t:
\bx^\top\bM\bx\leq1\}$, where $\bM\succ0$.
The dual norm is
$\lVert\bz\rVert_{\Uc^\circ}
=(\bz^\top\bM^{-1}\bz)^{1/2}$.
For any $\bz\in\Rb^t$, the metric projection
onto $\Kc_{\bC\bZ}$ in the dual norm
$\lVert\cdot\rVert_{\Uc^\circ}$ is
$\bp=(\bC\bZ)^\top\blambda^\star$, where
$\blambda^\star$ solves
\[
\min_{\blambda\in\Rb_+^m}
\left\lVert
\bM^{-1/2}\bigl(\bz-(\bC\bZ)^\top\blambda\bigr)
\right\rVert_2^2.
\]
The projection $\bp$ is unique, although
its coefficient vector $\blambda^\star$ need not be.


\matchedellipsoidonerow*
\begin{proof}
We first express the covering error in Euclidean
coordinates. The minimum-norm convex combination
in~\eqref{eq:matched-ellipsoid-one-row-program}
then gives a lower bound for all one-row scores
and an attaining linear--monotone score when
$\gamma>0$. We treat the case $\gamma=0$ separately.

\paragraph{Euclidean reduction.}
The transformation
$\bb\mapsto\bM^{-1/2}\bb$ converts the dual
ellipsoidal norm into the Euclidean norm.
Set $\widehat{\Kc}:=\bM^{-1/2}\Kc_{\bC\bZ}$,
which is generated by the unit vectors
$\bg_1,\ldots,\bg_n$ defined in the proposition.

Under the reduced-distance assumption,
$\Bc_{\Uc}=\Kc_{\bC\bZ}\cap\Uc^\circ$, so
$\Sigma_{\Uc}
=\{\bb\in\Kc_{\bC\bZ}:
\lVert\bb\rVert_{\Uc^\circ}=1\}$.
Since $\Vc=\Uc$ and
$\lVert\bb\rVert_{\Uc^\circ}
=\lVert\bM^{-1/2}\bb\rVert_2$,
Lemma~\ref{lem:norm-ball-identities-app} gives,
for every closed convex cone $\Kc\subseteq\Rb^t$,
\begin{equation}
\label{eq:matched-ellipsoid-whitened-error-app}
\begin{aligned}
\err_{\Uc}(\Kc)
&=R\max_{\bb\in\Sigma_{\Uc}}
\dist_{\Uc^\circ}(\bb,\Kc)\\
&=R\max_{\substack{\bu\in\widehat{\Kc}\\
                   \lVert\bu\rVert_2=1}}
\dist_2(\bu,\bM^{-1/2}\Kc).
\end{aligned}
\end{equation}

Let $\blambda^\star$ minimize
\eqref{eq:matched-ellipsoid-one-row-program}
and set $\bw:=\sum_i\lambda_i^\star\bg_i$.
Since $\blambda^\star\succeq\bzero$ and
$\bone^\top\blambda^\star=1$,
$\bw\in\conv\{\bg_1,\ldots,\bg_n\}$.
By the definition of $\gamma$, it is the
minimum-norm point of this convex hull, with
$\lVert\bw\rVert_2=\gamma\leq1$.


\paragraph{Lower bound.}
We show that every one-row score has covering error
at least $R\sqrt{1-\gamma^2}$.

Consider any one-row score $\bS$ with
$\bS\bZ\neq\bzero$, and define

\[
\bv:=
\frac{\bM^{-1/2}(\bS\bZ)^\top}
{\lVert\bM^{-1/2}(\bS\bZ)^\top\rVert_2}.
\]
Then $\lVert\bv\rVert_2=1$ and
$\bM^{-1/2}\Kc_{\bS\bZ}=\Rb_+\bv$.
Since
$\bv^\top\bw
=\sum_{i=1}^n\lambda_i^\star\bv^\top\bg_i$,
and the coefficients form a convex combination,
there exists $i\in[n]$ such that
$\bv^\top\bg_i
\leq\bv^\top\bw
\leq\lVert\bv\rVert_2\lVert\bw\rVert_2
=\gamma$.
For this index, the Euclidean distance from
$\bg_i$ to the ray $\Rb_+\bv$ satisfies
\[
\begin{aligned}
\dist_2(\bg_i,\Rb_+\bv)^2
&=\min_{\alpha\geq0}
\lVert\bg_i-\alpha\bv\rVert_2^2
=1-(\bv^\top\bg_i)_+^2
\geq1-\gamma^2\,.
\end{aligned}
\]
Since $\bg_i\in\widehat{\Kc}$ and
$\lVert\bg_i\rVert_2=1$,
Eq.~\eqref{eq:matched-ellipsoid-whitened-error-app}
therefore gives
\[
\begin{aligned}
\err_{\Uc}(\Kc_{\bS\bZ})
&=R\max_{\substack{\bu\in\widehat{\Kc}\\
\lVert\bu\rVert_2=1}}
\dist_2(\bu,\Rb_+\bv)\\
&\geq R\dist_2(\bg_i,\Rb_+\bv)\\
&\geq R\sqrt{1-\gamma^2}.
\end{aligned}
\]

If $\bS\bZ=\bzero$, then
$\Kc_{\bS\bZ}=\{\bzero\}$.
Since $\widehat{\Kc}$ contains unit vectors,
Eq.~\eqref{eq:matched-ellipsoid-whitened-error-app}
gives
\[
\begin{aligned}
\err_{\Uc}(\Kc_{\bS\bZ})
&=R\max_{\substack{\bu\in\widehat{\Kc}\\
\lVert\bu\rVert_2=1}}
\dist_2(\bu,\{\bzero\})
=R\geq R\sqrt{1-\gamma^2},
\end{aligned}
\]
where the inequality follows from $0\leq\gamma\leq1$.
Combining both cases, every one-row score satisfies
$\err_{\Uc}(\Kc_{\bS\bZ})
\geq R\sqrt{1-\gamma^2}$.
Consequently,
\[
\epsilon_1^{\mathrm{lm}}
\geq\epsilon_1^{\mathrm{lin}}
=\inf_{\bS\in\Rb^{1\times d}}
\err_{\Uc}(\Kc_{\bS\bZ})
\geq R\sqrt{1-\gamma^2}.
\]


\paragraph{Achievability.}
Suppose $\gamma>0$. We construct a linear--monotone
one-row score from the minimum-norm point $\bw$
and bound its covering error.

Choose
$\bS:=(\bM^{1/2}\bw)^\top\bZ^\dagger$.
Since $\bw\in\widehat{\Kc}$, we have
$\bM^{1/2}\bw\in\Kc_{\bC\bZ}$, so
$\bS$ is linear--monotone.
Moreover, $\bZ^\dagger\bZ=\bI_t$ gives
$\bS\bZ=(\bM^{1/2}\bw)^\top$, and hence
$\bM^{-1/2}\Kc_{\bS\bZ}=\Rb_+\bw$.
By~\eqref{eq:matched-ellipsoid-whitened-error-app},
\[
\err_{\Uc}(\Kc_{\bS\bZ})
=R\max_{\substack{\bu\in\widehat{\Kc}\\
\lVert\bu\rVert_2=1}}
\dist_2(\bu,\Rb_+\bw).
\]
We show that the distance in this maximum is at most
$\sqrt{1-\gamma^2}$.

Since $\bw$ is the minimum-norm point of
$\conv\{\bg_1,\ldots,\bg_n\}$, the Euclidean
projection optimality condition gives
$\bw^\top(\bg_i-\bw)\geq0$ for every $i\in[n]$.
Thus $\bw^\top\bg_i\geq\gamma^2$.

Fix any $\bu\in\widehat{\Kc}$ with
$\lVert\bu\rVert_2=1$, and write
$\bu=\sum_i\alpha_i\bg_i$, where $\alpha_i\geq0$.
Since $\lVert\bg_i\rVert_2=1$, the triangle
inequality gives
$1=\lVert\bu\rVert_2\leq\sum_i\alpha_i$.
Consequently,
\[
\bw^\top\bu
=\sum_i\alpha_i\bw^\top\bg_i
\geq\gamma^2\sum_i\alpha_i
\geq\gamma^2.
\]
Using $\lVert\bw\rVert_2=\gamma>0$,
we obtain
\[
\begin{aligned}
\dist_2(\bu,\Rb_+\bw)^2
&=\min_{\alpha\geq0}
\lVert\bu-\alpha\bw\rVert_2^2\\
&=1-\frac{(\bu^\top\bw)_+^2}{\gamma^2}\\
&\leq1-\gamma^2.
\end{aligned}
\]
Since $\bu$ was arbitrary, the covering-error
identity yields
$\err_{\Uc}(\Kc_{\bS\bZ})
\leq R\sqrt{1-\gamma^2}$.
Therefore,
$\epsilon_1^{\mathrm{lm}}
\leq R\sqrt{1-\gamma^2}$,
matching the lower bound.


It remains to consider $\gamma=0$ and establish
the pointedness characterization.
If $\gamma=0$, the lower bound gives
$\epsilon_1^{\mathrm{lin}}\geq R$.
The zero score $\bS=\bzero\in\Rb^{1\times d}$
is linear--monotone and has covering error $R$.
Hence
$\epsilon_1^{\mathrm{lin}}
=\epsilon_1^{\mathrm{lm}}=R$.
Together with the case $\gamma>0$, this proves
the claimed thresholds and their attainment.

Finally, $\gamma=0$ if and only if
$\bzero\in\conv\{\bg_1,\ldots,\bg_n\}$,
equivalently, there exists
$\blambda\succeq\bzero$ with
$\bone^\top\blambda=1$ and
$\sum_i\lambda_i\bg_i=\bzero$.
For any $j$ with $\lambda_j>0$, this gives
$-\bg_j=\sum_{i\ne j}(\lambda_i/\lambda_j)\bg_i
\in\widehat{\Kc}$, so $\widehat{\Kc}$
is nonpointed. Conversely, any nonzero vector
$\bu$ satisfying
$\bu,-\bu\in\widehat{\Kc}$ yields a
nontrivial nonnegative dependence among the generators.
Thus $\gamma>0$ if and only if
$\widehat{\Kc}$ is pointed, equivalently
$\Kc_{\bC\bZ}$ is pointed, since
$\bM^{-1/2}$ is invertible.
\end{proof}

For pointed $\Kc_{\bC\bZ}$, the proposition
determines the optimal one-row tolerance under
both design classes. When $r=2$, two rows achieve
exact improvement and the zero-row threshold is
$R$, so the complete dimension--tolerance frontier
is determined. For $r>2$, the proposition does not
characterize the intermediate score dimensions.


\section{Proof of the Statistical Matched-$\ell_p$ Frontier}
\label{app:statistical-matched-lp}

We prove Theorem~\ref{thm:statistical-matched-lp-frontier}.
Throughout, let $\tau:=\tau_{p,\lceil t/s\rceil}$.
We first recall a consequence of the deterministic
lower bound in Theorem~\ref{thm:absolute-lp-complete-frontier}
that will be used in the statistical converse.


\begin{lemma}
\label{lem:statistical-matched-lp-kernel}
For every $\bS\in\Rb^{s\times t}$, there exists
$\bx\in\Ker(\bS)$ such that
$\lVert\bx\rVert_p=1$ and
$\lVert\bx_-\rVert_p\geq\tau$.
\end{lemma}

\begin{proof}
The lower-bound argument in the proof of
Theorem~\ref{thm:absolute-lp-complete-frontier}
constructs, for every $\bS\in\Rb^{s\times t}$,
a nonzero $\bx\in\Ker(\bS)$ satisfying
$\lVert\bx_-\rVert_p\geq\tau\lVert\bx\rVert_p$.
Normalize this vector.
\end{proof}


\thmstatisticalmatchedlpfrontier*
\begin{proof}
We first establish the independence of $\lVert\bD\rVert_p$
and the score-improvement event $\{\bS\bD\succeq\bzero\}$.
For achievability, we use the deterministic deviation
bound for the block-sum scores to obtain a Gamma-tail
upper bound on the conditional violation probability.
For the converse, given any $\bS$ with positive coverage,
we translate a subset of $\Hc_{\bS}$ along the kernel
direction identified in
Lemma~\ref{lem:statistical-matched-lp-kernel}
to obtain a lower bound on the conditional violation
probability that is uniform over all such $\bS$.
The resulting probability bounds determine the
optimal error exponent, which we then invert to
obtain the confidence-tolerance asymptotic.

\paragraph{Radial decomposition.}
We show that $\eta\lVert\bD\rVert_p^p
\sim\operatorname{Gamma}(t/p,1)$ and that
$\lVert\bD\rVert_p$ is independent of the
score-improvement event $\{\bS\bD\succeq\bzero\}$.

For any measurable cone $\Hc\subseteq\Rb^t$ and $r>0$,
$\operatorname{vol}(\Hc\cap r\Bb_p^t)
=r^t\operatorname{vol}(\Hc\cap\Bb_p^t)$.
Consequently, for $0\leq a<b$,
\[
\operatorname{vol}\{\bx\in\Hc:
a<\lVert\bx\rVert_p\leq b\}
=
\operatorname{vol}(\Hc\cap\Bb_p^t)
\int_a^b tu^{t-1}\,du.
\]
Thus, under Lebesgue measure restricted to $\Hc$,
the radial variable $\lVert\bx\rVert_p$ has density
$tu^{t-1}\operatorname{vol}(\Hc\cap\Bb_p^t)$
on $(0,\infty)$.
Integrating~\eqref{eq:statistical-matched-lp-density}
and setting $g=\eta u^p$ gives
\[
\begin{aligned}
\Pr(\bD\in\Hc,\,\lVert\bD\rVert_p\leq r)
&=f_{\eta,p}(\bzero)
\operatorname{vol}(\Hc\cap\Bb_p^t)
\int_0^r tu^{t-1}e^{-\eta u^p}\,du\\
&=\frac{t f_{\eta,p}(\bzero)}{p\eta^{t/p}}
\operatorname{vol}(\Hc\cap\Bb_p^t)
\int_0^{\eta r^p}g^{t/p-1}e^{-g}\,dg.
\end{aligned}
\]
For $\Hc=\Rb^t$, the left-hand side is the
distribution function of $\lVert\bD\rVert_p$.
Since it tends to one as $r\to\infty$,
\[
\frac{t f_{\eta,p}(\bzero)}{p\eta^{t/p}}
\operatorname{vol}(\Bb_p^t)
=\frac{1}{\Gamma(t/p)}.
\]
It follows that $\eta\lVert\bD\rVert_p^p
\sim\operatorname{Gamma}(t/p,1)$ and, for every $r>0$,
\[
\Pr(\bS\bD\succeq\bzero,\,\lVert\bD\rVert_p\leq r)
=
\frac{\operatorname{vol}(\Hc_{\bS}\cap\Bb_p^t)}
{\operatorname{vol}(\Bb_p^t)}
\Pr(\lVert\bD\rVert_p\leq r).
\]
Letting $r\to\infty$ yields
\begin{equation}
\label{eq:statistical-lp-cone-volume}
q(\bS)=
\frac{\operatorname{vol}(\Hc_{\bS}\cap\Bb_p^t)}
{\operatorname{vol}(\Bb_p^t)},
\end{equation}
which also establishes the claimed independence.

\paragraph{Achievability.}
As in Theorem~\ref{thm:absolute-lp-complete-frontier},
partition $[t]$ into $s$ nonempty disjoint blocks
$I_1,\ldots,I_s$ of size at most $\lceil t/s\rceil$,
and define $\bS\in\Rb^{s\times t}$ by
$(\bS\bx)_j=\sum_{i\in I_j}x_i$ for $j\in[s]$.
Since the coordinates of $\bD$ are independent,
continuous, and symmetric about zero, so are the
block sums $(\bS\bD)_j$.
Hence $q(\bS)=2^{-s}\geq q_0$.

The H\"older inequality argument in the proof of
Theorem~\ref{thm:absolute-lp-complete-frontier}
gives
$\lVert\bx_-\rVert_p\leq\tau\lVert\bx\rVert_p$
whenever $\bS\bx\succeq\bzero$.
Thus, on the event $\{\bS\bD\succeq\bzero\}$,
a violation $\lVert\bD_-\rVert_p>\epsilon$ implies
$\lVert\bD\rVert_p>\epsilon/\tau$.
Consequently,
\begin{equation}
\label{eq:statistical-lp-block-tail}
\begin{aligned}
V_\epsilon^\star(s,q_0)
&\leq V_\epsilon(\bS)
\, \leq \, \Pr\bigl(\lVert\bD\rVert_p>\epsilon/\tau
\mid\bS\bD\succeq\bzero\bigr)\\
&=\Pr\bigl(\lVert\bD\rVert_p>\epsilon/\tau\bigr)
\, = \, Q\bigl(t/p,\eta(\epsilon/\tau)^p\bigr),
\end{aligned}
\end{equation}
where the first equality follows from the independence
of $\lVert\bD\rVert_p$ and $\{\bS\bD\succeq\bzero\}$,
and the second from
$\eta\lVert\bD\rVert_p^p\sim\operatorname{Gamma}(t/p,1)$.

Similarly, using independence and the moment formula
for the Gamma distribution, we obtain
\[
\begin{aligned}
\mathbb E\!\left[
\nu_{\Uc}(\bD)\mid\bS\bD\succeq\bzero
\right]
&\leq\tau\mathbb E\lVert\bD\rVert_p
=\tau\eta^{-1/p}
\frac{\Gamma((t+1)/p)}{\Gamma(t/p)},
\end{aligned}
\]
which proves
\eqref{eq:statistical-matched-lp-expected-deviation}.

\paragraph{Uniform converse.}
Fix any $\bS\in\Rb^{s\times t}$ with $q(\bS)>0$.
By Lemma~\ref{lem:statistical-matched-lp-kernel},
choose $\bx\in\Ker(\bS)$ with
$\lVert\bx\rVert_p=1$ and
$\lVert\bx_-\rVert_p\geq\tau$.

For any $a>0$, consider the set
$E_a:=\{\bz\in\Hc_{\bS}:\lVert\bz\rVert_p<a\}$.
Translating $E_a$ along $\bx$ leaves the scores
of all its elements unchanged.
We show that a translation by $(\epsilon+a)\bx/\tau$
ensures that every movement in the translated set
violates the tolerance $\epsilon$.

Indeed, for $\bz\in E_a$, let
$\by=(\epsilon+a)\bx/\tau+\bz$.
Then $\bS\by=\bS\bz\succeq\bzero$.
Since the negative-part map is nonexpansive
in $\ell_p$,
\[
\lVert\by_-\rVert_p
\geq\frac{\epsilon+a}{\tau}\lVert\bx_-\rVert_p
-\lVert\bz\rVert_p
\geq\epsilon+a-\lVert\bz\rVert_p
>\epsilon.
\]
Moreover, the triangle inequality gives
$\lVert\by\rVert_p\leq(\epsilon+a)/\tau+a$.

Thus, $(\epsilon+a)\bx/\tau+E_a $ is contained in
the set of score-improving movements that violate
the tolerance $\epsilon$.
By~\eqref{eq:statistical-lp-cone-volume},
$\operatorname{vol}(E_a)
=q(\bS)a^t\operatorname{vol}(\Bb_p^t)$.
Using the upper bound on $\lVert\by\rVert_p$
to lower-bound the density on the translated set,
we obtain
\begin{equation}
\label{eq:statistical-lp-uniform-risk-lower}
\begin{aligned}
V_\epsilon(\bS)
&=\frac{1}{q(\bS)}\, \Pr(\bS\bD\succeq\bzero,\,
\lVert\bD_-\rVert_p>\epsilon)\\
&\geq
\frac{1}{q(\bS)}
\int_{E_a}
f_{\eta,p}\!\left(
\frac{\epsilon+a}{\tau}\bx+\bz
\right)d\bz\\
&\geq
\frac{\operatorname{vol}(E_a)}{q(\bS)}
f_{\eta,p}(\bzero)
\exp\!\left[
-\eta\left(\frac{\epsilon+a}{\tau}+a\right)^p
\right]\\
&=
f_{\eta,p}(\bzero)\operatorname{vol}(\Bb_p^t)a^t
\exp\!\left[
-\eta\left(\frac{\epsilon+a}{\tau}+a\right)^p
\right].
\end{aligned}
\end{equation}
The coverage cancels, so the lower bound holds
uniformly over all score matrices with positive
coverage.
Taking the infimum over all $\bS$ with $q(\bS)\geq q_0$
and combining with~\eqref{eq:statistical-lp-block-tail}
proves~\eqref{eq:statistical-matched-lp-finite-bounds}.

\paragraph{Error exponent.}
Taking $a=\epsilon^{1-p}$ in
\eqref{eq:statistical-lp-uniform-risk-lower} gives
\[
\left(\frac{\epsilon+a}{\tau}+a\right)^p
=
(\epsilon/\tau)^p
\left(1+(1+\tau)\epsilon^{-p}\right)^p
=(\epsilon/\tau)^p+O(1).
\]
For the upper bound, recall that for fixed $\alpha>0$,
$Q(\alpha,z)=z^{\alpha-1}e^{-z}(1+O(z^{-1}))/\Gamma(\alpha)$
as $z\to\infty$.
Combining~\eqref{eq:statistical-lp-uniform-risk-lower}
and~\eqref{eq:statistical-lp-block-tail}, we obtain,
for some $c,C>0$ and all sufficiently large $\epsilon$,
\[
c\epsilon^{-t(p-1)}
\exp\!\left[-\eta(\epsilon/\tau)^p\right]
\leq V_\epsilon^\star(s,q_0)
\leq C\epsilon^{t-p}
\exp\!\left[-\eta(\epsilon/\tau)^p\right].
\]
Taking logarithms proves
\eqref{eq:statistical-matched-lp-exponent}.
Both bounds also hold for the block-sum scores.
Since these scores are linear--monotone, the same
asymptotic characterization holds under
linear--monotone design.


\paragraph{Confidence inversion.}
Let $\bS$ be the block-sum score matrix.
By the preceding bounds, for every fixed $0<\xi<\eta$
and all sufficiently large $\epsilon$,
\[
\exp\!\left[-(\eta+\xi)(\epsilon/\tau)^p\right]
\leq V_\epsilon^\star(s,q_0)
\leq V_\epsilon(\bS)
\leq\exp\!\left[-(\eta-\xi)(\epsilon/\tau)^p\right].
\]
Since $V_\epsilon(\bS)$ is nonincreasing in $\epsilon$
for every $\bS$ with $q(\bS)\geq q_0$ and the coverage
constraint is independent of $\epsilon$,
$V_\epsilon^\star(s,q_0)$ is also nonincreasing
in $\epsilon$.
Thus, for sufficiently small $\delta$, the lower
bound excludes every tolerance smaller than
$\tau[\log(1/\delta)/(\eta+\xi)]^{1/p}$.
The upper bound shows that the block-sum scores
achieve a conditional violation probability at most
$\delta$ at tolerance
$\tau[\log(1/\delta)/(\eta-\xi)]^{1/p}$.
Consequently,
\[
\tau\left[\frac{\log(1/\delta)}{\eta+\xi}\right]^{1/p}
\leq\epsilon_{\delta,q_0}^\star
\leq
\tau\left[\frac{\log(1/\delta)}{\eta-\xi}\right]^{1/p}.
\]
Dividing by
$\tau[\eta^{-1}\log(1/\delta)]^{1/p}$
and letting $\xi\downarrow0$ proves
\eqref{eq:statistical-matched-lp-confidence}
and establishes the asymptotic optimality of the
block-sum scores.
\end{proof}

\section{Proofs for Gaussian Score Reliability}
\label{app:gaussian-score-reliability}

As in Section~\ref{sec:gaussian-score-reliability}, let
$\bD\sim\Nc(\bzero,\bSigma)$ with $\bSigma\succ0$, and write
$\Hc=\Hc_{\bC\bZ}$ and
$\Kc=\Hc^*=\cone(\ba_1,\ldots,\ba_n)$, where each $\ba_i$ is
nonzero.
We first prove the maximin-correlation failure bounds and
large-margin asymptotics. We then establish the optimality
of linear--monotone design at every finite margin,
prove the optimality of $\bb_\star$ in rank two, and
give a rank-three counterexample.
Finally, we analyze the approximately rank-one regime.
Every score direction
$\bb\ne\bzero$ is deterministic and may depend on $u$ or $\bSigma$
where indicated; $\bSigma$ is positive definite before any limiting
argument.


\subsection{Maximin-Correlation Score and Conditional Failure Bounds}
\label{app:gaussian-core-correlation}

Recall from Eq.~\eqref{eq:gaussian-score-risk} that, for
$\bb\ne\bzero$ and $u\geq0$,
\[
T_{\bb}:=
\frac{\bb^\top\bD}{\sqrt{\bb^\top\bSigma\bb}},
\qquad
V_{0,u}(\bb):=
\Pr(\bD\notin\Hc\mid T_{\bb}\geq u).
\]
Let $\ba_1,\ldots,\ba_n$ be the nonzero generators used in
Section~\ref{sec:gaussian-reliability-score}, so that
$\Kc=\cone(\ba_1,\ldots,\ba_n)$.
Recall also that $\gamma$ and the maximin-correlation score
$\bb_\star$ are defined in
Eqs.~\eqref{eq:gaussian-minimax-correlation}--\eqref{eq:gaussian-maximin-property}.

For $-1\leq\rho\leq1$, let $(Y,Z)$ be jointly standard Gaussian with
$\operatorname{Corr}(Y,Z)=\rho$, and define
\[B_u(\rho):=\Pr(Y<0\mid Z\geq u).\]
For $|\rho|<1$,
$Y\mid Z=z\sim\Nc(\rho z,1-\rho^2)$; hence, writing $\phi$ and $\Phi$
for the standard normal density and distribution function, respectively,
\begin{equation}
\label{eq:gaussian-core-bivariate-tail}
B_u(\rho)
=
\frac{1}{\overline\Phi(u)}
\int_u^\infty
\phi(z)
\Phi\!\left(
-\frac{\rho z}{\sqrt{1-\rho^2}}
\right)\,dz.
\end{equation}
At the endpoints, $B_u(1)=0$ and $B_u(-1)=1$.
For $z\geq u\geq0$, the integrand in
Eq.~\eqref{eq:gaussian-core-bivariate-tail} is nonincreasing in
$\rho\in(-1,1)$, so $B_u(\rho)$ is nonincreasing on $[-1,1]$.


\propgaussianscoresandwich*
\begin{proof}
The proposition follows by combining the maximin property of
$\bb_\star$ with the monotonicity of $B_u$.
We first show that every score direction $\bb$ has some comparison
correlation $\bh_{\bb}^\top \bg_i$ at most $\gamma$, whereas all comparison correlations
of $\bb_\star$ are at least $\gamma$.
Since $B_u(\rho)$ is the corresponding individual conditional
failure probability, event inclusion and the union bound then give
the lower and upper bounds in
Eq.~\eqref{eq:gaussian-optimized-sandwich}, respectively.

Recall from Eq.~\eqref{eq:gaussian-correlation-geometry} that
$\bg_i:=\bSigma^{1/2}\ba_i/
\sqrt{\ba_i^\top\bSigma\ba_i}$.
By~\eqref{eq:gaussian-minimax-correlation},
$\bw=\sum_i\lambda_i^\star\bg_i$ minimizes the norm over
$\conv\{\bg_1,\ldots,\bg_n\}$, with $\lVert\bw\rVert_2=\gamma$.
As the projection of $\bzero$ onto this compact convex set, $\bw$ is
unique.
Since $\Kc$ is pointed and $\bSigma^{1/2}$ is invertible,
$\bzero\notin\conv\{\bg_1,\ldots,\bg_n\}$, and hence $\gamma>0$.
Therefore,
\[
\bb_\star=\bSigma^{-1/2}\bw
=\sum_{i=1}^n
\frac{\lambda_i^\star\ba_i}
{\sqrt{\ba_i^\top\bSigma\ba_i}}
\in\Kc\setminus\{\bzero\},
\qquad
\bh_{\bb_\star}=\frac{\bw}{\gamma}.
\]
Since $\bw$ is the projection of $\bzero$ onto
$\conv\{\bg_1,\ldots,\bg_n\}$, the projection inequality gives
$\bw^\top(\bg_i-\bw)\geq0$ which implies
$\bh_{\bb_\star}^\top\bg_i\geq\gamma$ for every $i\in [n]$.
Hence, 
$\min_i\bh_{\bb_\star}^\top\bg_i\geq\gamma$.

For every unit vector $\bh$, since
$\lambda_i^\star\geq0$ and $\sum_i\lambda_i^\star=1$,
\begin{equation}
\label{eq:gaussian-core-maximin-bound}
\min_i\bh^\top\bg_i
\leq
\sum_i\lambda_i^\star\bh^\top\bg_i
=
\bh^\top\bw
\leq
\lVert\bh\rVert_2\lVert\bw\rVert_2
=
\gamma\,.
\end{equation}
 Therefore
\[
\min_i\bh_{\bb_\star}^\top\bg_i
=
\gamma
=
\max_{\lVert\bh\rVert_2=1}
\min_i\bh^\top\bg_i,
\]
which proves Eq.~\eqref{eq:gaussian-maximin-property}.

We next relate the individual comparison failures
$\ba_i^\top\bD<0$ to their correlations with the score increment.
For $\bb\ne\bzero$, define
\[
\rho_i(\bb):=
\frac{\ba_i^\top\bSigma\bb}
{\sqrt{\ba_i^\top\bSigma\ba_i}\sqrt{\bb^\top\bSigma\bb}}
=\bh_{\bb}^\top\bg_i.
\]
Since $\bD$ is Gaussian,
\[
\left(
\frac{\ba_i^\top\bD}
{\sqrt{\ba_i^\top\bSigma\ba_i}},
T_{\bb}
\right)
\]
is a jointly standard Gaussian pair with correlation $\rho_i(\bb)$.
Therefore, by the definition of $B_u$,
\begin{equation}
\label{eq:gaussian-individual-failure-probability}
\Pr(\ba_i^\top\bD<0\mid T_{\bb}\geq u)
=
B_u\bigl(\rho_i(\bb)\bigr).
\end{equation}

Since
$\{\bD\notin\Hc\}
=\bigcup_{i\in[n]}\{\ba_i^\top\bD<0\}$,
inclusion of each event in the union and the union bound give
\begin{equation}
\label{eq:gaussian-individual-union-bounds}
\max_{i\in[n]}B_u\bigl(\rho_i(\bb)\bigr)
\leq
V_{0,u}(\bb)
\leq
\sum_{i=1}^n B_u\bigl(\rho_i(\bb)\bigr).
\end{equation}

It remains to combine these bounds with the maximin property.
For every $\bb\ne\bzero$,
Eq.~\eqref{eq:gaussian-core-maximin-bound} gives
$\min_i\rho_i(\bb)\leq\gamma$,
whereas
Eq.~\eqref{eq:gaussian-maximin-property} gives
$\min_i\rho_i(\bb_\star)=\gamma$.
Since $B_u$ is nonincreasing,
\[\max_i B_u\bigl(\rho_i(\bb)\bigr)
=
B_u\!\left(\min_i\rho_i(\bb)\right)
\geq B_u(\gamma)\]
for every $\bb\ne\bzero$, while
\[
\sum_{i=1}^n B_u\bigl(\rho_i(\bb_\star)\bigr)
\leq nB_u(\gamma).
\]

Together with~\eqref{eq:gaussian-individual-union-bounds}, these give
$
V_{0,u}(\bb)\geq B_u(\gamma)$, and 
$V_{0,u}(\bb_\star)\leq nB_u(\gamma)$.
Taking the infimum of the first inequality over $\bb\ne\bzero$
proves~\eqref{eq:gaussian-optimized-sandwich}.
\end{proof}


At $u=0$, central symmetry  gives coverage
$1/2$. For $\bb\in\Kc\setminus\{\bzero\}$, the inclusion
$\Hc\subseteq\{\bx:\bb^\top\bx\geq0\}$ then gives
\begin{equation}
\label{eq:gaussian-core-zero-margin-identity}
V_{0,0}(\bb)=1-2\Pr(\bD\in\Hc)\,.
\end{equation}


\subsection{Gaussian Tail Estimates and the Large-Margin Exponent}
\label{app:gaussian-core-tails}

We next record the two Gaussian-tail asymptotics used in the
large-margin and approximately rank-one analyses. For related
Gaussian tail bounds, see~\cite{savage1962mills}.

\begin{lemma}
\label{lem:gaussian-core-tail-estimates}
For fixed $0<\rho<1$, as $u\to\infty$,
\begin{equation}
\label{eq:gaussian-core-fixed-correlation-tail}
B_u(\rho)
\sim
\frac{(1-\rho^2)^{3/2}}{\sqrt{2\pi}\rho u}
\exp\!\left(
-\frac{\rho^2u^2}{2(1-\rho^2)}
\right).
\end{equation}
For fixed $u>0$, as $\rho\uparrow1$,
\begin{equation}
\label{eq:gaussian-core-high-correlation-tail}
B_u(\rho)
\sim
\frac{(1-\rho^2)^{3/2}}
{2\pi\rho u^2\overline\Phi(u)}
\exp\!\left(
-\frac{u^2}{2(1-\rho^2)}
\right).
\end{equation}
Here, $f\sim g$ means that $f/g\to1$ in the indicated limit.
\end{lemma}

The proof below in fact shows that the relative errors in
\eqref{eq:gaussian-core-fixed-correlation-tail} and
\eqref{eq:gaussian-core-high-correlation-tail} are of orders
$u^{-2}$ and $1-\rho^2$, respectively.
\begin{proof}

Integration by parts gives, for $x>0$,
\[
\overline\Phi(x)
=
\frac{\phi(x)}{x}
-
\int_x^\infty \frac{\phi(y)}{y^2}\,dy.
\]
Since $y^{-2}\leq x^{-2}$ for $y\geq x$,
\[
0\leq
\int_x^\infty \frac{\phi(y)}{y^2}\,dy
\leq
\frac{\overline\Phi(x)}{x^2}.
\]
Hence
\begin{equation}
\label{eq:gaussian-core-mills-bounds}
\frac{\phi(x)}{x(1+x^{-2})}
\leq
\overline\Phi(x)
\leq
\frac{\phi(x)}{x}.
\end{equation}


By~\eqref{eq:gaussian-core-bivariate-tail} and
$\Phi(-x)=\overline\Phi(x)$,
\[
\overline\Phi(u)B_u(\rho)
=
\int_u^\infty
\phi(z)\,
\overline\Phi\!\left(
\frac{\rho z}{\sqrt{1-\rho^2}}
\right)\,dz.
\]

Applying~\eqref{eq:gaussian-core-mills-bounds} with
$x=\rho z/\sqrt{1-\rho^2}$ and using $z\geq u$ gives
\[
\frac{\sqrt{1-\rho^2}}
{2\pi\rho\left(1+\frac{1-\rho^2}{\rho^2u^2}\right)}
\int_u^\infty
\frac{1}{z}
\exp\!\left(
-\frac{z^2}{2(1-\rho^2)}
\right)dz
\leq
\overline\Phi(u)B_u(\rho)
\]
and
\[
\overline\Phi(u)B_u(\rho)
\leq
\frac{\sqrt{1-\rho^2}}{2\pi\rho}
\int_u^\infty
\frac{1}{z}
\exp\!\left(
-\frac{z^2}{2(1-\rho^2)}
\right)dz.
\]

A further integration by parts gives
\[
\int_u^\infty
\frac{1}{z}
\exp\!\left(
-\frac{z^2}{2(1-\rho^2)}
\right)dz
=
\frac{1-\rho^2}{u^2}
\exp\!\left(
-\frac{u^2}{2(1-\rho^2)}
\right)
-
2(1-\rho^2)
\int_u^\infty
\frac{1}{z^3}
\exp\!\left(
-\frac{z^2}{2(1-\rho^2)}
\right)dz.
\]
Since $z^{-3}\leq u^{-2}z^{-1}$ for $z\geq u$,
\[
\frac{1-\rho^2}
{u^2\left(1+\frac{2(1-\rho^2)}{u^2}\right)}
\exp\!\left(
-\frac{u^2}{2(1-\rho^2)}
\right)
\leq
\int_u^\infty
\frac{1}{z}
\exp\!\left(
-\frac{z^2}{2(1-\rho^2)}
\right)dz
\]
and
\[
\int_u^\infty
\frac{1}{z}
\exp\!\left(
-\frac{z^2}{2(1-\rho^2)}
\right)dz
\leq
\frac{1-\rho^2}{u^2}
\exp\!\left(
-\frac{u^2}{2(1-\rho^2)}
\right).
\]

Combining the preceding bounds gives
\begin{equation}
\label{eq:gaussian-core-tail-ratio-bound}
\frac{1}
{\left(1+\frac{1-\rho^2}{\rho^2u^2}\right)
 \left(1+\frac{2(1-\rho^2)}{u^2}\right)}
\leq
\frac{\overline\Phi(u)B_u(\rho)}
{\displaystyle
\frac{(1-\rho^2)^{3/2}}{2\pi\rho u^2}
\exp\!\left(
-\frac{u^2}{2(1-\rho^2)}
\right)}
\leq 1.
\end{equation}

For fixed $0<\rho<1$, both factors in the left-hand denominator of
\eqref{eq:gaussian-core-tail-ratio-bound} converge to one as
$u\to\infty$. Hence
\[
\overline\Phi(u)B_u(\rho)
\sim
\frac{(1-\rho^2)^{3/2}}{2\pi\rho u^2}
\exp\!\left(
-\frac{u^2}{2(1-\rho^2)}
\right).
\]
Also,~\eqref{eq:gaussian-core-mills-bounds} gives
$\overline\Phi(u)\sim\phi(u)/u$.
Dividing and simplifying the exponent proves
\eqref{eq:gaussian-core-fixed-correlation-tail}.

For fixed $u>0$, both factors in the left-hand denominator of
\eqref{eq:gaussian-core-tail-ratio-bound} converge to one as
$\rho\uparrow1$.
Since
$\overline\Phi(u)>0$ is fixed,
\[
B_u(\rho)
\sim
\frac{(1-\rho^2)^{3/2}}
{2\pi\rho u^2\overline\Phi(u)}
\exp\!\left(
-\frac{u^2}{2(1-\rho^2)}
\right),
\]
which proves~\eqref{eq:gaussian-core-high-correlation-tail}.
\end{proof}


\thmgaussianlargemarginexponent*
\begin{proof}
For fixed $0<\gamma<1$,
\eqref{eq:gaussian-core-fixed-correlation-tail} gives
\[
-\frac{\log B_u(\gamma)}{u^2}
\longrightarrow
\frac{\gamma^2}{2(1-\gamma^2)}.
\]
By~\eqref{eq:gaussian-optimized-sandwich}, $B_u(\gamma)
\leq
\inf_{\bb\ne\bzero}V_{0,u}(\bb)
\leq
V_{0,u}(\bb_\star)
\leq
nB_u(\gamma)$. Taking the logarithms and dividing by $u^2$
gives~\eqref{eq:gaussian-large-margin-exponent}.

Since $\bb_\star\in\Kc\setminus\{\bzero\}$,
\[
B_u(\gamma)
\leq
\inf_{\bb\in\Kc\setminus\{\bzero\}}V_{0,u}(\bb)
\leq
V_{0,u}(\bb_\star)
\leq
nB_u(\gamma),
\]
so the same logarithmic rate holds under linear--monotone design.
\end{proof}

For a fixed $\bb\ne\bzero$, the failure probability $V_{0,u}(\bb)$
vanishes as $u\to\infty$ if and only if the score is positively
correlated with every comparison variable. Indeed, let
$\rho_i(\bb):=\bh_{\bb}^\top\bg_i$. If $\rho_i(\bb)>0$ for every
$i$, then each term in the upper bound of
\eqref{eq:gaussian-individual-union-bounds} tends to zero by
\eqref{eq:gaussian-core-fixed-correlation-tail} for
$\rho_i(\bb)<1$ and by $B_u(1)=0$ for $\rho_i(\bb)=1$.
Conversely, if $\rho_i(\bb)\leq0$ for some $i$, then the lower bound
in~\eqref{eq:gaussian-individual-union-bounds} and monotonicity of
$B_u$ give
\[
V_{0,u}(\bb)\geq B_u(\rho_i(\bb))\geq B_u(0)=\frac12
\]
for every $u\geq0$. Since $\rho_i(\bb)$ has the same sign as
$\ba_i^\top\bSigma\bb$, this is equivalent to
$\ba_i^\top\bSigma\bb>0$ for every $i\in[n]$.



\subsection{Finite-Margin Optimality and Its Limitations}
Theorem~\ref{thm:gaussian-large-margin-exponent} establishes the
optimal logarithmic decay rate of the failure probability as
$u\to\infty$, but does not imply that $\bb_\star$ minimizes the
failure probability at a fixed margin.
We first show that, in every rank, any score direction
outside $\Kc$ can be replaced by a linear--monotone score
with strictly smaller conditional failure probability.
We then show that $\bb_\star$ is optimal among all nonzero
score directions when $\dim\spann(\Kc)=2$, and give a
rank-three example in which it is suboptimal even among
linear--monotone scores.
Both optimality results allow a positive tolerance in the
reduced Mahalanobis distance.

Recall that, for every nonzero score direction $\bb$,
\[
T_{\bb}
:=
\frac{\bb^\top\bD}{\sqrt{\bb^\top\bSigma\bb}},
\qquad
\bh_{\bb}
:=
\frac{\bSigma^{1/2}\bb}
{\sqrt{\bb^\top\bSigma\bb}}.
\]
Thus, $T_{\bb}$ is the standardized score increment and
$\bh_{\bb}$ is the corresponding unit direction in whitened
coordinates.

For $u,\epsilon\geq0$, define the reduced Mahalanobis distance to
$\Hc$ and the corresponding conditional violation probability by
\begin{equation}
\label{eq:gaussian-mahalanobis-deviation}
\begin{aligned}
\nu_{\bSigma}(\bx)
&:=\inf_{\by\in\Hc}
\sqrt{(\bx-\by)^\top\bSigma^{-1}(\bx-\by)},\\
V_{\epsilon,u}(\bb)
&:=\Pr(\nu_{\bSigma}(\bD)>\epsilon\mid T_{\bb}\geq u).
\end{aligned}
\end{equation}
Thus, $V_{\epsilon,u}(\bb)$ is the conditional probability that
$\bD$ lies outside the $\epsilon$-neighborhood of $\Hc$ in the
reduced Mahalanobis distance.



\subsubsection{Optimality of Linear--Monotone Scores}
\label{app:gaussian-monotone-optimality}
\begin{proposition}
\label{prop:gaussian-monotone-optimality}
Suppose $\Kc$ is nonzero and pointed, and $\bSigma\succ0$.
For every $\bb\notin\Kc$, there exists
$\widetilde{\bb}\in\Kc\setminus\{\bzero\}$ such that
\begin{equation}
\label{eq:gaussian-monotone-dominance}
V_{\epsilon,u}(\widetilde{\bb})
<
V_{\epsilon,u}(\bb)
\qquad
\text{for every }u,\epsilon\geq0.
\end{equation}
Consequently, for every $u,\epsilon\geq0$, the minimum of
$V_{\epsilon,u}(\bb)$ over $\bb\ne\bzero$ is attained,
and every minimizer belongs to $\Kc$.
\end{proposition}

\begin{proof}
Fix a score direction $\bb\notin\Kc$.
We first construct a linear--monotone score direction
$\widetilde{\bb}\in\Kc\setminus\{\bzero\}$.
We then use a reflection in whitened coordinates to show
that, for every $u,\epsilon\geq0$,
\begin{equation}
\label{eq:gaussian-monotone-joint-success}
\Pr(\nu_{\bSigma}(\bD)\leq\epsilon,\,
T_{\widetilde{\bb}}\geq u)
>
\Pr(\nu_{\bSigma}(\bD)\leq\epsilon,\,
T_{\bb}\geq u).
\end{equation}
Since both scores have the same coverage
$\overline\Phi(u)$,
\eqref{eq:gaussian-monotone-joint-success} implies
\eqref{eq:gaussian-monotone-dominance}.

We work in whitened coordinates, where reflections
preserve Gaussian measure.
Let $\widehat{\bD}:=\bSigma^{-1/2}\bD\sim\Nc(\bzero,\bI_t)$,
$\widehat{\Kc}:=\bSigma^{1/2}\Kc$, and
$\widehat{\Hc}:=\bSigma^{-1/2}\Hc=\widehat{\Kc}^*$.
Since
$\nu_{\bSigma}(\bD)=\dist_2(\widehat{\bD},\widehat{\Hc})$,
the event $\nu_{\bSigma}(\bD)\leq\epsilon$ is equivalent to
$\widehat{\bD}\in\widehat{\Ac}_\epsilon$, where
\[
\widehat{\Ac}_\epsilon
:=\widehat{\Hc}+\epsilon\Bb_2^t.
\]
The key property of this acceptance set is that
adding any vector in $\widehat{\Hc}$ to an acceptable
movement preserves its acceptability:
\begin{equation}
\label{eq:gaussian-acceptance-closure}
\widehat{\Ac}_\epsilon+\widehat{\Hc}
\subseteq\widehat{\Ac}_\epsilon.
\end{equation}

\paragraph{Construction of a linear--monotone score.}
Write $\bh:=\bh_{\bb}$.
Then $\bh\notin\widehat{\Kc}$.
We seek a unit vector $\bk\in\widehat{\Kc}$ such that
$\bk-\bh\in\interior(\widehat{\Hc})$.
The first condition ensures that the new score is
linear--monotone.
The second ensures that the reflection exchanging
$\bh$ and $\bk$ moves each point satisfying only the
original score criterion along a direction in
$\widehat{\Hc}$, as we show below.

We first project $\bh$ onto $\widehat{\Kc}$ and then
adjust the projection to obtain a unit vector with
the desired properties.
Let $\bp:=\proj_{\widehat{\Kc}}\bh$.
The projection inequality gives
\[
(\bp-\bh)^\top(\bx-\bp)\geq0
\qquad\text{for every }\bx\in\widehat{\Kc}.
\]
Taking $\bx=\bzero$ and $\bx=2\bp$ yields
$(\bp-\bh)^\top\bp=0$.
Thus, $(\bp-\bh)^\top\bx\geq0$ for every
$\bx\in\widehat{\Kc}$, so $\bp-\bh\in\widehat{\Hc}$.
Moreover, since $\bh\notin\widehat{\Kc}$,
$\|\bp\|_2^2
=\|\bh\|_2^2-\|\bh-\bp\|_2^2<1$.
Thus, $\bp\in\widehat{\Kc}$ and
$\bp-\bh\in\widehat{\Hc}$, but $\|\bp\|_2<1$.
To obtain a unit vector while ensuring that the
difference from $\bh$ lies in the interior of
$\widehat{\Hc}$, we add a positive multiple of a
vector in $\widehat{\Kc}\cap\interior(\widehat{\Hc})$.

The maximin-correlation direction $\bh_{\bb_\star}$
provides such a vector.
Indeed, $\bb_\star\in\Kc$ and,
by~\eqref{eq:gaussian-maximin-property},
$\bh_{\bb_\star}^\top\bg_i\geq\gamma>0$
for every $i\in[n]$.
Since $\widehat{\Kc}=\cone(\bg_1,\ldots,\bg_n)$,
it follows that
\[
\bh_{\bb_\star}\in
\widehat{\Kc}\cap\interior(\widehat{\Hc}).
\]
By continuity, there exists $a>0$ such that
$\bk:=\bp+a\bh_{\bb_\star}$ has unit norm.
Thus, $\bk\in\widehat{\Kc}$ and
\begin{equation}
\label{eq:gaussian-monotone-displacement}
\bk-\bh
=(\bp-\bh)+a\bh_{\bb_\star}
\in\interior(\widehat{\Hc}).
\end{equation}
Set $\widetilde{\bb}:=\bSigma^{-1/2}\bk$.
Then $\widetilde{\bb}\in\Kc\setminus\{\bzero\}$
and $\bh_{\widetilde{\bb}}=\bk$.

\paragraph{Comparison of the two score criteria.}
Fix $u,\epsilon\geq0$ and let
\[
E_{\bh}:=\{\bx:\bh^\top\bx\geq u\},
\qquad
E_{\bk}:=\{\bx:\bk^\top\bx\geq u\}.
\]
Since $T_{\bb}=\bh^\top\widehat{\bD}$ and
$T_{\widetilde{\bb}}=\bk^\top\widehat{\bD}$,
\eqref{eq:gaussian-monotone-joint-success} is equivalent to
\[
\Pr(\widehat{\bD}\in\widehat{\Ac}_\epsilon\cap E_{\bk})
>
\Pr(\widehat{\bD}\in\widehat{\Ac}_\epsilon\cap E_{\bh}).
\]
Removing the common region
$\widehat{\Ac}_\epsilon\cap E_{\bh}\cap E_{\bk}$
from both events, it suffices to show that
\begin{equation}
\label{eq:gaussian-monotone-event-difference}
\Pr(\widehat{\bD}\in\widehat{\Ac}_\epsilon
\cap(E_{\bk}\setminus E_{\bh}))
>
\Pr(\widehat{\bD}\in\widehat{\Ac}_\epsilon
\cap(E_{\bh}\setminus E_{\bk})).
\end{equation}

We first establish the non-strict inequality
in~\eqref{eq:gaussian-monotone-event-difference} by mapping
$\widehat{\Ac}_\epsilon\cap(E_{\bh}\setminus E_{\bk})$
into $\widehat{\Ac}_\epsilon\cap(E_{\bk}\setminus E_{\bh})$
by a reflection.
Since reflections preserve standard Gaussian measure,
the image has the same Gaussian measure as the original
region.

To exchange the two score criteria, we reflect across
the hyperplane orthogonal to $\bk-\bh$.
Let
\[
\bd:=\frac{\bk-\bh}{\|\bk-\bh\|_2},
\qquad
\bJ:=\bI_t-2\bd\bd^\top.
\]
Since $\bh$ and $\bk$ are unit vectors, $\bJ$ exchanges
$\bh$ and $\bk$.
Hence it maps $E_{\bh}\setminus E_{\bk}$ bijectively
onto $E_{\bk}\setminus E_{\bh}$.

We now use the condition
$\bk-\bh\in\interior(\widehat{\Hc})$
established in~\eqref{eq:gaussian-monotone-displacement}.
For every $\bx\in E_{\bh}\setminus E_{\bk}$,
we have $\bk^\top\bx<u\leq\bh^\top\bx$, so
$\bd^\top\bx<0$.
Thus, the reflection moves $\bx$ by a positive
multiple of $\bd\in\widehat{\Hc}$:
\[
\bJ\bx-\bx=-2(\bd^\top\bx)\bd\in\widehat{\Hc}.
\]
By~\eqref{eq:gaussian-acceptance-closure},
the reflection preserves acceptability for every
$\bx\in E_{\bh}\setminus E_{\bk}$.
We have therefore established the inclusion
\begin{equation}
\label{eq:gaussian-reflection-inclusion}
\bJ\bigl(\widehat{\Ac}_\epsilon
\cap(E_{\bh}\setminus E_{\bk})\bigr)
\subseteq
\widehat{\Ac}_\epsilon
\cap(E_{\bk}\setminus E_{\bh}).
\end{equation}
Taking Gaussian measures on both sides gives the
non-strict inequality
in~\eqref{eq:gaussian-monotone-event-difference}.

\paragraph{Strict improvement.}
To establish the strict inequality
in~\eqref{eq:gaussian-monotone-event-difference},
it remains to show that the right-hand side
of~\eqref{eq:gaussian-reflection-inclusion}
contains a set of positive Gaussian measure
that is disjoint from the left-hand side.
Since $\bJ^{-1}=\bJ$, it suffices to find a set of
positive Gaussian measure in
$\widehat{\Ac}_\epsilon\cap(E_{\bk}\setminus E_{\bh})$
whose reflection lies outside $\widehat{\Ac}_\epsilon$.

We show that a sufficiently small neighborhood of
$r\bd$ has this property for all sufficiently large $r$.
Since $\bh$ and $\bk$ are unit vectors,
$\bk^\top\bd=-\bh^\top\bd=\|\bk-\bh\|_2/2>0$.
Hence, for sufficiently large $r$, the point $r\bd$
lies in the interior of $E_{\bk}\setminus E_{\bh}$.
Moreover, since $\bd\in\interior(\widehat{\Hc})$,
$r\bd$ lies in the interior of $\widehat{\Ac}_\epsilon$
for every $r>0$.

Its reflection $\bJ(r\bd)=-r\bd$, however, lies
outside $\widehat{\Ac}_\epsilon$ for sufficiently large
$r$, since $-\bd\notin\widehat{\Hc}$ and
\[
\dist_2(-r\bd,\widehat{\Hc})
=r\dist_2(-\bd,\widehat{\Hc})\to\infty
\qquad\text{as }r\to\infty.
\]
These properties persist in a neighborhood of $r\bd$,
which has positive Gaussian measure.
This proves~\eqref{eq:gaussian-monotone-event-difference}
and hence~\eqref{eq:gaussian-monotone-joint-success}.
Dividing by the common coverage $\overline\Phi(u)$ and
taking complements gives~\eqref{eq:gaussian-monotone-dominance}.

Finally, for fixed $u,\epsilon\geq0$, the conditional
violation probability is continuous in the whitened unit
score direction by dominated convergence, since Gaussian
hyperplanes have probability zero.
Compactness of the unit sphere therefore guarantees a
minimizer, and~\eqref{eq:gaussian-monotone-dominance}
implies that every minimizer belongs to $\Kc$.
\end{proof}


\subsubsection{Rank-Two Optimality}
\label{app:gaussian-rank-two-proof}
The condition $\dim\spann(\Kc)=2$ means that all comparison
constraints depend only on the projection onto the two-dimensional
subspace $\spann(\Kc)$; directions in $\spann(\Kc)^\perp$ are neutral
to every comparison.

\begin{theorem}
\label{thm:gaussian-rank-two-optimality}
Suppose $\Kc$ is pointed with $\dim\spann(\Kc)=2$ and
$\bSigma\succ0$. Then, for every $u,\epsilon\geq0$ and every
$\bb\ne\bzero$,
\begin{equation}
\label{eq:gaussian-rank-two-dominance}
V_{\epsilon,u}(\bb_\star)\leq V_{\epsilon,u}(\bb),
\qquad
V_{0,u}(\bb_\star)=2B_u(\gamma).
\end{equation}
\end{theorem}


\begin{proof}
By Proposition~\ref{prop:gaussian-monotone-optimality},
every minimizer of $V_{\epsilon,u}(\bb)$ belongs to
$\Kc$. Hence, it suffices to establish the inequality
in~\eqref{eq:gaussian-rank-two-dominance} for
$\bb\in\spann(\Kc)\setminus\{\bzero\}$.

The proof now reduces to planar geometry.
After whitening and restricting to the two-dimensional
span of the whitened generators, we first characterize
the event $\nu_{\bSigma}(\bD)\leq\epsilon$.
The two extreme rays of the whitened cone determine
a dual wedge centered on the maximin direction
$\bh_{\bb_\star}$.
On each circle centered at the origin, the
$\epsilon$-neighborhood of this wedge determines an arc
centered at $\bh_{\bb_\star}$.
We then characterize the score event $T_{\bb}\geq u$
on the same circle, which determines an arc centered
at $\bh_{\bb}$.
We show that the overlap of the two arcs is maximized
when $\bb=\bb_\star$.

Let
$\widehat{\bD}:=\bSigma^{-1/2}\bD$,
$\widehat\Kc:=\bSigma^{1/2}\Kc$, and
$\Ec:=\spann(\widehat\Kc)$, and let
$\widehat{\bD}_{\Ec}:=\proj_{\Ec}\widehat{\bD}$.
Since $\bD\sim\Nc(\bzero,\bSigma)$,
$\widehat{\bD}\sim\Nc(\bzero,\bI_t)$. Moreover,
$\dim(\Ec)=2$, so $\widehat{\bD}_{\Ec}$ is a standard
two-dimensional Gaussian vector on $\Ec$.

Let
\[
\Wc
:=
\widehat\Kc^*\cap\Ec
=
(\bSigma^{-1/2}\Hc)\cap\Ec,
\]
where the second equality follows from
$\widehat\Kc^*=\bSigma^{-1/2}\Hc$.
Thus, $\Wc$ is the two-dimensional component of the whitened
acceptance cone $\bSigma^{-1/2}\Hc$.
By Lemma~\ref{lem:lineality_dual_orthogonal} and
Proposition~\ref{prop:decomposition_cone},
\[
\bSigma^{-1/2}\Hc
=
\widehat\Kc^*
=
\Wc\oplus\Ec^\perp.
\]
Consequently,
\[
\nu_{\bSigma}(\bD)
=
\dist_2(\widehat{\bD},\bSigma^{-1/2}\Hc)
=
\dist_2(\widehat{\bD}_{\Ec},\Wc).
\]

Since $\widehat\Kc=\cone(\bg_1,\ldots,\bg_n)$ is finitely generated
and pointed, each extreme ray is generated by some member of the
normalized generator list. Because $\dim\spann(\widehat\Kc)=2$,
$\widehat\Kc$ has exactly two extreme rays.
Relabel the generators so that
$\bg_1$ and $\bg_2$ generate these rays, and let
$2\alpha\in(0,\pi)$ denote the angle between them, so that
$\bg_1^\top\bg_2=\cos(2\alpha)$. Then
$\widehat\Kc=\cone(\bg_1,\bg_2)$, and every $\bg_i$ lies between
$\bg_1$ and $\bg_2$.

For every unit vector $\bh$,
\[
\min_i\bh^\top\bg_i
\leq
\frac{1}{2}\bh^\top(\bg_1+\bg_2)
\leq
\frac{1}{2}\|\bg_1+\bg_2\|_2
=
\cos\alpha.
\]
On the other hand, for
$\bh_0:=(\bg_1+\bg_2)/(2\cos\alpha)$,
every $\bg_i$ forms an angle at most $\alpha$ with $\bh_0$, and hence
$\bh_0^\top\bg_i\geq\cos\alpha$.
Therefore the maximin value in
\eqref{eq:gaussian-maximin-property} is $\cos\alpha$.
Equality in the upper bound above requires
$\bh=\bh_0$, so
\[
\bh_{\bb_\star}
=
\frac{\bg_1+\bg_2}{2\cos\alpha},
\qquad
\gamma=\cos\alpha.
\]


Since
$\Wc=\{\bx\in\Ec:\bg_1^\top\bx\geq0,\,
\bg_2^\top\bx\geq0\}$, its two boundary rays are orthogonal to
$\bg_1$ and $\bg_2$, respectively. Thus $\Wc$ has the same angular
bisector $\bh_{\bb_\star}$ and half-angle
$\beta:=\pi/2-\alpha$. Equivalently,
\[
\Wc
=
\{\bx\in\Ec:
\bh_{\bb_\star}^{\top}\bx
\geq
\|\bx\|_2\cos\beta\}.
\]

Since $\widehat{\bD}_{\Ec}$ is a standard two-dimensional Gaussian
vector on $\Ec$, write
$\widehat{\bD}_{\Ec}=R\bU$, where
$R=\|\widehat{\bD}_{\Ec}\|_2$ and $\bU$ is uniform on the unit
circle in $\Ec$ and independent of $R$.

\paragraph{Mahalanobis tolerance event.}
Conditional on $R=s>0$, let
$\vartheta_\star:=\angle(\bU,\bh_{\bb_\star})\in[0,\pi]$.
Then $\nu_{\bSigma}(\bD)\leq\epsilon$ is equivalent to
$\dist_2(s\bU,\Wc)\leq\epsilon$.
If $s\leq\epsilon$, this holds for every $\bU$, since
$\dist_2(s\bU,\Wc)\leq\|s\bU\|_2=s\leq\epsilon$.
Suppose $s>\epsilon$. Since $\Wc$ is the wedge of half-angle
$\beta$ centered at $\bh_{\bb_\star}$,
$\vartheta_\star\leq\beta$ implies $s\bU\in\Wc$.
For $\vartheta_\star>\beta$,
$\dist_2(s\bU,\Wc)=s\sin(\vartheta_\star-\beta)$ if
$\vartheta_\star-\beta\leq\pi/2$, and equals $s$ otherwise.
Thus, for $s>\epsilon$, the tolerance event on the circle of radius
$s$ is an arc centered at $\bh_{\bb_\star}$ with half-angle
$\beta+\arcsin(\epsilon/s)$; for $s\leq\epsilon$, it is the entire
circle.

Combining the two cases,
\[
\dist_2(s\bU,\Wc)\leq\epsilon
\quad\Longleftrightarrow\quad
s\leq\epsilon
\quad\text{or}\quad
\left[
s>\epsilon
\ \text{and}
\vartheta_\star\leq\beta+\arcsin(\epsilon/s)
\right].
\]

\paragraph{Score event $T_{\bb}\geq u$.}
Since
$\Ec=\bSigma^{1/2}\spann(\Kc)$, every
$\bb\in\spann(\Kc)\setminus\{\bzero\}$ satisfies
$\bh_{\bb}\in\Ec$. Therefore,
$T_{\bb}=\bh_{\bb}^{\top}\widehat{\bD}_{\Ec}$.
Conditional on $R=s>0$, let
$\vartheta_{\bb}:=\angle(\bU,\bh_{\bb})\in[0,\pi]$.
Then $T_{\bb}=s\cos\vartheta_{\bb}$.
Thus, if $s<u$, the score event $T_{\bb}\geq u$ is empty,
whereas for $s\geq u$ it is an arc on the circle of radius $s$
centered at $\bh_{\bb}$ with half-angle $\arccos(u/s)$.
Combining the two cases,
\[
T_{\bb}\geq u
\quad\Longleftrightarrow\quad
s\geq u
\quad\text{and}\quad
\vartheta_{\bb}\leq\arccos(u/s).
\]


\begin{figure}[t]
\centering

\definecolor{wedgeblue}{RGB}{65,100,175}
\definecolor{epsgreen}{RGB}{0,145,120}
\definecolor{scoreorange}{RGB}{225,125,30}

\begin{tikzpicture}[
    >=Latex,
    line cap=round,
    line join=round,
    font=\small,
    scale=1.12
]

\def\R{3.1}
\def\betaang{30}
\def\thetaang{50}

\def\epsdist{0.55}

\def\scorehalf{44}

\def\tolfar{8.0}
\def\linelen{5.5}

\pgfmathsetmacro{\scoreoffset}{\R*cos(\scorehalf)}
\pgfmathsetmacro{\epsang}{asin(\epsdist/\R)}
\pgfmathsetmacro{\tolhalf}{\betaang+\epsang}
\pgfmathsetmacro{\scorelo}{\thetaang-\scorehalf}
\pgfmathsetmacro{\scorehi}{\thetaang+\scorehalf}

\pgfmathsetmacro{\tolradius}{\R-0.07}
\pgfmathsetmacro{\scoreradius}{\R+0.07}

\coordinate (O) at (0,0);


\coordinate (Eup) at
({
 -\epsdist*sin(\betaang)
},
{
  \epsdist*cos(\betaang)
});

\coordinate (Edown) at
({
 -\epsdist*sin(\betaang)
},
{
 -\epsdist*cos(\betaang)
});

\coordinate (Fup) at
({
 -\epsdist*sin(\betaang)
 + \tolfar*cos(\betaang)
},
{
  \epsdist*cos(\betaang)
 + \tolfar*sin(\betaang)
});

\coordinate (Fdown) at
({
 -\epsdist*sin(\betaang)
 + \tolfar*cos(\betaang)
},
{
 -\epsdist*cos(\betaang)
 - \tolfar*sin(\betaang)
});


\coordinate (P1) at
({
 \scoreoffset*cos(\thetaang)
 - \linelen*sin(\thetaang)
},
{
 \scoreoffset*sin(\thetaang)
 + \linelen*cos(\thetaang)
});

\coordinate (P2) at
({
 \scoreoffset*cos(\thetaang)
 + \linelen*sin(\thetaang)
},
{
 \scoreoffset*sin(\thetaang)
 - \linelen*cos(\thetaang)
});

\coordinate (Q1) at
({
 \scoreoffset*cos(\thetaang)
 - \linelen*sin(\thetaang)
 + 8*cos(\thetaang)
},
{
 \scoreoffset*sin(\thetaang)
 + \linelen*cos(\thetaang)
 + 8*sin(\thetaang)
});

\coordinate (Q2) at
({
 \scoreoffset*cos(\thetaang)
 + \linelen*sin(\thetaang)
 + 8*cos(\thetaang)
},
{
 \scoreoffset*sin(\thetaang)
 - \linelen*cos(\thetaang)
 + 8*sin(\thetaang)
});


\begin{scope}
\clip (-4.0,-3.7) rectangle (4.8,3.8);

\path[
    fill=epsgreen!15,
    draw=epsgreen!70!black,
    line width=0.9pt
]
(Fup)
--
(Eup)
arc[
    start angle={90+\betaang},
    end angle={270-\betaang},
    radius=\epsdist
]
--
(Fdown)
-- cycle;

\path[
    fill=wedgeblue!18
]
(O)
--
({-\betaang}:8)
arc[
    start angle=-\betaang,
    end angle=\betaang,
    radius=8
]
-- cycle;

\path[
    fill=scoreorange!14,
    fill opacity=0.72
]
(P1)--(P2)--(Q2)--(Q1)--cycle;

\end{scope}

\draw[
    black,
    line width=0.9pt
]
(O) circle[radius=\R];

\draw[
    black!45,
    dashed,
    line width=0.7pt
]
(O)--({145}:\R);

\node[
    black!55
] at (-1.05,1.30)
{$R=s$};


\draw[
    epsgreen!90!black,
    line width=2.8pt
]
({-\tolhalf}:\tolradius)
arc[
    start angle=-\tolhalf,
    end angle=\tolhalf,
    radius=\tolradius
];

\draw[
    scoreorange!90!black,
    line width=2.8pt
]
({\scorelo}:\scoreradius)
arc[
    start angle=\scorelo,
    end angle=\scorehi,
    radius=\scoreradius
];

\draw[
    wedgeblue,
    line width=1.3pt
]
(O)--({\betaang}:4.15);

\draw[
    wedgeblue,
    line width=1.3pt
]
(O)--({-\betaang}:4.15);

\draw[
    ->,
    wedgeblue!90!black,
    line width=1.45pt
]
(O)--(1.72,0)
node[right=2pt]
{$\bh_{\bb_\star}$};

\def\tmark{1.55}

\coordinate (B) at
({
 \tmark*cos(-\betaang)
},
{
 \tmark*sin(-\betaang)
});

\coordinate (Beps) at
({
 \tmark*cos(-\betaang)
 - \epsdist*sin(\betaang)
},
{
 \tmark*sin(-\betaang)
 - \epsdist*cos(\betaang)
});

\draw[
    <->,
    epsgreen!85!black,
    line width=0.8pt
]
(B)--(Beps)
node[
    midway,
    below right=-1pt
]
{$\epsilon$};

\draw[
    ->,
    scoreorange!90!black,
    line width=1.45pt
]
(O)--
({
 1.88*cos(\thetaang)
},
{
 1.88*sin(\thetaang)
})
node[
    above =-3 pt
]
{$\bh_{\bb}$};

\draw[
    scoreorange!90!black,
    line width=1.2pt
]
(P1)--(P2);

\fill (O) circle[radius=1.7pt];


\begin{scope}[shift={(-6.25,0.80)}]

\path[
    fill=wedgeblue!18,
    draw=wedgeblue,
    line width=0.7pt
]
(0,0) rectangle (0.38,0.25);

\node[
    anchor=west
] at (0.50,0.125)
{$\Wc$};

\path[
    fill=epsgreen!15,
    draw=epsgreen!70!black,
    line width=0.7pt
]
(0,-0.65) rectangle (0.38,-0.40);

\node[
    anchor=west
] at (0.50,-0.525)
{$\nu_{\bSigma}(\bD)\leq\epsilon$};

\path[
    fill=scoreorange!14,
    draw=scoreorange!90!black,
    line width=0.7pt
]
(0,-1.30) rectangle (0.38,-1.05);

\node[
    anchor=west
] at (0.50,-1.175)
{$T_{\bb}\geq u$};

\end{scope}

\end{tikzpicture}

\caption{
Planar geometry used in the proof of Theorem~\ref{thm:gaussian-rank-two-optimality}.
The circle $R=s> \epsilon$ is a fixed-radius cross-section of the two event
regions. The emphasized teal and orange curves show the corresponding
arcs on this circle.
}
\label{fig:gaussian-rank-two-geometry}
\end{figure}
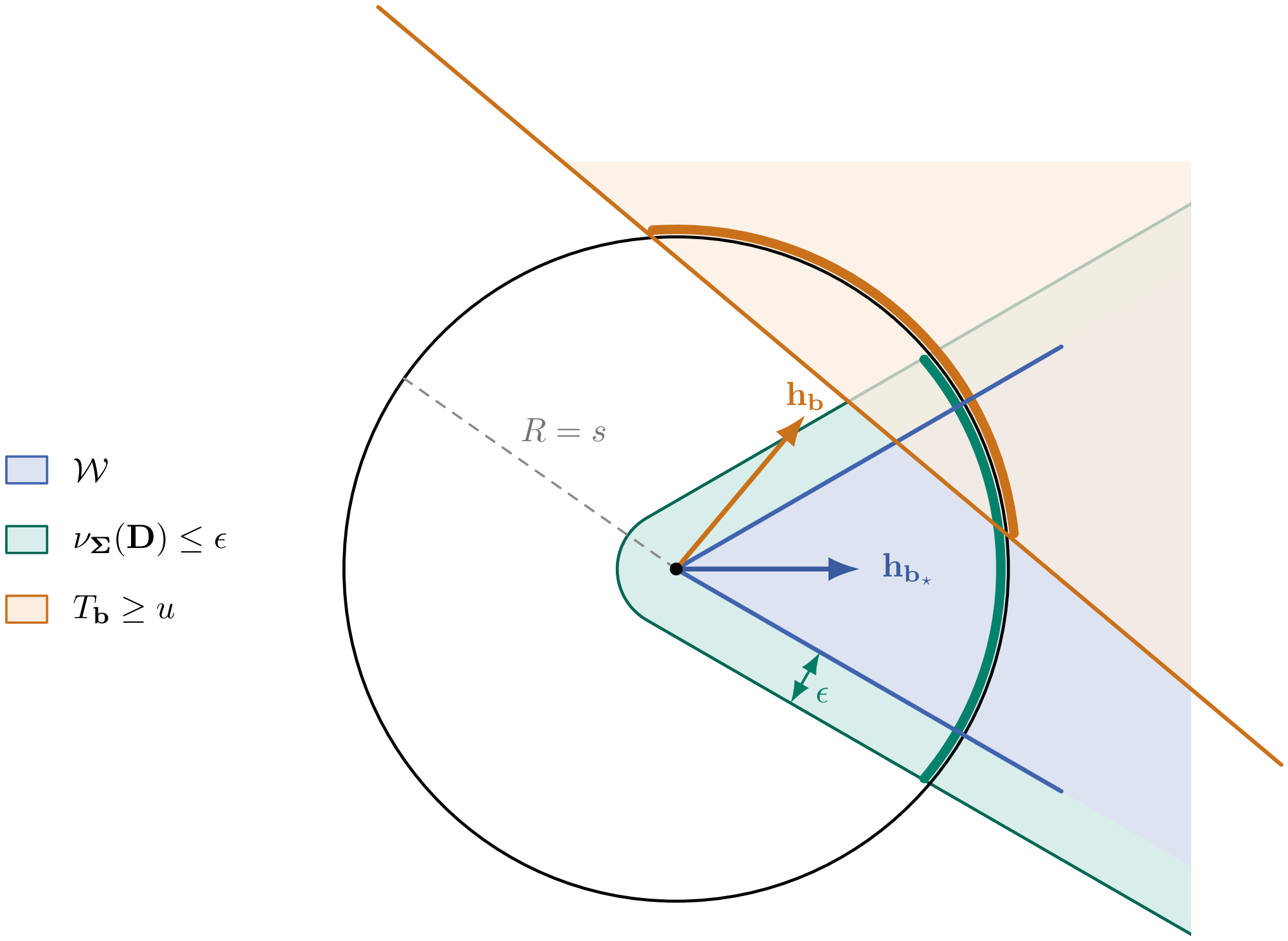


\paragraph{Comparison of the two events.}
Fix $s>0$. Conditional on $R=s$, the lengths of both arcs are
independent of $\bb$, and their intersection has length at most the
length of the shorter arc. For $\bb=\bb_\star$, this upper bound is
attained: if both events are proper arcs, they have the same center
and one contains the other; the empty and full-circle cases are
immediate.
Hence $\bb_\star$
maximizes the intersection probability conditional on $R=s$.
Integrating over $R$ gives
\[
\Pr\bigl(
\nu_{\bSigma}(\bD)\leq\epsilon,\,
T_{\bb_\star}\geq u
\bigr)
\geq
\Pr\bigl(
\nu_{\bSigma}(\bD)\leq\epsilon,\,
T_{\bb}\geq u
\bigr).
\]
Finally, $\Pr(T_{\bb}\geq u)=\overline\Phi(u)$ for every
$\bb\ne\bzero$. Dividing by this common coverage and taking
complements yields
\[
V_{\epsilon,u}(\bb_\star)
\leq
V_{\epsilon,u}(\bb).
\]

\paragraph{Exact failure probability.}
It remains to evaluate $V_{0,u}(\bb_\star)$. Since $\bg_1$ and
$\bg_2$ generate $\widehat\Kc$, conditional on
$T_{\bb_\star}\geq u$ the failure event $\bD\notin\Hc$ is
\[
\{\bg_1^\top\widehat{\bD}_{\Ec}<0\}
\;\cup\;
\{\bg_2^\top\widehat{\bD}_{\Ec}<0\}.
\]
On the event $T_{\bb_\star}\geq u$, these two failure events are
disjoint. Indeed, if both inequalities held, then
$\bh_{\bb_\star}=(\bg_1+\bg_2)/(2\cos\alpha)$ would give
$T_{\bb_\star}
=\bh_{\bb_\star}^\top\widehat{\bD}_{\Ec}<0$, contradicting
$T_{\bb_\star}\geq u\geq0$.

Moreover, since $\bg_i\in\Ec$,
\[
\bg_i^\top\widehat{\bD}_{\Ec}
=
\bg_i^\top\widehat{\bD}
=
\frac{\ba_i^\top\bD}
{\sqrt{\ba_i^\top\bSigma\ba_i}},
\qquad i=1,2.
\]
Also,
$\bg_i^\top\bh_{\bb_\star}=\gamma$ for $i=1,2$.
Therefore, applying
\eqref{eq:gaussian-individual-failure-probability} with
$\bb=\bb_\star$ gives
\[
\Pr\!\left(
\bg_i^\top\widehat{\bD}_{\Ec}<0
\mid T_{\bb_\star}\geq u
\right)
=
B_u(\gamma),
\qquad i=1,2.
\]
Therefore,
\[
V_{0,u}(\bb_\star)=2B_u(\gamma),
\]
which completes the proof.
\end{proof}

\subsubsection{Rank-Three Limitations}
\label{app:gaussian-rank-three-proof}

The rank-two optimality result does not extend to
$\dim\spann(\Kc)\geq3$ in general. We give an example with a pointed
cone $\Kc$ satisfying $\dim\spann(\Kc)=3$ in which, for every fixed
$u>0$, there exists $\bb\in\Kc$ such that
$V_{0,u}(\bb)<V_{0,u}(\bb_\star)$.
For the same example, at $u=0$, for every $\epsilon>0$ there exists
$\bb\in\Kc$ such that
$V_{\epsilon,0}(\bb)<V_{\epsilon,0}(\bb_\star)$.

\begin{example}
\label{ex:gaussian-rank-three-limitation}
Let $\bD=(X,Y,Z)^\top\sim\Nc(\bzero,\bI_3)$, and let
\begin{equation}
\label{eq:gaussian-rank-three-cone}
\Hc
=
\{(x,y,z):x\geq|y|,\ 2x+z\geq0\}.
\end{equation}
Equivalently,
\[
\Kc
=
\cone\!\left\{
(1,1,0)^\top,\,
(1,-1,0)^\top,\,
(2,0,1)^\top
\right\}.
\]
For $\theta\geq0$, define the unit score direction
$\bb_\theta:=(\cos\theta,0,\sin\theta)^\top$.
\end{example}

Since $\bSigma=\bI_3$ in this example,
$\bh_{\bb}=\bb/\lVert\bb\rVert_2$ for every $\bb\ne\bzero$.
In particular, $\bh_{\bb_\theta}=\bb_\theta$ and
$T_{\bb_\theta}=\bb_\theta^\top\bD$.



\begin{lemma}
\label{lem:gaussian-rank-three-exact-limitation}
For Example~\ref{ex:gaussian-rank-three-limitation},
$\Kc$ is pointed with $\dim\spann(\Kc)=3$,
$\gamma=1/\sqrt2$, and $\bb_\star=\gamma \be_1$.
Moreover, $\bb_\theta\in\Kc$ for
$0\leq\theta\leq\arctan(1/2)$. For every fixed $u>0$,
\[
\left.
\frac{d}{d\theta}
\Pr\!\left(\bD\in\Hc,\ T_{\bb_\theta}\geq u\right)
\right|_{\theta=0}
>0,
\]
and consequently
$V_{0,u}(\bb_\theta)<V_{0,u}(\bb_\star)$
for all sufficiently small $\theta>0$.
\end{lemma}
\begin{proof}

\emph{Geometry and maximin score.}
The three generators of $\Kc$ are linearly independent, so
$\dim\spann(\Kc)=3$ and $\Kc$ is pointed. Their normalized versions are
\[
\bg_1=\frac{1}{\sqrt2}(1,1,0)^\top,\qquad
\bg_2=\frac{1}{\sqrt2}(1,-1,0)^\top,\qquad
\bg_3=\frac{1}{\sqrt5}(2,0,1)^\top.
\]
For every convex combination
$\sum_{i=1}^3\lambda_i\bg_i$, its first coordinate is
\[
\frac{\lambda_1+\lambda_2}{\sqrt2}
+\frac{2\lambda_3}{\sqrt5}
\geq \frac{1}{\sqrt2},
\]
and hence $\|\sum_{i=1}^3\lambda_i\bg_i\|_2\geq 1/\sqrt2$.
On the other hand,
$(\bg_1+\bg_2)/2=\be_1/\sqrt2$, so this lower bound is attained.
Therefore,
$\gamma=1/\sqrt2$ and $\bw=\be_1/\sqrt2$.
Since $\bSigma=\bI_3$, it follows that
$\bb_\star=\bw=\gamma\be_1$ and $T_{\bb_\star}=X$.


\medskip
\noindent\emph{Feasible perturbation.}
Since
$\be_1=\frac12(1,1,0)^\top+\frac12(1,-1,0)^\top\in\Kc$, we can write
\[
\bb_\theta
=
(\cos\theta-2\sin\theta)\be_1
+\sin\theta(2,0,1)^\top.
\]
For $0\leq\theta\leq\arctan(1/2)$, both coefficients are
nonnegative, and hence $\bb_\theta\in\Kc$.
Moreover, $\bb_0=\be_1$, while
$\bb_\star=\gamma\be_1$. Since the standardized score is invariant
under positive rescaling,
$T_{\bb_0}=T_{\bb_\star}=X$.
Finally, $\lVert\bb_\theta\rVert_2=1$ and $\bSigma=\bI_3$, so
$T_{\bb_\theta}=\bb_\theta^\top\bD$ and
$\Pr(T_{\bb_\theta}\geq u)=\overline\Phi(u)$ for every $\theta$.


\medskip
\noindent\emph{Finite-margin improvement.}
Fix $u>0$ and define
$P_u(\theta):=\Pr(\bD\in\Hc,\ T_{\bb_\theta}\geq u)$.
By the definition of $\Hc$,
\[
\bD=(X,Y,Z)^\top\in\Hc
\quad\Longleftrightarrow\quad
X\geq |Y|
\ \text{ and }
X\geq -Z/2,
\]
or equivalently
$X\geq \max\{|Y|,-Z/2\}$.

Also, since
$T_{\bb_\theta}=\bb_\theta^\top\bD
=\cos\theta\,X+\sin\theta\,Z$,
for $|\theta|<\pi/2$ we have
\[
T_{\bb_\theta}\geq u
\quad\Longleftrightarrow\quad
X\geq u\sec\theta-Z\tan\theta.
\]
Hence, conditional on $(Y,Z)$, both events impose lower bounds on
$X$, and their intersection is
\[
X\geq
\max\{|Y|,-Z/2,u\sec\theta-Z\tan\theta\}.
\]
Since $X$ is standard normal and independent of $(Y,Z)$,
\begin{align}
\label{eq:gaussian-rank-three-joint-success}
P_u(\theta)
=
\mathbb E\,\overline\Phi\!\left(
\max\{|Y|,-Z/2,u\sec\theta-Z\tan\theta\}
\right).    
\end{align}


We first compute the derivative of the integrand in
Eq.~\eqref{eq:gaussian-rank-three-joint-success} at $\theta=0$.
We claim that, almost surely in $(Y,Z)$,
\begin{equation}
\label{eq:gaussian-rank-three-pointwise-derivative}
\left.
\frac{d}{d\theta}
\overline\Phi\!\left(
\max\{|Y|,-Z/2,u\sec\theta-Z\tan\theta\}
\right)
\right|_{\theta=0}
=
Z\phi(u)\,
\mathbf1_{\{|Y|<u,\ Z>-2u\}}.
\end{equation}

At $\theta=0$, the third term in the maximum $u\sec\theta-Z\tan\theta = u$.
The event
$\max\{|Y|,-Z/2\}=u$ has probability zero. Outside this null event,
either $\max\{|Y|,-Z/2\}<u$ or
$\max\{|Y|,-Z/2\}>u$.

If $\max\{|Y|,-Z/2\}<u$,  the third term $u\sec\theta-Z\tan\theta$ is strictly largest at
$\theta=0$, and therefore remains largest for all sufficiently small
$\theta$. Hence
\[
\left.
\frac{d}{d\theta}
\overline\Phi\!\left(
u\sec\theta-Z\tan\theta
\right)
\right|_{\theta=0}
=
Z\phi(u).
\]
If $\max\{|Y|,-Z/2\}>u$, one of the first two terms $|Y|$ and $-Z/2$ remains strictly
larger than the third term $u\sec\theta-Z\tan\theta$ in a neighborhood of $\theta=0$, so the
integrand is locally constant. This proves
Eq.~\eqref{eq:gaussian-rank-three-pointwise-derivative} almost surely.

It remains to justify differentiating
Eq.~\eqref{eq:gaussian-rank-three-joint-success} under the
expectation. We do this by dominated convergence. Together with
Eq.~\eqref{eq:gaussian-rank-three-pointwise-derivative}, this will
give
\begin{equation}
\label{eq:gaussian-rank-three-positive-derivative}
P_u'(0)
=
\phi(u)\mathbb E\!\left[
Z\,\mathbf1_{\{|Y|<u,\ Z>-2u\}}
\right].
\end{equation}

Fix $0<\theta_0<\pi/2$. For $0<|\theta|\leq\theta_0$,
\[
\left|
\frac{u\sec\theta-Z\tan\theta-u}{\theta}
\right|
\leq
u\frac{|\sec\theta-1|}{|\theta|}
+
|Z|\frac{|\tan\theta|}{|\theta|}
\leq
C_{\theta_0}(u+|Z|),
\]
for some finite constant $C_{\theta_0}$ independent of $\theta$ and
$Z$. 

To obtain a corresponding bound for the integrand, the
mean-value theorem and
$|\overline\Phi'(x)|\leq\phi(0)$ give
\[
\begin{aligned}
&\frac{1}{|\theta|}
\left|
\overline\Phi\!\left(
\max\{|Y|,-Z/2,u\sec\theta-Z\tan\theta\}
\right)
-
\overline\Phi\!\left(
\max\{|Y|,-Z/2,u\}
\right)
\right|\\
&\qquad\leq
\frac{\phi(0)}{|\theta|}
\left|
\max\{|Y|,-Z/2,u\sec\theta-Z\tan\theta\}
-
\max\{|Y|,-Z/2,u\}
\right|\\
&\qquad\leq
\frac{\phi(0)}{|\theta|}
\left|u\sec\theta-Z\tan\theta-u\right|
\leq
\phi(0)C_{\theta_0}(u+|Z|).
\end{aligned}
\]

The second inequality holds because the first two arguments of the
maximum are unchanged. Since
$\mathbb E|Z|<\infty$, the final bound is integrable. Hence dominated convergence permits differentiation under the expectation, proving Eq.~\eqref{eq:gaussian-rank-three-positive-derivative}.


It remains to evaluate the expectation in Eq.~\eqref{eq:gaussian-rank-three-positive-derivative}. Since $Y$ and $Z$ are
independent,
\[
\begin{aligned}
\mathbb E\!\left[
Z\,\mathbf1_{\{|Y|<u,\ Z>-2u\}}
\right]
&=
\Pr(|Y|<u)\,
\mathbb E\!\left[Z\,\mathbf1_{\{Z>-2u\}}\right] \\
&=
[2\Phi(u)-1]
\int_{-2u}^{\infty}z\phi(z)\,dz \\
&=
[2\Phi(u)-1]\phi(2u),
\end{aligned}
\]
where the last equality follows from
$\phi'(z)=-z\phi(z)$. Therefore,
\[
P_u'(0)
=
\phi(u)[2\Phi(u)-1]\phi(2u)>0,
\]
where strict positivity follows from $u>0$.


Since every $\bb_\theta$ has coverage $\overline\Phi(u)$,
\[
V_{0,u}(\bb_\theta)
=
1-\frac{P_u(\theta)}{\overline\Phi(u)}.
\]
Moreover, $T_{\bb_0}=T_{\bb_\star}$, so
$V_{0,u}(\bb_0)=V_{0,u}(\bb_\star)$.
Since $P_u'(0)>0$, we have
$P_u(\theta)>P_u(0)$ for all sufficiently small $\theta>0$.
It follows that
$V_{0,u}(\bb_\theta)<V_{0,u}(\bb_\star)$
for all sufficiently small $\theta>0$.
\end{proof}


This finite-margin failure in Lemma~\ref{lem:gaussian-rank-three-exact-limitation} does not contradict
Theorem~\ref{thm:gaussian-large-margin-exponent}. Since
$\gamma=1/\sqrt2$, the theorem gives
\[
\lim_{u\to\infty}
-\frac{\log V_{0,u}(\bb_\star)}{u^2}
=
\frac12.
\]
For any fixed $0<\theta\leq\arctan(1/2)$, the minimum correlation associated
with $\bb_\theta$ is
$\rho_\theta=\cos\theta/\sqrt2<1/\sqrt2$. Hence,
Eqs.~\eqref{eq:gaussian-individual-union-bounds} and
\eqref{eq:gaussian-core-fixed-correlation-tail} give
\[
\lim_{u\to\infty}
-\frac{\log V_{0,u}(\bb_\theta)}{u^2}
=
\frac{\rho_\theta^2}{2(1-\rho_\theta^2)}
<
\frac12.
\]
Thus, Lemma~\ref{lem:gaussian-rank-three-exact-limitation} shows that
for every $u>0$ there exists a sufficiently small $\theta_u>0$ such
that
$V_{0,u}(\bb_{\theta_u})<V_{0,u}(\bb_\star)$, while every fixed
$0<\theta\leq\arctan(1/2)$ has a strictly smaller large-margin
logarithmic rate than $\bb_\star$.

\begin{lemma}
\label{lem:gaussian-rank-three-tolerance-limitation}
For Example~\ref{ex:gaussian-rank-three-limitation}, fix $u=0$.
For every $\epsilon>0$, there exists a feasible $\theta>0$ such that
\[
V_{\epsilon,0}(\bb_\theta)
<
V_{\epsilon,0}(\bb_\star).
\]
\end{lemma}
\begin{proof}

\emph{Conditional representation.}
Fix $\epsilon>0$. Since $\bSigma=\bI_3$,
$\nu_{\bSigma}(\bx)=\dist_2(\bx,\Hc)$. Define
\[
\Ac_\epsilon
:=
\{\bx:\dist_2(\bx,\Hc)\leq\epsilon\}
\]
and
\[
P_\epsilon(\theta)
:=
\Pr(\bD\in\Ac_\epsilon,\ T_{\bb_\theta}\geq0).
\]
As in the proof of
Lemma~\ref{lem:gaussian-rank-three-exact-limitation}, $T_{\bb_\theta}
=
\cos\theta\,X+\sin\theta\,Z.$
Hence, for $|\theta|<\pi/2$, $T_{\bb_\theta}\geq0$ if and only if $X\geq-Z\tan\theta.$
Conditional on $(Y,Z)$, and using the independence of $X$ from
$(Y,Z)$, we therefore have
\begin{align}
P_\epsilon(\theta)
&=
\mathbb E\int_{-Z\tan\theta}^{\infty}
\phi(x)
\mathbf1_{\{(x,Y,Z)^\top\in\Ac_\epsilon\}}\,dx\,, \notag
\\
\label{eq:gaussian-g2b-oriented-increment}
\text{ and }\quad P_\epsilon(\theta)-P_\epsilon(0)
&=
\mathbb E\int_{-Z\tan\theta}^{0}
\phi(x)
\mathbf1_{\{(x,Y,Z)^\top\in\Ac_\epsilon\}}\,dx.
\end{align}


\medskip
\noindent\emph{Derivative at zero.}
Let
$f(y,z):=\dist_2((0,y,z)^\top,\Hc)$.
Since $\Hc$ is a closed cone, $f$ is continuous and positively
homogeneous. For each fixed  pair $(y,z)$, the equation
$f(ry, rz)=\epsilon$ has at most one solution $r>0$. Hence the level
set $\{(y,z):f(y,z)=\epsilon\}$ has two-dimensional Lebesgue measure
zero, and therefore
$\Pr(f(Y,Z)=\epsilon)=0$.

Fix $(Y,Z)$ outside this null event such that $f(Y,Z)\ne\epsilon$ and note that $x\mapsto\dist_2((x,Y,Z)^\top,\Hc)$ is continuous. If $f(Y,Z)<\epsilon$, then by
continuity there exists a neighborhood of $x=0$ on which
$\dist_2((x,Y,Z)^\top,\Hc)<\epsilon$; if $f(Y,Z)>\epsilon$, then $\dist_2((x,Y,Z)^\top,\Hc)>\epsilon$ in a
neighborhood of zero. Thus the indicator in
Eq.~\eqref{eq:gaussian-g2b-oriented-increment} is constant in a neighborhood around
$x=0$, with value
$\mathbf1_{\{(0,Y,Z)^\top\in\Ac_\epsilon\}}$. Consequently, as $\theta\to0$,
\begin{equation}
\label{eq:gaussian-g2b-pointwise-derivative}
\frac{1}{\theta}
\int_{-Z\tan\theta}^{0}
\phi(x)\mathbf1_{\{(x,Y,Z)^\top\in\Ac_\epsilon\}}\,dx
\longrightarrow
Z\phi(0)\mathbf1_{\{(0,Y,Z)^\top\in\Ac_\epsilon\}}
\end{equation}
almost surely.

For $\theta$ sufficiently close to zero, since
$\phi(x)\leq\phi(0)$ for all $x$,
\[
\frac{1}{|\theta|}
\left|
\int_{-Z\tan\theta}^{0}
\phi(x)\mathbf1_{\{(x,Y,Z)^\top\in\Ac_\epsilon\}}\,dx
\right|
\leq
\phi(0)|Z|\left|\frac{\tan\theta}{\theta}\right|
\leq C|Z|,
\]
where the last inequality follows because
$|\tan\theta/\theta|$ is bounded in a neighborhood of zero.
Since $\mathbb E|Z|<\infty$, dominated convergence applied to
Eq.~\eqref{eq:gaussian-g2b-pointwise-derivative}, together with
Eq.~\eqref{eq:gaussian-g2b-oriented-increment}, gives
\begin{equation}
\label{eq:gaussian-g2b-tolerance-derivative}
P_\epsilon'(0)
=
\phi(0)\mathbb E\!\left[
Z\,\mathbf1_{\{(0,Y,Z)^\top\in\Ac_\epsilon\}}
\right].
\end{equation}

\medskip
\noindent\emph{Positivity and violation comparison.}
It remains to show that the expectation in
Eq.~\eqref{eq:gaussian-g2b-tolerance-derivative} is strictly positive.

To do so, for each $y\in\mathbb R$
consider the vertical section
$S_y:=\{z:(0,y,z)^\top\in\Ac_\epsilon\}$. We will show that every
nonempty $S_y$ is a closed upper interval $[\ell(y),\infty)$ with
$\ell(y)\geq-\sqrt5\,\epsilon$, and that
$\ell(y)\leq0$ whenever $|y|<\epsilon$. 

Since $\Ac_\epsilon$ is closed, $S_y$ is also closed.
Since $\Hc+\Rb_+\be_3\subseteq\Hc$, increasing the third coordinate
cannot increase the distance to $\Hc$. Hence
$\Ac_\epsilon+\Rb_+\be_3\subseteq\Ac_\epsilon$, so each $S_y$ is an
upper interval set $[\ell(y),\infty)$. 

Moreover,
$\Hc\subseteq\{(x,y,z):2x+z\geq0\}$, and therefore
$\dist_2((0,y,z)^\top,\Hc)\geq(-z)_+/\sqrt5$. Thus
$(0,y,z)^\top\in\Ac_\epsilon$ implies
$z\geq-\sqrt5\,\epsilon$. It follows that every nonempty section has
the form $S_y=[\ell(y),\infty)$ with
$\ell(y)\geq-\sqrt5\,\epsilon$.

Finally, if $|y|<\epsilon$, then
$(0,0,z)^\top\in\Hc$ for every $z\geq0$, while
$\lVert(0,y,z)^\top-(0,0,z)^\top\rVert_2=|y|<\epsilon$.
Hence $[0,\infty)\subseteq S_y$, so
$\ell(y)\leq0$ whenever $|y|<\epsilon$.

Since $\mathbb E|Z|<\infty$, Fubini's theorem gives
\[
\mathbb E\!\left[
Z\,\mathbf1_{\{(0,Y,Z)^\top\in\Ac_\epsilon\}}
\right]
=
\int_{\mathbb R}\phi(y)
\left(\int_{S_y}z\phi(z)\,dz\right)dy.
\]
If $S_y=[\ell(y),\infty)$, then
$\int_{S_y}z\phi(z)\,dz=\phi(\ell(y))>0$, while an empty section
contributes zero. For $|y|<\epsilon$, we have
$-\sqrt5\,\epsilon\leq\ell(y)\leq0$, and therefore
$\phi(\ell(y))\geq\phi(\sqrt5\,\epsilon)$. Hence
\begin{equation}
\label{eq:gaussian-rank-three-tolerance-positive-derivative}
P_\epsilon'(0)
\geq
\phi(0)[2\Phi(\epsilon)-1]\phi(\sqrt5\,\epsilon)
>0,
\end{equation}
where we used
Eq.~\eqref{eq:gaussian-g2b-tolerance-derivative}.

Since $T_{\bb_\theta}$ is standard normal,
$\Pr(T_{\bb_\theta}\geq0)=1/2$, and therefore
$V_{\epsilon,0}(\bb_\theta)=1-2P_\epsilon(\theta)$. Moreover,
$T_{\bb_0}=T_{\bb_\star}$, so
$V_{\epsilon,0}(\bb_0)=V_{\epsilon,0}(\bb_\star)$. Since
$P_\epsilon'(0)>0$, we have
$P_\epsilon(\theta)>P_\epsilon(0)$ for all sufficiently small
$\theta>0$. Such $\theta$ are feasible by
Lemma~\ref{lem:gaussian-rank-three-exact-limitation}, and hence
$V_{\epsilon,0}(\bb_\theta)<V_{\epsilon,0}(\bb_\star)$ for all
sufficiently small $\theta>0$.
\end{proof}


\subsection{Nearly Rank-One Covariance}
\label{app:gaussian-core-rank-one}
We consider the small-noise model
\[
\bD_\sigma=Z_0\bv+\sigma\bG,
\qquad
\bSigma_\sigma=\bv\bv^\top+\sigma^2\bI_t,
\]
where $Z_0\sim\Nc(0,1)$ and $\bG\sim\Nc(\bzero,\bI_t)$ are independent,
$\bv\ne\bzero$ is fixed, and $\sigma\downarrow0$. Thus the covariance $\bSigma_\sigma$
approaches the rank-one matrix $\bv\bv^\top$, while for every fixed
score margin $u\geq0$ the coverage remains
$\Pr(T_{\bb}\geq u)=\overline\Phi(u)$, independently of $\sigma$ and
the nonzero score direction $\bb$.

For a fixed margin $u\geq0$, we call the model \textit{scalar-score reliable}
if there exist nonzero, possibly $\sigma$-dependent score directions
$\bb_\sigma$ such that
$V_{0,u}^{(\sigma)}(\bb_\sigma)\to0$ as $\sigma\downarrow0$.
We first identify when this reliability property holds.
We then restrict to the reliable regime. At zero margin, we determine
the asymptotic behavior of $V_{0,0}^{(\sigma)}(\bb)$ as
$\sigma\downarrow0$. For each fixed positive margin $u>0$, we
determine the asymptotic order of the optimal failure probability
$\inf_{\bb\ne\bzero}V_{0,u}^{(\sigma)}(\bb)$ and characterize the
score geometry that governs this decay.
The position of $\spann(\bv)$ relative to $\Hc$ determines whether
scalar-score reliability is possible, while, once it is possible, the
geometry of the comparison cone relative to $\bv$ determines the
asymptotically relevant score directions and failure rates.


\subsubsection{Scalar-Score Reliability Criterion}
\label{sec:gaussian-rank-one-reliability-criterion}

We first characterize the geometric relationship between
$\spann(\bv)$ and the comparison cone $\Hc$ under which scalar-score
reliability is achievable in the nearly rank-one limit.
The following
theorem gives an exact criterion for vanishing conditional failure $V_{0,u}^{(\sigma)}(\bb_\sigma)$ at
any fixed score margin $u$ and shows that the criterion is unchanged when
the score directions are restricted to $\Kc$ under
linear--monotone design.

\thmgaussianorientation*
\begin{proof}
Fix a finite margin $u\geq0$. We first prove sufficiency by showing
that, when $\spann(\bv)$ meets $\interior(\Hc)$, a fixed score
$\bb\in\Kc\setminus\{\bzero\}$ has vanishing conditional failure as
$\sigma\downarrow0$. 
For necessity, we assume
$\spann(\bv)\cap\interior(\Hc)=\varnothing$ and treat separately the
three remaining cases: 1) $\bv\in\lineality(\Hc)$, 2) $\bv$ or
$-\bv$ lies in $\partial\Hc\setminus\lineality(\Hc)$, and
3) $\bv,-\bv\notin\Hc$.
 In each case, we obtain a lower bound on
the failure probability that is uniform over all nonzero score
directions.

\emph{Sufficiency.}
Suppose $\spann(\bv)\cap\interior(\Hc)\ne\varnothing$. Replacing
$\bv$ by $-\bv$ if necessary, we may assume
$\bv\in\interior(\Hc)$. Recall that
$\Kc=\cone(\ba_1,\ldots,\ba_n)$, so that
$\Hc=\{\bx:\ba_i^\top\bx\geq0,\ i\in[n]\}$. Since
$\bv\in\interior(\Hc)$ and each $\ba_i\ne\bzero$,
$\ba_i^\top\bv>0$ for every $i\in[n]$.

Choose any fixed $\bb\in\Kc\setminus\{\bzero\}$. Then
$\bb^\top\bv>0$, and under Eq.~\eqref{eq:gaussian-rank-one-model},
\[
T_{\bb,\sigma}
=
\frac{(\bb^\top\bv)Z_0+\sigma\bb^\top\bG}
{\sqrt{(\bb^\top\bv)^2+\sigma^2\lVert\bb\rVert_2^2}}
\longrightarrow Z_0
\qquad\text{almost surely}.
\]
Almost surely, on $\{Z_0>0\}$,
$\ba_i^\top\bD_\sigma\to(\ba_i^\top\bv)Z_0>0$ for every $i$,
and hence $\bD_\sigma\in\Hc$ for all sufficiently small $\sigma$.
Likewise, almost surely on $\{Z_0<0\}$,
$T_{\bb,\sigma}<u$ for all sufficiently small $\sigma$, since
$u\geq0$. Therefore
$\mathbf1_{\{\bD_\sigma\notin\Hc,\,
T_{\bb,\sigma}\geq u\}}\to0$ almost surely.
Dominated convergence gives
$\Pr(\bD_\sigma\notin\Hc,\,
T_{\bb,\sigma}\geq u)\to0$, and division by the fixed coverage
$\overline\Phi(u)>0$ yields
$V_{0,u}^{(\sigma)}(\bb)\to0$. Since
$\bb\in\Kc\setminus\{\bzero\}$, this proves sufficiency for both
unrestricted and linear--monotone score directions.

\medskip
\noindent\emph{Necessity.}
Suppose
$\spann(\bv)\cap\interior(\Hc)=\varnothing$. We consider separately
the three cases identified above.

\emph{Case 1: $\bv\in\lineality(\Hc)$.}
Since both $\bv$ and $-\bv$ belong to $\Hc$, we have
$\ba_i^\top\bv=0$ for every generator $\ba_i$ of $\Kc$. Therefore
$\bSigma_\sigma^{1/2}\ba_i=\sigma\ba_i$, and the corresponding
whitened unit directions are
$\bg_{i,\sigma}=\ba_i/\lVert\ba_i\rVert_2$, independently of
$\sigma$. Since $\dim\spann(\Kc)\geq2$, there exist two noncollinear
generators $\ba_i$ and $\ba_j$. For this pair, define
\[
c:=
\frac12
\left\|
\frac{\ba_i}{\lVert\ba_i\rVert_2}
+
\frac{\ba_j}{\lVert\ba_j\rVert_2}
\right\|_2
<1.
\]
For every unit score direction $\bh$,
\[
\min_{k\in[n]}\bh^\top\bg_{k,\sigma}
\leq
\min\{\bh^\top\bg_{i,\sigma},\bh^\top\bg_{j,\sigma}\}
\leq
\frac12\bh^\top(\bg_{i,\sigma}+\bg_{j,\sigma})
\leq c.
\]
Hence the maximin correlation satisfies $\gamma_\sigma\leq c$.
Proposition~\ref{prop:gaussian-score-sandwich} and the monotonicity
of $B_u$ therefore give, for every $\bb\ne\bzero$,
\[
V_{0,u}^{(\sigma)}(\bb)
\geq B_u(\gamma_\sigma)
\geq B_u(c)>0.
\]
Thus the failure probability is bounded away from zero uniformly over
all nonzero score directions and all $\sigma>0$.

\emph{Case 2: $\bv$ or $-\bv$ lies in
$\partial\Hc\setminus\lineality(\Hc)$.}
Choose the orientation so that
$\bv\in\partial\Hc\setminus\lineality(\Hc)$. Since
$\bv\in\Hc$, we have $\ba_k^\top\bv\geq0$ for every $k$. Because
$\bv$ lies on the boundary of $\Hc$ but not in its lineality space,
there exist generators $\ba_i,\ba_j$ such that
$\ba_i^\top\bv>0$ and $\ba_j^\top\bv=0$.

For the corresponding whitened unit directions,
\[
\bg_{i,\sigma}^\top\bg_{j,\sigma}
=
\frac{\sigma\ba_i^\top\ba_j}
{\lVert\ba_j\rVert_2
\sqrt{(\ba_i^\top\bv)^2+\sigma^2\lVert\ba_i\rVert_2^2}}
\longrightarrow0.
\]
Define
\[
c_\sigma:=
\frac12\lVert\bg_{i,\sigma}+\bg_{j,\sigma}\rVert_2.
\]
For every unit score direction $\bh$,
\[
\min_{k\in[n]}\bh^\top\bg_{k,\sigma}
\leq
\min\{\bh^\top\bg_{i,\sigma},\bh^\top\bg_{j,\sigma}\}
\leq
\frac12\bh^\top(\bg_{i,\sigma}+\bg_{j,\sigma})
\leq c_\sigma.
\]
Hence $\gamma_\sigma\leq c_\sigma$. Moreover,
$\bg_{i,\sigma}^\top\bg_{j,\sigma}\to0$ implies
$c_\sigma\to1/\sqrt2$. Proposition~\ref{prop:gaussian-score-sandwich}
and monotonicity of $B_u$ therefore give
\[
V_{0,u}^{(\sigma)}(\bb)
\geq
B_u(\gamma_\sigma)
\geq
B_u(c_\sigma)
\]
for every $\bb\ne\bzero$. Since $B_u$ is continuous at
$1/\sqrt2$,
\begin{equation}
\label{eq:gaussian-core-boundary-obstruction}
\liminf_{\sigma\downarrow0}\inf_{\bb\ne\bzero}
V_{0,u}^{(\sigma)}(\bb)
\geq
B_u(1/\sqrt2)>0.
\end{equation}

\emph{Case 3: $\bv,-\bv\notin\Hc$.}
For every realization with $Z_0\ne0$, the vector $Z_0\bv$ lies
outside $\Hc$. Hence at least one comparison inequality is violated:
there exists an index $i$ such that
$(\ba_i^\top\bv)Z_0<0$. Since
$\ba_i^\top\bD_\sigma\to(\ba_i^\top\bv)Z_0$ almost surely as
$\sigma\downarrow0$, we have
$\bD_\sigma\notin\Hc$ for all sufficiently small $\sigma$, almost
surely on $\{Z_0\ne0\}$. Therefore
$\mathbf1_{\{\bD_\sigma\in\Hc\}}\to0$ almost surely, and dominated
convergence gives
\[
\Pr(\bD_\sigma\in\Hc)\longrightarrow0.
\]
For every $\bb\ne\bzero$,
\[
1-V_{0,u}^{(\sigma)}(\bb)
=
\Pr(\bD_\sigma\in\Hc\mid T_{\bb,\sigma}\geq u)
\leq
\frac{\Pr(\bD_\sigma\in\Hc)}{\overline\Phi(u)}
\longrightarrow0.
\]
Hence
$V_{0,u}^{(\sigma)}(\bb)\to1$ uniformly over all nonzero score
directions.

These three cases exhaust
$\spann(\bv)\cap\interior(\Hc)=\varnothing$. In each case, the
failure probability is bounded away from zero uniformly over all
nonzero score directions for all sufficiently small $\sigma$.
Therefore no, possibly $\sigma$-dependent, sequence
$\bb_\sigma\ne\bzero$ can satisfy
$V_{0,u}^{(\sigma)}(\bb_\sigma)\to0$. Together with the sufficiency
argument, this proves the claimed equivalence, both for unrestricted
scores and under the restriction
$\bb_\sigma\in\Kc\setminus\{\bzero\}$.
\end{proof}


\medskip
\noindent\emph{Zero-margin refinements.}
For completeness, at zero margin $u=0$ the boundary and lineality cases in
the necessity argument admit sharper descriptions of the zero-margin failure probability.

First suppose
$\bv\in\partial\Hc\setminus\lineality(\Hc)$, with the orientation
chosen as in Case~2, and fix
$\bb\in\Kc\setminus\{\bzero\}$. Define
$I_0:=\{i:\ba_i^\top\bv=0\}$ and
\[
q_0:=
\Pr\!\left(
\ba_i^\top\bG\geq0\ \text{for all }i\in I_0
\right).
\]
For $i\in I_0$, the corresponding comparison inequality is
$\ba_i^\top\bD_\sigma=\sigma\ba_i^\top\bG\geq0$, so its validity is
determined entirely by $\bG$ and does not depend on $\sigma$. For
$i\notin I_0$, we have $\ba_i^\top\bv>0$, and
$\ba_i^\top\bD_\sigma
=
(\ba_i^\top\bv)Z_0+\sigma\ba_i^\top\bG$.
Thus, almost surely on $\{Z_0>0\}$, every inequality $\ba_i^\top\bD_\sigma\geq 0$ with
$i\notin I_0$ holds for all sufficiently small $\sigma$. On
$\{Z_0<0\}$, every such inequality eventually fails; in particular,
since $\bv\notin\lineality(\Hc)$ implies $I_0\ne[n]$,
$\bD_\sigma\notin\Hc$ for all sufficiently small $\sigma$.
Thus, almost surely,
\[
\mathbf1_{\{\bD_\sigma\in\Hc\}}
\longrightarrow
\mathbf1_{\{Z_0>0\}}
\mathbf1_{\{\ba_i^\top\bG\geq0\text{ for all }i\in I_0\}}.
\]
Independence of $Z_0$ and $\bG$ and dominated convergence therefore give
$\Pr(\bD_\sigma\in\Hc)\to q_0/2$.
By
Eq.~\eqref{eq:gaussian-core-zero-margin-identity},
\[
V_{0,0}^{(\sigma)}(\bb)\longrightarrow1-q_0\geq\frac12,
\]
since $I_0\ne\varnothing$ and
$q_0\leq\Pr(\ba_j^\top\bG\geq0)=1/2$ for any $j\in I_0$.

If $\bv\in\lineality(\Hc)$, then
$\bx\in\Hc$ if and only if $\bx+t\bv\in\Hc$ for every $t\in\mathbb R$.
Hence
$\bD_\sigma\in\Hc$ if and only if $\sigma\bG\in\Hc$, which, since
$\Hc$ is a cone and $\sigma>0$, is equivalent to $\bG\in\Hc$.
Thus, by~\eqref{eq:gaussian-core-zero-margin-identity},
for every $\bb\in\Kc\setminus\{\bzero\}$ and every $\sigma>0$,
\[
V_{0,0}^{(\sigma)}(\bb)
=
1-2\Pr(\bG\in\Hc).
\]

\medskip
\noindent\emph{Rank-one comparison cone.}
Theorem~\ref{thm:gaussian-orientation} excludes the case
$\dim\spann(\Kc)=1$. If $\Kc=\Rb_+\ba$ is a nonzero ray, then
$\Hc=\{\bx:\ba^\top\bx\geq0\}$. For $\bb=\ba$, the event
$T_{\ba,\sigma}\geq u$ implies $\bD_\sigma\in\Hc$ for every
$\sigma>0$ and $u\geq0$. Thus
$V_{0,u}^{(\sigma)}(\ba)=0$ for every $\bv$ in the model.


\subsubsection{Sharp Asymptotics in the Reliable Regime}
\label{sec:gaussian-rank-one-sharp-asymptotics}

We now assume that the scalar-score reliability criterion of
Theorem~\ref{thm:gaussian-orientation} holds. Replacing $\bv$ by
$-\bv$ if necessary, we may therefore take
$\bv\in\interior(\Hc)$. We sharpen the preceding qualitative result
by determining the failure rates and the corresponding score geometry
as $\sigma\downarrow0$.

Recall that
$\Kc=\cone(\ba_1,\ldots,\ba_n)$, where the nonzero vectors
$\ba_i$ are the comparison generators, so that
$\Hc=\{\bx:\ba_i^\top\bx\geq0,\ i\in[n]\}$. Since
$\bv\in\interior(\Hc)$, we have $\ba_i^\top\bv>0$ for every $i$.
Define
$\bp_i:=\ba_i/(\ba_i^\top\bv)$,
$W_{\bv}:=\max_{i\in[n]}(-\bp_i^\top\bG)$, and
$m_{\bv}:=\mathbb{E} [W_{\bv}]$.
Define
\begin{equation}
\label{eq:gaussian-rank-one-enclosing-ball}
R_{\bv}:=\min_{\bc\in\Rb^t}
\max_{i\in[n]}\lVert\bp_i-\bc\rVert_2.
\end{equation}
Then $R_{\bv}$ is the radius of the smallest Euclidean ball containing
$\bp_1,\ldots,\bp_n$; let $\bc_{\bv}$ denote its center.
The theorem gives the zero-margin asymptotics in terms of $m_{\bv}$,
identifies $R_{\bv}$ and $\bc_{\bv}$ as the geometric quantities
governing the maximin score, and then uses this geometry to obtain the
sharp failure rate at every fixed positive margin $u$.

\thmgaussiannearrankone*

The proof separates the geometry of the normalized generators from its
consequences for the maximin score. Define
\[
P_{\bv}:=\Kc\cap\{\bp:\bp^\top\bv=1\}.
\]
Since $\Kc=\cone(\ba_1,\ldots,\ba_n)$ and
$\bp_i=\ba_i/(\ba_i^\top\bv)$, we have
$P_{\bv}=\conv\{\bp_1,\ldots,\bp_n\}$. Thus $P_{\bv}$ is compact and
depends only on $\Kc$ and $\bv$. Moreover,
$W_{\bv}=\max_{\bp\in P_{\bv}}(-\bp^\top\bG)$, and the smallest
Euclidean ball containing $\bp_1,\ldots,\bp_n$ is the smallest
Euclidean ball containing $P_{\bv}$. The next two lemmas use this
geometry to characterize the maximin correlation and score direction.

\begin{lemma}
\label{lem:gaussian-rank-one-ball-geometry}
Let $R_{\bv}$ be defined by
Eq.~\eqref{eq:gaussian-rank-one-enclosing-ball}, and let
$\bc_{\bv}$ denote the center of the corresponding smallest
Euclidean ball containing $\bp_1,\ldots,\bp_n$. For
$\blambda\in\Rb_+^n$ satisfying $\bone^\top\blambda=1$, write
$\bar\bp_{\blambda}:=\sum_i\lambda_i\bp_i$ and define
$F(\blambda):=\sum_i\lambda_i\lVert\bp_i\rVert_2^2
-\lVert\bar\bp_{\blambda}\rVert_2^2$.
Then $R_{\bv}>0$ and
\begin{equation}
\label{eq:gaussian-rank-one-ball-variance}
\max_{\substack{\blambda\in\Rb_+^n\\
\bone^\top\blambda=1}}
F(\blambda)
=
R_{\bv}^2.
\end{equation}
Moreover, every such $\blambda$ satisfies
$\lVert\bar\bp_{\blambda}-\bc_{\bv}\rVert_2^2
\leq R_{\bv}^2-F(\blambda)$.
\end{lemma}
\begin{proof}
The function
$\bc\mapsto\max_i\lVert\bp_i-\bc\rVert_2$ is continuous and
coercive, so the minimum defining $R_{\bv}$ is attained. Its
minimizer is unique. Indeed, if distinct points $\bc$ and $\bc'$
both attained the minimum, then for every $i$,
\[
\left\lVert\bp_i-\frac{\bc+\bc'}{2}\right\rVert_2^2
\leq
R_{\bv}^2-\frac{\lVert\bc-\bc'\rVert_2^2}{4}
<R_{\bv}^2,
\]
contradicting minimality. Moreover, $R_{\bv}>0$, since otherwise all
the $\bp_i$ would coincide, which would imply
$\dim\spann(\Kc)=1$.

Fix $\blambda\in\Rb_+^n$ with $\bone^\top\blambda=1$. For any
$\bc\in\Rb^t$, expanding the squared distances gives
\[
F(\blambda)
=
\sum_i\lambda_i\lVert\bp_i-\bc\rVert_2^2
-
\lVert\bar\bp_{\blambda}-\bc\rVert_2^2.
\]
Taking $\bc=\bc_{\bv}$ and using
$\lVert\bp_i-\bc_{\bv}\rVert_2\leq R_{\bv}$ for every $i$ yields
$F(\blambda)\leq
R_{\bv}^2-\lVert\bar\bp_{\blambda}-\bc_{\bv}\rVert_2^2$.
This proves the stated inequality and, in particular,
$F(\blambda)\leq R_{\bv}^2$.

It remains to show that this upper bound is attained. Let
$I_\star:=\{i:\lVert\bp_i-\bc_{\bv}\rVert_2=R_{\bv}\}$ denote the
active points. We claim that
$\bc_{\bv}\in\conv\{\bp_i:i\in I_\star\}$. Otherwise, let $\bc'$
be the Euclidean projection of $\bc_{\bv}$ onto this convex hull and
set $\bd:=\bc'-\bc_{\bv}\ne\bzero$. The projection inequality gives
$(\bp_i-\bc_{\bv})^\top\bd\geq\lVert\bd\rVert_2^2$ for every
$i\in I_\star$. Hence moving $\bc_{\bv}$ a sufficiently small
positive distance in the direction $\bd$ strictly decreases the
distance to every active point. Since there are finitely many inactive
points and each lies strictly inside the ball, their distances remain
below $R_{\bv}$ for a sufficiently small move. This contradicts the
minimality of $\bc_{\bv}$.

Thus $\bc_{\bv}$ is a convex combination of the active points.
Choose nonnegative weights $\lambda_i^\star$, supported on
$I_\star$ and summing to one, such that
$\sum_i\lambda_i^\star\bp_i=\bc_{\bv}$. Applying the preceding
identity with these weights and $\bc=\bc_{\bv}$ gives
$F(\blambda^\star)=R_{\bv}^2$. Together with the upper bound, this
proves Eq.~\eqref{eq:gaussian-rank-one-ball-variance}.
\end{proof}

For the covariance
$\bSigma_\sigma=\bv\bv^\top+\sigma^2\bI_t$, the normalization
$\bp_i^\top\bv=1$ gives
$\bp_i^\top\bSigma_\sigma\bp_i
=1+\sigma^2\lVert\bp_i\rVert_2^2$. Hence the whitened unit
generators in Eq.~\eqref{eq:gaussian-correlation-geometry} can be
written as
\[
\bg_{i,\sigma}
=
\frac{\bSigma_\sigma^{1/2}\bp_i}
{\sqrt{1+\sigma^2\lVert\bp_i\rVert_2^2}}.
\]
We write $\gamma_\sigma$ for the corresponding maximin correlation
defined in Eq.~\eqref{eq:gaussian-minimax-correlation}. Thus
$\gamma_\sigma^2$ is the minimum squared norm of a convex combination
of $\bg_{1,\sigma},\ldots,\bg_{n,\sigma}$. The next lemma shows that
the rate at which this maximin correlation approaches one is governed
by the enclosing-ball radius $R_{\bv}$, while the associated score
direction converges to its center $\bc_{\bv}$.

\begin{lemma}
\label{lem:gaussian-rank-one-maximin-geometry}
Under the assumptions of
Theorem~\ref{thm:gaussian-near-rank-one}, as $\sigma\downarrow0$,
$\gamma_\sigma^2=1-R_{\bv}^2\sigma^2+O(\sigma^4)$.
Moreover, the maximin score satisfies
$\bb_{\star,\sigma}/(\bb_{\star,\sigma}^\top\bv)
\to\bc_{\bv}$.
\end{lemma}
\begin{proof}
\emph{Maximin correlation.}
Write
$Q_{ij}^{(\sigma)}:=\bg_{i,\sigma}^\top\bg_{j,\sigma}$ for the
correlation between the $i$th and $j$th normalized comparison
variables.
Using $\bp_i^\top\bv=\bp_j^\top\bv=1$, we obtain
\begin{equation}
\label{eq:gaussian-core-gram-expansion}
Q_{ij}^{(\sigma)}
=
\frac{1+\sigma^2\bp_i^\top\bp_j}
{\sqrt{(1+\sigma^2\lVert\bp_i\rVert_2^2)
(1+\sigma^2\lVert\bp_j\rVert_2^2)}}
=
1-\frac{\sigma^2}{2}\lVert\bp_i-\bp_j\rVert_2^2
+O(\sigma^4).
\end{equation}
Since the generating set $\{\ba_i\}_{i=1}^n$ is fixed as
$\sigma\downarrow0$, the $O(\sigma^4)$ remainder can be taken
uniformly over $i,j$.

Now fix $\blambda\in\Rb_+^n$ with
$\bone^\top\blambda=1$. Then
$\lVert\sum_i\lambda_i\bg_{i,\sigma}\rVert_2^2
=\sum_{i,j}\lambda_i\lambda_jQ_{ij}^{(\sigma)}$.
Also, expanding the squared distances and using
$\sum_i\lambda_i=1$ gives
$\frac12\sum_{i,j}\lambda_i\lambda_j
\lVert\bp_i-\bp_j\rVert_2^2=F(\blambda)$.
Therefore Eq.~\eqref{eq:gaussian-core-gram-expansion} gives, uniformly
over all such $\blambda$,
\begin{equation}
\label{eq:gaussian-core-simplex-uniformity}
\sum_{i,j}\lambda_i\lambda_jQ_{ij}^{(\sigma)}
=
1-\sigma^2F(\blambda)+O(\sigma^4).
\end{equation}
By Eq.~\eqref{eq:gaussian-minimax-correlation},
$\gamma_\sigma^2$ is the minimum of the left-hand side of
Eq.~\eqref{eq:gaussian-core-simplex-uniformity} over
$\blambda\in\Rb_+^n$ with $\bone^\top\blambda=1$.
Since the $O(\sigma^4)$ remainder is uniform over these weights,
minimizing that expansion gives
$\gamma_\sigma^2
=1-\sigma^2\max_{\blambda}F(\blambda)+O(\sigma^4)$.
Lemma~\ref{lem:gaussian-rank-one-ball-geometry} gives
$\max_{\blambda}F(\blambda)=R_{\bv}^2$, and hence
$\gamma_\sigma^2=1-R_{\bv}^2\sigma^2+O(\sigma^4)$.

\medskip
\noindent\emph{Score direction.}
Let $\blambda_\sigma$ be a minimizer in
Eq.~\eqref{eq:gaussian-minimax-correlation}, and let
$\blambda^\star$ maximize $F$, so that
$F(\blambda^\star)=R_{\bv}^2$ by
Lemma~\ref{lem:gaussian-rank-one-ball-geometry}. Since
$\blambda_\sigma$ minimizes
$\sum_{i,j}\lambda_i\lambda_jQ_{ij}^{(\sigma)}$, comparing
$\blambda_\sigma$ with $\blambda^\star$ in the uniform expansion
\eqref{eq:gaussian-core-simplex-uniformity} gives
$0\leq R_{\bv}^2-F(\blambda_\sigma)\leq C\sigma^2$.
The inequality in
Lemma~\ref{lem:gaussian-rank-one-ball-geometry} therefore yields
$\lVert\bar\bp_{\blambda_\sigma}-\bc_{\bv}\rVert_2\to0$.

It remains to transfer this convergence from the convex combination
$\bar\bp_{\blambda_\sigma}$ to the corresponding maximin score.
By the definition of $\bb_{\star,\sigma}$,
\[
\bb_{\star,\sigma}
=
\sum_i
\frac{\lambda_{\sigma,i}\bp_i}
{\sqrt{1+\sigma^2\lVert\bp_i\rVert_2^2}},
\qquad
\bb_{\star,\sigma}^\top\bv
=
\sum_i
\frac{\lambda_{\sigma,i}}
{\sqrt{1+\sigma^2\lVert\bp_i\rVert_2^2}}.
\]
The second quantity is positive, so
$\bb_{\star,\sigma}/(\bb_{\star,\sigma}^\top\bv)$ is a convex
combination of the $\bp_i$. Since the $\bp_i$ are bounded,
$(1+\sigma^2\lVert\bp_i\rVert_2^2)^{-1/2}=1+O(\sigma^2)$ uniformly
in $i$. Consequently, the weights in this convex combination differ
from $\lambda_{\sigma,i}$ by total $\ell_1$ error $O(\sigma^2)$.
It follows that
$\bb_{\star,\sigma}/(\bb_{\star,\sigma}^\top\bv)
-\bar\bp_{\blambda_\sigma}\to\bzero$.
Together with
$\bar\bp_{\blambda_\sigma}\to\bc_{\bv}$, this proves
$\bb_{\star,\sigma}/(\bb_{\star,\sigma}^\top\bv)\to\bc_{\bv}$.
\end{proof}


\begin{proof}[Proof of theorem~\ref{thm:gaussian-near-rank-one}]

\emph{Part~(i).}
Since $\bv\in\interior(\Hc)$, we have
$\ba_i^\top\bv>0$ for every $i$. Moreover,
$\ba_i=(\ba_i^\top\bv)\bp_i$, and hence
$\ba_i^\top\bD_\sigma
=(\ba_i^\top\bv)(Z_0+\sigma\bp_i^\top\bG)$.
Therefore $\ba_i^\top\bD_\sigma\geq0$ for every $i$ if and only if
$Z_0\geq-\sigma\bp_i^\top\bG$ for every $i$, or equivalently,
$Z_0\geq\sigma W_{\bv}$. Conditioning on $\bG$ and using the
independence of $Z_0$ and $\bG$ gives
$\Pr(\bD_\sigma\in\Hc)
=\mathbb E[\overline\Phi(\sigma W_{\bv})]$.
Combining this with
Eq.~\eqref{eq:gaussian-core-zero-margin-identity}, for every
$\bb\in\Kc\setminus\{\bzero\}$,
\begin{equation}
\label{eq:gaussian-core-factor-identity}
V_{0,0}^{(\sigma)}(\bb)
=
\mathbb E\bigl[2\Phi(\sigma W_{\bv})-1\bigr].
\end{equation}

Let $f(x):=2\Phi(x)-1$. Then
$f(0)=f''(0)=0$, $f'(0)=\sqrt{2/\pi}$, and
$f'''(x)=2(x^2-1)\phi(x)$ is bounded. Taylor's theorem therefore gives
$|f(x)-\sqrt{2/\pi}\,x|\leq C|x|^3$ for all $x\in\mathbb R$.
Moreover,
$|W_{\bv}|\leq\max_i\lVert\bp_i\rVert_2\lVert\bG\rVert_2$, so
$\mathbb E|W_{\bv}|^3<\infty$. Applying the Taylor bound in
Eq.~\eqref{eq:gaussian-core-factor-identity}, taking expectations,
and using $m_{\bv}=\mathbb E W_{\bv}$ gives
\[
V_{0,0}^{(\sigma)}(\bb)
=
\sqrt{\frac{2}{\pi}}\,m_{\bv}\sigma+O(\sigma^3).
\]
The right-hand side of
Eq.~\eqref{eq:gaussian-core-factor-identity} does not depend on
$\bb$. Hence the expansion holds uniformly over
$\bb\in\Kc\setminus\{\bzero\}$, including score directions $\bb$ that
depend on $\sigma$.

It remains to show that $m_{\bv}>0$. Since
$\dim\spann(\Kc)\geq2$, not all of the normalized generators
$\bp_i$ can coincide. Choose $\bp_i\ne\bp_j$. Since
$-\bp_i^\top\bG$ and $-\bp_j^\top\bG$ are centered Gaussian random
variables,
\[
m_{\bv}
\geq
\mathbb E\max\{-\bp_i^\top\bG,-\bp_j^\top\bG\}
=
\frac12\mathbb E|(\bp_i-\bp_j)^\top\bG|
=
\frac{\lVert\bp_i-\bp_j\rVert_2}{\sqrt{2\pi}}
>0.
\]


\medskip
\emph{Part~(ii).}
Lemma~\ref{lem:gaussian-rank-one-ball-geometry} gives $R_{\bv}>0$,
while Lemma~\ref{lem:gaussian-rank-one-maximin-geometry} gives
$\gamma_\sigma^2=1-R_{\bv}^2\sigma^2+O(\sigma^4)$ and
$\bb_{\star,\sigma}/(\bb_{\star,\sigma}^\top\bv)\to\bc_{\bv}$.
This proves part~(ii).


\medskip
\emph{Part~(iii).}
Fix $u>0$. By part~(ii),
\[
1-\gamma_\sigma^2
=
R_{\bv}^2\sigma^2+O(\sigma^4)
=
R_{\bv}^2\sigma^2\bigl(1+O(\sigma^2)\bigr).
\]
Since $R_{\bv}>0$, we have $0<\gamma_\sigma<1$ for all sufficiently
small $\sigma$, and $\gamma_\sigma\to1$. Moreover,
\begin{equation}
\label{eq:gaussian-core-reciprocal-expansion}
\frac{1}{1-\gamma_\sigma^2}
=
\frac{1}{R_{\bv}^2\sigma^2}+O(1).
\end{equation}

Applying the fixed-$u$ high-correlation estimate
\eqref{eq:gaussian-core-high-correlation-tail} with
$\rho=\gamma_\sigma$ gives
\[
B_u(\gamma_\sigma)
\sim
\frac{(1-\gamma_\sigma^2)^{3/2}}
{2\pi\gamma_\sigma u^2\overline\Phi(u)}
\exp\!\left(
-\frac{u^2}{2(1-\gamma_\sigma^2)}
\right).
\]
The prefactor is of order $\sigma^3$, since
$\gamma_\sigma\to1$ and
$(1-\gamma_\sigma^2)^{3/2}\sim R_{\bv}^3\sigma^3$.
Also, Eq.~\eqref{eq:gaussian-core-reciprocal-expansion} gives
$-u^2/[2(1-\gamma_\sigma^2)]
=-u^2/(2R_{\bv}^2\sigma^2)+O(1)$.
Hence the two exponential factors differ by multiplicative factors
bounded above and below by positive constants for all sufficiently
small $\sigma$. Therefore
\begin{equation}
\label{eq:gaussian-core-sharp-bivariate-order}
B_u(\gamma_\sigma)
=
\Theta\!\left(
\sigma^3
\exp\!\left\{-\frac{u^2}{2R_{\bv}^2\sigma^2}\right\}
\right),
\end{equation}
with constants depending only on $u$, $\Kc$, and $\bv$.

To transfer this estimate to the failure probabilities, the lower
bound in Proposition~\ref{prop:gaussian-score-sandwich} gives
\[
B_u(\gamma_\sigma)
\leq
\inf_{\bb\ne\bzero}V_{0,u}^{(\sigma)}(\bb).
\]

For an upper bound with a constant depending only on $\Kc$, let
$E\subseteq[n]$ index one generator from each extreme ray of $\Kc$.
These generators generate $\Kc$, and hence
\[
\{\bD_\sigma\notin\Hc\}
=
\bigcup_{i\in E}\{\ba_i^\top\bD_\sigma<0\}.
\]
For the maximin score $\bb_{\star,\sigma}$, the correlation with each
comparison variable $\ba_i^\top\bD_\sigma$ is at least
$\gamma_\sigma$. Therefore, by monotonicity of $B_u$ and the union
bound,
\[
V_{0,u}^{(\sigma)}(\bb_{\star,\sigma})
\leq
|E|B_u(\gamma_\sigma).
\]
Since $|E|$ is the number of extreme rays of $\Kc$, it depends only
on $\Kc$.

Finally, by Proposition~\ref{prop:gaussian-monotone-optimality}
and since $\bb_{\star,\sigma}\in\Kc\setminus\{\bzero\}$,
\[
\inf_{\bb\ne\bzero}V_{0,u}^{(\sigma)}(\bb)
=
\inf_{\bb\in\Kc\setminus\{\bzero\}}
V_{0,u}^{(\sigma)}(\bb)
\leq
V_{0,u}^{(\sigma)}(\bb_{\star,\sigma}).
\]
Combining these inequalities with
Eq.~\eqref{eq:gaussian-core-sharp-bivariate-order} proves
Eq.~\eqref{eq:gaussian-rank-one-sharp-sandwich}, with
$c_-,c_+,\sigma_0$ depending only on $u$, $\Kc$, and $\bv$.
\end{proof}




The main text also states, after
Theorem~\ref{thm:gaussian-near-rank-one}, that the fixed score
$\bc_{\bv}$ achieves the same asymptotic order as
$\bb_{\star,\sigma}$. We verify this claim next.

\begin{proof}[Fixed score $\bc_{\bv}$]
The proof of Lemma~\ref{lem:gaussian-rank-one-ball-geometry} shows
that $\bc_{\bv}$ is a convex combination of the $\bp_i$.
Hence $\bc_{\bv}\in\Kc$, $\bc_{\bv}^\top\bv=1$, and
$\bc_{\bv}\ne\bzero$.

For each $i\in[n]$, let $\rho_{i,\sigma}$ denote the correlation
between $\bc_{\bv}^\top\bD_\sigma$ and
$\ba_i^\top\bD_\sigma$. Using
$\bSigma_\sigma=\bv\bv^\top+\sigma^2\bI_t$ and
$\bp_i^\top\bv=\bc_{\bv}^\top\bv=1$ gives
\[
\rho_{i,\sigma}
=
\frac{1+\sigma^2\bp_i^\top\bc_{\bv}}
{\sqrt{(1+\sigma^2\lVert\bp_i\rVert_2^2)
(1+\sigma^2\lVert\bc_{\bv}\rVert_2^2)}}
=
1-\frac{\sigma^2}{2}
\lVert\bp_i-\bc_{\bv}\rVert_2^2
+O(\sigma^4),
\]
uniformly over $i$. Let
$\rho_\sigma:=\min_{i\in[n]}\rho_{i,\sigma}$. Since
$\max_i\lVert\bp_i-\bc_{\bv}\rVert_2=R_{\bv}$, the preceding
expansion gives
$1-\rho_\sigma^2=R_{\bv}^2\sigma^2+O(\sigma^4)$.
Thus $\rho_\sigma\to1$ and
$(1-\rho_\sigma^2)^{-1}
=(R_{\bv}^2\sigma^2)^{-1}+O(1)$.

For every fixed $u>0$, the high-correlation estimate
\eqref{eq:gaussian-core-high-correlation-tail} therefore gives
\[
B_u(\rho_\sigma)
=
\Theta\!\left(
\sigma^3
\exp\!\left\{-\frac{u^2}{2R_{\bv}^2\sigma^2}\right\}
\right).
\]
By Eq.~\eqref{eq:gaussian-individual-union-bounds} and the
monotonicity of $B_u$,
\[
B_u(\rho_\sigma)
\leq
V_{0,u}^{(\sigma)}(\bc_{\bv})
\leq
n B_u(\rho_\sigma).
\]
Hence $V_{0,u}^{(\sigma)}(\bc_{\bv})$ has the same asymptotic order
as $V_{0,u}^{(\sigma)}(\bb_{\star,\sigma})$, proving the claim.
\end{proof}


\subsubsection{Exact Asymptotics for the Two-Dimensional Orthant}
\label{app:gaussian-core-orthant-orientation}

Theorem~\ref{thm:gaussian-near-rank-one} gives, for fixed $u>0$,
$V_{0,u}^{(\sigma)}(\bb_{\star,\sigma})
=
\Theta\!\left(
\sigma^3 e^{-u^2/(2R_{\bv}^2\sigma^2)}
\right)$,
but does not identify the leading constant. For
$\Hc=\Rb_+^2$ and $\bv=(1,1)^\top$, the symmetry yields
$R_{\bv}^2=1/2$ and
$\bb_{\star,\sigma}$ is a positive multiple of $(1,1)^\top$ for every
$\sigma$. The example therefore makes the contrast explicit:
$V_{0,0}^{(\sigma)}(\bb)=\Theta(\sigma)$ for every
$\bb\in\Kc\setminus\{\bzero\}$, whereas for every fixed $u>0$,
$V_{0,u}^{(\sigma)}(\bb_{\star,\sigma})
=\Theta\!\left(\sigma^3e^{-u^2/\sigma^2}\right)$.

\begin{example}
\label{ex:gaussian-positive-orthant}
Let $\Hc=\Rb_+^2$ and $\bv=(1,1)^\top$. Then
$\bc_{\bv}=(1/2,1/2)^\top$, $R_{\bv}^2=1/2$, and
$\bb_{\star,\sigma}$ is a positive multiple of $(1,1)^\top$ for
every $\sigma>0$. Moreover, for every
$\bb\in\Kc\setminus\{\bzero\}$,
\begin{equation}
\label{eq:gaussian-orthant-rates}
V_{0,0}^{(\sigma)}(\bb)
=
\frac1\pi\arccos\!\left(\frac1{1+\sigma^2}\right)
\sim
\frac{\sqrt2}{\pi}\sigma
\qquad
(\sigma\downarrow0).
\end{equation}
For every fixed $u>0$,
\begin{equation}
\label{eq:gaussian-orthant-positive-margin}
V_{0,u}^{(\sigma)}(\bb_{\star,\sigma})
\sim
\frac{e^{-u^2}}
{2\sqrt2\,\pi u^2\overline\Phi(u)}
\sigma^3e^{-u^2/\sigma^2}
\qquad
(\sigma\downarrow0).
\end{equation}
The corresponding coverage is $1/2$ at $u=0$ and
$\overline\Phi(u)$ for fixed $u>0$, independently of $\sigma$.
\end{example}

Here, \(f\sim g\) means that \(f/g\to1\) in the indicated limit.

\begin{proof}[Verification of Example~\ref{ex:gaussian-positive-orthant}]
Since $\bv=(1,1)^\top$,
\[
\bSigma_\sigma=
\begin{pmatrix}
1+\sigma^2 & 1\\
1 & 1+\sigma^2
\end{pmatrix},
\qquad
\rho_\sigma:=
\operatorname{Corr}(D_{\sigma,1},D_{\sigma,2})
=
\frac{1}{1+\sigma^2}.
\]
Here the comparison generators are $\ba_1=\be_1$ and
$\ba_2=\be_2$. Under
$\bSigma_\sigma$, their whitened unit versions from
Eq.~\eqref{eq:gaussian-correlation-geometry} are
\[
\bg_{i,\sigma}
=
\frac{\bSigma_\sigma^{1/2}\be_i}
{\sqrt{1+\sigma^2}},
\qquad i=1,2.
\]
Their inner product is
$\bg_{1,\sigma}^\top\bg_{2,\sigma}
=\rho_\sigma=1/(1+\sigma^2)$.

We first determine the maximin correlation
$\gamma_\sigma$. By Eq.~\eqref{eq:gaussian-minimax-correlation},
\[
\gamma_\sigma^2
=
\min_{0\leq \lambda\leq1}
\left\lVert
\lambda\bg_{1,\sigma}+(1-\lambda)\bg_{2,\sigma}
\right\rVert_2^2.
\]
Since both $\bg_{1,\sigma}$ and $\bg_{2,\sigma}$ have unit norm,
the objective is
$\lambda^2+(1-\lambda)^2+2\lambda(1-\lambda)\rho_\sigma$.
Because $\rho_\sigma<1$, the minimum is attained at $\lambda=1/2$.
Therefore
$\gamma_\sigma^2=(1+\rho_\sigma)/2
=(2+\sigma^2)/(2+2\sigma^2)$.
The corresponding vector in
Eq.~\eqref{eq:gaussian-minimax-correlation} is
$\bw_\sigma=(\bg_{1,\sigma}+\bg_{2,\sigma})/2$, so
\[\bb_{\star,\sigma}
=\bSigma_\sigma^{-1/2}\bw_\sigma=(1,1)^\top/(2\sqrt{1+\sigma^2})\] is a positive multiple of
$\be_1+\be_2=(1,1)^\top$.

Finally, since
$\bp_i=\ba_i/(\ba_i^\top\bv)$, here
$\bp_1=\be_1$ and $\bp_2=\be_2$. The smallest Euclidean ball
containing these two points has center
$\bc_{\bv}=(\be_1+\be_2)/2=(1/2,1/2)^\top$ and radius
$R_{\bv}=\lVert\be_1-\be_2\rVert_2/2$, hence
$R_{\bv}^2=1/2$.

Since $\bb_{\star,\sigma}$ is a positive multiple of $(1,1)^\top$,
its standardized score is
\[
T_{\bb_{\star,\sigma}} := \frac{\bb_{\star,\sigma}^\top\bD_\sigma}
{\sqrt{\bb_{\star,\sigma}^\top\,\bSigma_\sigma\, \bb_{\star,\sigma}}}
=
\frac{D_{\sigma,1}+D_{\sigma,2}}
{\sqrt{2(2+\sigma^2)}}.
\]
By symmetry, its correlation with each standardized comparison
variable $D_{\sigma,i}/\sqrt{1+\sigma^2}$ is $\gamma_\sigma$.
Thus, by the definition of $B_u$,
\[
\Pr(D_{\sigma,i}<0\mid T_{\bb_{\star,\sigma}}\geq u)
=
B_u(\gamma_\sigma),
\qquad i=1,2.
\]
Moreover, for $u\geq0$, the events $D_{\sigma,1}<0$ and
$D_{\sigma,2}<0$ are disjoint on
$\{T_{\bb_{\star,\sigma}}\geq u\}$. Therefore
\begin{equation}
\label{eq:gaussian-core-orthant-two-tails}
V_{0,u}^{(\sigma)}(\bb_{\star,\sigma})
=
2B_u(\gamma_\sigma),
\qquad u\geq0.
\end{equation}

At $u=0$, Eq.~\eqref{eq:gaussian-core-orthant-two-tails} gives
$V_{0,0}^{(\sigma)}(\bb_{\star,\sigma})
=
2B_0(\gamma_\sigma)$.
For two standard Gaussian variables with correlation $\rho$, the
bivariate orthant formula gives
$B_0(\rho)=\arccos(\rho)/\pi$. Hence
\[
V_{0,0}^{(\sigma)}(\bb_{\star,\sigma})
=
\frac{2}{\pi}\arccos(\gamma_\sigma)
=
\frac{1}{\pi}\arccos(\rho_\sigma),
\]
where the second equality follows from
$\gamma_\sigma^2=(1+\rho_\sigma)/2$.
Since $1-\rho_\sigma\sim\sigma^2$ and
$\arccos(1-x)\sim\sqrt{2x}$ as $x\downarrow0$,
\[
V_{0,0}^{(\sigma)}(\bb_{\star,\sigma})
\sim
\frac{\sqrt{2}}{\pi}\sigma.
\]
By Eq.~\eqref{eq:gaussian-core-zero-margin-identity}, the same exact
formula, and hence the same asymptotic expansion, holds for every
$\bb\in\Kc\setminus\{\bzero\}$. This proves
Eq.~\eqref{eq:gaussian-orthant-rates}.

Finally, fix $u>0$. Since
$1-\gamma_\sigma^2=\sigma^2/[2(1+\sigma^2)]$, we have
$(1-\gamma_\sigma^2)^{3/2}/\gamma_\sigma
\sim\sigma^3/(2\sqrt{2})$ and
\[
\frac{u^2}{2(1-\gamma_\sigma^2)}
=
\frac{u^2}{\sigma^2}+u^2.
\]
Therefore Eq.~\eqref{eq:gaussian-core-high-correlation-tail} gives
\[
B_u(\gamma_\sigma)
\sim
\frac{e^{-u^2}}
{4\sqrt{2}\,\pi u^2\overline\Phi(u)}
\sigma^3e^{-u^2/\sigma^2}.
\]
Using Eq.~\eqref{eq:gaussian-core-orthant-two-tails} then proves
Eq.~\eqref{eq:gaussian-orthant-positive-margin}.
\end{proof}

\end{document}